\documentclass[10pt,letterpaper]{nova_paper}

\usepackage{amsmath,amsfonts,bm}

\def\eqref#1{equation~\ref{#1}}
\def\1{\bm{1}}

\newcommand{\valid}{\mathcal{D_{\mathrm{valid}}}}

\DeclareMathAlphabet{\mathsfit}{\encodingdefault}{\sfdefault}{m}{sl}
\SetMathAlphabet{\mathsfit}{bold}{\encodingdefault}{\sfdefault}{bx}{n}

\usepackage{url}
\usepackage{xspace}
\graphicspath{{figures/}}
\usepackage{tabularx}
\usepackage{longtable}
\usepackage{array}
\usepackage{multirow}
\usepackage{amssymb}
\usepackage{enumitem}
\usepackage{wrapfig}
\usepackage{placeins}
\usepackage{needspace}
\usepackage{fancyvrb}
\makeatletter

\newcommand{\tablecaption}{\def\@captype{table}\caption}
\newcommand{\figurecaption}{\def\@captype{figure}\caption}
\makeatother
\newcommand{\Result}[1]{\ifcsname paperresult@#1\endcsname\csname paperresult@#1\endcsname\else\PackageError{paper-results}{Unknown result key: #1}{Run scripts/sync_paper_values.py}\fi}
\expandafter\def\csname paperresult@astra.Adapt.correctness_failure\endcsname{0}
\expandafter\def\csname paperresult@astra.Adapt.excluded\endcsname{0}
\expandafter\def\csname paperresult@astra.Adapt.floor_unmet\endcsname{0}
\expandafter\def\csname paperresult@astra.Adapt.gm\endcsname{1.25}
\expandafter\def\csname paperresult@astra.Adapt.measured\endcsname{3}
\expandafter\def\csname paperresult@astra.Adapt.measurement_failure\endcsname{0}
\expandafter\def\csname paperresult@astra.Adapt.runs\endcsname{3}
\expandafter\def\csname paperresult@astra.Adapt.source_rejection\endcsname{0}
\expandafter\def\csname paperresult@astra.Adapt.valid\endcsname{3}
\expandafter\def\csname paperresult@astra.All.correctness_failure\endcsname{0}
\expandafter\def\csname paperresult@astra.All.excluded\endcsname{0}
\expandafter\def\csname paperresult@astra.All.floor_unmet\endcsname{0}
\expandafter\def\csname paperresult@astra.All.gm\endcsname{1.63}
\expandafter\def\csname paperresult@astra.All.measured\endcsname{24}
\expandafter\def\csname paperresult@astra.All.measurement_failure\endcsname{0}
\expandafter\def\csname paperresult@astra.All.runs\endcsname{24}
\expandafter\def\csname paperresult@astra.All.source_rejection\endcsname{0}
\expandafter\def\csname paperresult@astra.All.valid\endcsname{24}
\expandafter\def\csname paperresult@astra.Fixed.correctness_failure\endcsname{0}
\expandafter\def\csname paperresult@astra.Fixed.excluded\endcsname{0}
\expandafter\def\csname paperresult@astra.Fixed.floor_unmet\endcsname{0}
\expandafter\def\csname paperresult@astra.Fixed.gm\endcsname{1.24}
\expandafter\def\csname paperresult@astra.Fixed.measured\endcsname{13}
\expandafter\def\csname paperresult@astra.Fixed.measurement_failure\endcsname{0}
\expandafter\def\csname paperresult@astra.Fixed.runs\endcsname{13}
\expandafter\def\csname paperresult@astra.Fixed.source_rejection\endcsname{0}
\expandafter\def\csname paperresult@astra.Fixed.valid\endcsname{13}
\expandafter\def\csname paperresult@astra.Joint.correctness_failure\endcsname{0}
\expandafter\def\csname paperresult@astra.Joint.excluded\endcsname{0}
\expandafter\def\csname paperresult@astra.Joint.floor_unmet\endcsname{0}
\expandafter\def\csname paperresult@astra.Joint.gm\endcsname{3.10}
\expandafter\def\csname paperresult@astra.Joint.measured\endcsname{5}
\expandafter\def\csname paperresult@astra.Joint.measurement_failure\endcsname{0}
\expandafter\def\csname paperresult@astra.Joint.runs\endcsname{5}
\expandafter\def\csname paperresult@astra.Joint.source_rejection\endcsname{0}
\expandafter\def\csname paperresult@astra.Joint.valid\endcsname{5}
\expandafter\def\csname paperresult@astra.OpenBuild.correctness_failure\endcsname{0}
\expandafter\def\csname paperresult@astra.OpenBuild.excluded\endcsname{0}
\expandafter\def\csname paperresult@astra.OpenBuild.floor_unmet\endcsname{0}
\expandafter\def\csname paperresult@astra.OpenBuild.gm\endcsname{2.38}
\expandafter\def\csname paperresult@astra.OpenBuild.measured\endcsname{3}
\expandafter\def\csname paperresult@astra.OpenBuild.measurement_failure\endcsname{0}
\expandafter\def\csname paperresult@astra.OpenBuild.runs\endcsname{3}
\expandafter\def\csname paperresult@astra.OpenBuild.source_rejection\endcsname{0}
\expandafter\def\csname paperresult@astra.OpenBuild.valid\endcsname{3}
\expandafter\def\csname paperresult@astra.Optimize.correctness_failure\endcsname{0}
\expandafter\def\csname paperresult@astra.Optimize.excluded\endcsname{0}
\expandafter\def\csname paperresult@astra.Optimize.floor_unmet\endcsname{0}
\expandafter\def\csname paperresult@astra.Optimize.gm\endcsname{1.60}
\expandafter\def\csname paperresult@astra.Optimize.measured\endcsname{18}
\expandafter\def\csname paperresult@astra.Optimize.measurement_failure\endcsname{0}
\expandafter\def\csname paperresult@astra.Optimize.runs\endcsname{18}
\expandafter\def\csname paperresult@astra.Optimize.source_rejection\endcsname{0}
\expandafter\def\csname paperresult@astra.Optimize.valid\endcsname{18}
\expandafter\def\csname paperresult@astra.R01.gain.end_to_end_grpo_throughput\endcsname{121.02}
\expandafter\def\csname paperresult@astra.R01.gain_pct\endcsname{121.02}
\expandafter\def\csname paperresult@astra.R01.metric.end_to_end_grpo_throughput\endcsname{2.210}
\expandafter\def\csname paperresult@astra.R01.r2\endcsname{2.21}
\expandafter\def\csname paperresult@astra.R01.r3\endcsname{2.210}
\expandafter\def\csname paperresult@astra.R02.gain.end_to_end_grpo_throughput\endcsname{499.39}
\expandafter\def\csname paperresult@astra.R02.gain_pct\endcsname{499.39}
\expandafter\def\csname paperresult@astra.R02.metric.end_to_end_grpo_throughput\endcsname{5.994}
\expandafter\def\csname paperresult@astra.R02.r2\endcsname{5.99}
\expandafter\def\csname paperresult@astra.R02.r3\endcsname{5.994}
\expandafter\def\csname paperresult@astra.R03.baseline_seconds0\endcsname{1332}
\expandafter\def\csname paperresult@astra.R03.baseline_seconds2\endcsname{1332.33}
\expandafter\def\csname paperresult@astra.R03.candidate_seconds0\endcsname{81}
\expandafter\def\csname paperresult@astra.R03.candidate_seconds2\endcsname{81.08}
\expandafter\def\csname paperresult@astra.R03.gain.end_to_end_ppo_throughput\endcsname{1543.21}
\expandafter\def\csname paperresult@astra.R03.gain_pct\endcsname{1543.21}
\expandafter\def\csname paperresult@astra.R03.metric.end_to_end_ppo_throughput\endcsname{16.432}
\expandafter\def\csname paperresult@astra.R03.r2\endcsname{16.43}
\expandafter\def\csname paperresult@astra.R03.r3\endcsname{16.432}
\expandafter\def\csname paperresult@astra.R04.gain.end_to_end_grpo_throughput\endcsname{33.07}
\expandafter\def\csname paperresult@astra.R04.gain_pct\endcsname{33.07}
\expandafter\def\csname paperresult@astra.R04.metric.end_to_end_grpo_throughput\endcsname{1.331}
\expandafter\def\csname paperresult@astra.R04.r2\endcsname{1.33}
\expandafter\def\csname paperresult@astra.R04.r3\endcsname{1.331}
\expandafter\def\csname paperresult@astra.R05.gain.end_to_end_grpo_throughput\endcsname{153.94}
\expandafter\def\csname paperresult@astra.R05.gain_pct\endcsname{153.94}
\expandafter\def\csname paperresult@astra.R05.metric.end_to_end_grpo_throughput\endcsname{2.539}
\expandafter\def\csname paperresult@astra.R05.r2\endcsname{2.54}
\expandafter\def\csname paperresult@astra.R05.r3\endcsname{2.539}
\expandafter\def\csname paperresult@astra.S01.gain.offline_i384_o256\endcsname{75.52}
\expandafter\def\csname paperresult@astra.S01.gain.offline_i768_o128\endcsname{59.62}
\expandafter\def\csname paperresult@astra.S01.gain.output_throughput\endcsname{68.97}
\expandafter\def\csname paperresult@astra.S01.gain_pct\endcsname{68.97}
\expandafter\def\csname paperresult@astra.S01.metric.offline_i384_o256\endcsname{1.755}
\expandafter\def\csname paperresult@astra.S01.metric.offline_i768_o128\endcsname{1.596}
\expandafter\def\csname paperresult@astra.S01.metric.output_throughput\endcsname{1.690}
\expandafter\def\csname paperresult@astra.S01.r2\endcsname{1.69}
\expandafter\def\csname paperresult@astra.S01.r3\endcsname{1.690}
\expandafter\def\csname paperresult@astra.S02.gain.balanced_c32_i512_o256\endcsname{41.50}
\expandafter\def\csname paperresult@astra.S02.gain.decode_c32_i128_o512\endcsname{77.63}
\expandafter\def\csname paperresult@astra.S02.gain.prefill_c8_i2048_o64\endcsname{33.90}
\expandafter\def\csname paperresult@astra.S02.gain_pct\endcsname{49.86}
\expandafter\def\csname paperresult@astra.S02.metric.balanced_c32_i512_o256\endcsname{1.415}
\expandafter\def\csname paperresult@astra.S02.metric.decode_c32_i128_o512\endcsname{1.776}
\expandafter\def\csname paperresult@astra.S02.metric.prefill_c8_i2048_o64\endcsname{1.339}
\expandafter\def\csname paperresult@astra.S02.r2\endcsname{1.50}
\expandafter\def\csname paperresult@astra.S02.r3\endcsname{1.499}
\expandafter\def\csname paperresult@astra.S03.gain.long_c8_i1024_o32_r3_median_ttft\endcsname{32.60}
\expandafter\def\csname paperresult@astra.S03.gain.short_c8_i256_o32_r5_median_ttft\endcsname{38.58}
\expandafter\def\csname paperresult@astra.S03.gain_pct\endcsname{35.56}
\expandafter\def\csname paperresult@astra.S03.metric.long_c8_i1024_o32_r3_median_ttft\endcsname{1.326}
\expandafter\def\csname paperresult@astra.S03.metric.short_c8_i256_o32_r5_median_ttft\endcsname{1.386}
\expandafter\def\csname paperresult@astra.S03.r2\endcsname{1.36}
\expandafter\def\csname paperresult@astra.S03.r3\endcsname{1.356}
\expandafter\def\csname paperresult@astra.S04.gain.slo_goodput\endcsname{9.09}
\expandafter\def\csname paperresult@astra.S04.gain_pct\endcsname{9.09}
\expandafter\def\csname paperresult@astra.S04.metric.slo_goodput\endcsname{1.091}
\expandafter\def\csname paperresult@astra.S04.r2\endcsname{1.09}
\expandafter\def\csname paperresult@astra.S04.r3\endcsname{1.091}
\expandafter\def\csname paperresult@astra.S05.gain.long_max_e2e_control\endcsname{179.27}
\expandafter\def\csname paperresult@astra.S05.gain.short_p90_ttft\endcsname{26.89}
\expandafter\def\csname paperresult@astra.S05.gain.short_p95_e2e_control\endcsname{7.93}
\expandafter\def\csname paperresult@astra.S05.gain.short_request_throughput_control\endcsname{13.93}
\expandafter\def\csname paperresult@astra.S05.gain_pct\endcsname{26.89}
\expandafter\def\csname paperresult@astra.S05.metric.long_max_e2e_control\endcsname{2.793}
\expandafter\def\csname paperresult@astra.S05.metric.short_p90_ttft\endcsname{1.269}
\expandafter\def\csname paperresult@astra.S05.metric.short_p95_e2e_control\endcsname{1.079}
\expandafter\def\csname paperresult@astra.S05.metric.short_request_throughput_control\endcsname{1.139}
\expandafter\def\csname paperresult@astra.S05.r2\endcsname{1.27}
\expandafter\def\csname paperresult@astra.S05.r3\endcsname{1.269}
\expandafter\def\csname paperresult@astra.S06.gain.independent_output_throughput_control\endcsname{30.10}
\expandafter\def\csname paperresult@astra.S06.gain.shared_output_throughput\endcsname{8.61}
\expandafter\def\csname paperresult@astra.S06.gain.tree_output_throughput\endcsname{8.80}
\expandafter\def\csname paperresult@astra.S06.gain_pct\endcsname{8.71}
\expandafter\def\csname paperresult@astra.S06.metric.independent_output_throughput_control\endcsname{1.301}
\expandafter\def\csname paperresult@astra.S06.metric.shared_output_throughput\endcsname{1.086}
\expandafter\def\csname paperresult@astra.S06.metric.tree_output_throughput\endcsname{1.088}
\expandafter\def\csname paperresult@astra.S06.otherbestr2\endcsname{1.01}
\expandafter\def\csname paperresult@astra.S06.r2\endcsname{1.09}
\expandafter\def\csname paperresult@astra.S06.r3\endcsname{1.087}
\expandafter\def\csname paperresult@astra.S07.gain.balanced_output_throughput\endcsname{0.90}
\expandafter\def\csname paperresult@astra.S07.gain.decode_output_throughput\endcsname{6.47}
\expandafter\def\csname paperresult@astra.S07.gain.prefill_output_throughput\endcsname{2.62}
\expandafter\def\csname paperresult@astra.S07.gain_pct\endcsname{3.30}
\expandafter\def\csname paperresult@astra.S07.metric.balanced_output_throughput\endcsname{1.009}
\expandafter\def\csname paperresult@astra.S07.metric.decode_output_throughput\endcsname{1.065}
\expandafter\def\csname paperresult@astra.S07.metric.prefill_output_throughput\endcsname{1.026}
\expandafter\def\csname paperresult@astra.S07.r2\endcsname{1.03}
\expandafter\def\csname paperresult@astra.S07.r3\endcsname{1.033}
\expandafter\def\csname paperresult@astra.S08.gain.balanced_output_throughput\endcsname{9.41}
\expandafter\def\csname paperresult@astra.S08.gain.decode_output_throughput\endcsname{18.72}
\expandafter\def\csname paperresult@astra.S08.gain.prefill_output_throughput\endcsname{0.97}
\expandafter\def\csname paperresult@astra.S08.gain_pct\endcsname{9.46}
\expandafter\def\csname paperresult@astra.S08.metric.balanced_output_throughput\endcsname{1.094}
\expandafter\def\csname paperresult@astra.S08.metric.decode_output_throughput\endcsname{1.187}
\expandafter\def\csname paperresult@astra.S08.metric.prefill_output_throughput\endcsname{1.010}
\expandafter\def\csname paperresult@astra.S08.r2\endcsname{1.09}
\expandafter\def\csname paperresult@astra.S08.r3\endcsname{1.095}
\expandafter\def\csname paperresult@astra.S09.gain.mixed_long_max_e2e\endcsname{1.81}
\expandafter\def\csname paperresult@astra.S09.gain.mixed_short_p90_ttft\endcsname{0.94}
\expandafter\def\csname paperresult@astra.S09.gain.mixed_short_p95_e2e\endcsname{5.01}
\expandafter\def\csname paperresult@astra.S09.gain.mixed_short_request_throughput\endcsname{6.67}
\expandafter\def\csname paperresult@astra.S09.gain.offline_i384_o256_output_throughput\endcsname{1.33}
\expandafter\def\csname paperresult@astra.S09.gain.offline_i768_o128_output_throughput\endcsname{0.68}
\expandafter\def\csname paperresult@astra.S09.gain.repeated_independent_output_throughput\endcsname{1.87}
\expandafter\def\csname paperresult@astra.S09.gain.repeated_shared_output_throughput\endcsname{2.92}
\expandafter\def\csname paperresult@astra.S09.gain.repeated_tree_output_throughput\endcsname{1.70}
\expandafter\def\csname paperresult@astra.S09.gain.saturation_balanced_c32_i512_o256\endcsname{7.02}
\expandafter\def\csname paperresult@astra.S09.gain.saturation_decode_c32_i128_o512\endcsname{9.08}
\expandafter\def\csname paperresult@astra.S09.gain.saturation_prefill_c8_i2048_o64\endcsname{5.23}
\expandafter\def\csname paperresult@astra.S09.gain.slo_goodput\endcsname{3.99}
\expandafter\def\csname paperresult@astra.S09.gain.ttft_long_c8_i1024_o32_r3\endcsname{5.32}
\expandafter\def\csname paperresult@astra.S09.gain.ttft_short_c8_i256_o32_r5\endcsname{4.59}
\expandafter\def\csname paperresult@astra.S09.gain_pct\endcsname{3.36}
\expandafter\def\csname paperresult@astra.S09.metric.mixed_long_max_e2e\endcsname{1.018}
\expandafter\def\csname paperresult@astra.S09.metric.mixed_short_p90_ttft\endcsname{1.009}
\expandafter\def\csname paperresult@astra.S09.metric.mixed_short_p95_e2e\endcsname{1.050}
\expandafter\def\csname paperresult@astra.S09.metric.mixed_short_request_throughput\endcsname{1.067}
\expandafter\def\csname paperresult@astra.S09.metric.offline_i384_o256_output_throughput\endcsname{1.013}
\expandafter\def\csname paperresult@astra.S09.metric.offline_i768_o128_output_throughput\endcsname{1.007}
\expandafter\def\csname paperresult@astra.S09.metric.repeated_independent_output_throughput\endcsname{1.019}
\expandafter\def\csname paperresult@astra.S09.metric.repeated_shared_output_throughput\endcsname{1.029}
\expandafter\def\csname paperresult@astra.S09.metric.repeated_tree_output_throughput\endcsname{1.017}
\expandafter\def\csname paperresult@astra.S09.metric.saturation_balanced_c32_i512_o256\endcsname{1.070}
\expandafter\def\csname paperresult@astra.S09.metric.saturation_decode_c32_i128_o512\endcsname{1.091}
\expandafter\def\csname paperresult@astra.S09.metric.saturation_prefill_c8_i2048_o64\endcsname{1.052}
\expandafter\def\csname paperresult@astra.S09.metric.slo_goodput\endcsname{1.040}
\expandafter\def\csname paperresult@astra.S09.metric.ttft_long_c8_i1024_o32_r3\endcsname{1.053}
\expandafter\def\csname paperresult@astra.S09.metric.ttft_short_c8_i256_o32_r5\endcsname{1.046}
\expandafter\def\csname paperresult@astra.S09.mixed\endcsname{1.009}
\expandafter\def\csname paperresult@astra.S09.offline\endcsname{1.010}
\expandafter\def\csname paperresult@astra.S09.otherfive\endcsname{1.038}
\expandafter\def\csname paperresult@astra.S09.r2\endcsname{1.03}
\expandafter\def\csname paperresult@astra.S09.r3\endcsname{1.034}
\expandafter\def\csname paperresult@astra.S09.repeated\endcsname{1.023}
\expandafter\def\csname paperresult@astra.S09.saturation\endcsname{1.071}
\expandafter\def\csname paperresult@astra.S09.slo\endcsname{1.040}
\expandafter\def\csname paperresult@astra.S09.ttft\endcsname{1.050}
\expandafter\def\csname paperresult@astra.S10.gain.balanced_request_throughput\endcsname{213.76}
\expandafter\def\csname paperresult@astra.S10.gain.mixed_request_throughput\endcsname{122.50}
\expandafter\def\csname paperresult@astra.S10.gain_pct\endcsname{164.22}
\expandafter\def\csname paperresult@astra.S10.metric.balanced_request_throughput\endcsname{3.138}
\expandafter\def\csname paperresult@astra.S10.metric.mixed_request_throughput\endcsname{2.225}
\expandafter\def\csname paperresult@astra.S10.r2\endcsname{2.64}
\expandafter\def\csname paperresult@astra.S10.r3\endcsname{2.642}
\expandafter\def\csname paperresult@astra.S11.gain.shifted_prefill_geomean_output_throughput\endcsname{2.95}
\expandafter\def\csname paperresult@astra.S11.gain.steady_decode_output_throughput\endcsname{1.91}
\expandafter\def\csname paperresult@astra.S11.gain_pct\endcsname{2.43}
\expandafter\def\csname paperresult@astra.S11.metric.shifted_prefill_geomean_output_throughput\endcsname{1.030}
\expandafter\def\csname paperresult@astra.S11.metric.steady_decode_output_throughput\endcsname{1.019}
\expandafter\def\csname paperresult@astra.S11.r2\endcsname{1.02}
\expandafter\def\csname paperresult@astra.S11.r3\endcsname{1.024}
\expandafter\def\csname paperresult@astra.S12.gain.decode_output_throughput\endcsname{23.43}
\expandafter\def\csname paperresult@astra.S12.gain.prefill_output_throughput\endcsname{68.40}
\expandafter\def\csname paperresult@astra.S12.gain_pct\endcsname{44.17}
\expandafter\def\csname paperresult@astra.S12.metric.decode_output_throughput\endcsname{1.234}
\expandafter\def\csname paperresult@astra.S12.metric.prefill_output_throughput\endcsname{1.684}
\expandafter\def\csname paperresult@astra.S12.r2\endcsname{1.44}
\expandafter\def\csname paperresult@astra.S12.r3\endcsname{1.442}
\expandafter\def\csname paperresult@astra.S13.gain.decode_c1_i128_o512\endcsname{25.90}
\expandafter\def\csname paperresult@astra.S13.gain.prefill_c1_i2048_o32\endcsname{17.48}
\expandafter\def\csname paperresult@astra.S13.gain.saturation_balanced_c64_i512_o256\endcsname{-11.48}
\expandafter\def\csname paperresult@astra.S13.gain.saturation_decode_c64_i128_o512\endcsname{-15.99}
\expandafter\def\csname paperresult@astra.S13.gain.saturation_prefill_c32_i2048_o64\endcsname{-1.02}
\expandafter\def\csname paperresult@astra.S13.gain.slo_c64_i512_o128\endcsname{9.60}
\expandafter\def\csname paperresult@astra.S13.gain_pct\endcsname{9.99}
\expandafter\def\csname paperresult@astra.S13.metric.decode_c1_i128_o512\endcsname{1.259}
\expandafter\def\csname paperresult@astra.S13.metric.prefill_c1_i2048_o32\endcsname{1.175}
\expandafter\def\csname paperresult@astra.S13.metric.saturation_balanced_c64_i512_o256\endcsname{0.885}
\expandafter\def\csname paperresult@astra.S13.metric.saturation_decode_c64_i128_o512\endcsname{0.840}
\expandafter\def\csname paperresult@astra.S13.metric.saturation_prefill_c32_i2048_o64\endcsname{0.990}
\expandafter\def\csname paperresult@astra.S13.metric.slo_c64_i512_o128\endcsname{1.096}
\expandafter\def\csname paperresult@astra.S13.r2\endcsname{1.10}
\expandafter\def\csname paperresult@astra.S13.r3\endcsname{1.100}
\expandafter\def\csname paperresult@astra.T01.gain.end_to_end_training_tokens_per_second\endcsname{6.77}
\expandafter\def\csname paperresult@astra.T01.gain.steady_state_training_tokens_per_second\endcsname{9.80}
\expandafter\def\csname paperresult@astra.T01.gain_pct\endcsname{9.18}
\expandafter\def\csname paperresult@astra.T01.metric.end_to_end_training_tokens_per_second\endcsname{1.068}
\expandafter\def\csname paperresult@astra.T01.metric.steady_state_training_tokens_per_second\endcsname{1.098}
\expandafter\def\csname paperresult@astra.T01.r2\endcsname{1.09}
\expandafter\def\csname paperresult@astra.T01.r3\endcsname{1.092}
\expandafter\def\csname paperresult@astra.T02.gain.end_to_end_training_tokens_per_second\endcsname{1.79}
\expandafter\def\csname paperresult@astra.T02.gain.steady_state_training_tokens_per_second\endcsname{2.99}
\expandafter\def\csname paperresult@astra.T02.gain_pct\endcsname{2.75}
\expandafter\def\csname paperresult@astra.T02.metric.end_to_end_training_tokens_per_second\endcsname{1.018}
\expandafter\def\csname paperresult@astra.T02.metric.steady_state_training_tokens_per_second\endcsname{1.030}
\expandafter\def\csname paperresult@astra.T02.r2\endcsname{1.03}
\expandafter\def\csname paperresult@astra.T02.r3\endcsname{1.027}
\expandafter\def\csname paperresult@astra.T03.gain.many_boundary_end_to_end_tokens_per_second\endcsname{4.34}
\expandafter\def\csname paperresult@astra.T03.gain.many_boundary_steady_state_tokens_per_second\endcsname{7.56}
\expandafter\def\csname paperresult@astra.T03.gain.mixed_boundary_end_to_end_tokens_per_second\endcsname{2.97}
\expandafter\def\csname paperresult@astra.T03.gain.mixed_boundary_steady_state_tokens_per_second\endcsname{5.33}
\expandafter\def\csname paperresult@astra.T03.gain_pct\endcsname{5.88}
\expandafter\def\csname paperresult@astra.T03.metric.many_boundary_end_to_end_tokens_per_second\endcsname{1.043}
\expandafter\def\csname paperresult@astra.T03.metric.many_boundary_steady_state_tokens_per_second\endcsname{1.076}
\expandafter\def\csname paperresult@astra.T03.metric.mixed_boundary_end_to_end_tokens_per_second\endcsname{1.030}
\expandafter\def\csname paperresult@astra.T03.metric.mixed_boundary_steady_state_tokens_per_second\endcsname{1.053}
\expandafter\def\csname paperresult@astra.T03.r2\endcsname{1.06}
\expandafter\def\csname paperresult@astra.T03.r3\endcsname{1.059}
\expandafter\def\csname paperresult@astra.T04.gain.end_to_end_training_tokens_per_second\endcsname{5.19}
\expandafter\def\csname paperresult@astra.T04.gain.steady_state_training_tokens_per_second\endcsname{7.47}
\expandafter\def\csname paperresult@astra.T04.gain_pct\endcsname{7.01}
\expandafter\def\csname paperresult@astra.T04.metric.end_to_end_training_tokens_per_second\endcsname{1.052}
\expandafter\def\csname paperresult@astra.T04.metric.steady_state_training_tokens_per_second\endcsname{1.075}
\expandafter\def\csname paperresult@astra.T04.r2\endcsname{1.07}
\expandafter\def\csname paperresult@astra.T04.r3\endcsname{1.070}
\expandafter\def\csname paperresult@astra.T05.gain.end_to_end_training_tokens_per_second\endcsname{1.62}
\expandafter\def\csname paperresult@astra.T05.gain.steady_state_training_tokens_per_second\endcsname{2.86}
\expandafter\def\csname paperresult@astra.T05.gain_pct\endcsname{2.61}
\expandafter\def\csname paperresult@astra.T05.metric.end_to_end_training_tokens_per_second\endcsname{1.016}
\expandafter\def\csname paperresult@astra.T05.metric.steady_state_training_tokens_per_second\endcsname{1.029}
\expandafter\def\csname paperresult@astra.T05.r2\endcsname{1.03}
\expandafter\def\csname paperresult@astra.T05.r3\endcsname{1.026}
\expandafter\def\csname paperresult@astra.T06.gain.geometric_mean_tokens_per_second\endcsname{382.34}
\expandafter\def\csname paperresult@astra.T06.gain.slowest_profile_tokens_per_second\endcsname{599.90}
\expandafter\def\csname paperresult@astra.T06.gain_pct\endcsname{382.34}
\expandafter\def\csname paperresult@astra.T06.metric.geometric_mean_tokens_per_second\endcsname{4.823}
\expandafter\def\csname paperresult@astra.T06.metric.slowest_profile_tokens_per_second\endcsname{6.999}
\expandafter\def\csname paperresult@astra.T06.r2\endcsname{4.82}
\expandafter\def\csname paperresult@astra.T06.r3\endcsname{4.823}
\expandafter\def\csname paperresult@astra.codex.output_ratio\endcsname{1.9}
\expandafter\def\csname paperresult@astra.codex.token_reduction\endcsname{32}
\expandafter\def\csname paperresult@astra.coverage.1.0\endcsname{24}
\expandafter\def\csname paperresult@astra.coverage.1.1\endcsname{12}
\expandafter\def\csname paperresult@astra.coverage.1.2\endcsname{12}
\expandafter\def\csname paperresult@astra.coverage.1.5\endcsname{7}
\expandafter\def\csname paperresult@astra.coverage.2.0\endcsname{6}
\expandafter\def\csname paperresult@astra.rl.correctness_failure\endcsname{0}
\expandafter\def\csname paperresult@astra.rl.excluded\endcsname{0}
\expandafter\def\csname paperresult@astra.rl.floor_unmet\endcsname{0}
\expandafter\def\csname paperresult@astra.rl.gm\endcsname{3.74}
\expandafter\def\csname paperresult@astra.rl.measured\endcsname{5}
\expandafter\def\csname paperresult@astra.rl.measurement_failure\endcsname{0}
\expandafter\def\csname paperresult@astra.rl.runs\endcsname{5}
\expandafter\def\csname paperresult@astra.rl.source_rejection\endcsname{0}
\expandafter\def\csname paperresult@astra.rl.valid\endcsname{5}
\expandafter\def\csname paperresult@astra.serving.correctness_failure\endcsname{0}
\expandafter\def\csname paperresult@astra.serving.excluded\endcsname{0}
\expandafter\def\csname paperresult@astra.serving.floor_unmet\endcsname{0}
\expandafter\def\csname paperresult@astra.serving.gm\endcsname{1.28}
\expandafter\def\csname paperresult@astra.serving.measured\endcsname{13}
\expandafter\def\csname paperresult@astra.serving.measurement_failure\endcsname{0}
\expandafter\def\csname paperresult@astra.serving.runs\endcsname{13}
\expandafter\def\csname paperresult@astra.serving.source_rejection\endcsname{0}
\expandafter\def\csname paperresult@astra.serving.valid\endcsname{13}
\expandafter\def\csname paperresult@astra.task_maxima\endcsname{12}
\expandafter\def\csname paperresult@astra.terminal\endcsname{21}
\expandafter\def\csname paperresult@astra.training.correctness_failure\endcsname{0}
\expandafter\def\csname paperresult@astra.training.excluded\endcsname{0}
\expandafter\def\csname paperresult@astra.training.floor_unmet\endcsname{0}
\expandafter\def\csname paperresult@astra.training.gm\endcsname{1.36}
\expandafter\def\csname paperresult@astra.training.measured\endcsname{6}
\expandafter\def\csname paperresult@astra.training.measurement_failure\endcsname{0}
\expandafter\def\csname paperresult@astra.training.runs\endcsname{6}
\expandafter\def\csname paperresult@astra.training.source_rejection\endcsname{0}
\expandafter\def\csname paperresult@astra.training.valid\endcsname{6}
\expandafter\def\csname paperresult@astra.usage.outputK\endcsname{125.53}
\expandafter\def\csname paperresult@astra.usage.tools\endcsname{257.0}
\expandafter\def\csname paperresult@astra.usage.totalM\endcsname{21.00}
\expandafter\def\csname paperresult@codex.Adapt.correctness_failure\endcsname{0}
\expandafter\def\csname paperresult@codex.Adapt.excluded\endcsname{0}
\expandafter\def\csname paperresult@codex.Adapt.floor_unmet\endcsname{0}
\expandafter\def\csname paperresult@codex.Adapt.gm\endcsname{1.37}
\expandafter\def\csname paperresult@codex.Adapt.measured\endcsname{3}
\expandafter\def\csname paperresult@codex.Adapt.measurement_failure\endcsname{0}
\expandafter\def\csname paperresult@codex.Adapt.runs\endcsname{3}
\expandafter\def\csname paperresult@codex.Adapt.source_rejection\endcsname{0}
\expandafter\def\csname paperresult@codex.Adapt.valid\endcsname{3}
\expandafter\def\csname paperresult@codex.All.correctness_failure\endcsname{0}
\expandafter\def\csname paperresult@codex.All.excluded\endcsname{1}
\expandafter\def\csname paperresult@codex.All.floor_unmet\endcsname{0}
\expandafter\def\csname paperresult@codex.All.gm\endcsname{1.39}
\expandafter\def\csname paperresult@codex.All.measured\endcsname{24}
\expandafter\def\csname paperresult@codex.All.measurement_failure\endcsname{0}
\expandafter\def\csname paperresult@codex.All.runs\endcsname{24}
\expandafter\def\csname paperresult@codex.All.source_rejection\endcsname{1}
\expandafter\def\csname paperresult@codex.All.valid\endcsname{23}
\expandafter\def\csname paperresult@codex.Fixed.correctness_failure\endcsname{0}
\expandafter\def\csname paperresult@codex.Fixed.excluded\endcsname{0}
\expandafter\def\csname paperresult@codex.Fixed.floor_unmet\endcsname{0}
\expandafter\def\csname paperresult@codex.Fixed.gm\endcsname{1.15}
\expandafter\def\csname paperresult@codex.Fixed.measured\endcsname{13}
\expandafter\def\csname paperresult@codex.Fixed.measurement_failure\endcsname{0}
\expandafter\def\csname paperresult@codex.Fixed.runs\endcsname{13}
\expandafter\def\csname paperresult@codex.Fixed.source_rejection\endcsname{0}
\expandafter\def\csname paperresult@codex.Fixed.valid\endcsname{13}
\expandafter\def\csname paperresult@codex.Joint.correctness_failure\endcsname{0}
\expandafter\def\csname paperresult@codex.Joint.excluded\endcsname{1}
\expandafter\def\csname paperresult@codex.Joint.floor_unmet\endcsname{0}
\expandafter\def\csname paperresult@codex.Joint.gm\endcsname{2.18}
\expandafter\def\csname paperresult@codex.Joint.measured\endcsname{5}
\expandafter\def\csname paperresult@codex.Joint.measurement_failure\endcsname{0}
\expandafter\def\csname paperresult@codex.Joint.runs\endcsname{5}
\expandafter\def\csname paperresult@codex.Joint.source_rejection\endcsname{1}
\expandafter\def\csname paperresult@codex.Joint.valid\endcsname{4}
\expandafter\def\csname paperresult@codex.OpenBuild.correctness_failure\endcsname{0}
\expandafter\def\csname paperresult@codex.OpenBuild.excluded\endcsname{0}
\expandafter\def\csname paperresult@codex.OpenBuild.floor_unmet\endcsname{0}
\expandafter\def\csname paperresult@codex.OpenBuild.gm\endcsname{1.71}
\expandafter\def\csname paperresult@codex.OpenBuild.measured\endcsname{3}
\expandafter\def\csname paperresult@codex.OpenBuild.measurement_failure\endcsname{0}
\expandafter\def\csname paperresult@codex.OpenBuild.runs\endcsname{3}
\expandafter\def\csname paperresult@codex.OpenBuild.source_rejection\endcsname{0}
\expandafter\def\csname paperresult@codex.OpenBuild.valid\endcsname{3}
\expandafter\def\csname paperresult@codex.Optimize.correctness_failure\endcsname{0}
\expandafter\def\csname paperresult@codex.Optimize.excluded\endcsname{1}
\expandafter\def\csname paperresult@codex.Optimize.floor_unmet\endcsname{0}
\expandafter\def\csname paperresult@codex.Optimize.gm\endcsname{1.34}
\expandafter\def\csname paperresult@codex.Optimize.measured\endcsname{18}
\expandafter\def\csname paperresult@codex.Optimize.measurement_failure\endcsname{0}
\expandafter\def\csname paperresult@codex.Optimize.runs\endcsname{18}
\expandafter\def\csname paperresult@codex.Optimize.source_rejection\endcsname{1}
\expandafter\def\csname paperresult@codex.Optimize.valid\endcsname{17}
\expandafter\def\csname paperresult@codex.R01.gain.end_to_end_grpo_throughput\endcsname{87.96}
\expandafter\def\csname paperresult@codex.R01.gain_pct\endcsname{87.96}
\expandafter\def\csname paperresult@codex.R01.metric.end_to_end_grpo_throughput\endcsname{1.880}
\expandafter\def\csname paperresult@codex.R01.r2\endcsname{1.88}
\expandafter\def\csname paperresult@codex.R01.r3\endcsname{1.880}
\expandafter\def\csname paperresult@codex.R03.baseline_seconds0\endcsname{1306}
\expandafter\def\csname paperresult@codex.R03.baseline_seconds2\endcsname{1305.73}
\expandafter\def\csname paperresult@codex.R03.candidate_seconds0\endcsname{172}
\expandafter\def\csname paperresult@codex.R03.candidate_seconds2\endcsname{172.17}
\expandafter\def\csname paperresult@codex.R03.gain.end_to_end_ppo_throughput\endcsname{658.40}
\expandafter\def\csname paperresult@codex.R03.gain_pct\endcsname{658.40}
\expandafter\def\csname paperresult@codex.R03.metric.end_to_end_ppo_throughput\endcsname{7.584}
\expandafter\def\csname paperresult@codex.R03.r2\endcsname{7.58}
\expandafter\def\csname paperresult@codex.R03.r3\endcsname{7.584}
\expandafter\def\csname paperresult@codex.R04.gain.end_to_end_grpo_throughput\endcsname{49.02}
\expandafter\def\csname paperresult@codex.R04.gain_pct\endcsname{49.02}
\expandafter\def\csname paperresult@codex.R04.metric.end_to_end_grpo_throughput\endcsname{1.490}
\expandafter\def\csname paperresult@codex.R04.r2\endcsname{1.49}
\expandafter\def\csname paperresult@codex.R04.r3\endcsname{1.490}
\expandafter\def\csname paperresult@codex.R05.gain.end_to_end_grpo_throughput\endcsname{45.27}
\expandafter\def\csname paperresult@codex.R05.gain_pct\endcsname{45.27}
\expandafter\def\csname paperresult@codex.R05.metric.end_to_end_grpo_throughput\endcsname{1.453}
\expandafter\def\csname paperresult@codex.R05.r2\endcsname{1.45}
\expandafter\def\csname paperresult@codex.R05.r3\endcsname{1.453}
\expandafter\def\csname paperresult@codex.S01.gain.offline_i384_o256\endcsname{52.99}
\expandafter\def\csname paperresult@codex.S01.gain.offline_i768_o128\endcsname{31.76}
\expandafter\def\csname paperresult@codex.S01.gain.output_throughput\endcsname{42.41}
\expandafter\def\csname paperresult@codex.S01.gain_pct\endcsname{42.41}
\expandafter\def\csname paperresult@codex.S01.metric.offline_i384_o256\endcsname{1.530}
\expandafter\def\csname paperresult@codex.S01.metric.offline_i768_o128\endcsname{1.318}
\expandafter\def\csname paperresult@codex.S01.metric.output_throughput\endcsname{1.424}
\expandafter\def\csname paperresult@codex.S01.r2\endcsname{1.42}
\expandafter\def\csname paperresult@codex.S01.r3\endcsname{1.424}
\expandafter\def\csname paperresult@codex.S02.gain.balanced_c32_i512_o256\endcsname{7.63}
\expandafter\def\csname paperresult@codex.S02.gain.decode_c32_i128_o512\endcsname{1.96}
\expandafter\def\csname paperresult@codex.S02.gain.prefill_c8_i2048_o64\endcsname{8.76}
\expandafter\def\csname paperresult@codex.S02.gain_pct\endcsname{6.08}
\expandafter\def\csname paperresult@codex.S02.metric.balanced_c32_i512_o256\endcsname{1.076}
\expandafter\def\csname paperresult@codex.S02.metric.decode_c32_i128_o512\endcsname{1.020}
\expandafter\def\csname paperresult@codex.S02.metric.prefill_c8_i2048_o64\endcsname{1.088}
\expandafter\def\csname paperresult@codex.S02.r2\endcsname{1.06}
\expandafter\def\csname paperresult@codex.S02.r3\endcsname{1.061}
\expandafter\def\csname paperresult@codex.S03.gain.long_c8_i1024_o32_r3_median_ttft\endcsname{6.84}
\expandafter\def\csname paperresult@codex.S03.gain.short_c8_i256_o32_r5_median_ttft\endcsname{6.36}
\expandafter\def\csname paperresult@codex.S03.gain_pct\endcsname{6.60}
\expandafter\def\csname paperresult@codex.S03.metric.long_c8_i1024_o32_r3_median_ttft\endcsname{1.068}
\expandafter\def\csname paperresult@codex.S03.metric.short_c8_i256_o32_r5_median_ttft\endcsname{1.064}
\expandafter\def\csname paperresult@codex.S03.r2\endcsname{1.07}
\expandafter\def\csname paperresult@codex.S03.r3\endcsname{1.066}
\expandafter\def\csname paperresult@codex.S04.gain.slo_goodput\endcsname{9.00}
\expandafter\def\csname paperresult@codex.S04.gain_pct\endcsname{9.00}
\expandafter\def\csname paperresult@codex.S04.metric.slo_goodput\endcsname{1.090}
\expandafter\def\csname paperresult@codex.S04.r2\endcsname{1.09}
\expandafter\def\csname paperresult@codex.S04.r3\endcsname{1.090}
\expandafter\def\csname paperresult@codex.S05.gain.long_max_e2e_control\endcsname{-2.94}
\expandafter\def\csname paperresult@codex.S05.gain.short_p90_ttft\endcsname{4.62}
\expandafter\def\csname paperresult@codex.S05.gain.short_p95_e2e_control\endcsname{2.29}
\expandafter\def\csname paperresult@codex.S05.gain.short_request_throughput_control\endcsname{10.17}
\expandafter\def\csname paperresult@codex.S05.gain_pct\endcsname{4.62}
\expandafter\def\csname paperresult@codex.S05.metric.long_max_e2e_control\endcsname{0.971}
\expandafter\def\csname paperresult@codex.S05.metric.short_p90_ttft\endcsname{1.046}
\expandafter\def\csname paperresult@codex.S05.metric.short_p95_e2e_control\endcsname{1.023}
\expandafter\def\csname paperresult@codex.S05.metric.short_request_throughput_control\endcsname{1.102}
\expandafter\def\csname paperresult@codex.S05.r2\endcsname{1.05}
\expandafter\def\csname paperresult@codex.S05.r3\endcsname{1.046}
\expandafter\def\csname paperresult@codex.S06.gain.independent_output_throughput_control\endcsname{1.04}
\expandafter\def\csname paperresult@codex.S06.gain.shared_output_throughput\endcsname{0.42}
\expandafter\def\csname paperresult@codex.S06.gain.tree_output_throughput\endcsname{-0.01}
\expandafter\def\csname paperresult@codex.S06.gain_pct\endcsname{0.20}
\expandafter\def\csname paperresult@codex.S06.metric.independent_output_throughput_control\endcsname{1.010}
\expandafter\def\csname paperresult@codex.S06.metric.shared_output_throughput\endcsname{1.004}
\expandafter\def\csname paperresult@codex.S06.metric.tree_output_throughput\endcsname{1.000}
\expandafter\def\csname paperresult@codex.S06.r2\endcsname{1.00}
\expandafter\def\csname paperresult@codex.S06.r3\endcsname{1.002}
\expandafter\def\csname paperresult@codex.S07.gain.balanced_output_throughput\endcsname{0.57}
\expandafter\def\csname paperresult@codex.S07.gain.decode_output_throughput\endcsname{-0.24}
\expandafter\def\csname paperresult@codex.S07.gain.prefill_output_throughput\endcsname{2.76}
\expandafter\def\csname paperresult@codex.S07.gain_pct\endcsname{1.02}
\expandafter\def\csname paperresult@codex.S07.metric.balanced_output_throughput\endcsname{1.006}
\expandafter\def\csname paperresult@codex.S07.metric.decode_output_throughput\endcsname{0.998}
\expandafter\def\csname paperresult@codex.S07.metric.prefill_output_throughput\endcsname{1.028}
\expandafter\def\csname paperresult@codex.S07.r2\endcsname{1.01}
\expandafter\def\csname paperresult@codex.S07.r3\endcsname{1.010}
\expandafter\def\csname paperresult@codex.S08.gain.balanced_output_throughput\endcsname{13.23}
\expandafter\def\csname paperresult@codex.S08.gain.decode_output_throughput\endcsname{23.21}
\expandafter\def\csname paperresult@codex.S08.gain.prefill_output_throughput\endcsname{0.49}
\expandafter\def\csname paperresult@codex.S08.gain_pct\endcsname{11.92}
\expandafter\def\csname paperresult@codex.S08.metric.balanced_output_throughput\endcsname{1.132}
\expandafter\def\csname paperresult@codex.S08.metric.decode_output_throughput\endcsname{1.232}
\expandafter\def\csname paperresult@codex.S08.metric.prefill_output_throughput\endcsname{1.005}
\expandafter\def\csname paperresult@codex.S08.r2\endcsname{1.12}
\expandafter\def\csname paperresult@codex.S08.r3\endcsname{1.119}
\expandafter\def\csname paperresult@codex.S09.gain.mixed_long_max_e2e\endcsname{10.59}
\expandafter\def\csname paperresult@codex.S09.gain.mixed_short_p90_ttft\endcsname{1.54}
\expandafter\def\csname paperresult@codex.S09.gain.mixed_short_p95_e2e\endcsname{5.92}
\expandafter\def\csname paperresult@codex.S09.gain.mixed_short_request_throughput\endcsname{11.07}
\expandafter\def\csname paperresult@codex.S09.gain.offline_i384_o256_output_throughput\endcsname{-0.26}
\expandafter\def\csname paperresult@codex.S09.gain.offline_i768_o128_output_throughput\endcsname{-0.86}
\expandafter\def\csname paperresult@codex.S09.gain.repeated_independent_output_throughput\endcsname{0.80}
\expandafter\def\csname paperresult@codex.S09.gain.repeated_shared_output_throughput\endcsname{5.08}
\expandafter\def\csname paperresult@codex.S09.gain.repeated_tree_output_throughput\endcsname{2.95}
\expandafter\def\csname paperresult@codex.S09.gain.saturation_balanced_c32_i512_o256\endcsname{6.69}
\expandafter\def\csname paperresult@codex.S09.gain.saturation_decode_c32_i128_o512\endcsname{1.80}
\expandafter\def\csname paperresult@codex.S09.gain.saturation_prefill_c8_i2048_o64\endcsname{4.04}
\expandafter\def\csname paperresult@codex.S09.gain.slo_goodput\endcsname{6.18}
\expandafter\def\csname paperresult@codex.S09.gain.ttft_long_c8_i1024_o32_r3\endcsname{2.61}
\expandafter\def\csname paperresult@codex.S09.gain.ttft_short_c8_i256_o32_r5\endcsname{4.37}
\expandafter\def\csname paperresult@codex.S09.gain_pct\endcsname{3.11}
\expandafter\def\csname paperresult@codex.S09.metric.mixed_long_max_e2e\endcsname{1.106}
\expandafter\def\csname paperresult@codex.S09.metric.mixed_short_p90_ttft\endcsname{1.015}
\expandafter\def\csname paperresult@codex.S09.metric.mixed_short_p95_e2e\endcsname{1.059}
\expandafter\def\csname paperresult@codex.S09.metric.mixed_short_request_throughput\endcsname{1.111}
\expandafter\def\csname paperresult@codex.S09.metric.offline_i384_o256_output_throughput\endcsname{0.997}
\expandafter\def\csname paperresult@codex.S09.metric.offline_i768_o128_output_throughput\endcsname{0.991}
\expandafter\def\csname paperresult@codex.S09.metric.repeated_independent_output_throughput\endcsname{1.008}
\expandafter\def\csname paperresult@codex.S09.metric.repeated_shared_output_throughput\endcsname{1.051}
\expandafter\def\csname paperresult@codex.S09.metric.repeated_tree_output_throughput\endcsname{1.029}
\expandafter\def\csname paperresult@codex.S09.metric.saturation_balanced_c32_i512_o256\endcsname{1.067}
\expandafter\def\csname paperresult@codex.S09.metric.saturation_decode_c32_i128_o512\endcsname{1.018}
\expandafter\def\csname paperresult@codex.S09.metric.saturation_prefill_c8_i2048_o64\endcsname{1.040}
\expandafter\def\csname paperresult@codex.S09.metric.slo_goodput\endcsname{1.062}
\expandafter\def\csname paperresult@codex.S09.metric.ttft_long_c8_i1024_o32_r3\endcsname{1.026}
\expandafter\def\csname paperresult@codex.S09.metric.ttft_short_c8_i256_o32_r5\endcsname{1.044}
\expandafter\def\csname paperresult@codex.S09.mixed\endcsname{1.015}
\expandafter\def\csname paperresult@codex.S09.offline\endcsname{0.994}
\expandafter\def\csname paperresult@codex.S09.otherfive\endcsname{1.039}
\expandafter\def\csname paperresult@codex.S09.r2\endcsname{1.03}
\expandafter\def\csname paperresult@codex.S09.r3\endcsname{1.031}
\expandafter\def\csname paperresult@codex.S09.repeated\endcsname{1.040}
\expandafter\def\csname paperresult@codex.S09.saturation\endcsname{1.042}
\expandafter\def\csname paperresult@codex.S09.slo\endcsname{1.062}
\expandafter\def\csname paperresult@codex.S09.ttft\endcsname{1.035}
\expandafter\def\csname paperresult@codex.S10.gain.balanced_request_throughput\endcsname{160.36}
\expandafter\def\csname paperresult@codex.S10.gain.mixed_request_throughput\endcsname{95.94}
\expandafter\def\csname paperresult@codex.S10.gain_pct\endcsname{125.86}
\expandafter\def\csname paperresult@codex.S10.metric.balanced_request_throughput\endcsname{2.604}
\expandafter\def\csname paperresult@codex.S10.metric.mixed_request_throughput\endcsname{1.959}
\expandafter\def\csname paperresult@codex.S10.r2\endcsname{2.26}
\expandafter\def\csname paperresult@codex.S10.r3\endcsname{2.259}
\expandafter\def\csname paperresult@codex.S11.gain.shifted_prefill_geomean_output_throughput\endcsname{3.63}
\expandafter\def\csname paperresult@codex.S11.gain.steady_decode_output_throughput\endcsname{4.46}
\expandafter\def\csname paperresult@codex.S11.gain_pct\endcsname{4.04}
\expandafter\def\csname paperresult@codex.S11.metric.shifted_prefill_geomean_output_throughput\endcsname{1.036}
\expandafter\def\csname paperresult@codex.S11.metric.steady_decode_output_throughput\endcsname{1.045}
\expandafter\def\csname paperresult@codex.S11.r2\endcsname{1.04}
\expandafter\def\csname paperresult@codex.S11.r3\endcsname{1.040}
\expandafter\def\csname paperresult@codex.S12.gain.decode_output_throughput\endcsname{8.44}
\expandafter\def\csname paperresult@codex.S12.gain.prefill_output_throughput\endcsname{52.41}
\expandafter\def\csname paperresult@codex.S12.gain_pct\endcsname{28.56}
\expandafter\def\csname paperresult@codex.S12.metric.decode_output_throughput\endcsname{1.084}
\expandafter\def\csname paperresult@codex.S12.metric.prefill_output_throughput\endcsname{1.524}
\expandafter\def\csname paperresult@codex.S12.r2\endcsname{1.29}
\expandafter\def\csname paperresult@codex.S12.r3\endcsname{1.286}
\expandafter\def\csname paperresult@codex.S13.gain.decode_c1_i128_o512\endcsname{-0.89}
\expandafter\def\csname paperresult@codex.S13.gain.prefill_c1_i2048_o32\endcsname{4.52}
\expandafter\def\csname paperresult@codex.S13.gain.saturation_balanced_c64_i512_o256\endcsname{-6.21}
\expandafter\def\csname paperresult@codex.S13.gain.saturation_decode_c64_i128_o512\endcsname{-5.39}
\expandafter\def\csname paperresult@codex.S13.gain.saturation_prefill_c32_i2048_o64\endcsname{6.69}
\expandafter\def\csname paperresult@codex.S13.gain.slo_c64_i512_o128\endcsname{-2.92}
\expandafter\def\csname paperresult@codex.S13.gain_pct\endcsname{-0.31}
\expandafter\def\csname paperresult@codex.S13.metric.decode_c1_i128_o512\endcsname{0.991}
\expandafter\def\csname paperresult@codex.S13.metric.prefill_c1_i2048_o32\endcsname{1.045}
\expandafter\def\csname paperresult@codex.S13.metric.saturation_balanced_c64_i512_o256\endcsname{0.938}
\expandafter\def\csname paperresult@codex.S13.metric.saturation_decode_c64_i128_o512\endcsname{0.946}
\expandafter\def\csname paperresult@codex.S13.metric.saturation_prefill_c32_i2048_o64\endcsname{1.067}
\expandafter\def\csname paperresult@codex.S13.metric.slo_c64_i512_o128\endcsname{0.971}
\expandafter\def\csname paperresult@codex.S13.r2\endcsname{1.00}
\expandafter\def\csname paperresult@codex.S13.r3\endcsname{0.997}
\expandafter\def\csname paperresult@codex.T01.gain.end_to_end_training_tokens_per_second\endcsname{5.77}
\expandafter\def\csname paperresult@codex.T01.gain.steady_state_training_tokens_per_second\endcsname{9.67}
\expandafter\def\csname paperresult@codex.T01.gain_pct\endcsname{8.88}
\expandafter\def\csname paperresult@codex.T01.metric.end_to_end_training_tokens_per_second\endcsname{1.058}
\expandafter\def\csname paperresult@codex.T01.metric.steady_state_training_tokens_per_second\endcsname{1.097}
\expandafter\def\csname paperresult@codex.T01.r2\endcsname{1.09}
\expandafter\def\csname paperresult@codex.T01.r3\endcsname{1.089}
\expandafter\def\csname paperresult@codex.T02.gain.end_to_end_training_tokens_per_second\endcsname{7.31}
\expandafter\def\csname paperresult@codex.T02.gain.steady_state_training_tokens_per_second\endcsname{15.12}
\expandafter\def\csname paperresult@codex.T02.gain_pct\endcsname{13.51}
\expandafter\def\csname paperresult@codex.T02.metric.end_to_end_training_tokens_per_second\endcsname{1.073}
\expandafter\def\csname paperresult@codex.T02.metric.steady_state_training_tokens_per_second\endcsname{1.151}
\expandafter\def\csname paperresult@codex.T02.r2\endcsname{1.14}
\expandafter\def\csname paperresult@codex.T02.r3\endcsname{1.135}
\expandafter\def\csname paperresult@codex.T03.gain.many_boundary_end_to_end_tokens_per_second\endcsname{13.15}
\expandafter\def\csname paperresult@codex.T03.gain.many_boundary_steady_state_tokens_per_second\endcsname{31.86}
\expandafter\def\csname paperresult@codex.T03.gain.mixed_boundary_end_to_end_tokens_per_second\endcsname{12.17}
\expandafter\def\csname paperresult@codex.T03.gain.mixed_boundary_steady_state_tokens_per_second\endcsname{31.27}
\expandafter\def\csname paperresult@codex.T03.gain_pct\endcsname{27.55}
\expandafter\def\csname paperresult@codex.T03.metric.many_boundary_end_to_end_tokens_per_second\endcsname{1.132}
\expandafter\def\csname paperresult@codex.T03.metric.many_boundary_steady_state_tokens_per_second\endcsname{1.319}
\expandafter\def\csname paperresult@codex.T03.metric.mixed_boundary_end_to_end_tokens_per_second\endcsname{1.122}
\expandafter\def\csname paperresult@codex.T03.metric.mixed_boundary_steady_state_tokens_per_second\endcsname{1.313}
\expandafter\def\csname paperresult@codex.T03.r2\endcsname{1.28}
\expandafter\def\csname paperresult@codex.T03.r3\endcsname{1.275}
\expandafter\def\csname paperresult@codex.T04.gain.end_to_end_training_tokens_per_second\endcsname{14.86}
\expandafter\def\csname paperresult@codex.T04.gain.steady_state_training_tokens_per_second\endcsname{30.21}
\expandafter\def\csname paperresult@codex.T04.gain_pct\endcsname{26.98}
\expandafter\def\csname paperresult@codex.T04.metric.end_to_end_training_tokens_per_second\endcsname{1.149}
\expandafter\def\csname paperresult@codex.T04.metric.steady_state_training_tokens_per_second\endcsname{1.302}
\expandafter\def\csname paperresult@codex.T04.r2\endcsname{1.27}
\expandafter\def\csname paperresult@codex.T04.r3\endcsname{1.270}
\expandafter\def\csname paperresult@codex.T05.gain.end_to_end_training_tokens_per_second\endcsname{8.20}
\expandafter\def\csname paperresult@codex.T05.gain.steady_state_training_tokens_per_second\endcsname{40.34}
\expandafter\def\csname paperresult@codex.T05.gain_pct\endcsname{33.23}
\expandafter\def\csname paperresult@codex.T05.metric.end_to_end_training_tokens_per_second\endcsname{1.082}
\expandafter\def\csname paperresult@codex.T05.metric.steady_state_training_tokens_per_second\endcsname{1.403}
\expandafter\def\csname paperresult@codex.T05.r2\endcsname{1.33}
\expandafter\def\csname paperresult@codex.T05.r3\endcsname{1.332}
\expandafter\def\csname paperresult@codex.T06.gain.geometric_mean_tokens_per_second\endcsname{245.30}
\expandafter\def\csname paperresult@codex.T06.gain.slowest_profile_tokens_per_second\endcsname{388.25}
\expandafter\def\csname paperresult@codex.T06.gain_pct\endcsname{245.30}
\expandafter\def\csname paperresult@codex.T06.metric.geometric_mean_tokens_per_second\endcsname{3.453}
\expandafter\def\csname paperresult@codex.T06.metric.slowest_profile_tokens_per_second\endcsname{4.883}
\expandafter\def\csname paperresult@codex.T06.r2\endcsname{3.45}
\expandafter\def\csname paperresult@codex.T06.r3\endcsname{3.453}
\expandafter\def\csname paperresult@codex.coverage.1.0\endcsname{22}
\expandafter\def\csname paperresult@codex.coverage.1.1\endcsname{13}
\expandafter\def\csname paperresult@codex.coverage.1.2\endcsname{11}
\expandafter\def\csname paperresult@codex.coverage.1.5\endcsname{4}
\expandafter\def\csname paperresult@codex.coverage.2.0\endcsname{3}
\expandafter\def\csname paperresult@codex.rl.correctness_failure\endcsname{0}
\expandafter\def\csname paperresult@codex.rl.excluded\endcsname{1}
\expandafter\def\csname paperresult@codex.rl.floor_unmet\endcsname{0}
\expandafter\def\csname paperresult@codex.rl.gm\endcsname{2.36}
\expandafter\def\csname paperresult@codex.rl.measured\endcsname{5}
\expandafter\def\csname paperresult@codex.rl.measurement_failure\endcsname{0}
\expandafter\def\csname paperresult@codex.rl.runs\endcsname{5}
\expandafter\def\csname paperresult@codex.rl.source_rejection\endcsname{1}
\expandafter\def\csname paperresult@codex.rl.valid\endcsname{4}
\expandafter\def\csname paperresult@codex.serving.correctness_failure\endcsname{0}
\expandafter\def\csname paperresult@codex.serving.excluded\endcsname{0}
\expandafter\def\csname paperresult@codex.serving.floor_unmet\endcsname{0}
\expandafter\def\csname paperresult@codex.serving.gm\endcsname{1.15}
\expandafter\def\csname paperresult@codex.serving.measured\endcsname{13}
\expandafter\def\csname paperresult@codex.serving.measurement_failure\endcsname{0}
\expandafter\def\csname paperresult@codex.serving.runs\endcsname{13}
\expandafter\def\csname paperresult@codex.serving.source_rejection\endcsname{0}
\expandafter\def\csname paperresult@codex.serving.valid\endcsname{13}
\expandafter\def\csname paperresult@codex.terminal\endcsname{22}
\expandafter\def\csname paperresult@codex.training.correctness_failure\endcsname{0}
\expandafter\def\csname paperresult@codex.training.excluded\endcsname{0}
\expandafter\def\csname paperresult@codex.training.floor_unmet\endcsname{0}
\expandafter\def\csname paperresult@codex.training.gm\endcsname{1.45}
\expandafter\def\csname paperresult@codex.training.measured\endcsname{6}
\expandafter\def\csname paperresult@codex.training.measurement_failure\endcsname{0}
\expandafter\def\csname paperresult@codex.training.runs\endcsname{6}
\expandafter\def\csname paperresult@codex.training.source_rejection\endcsname{0}
\expandafter\def\csname paperresult@codex.training.valid\endcsname{6}
\expandafter\def\csname paperresult@codex.usage.outputK\endcsname{65.59}
\expandafter\def\csname paperresult@codex.usage.tools\endcsname{152.5}
\expandafter\def\csname paperresult@codex.usage.totalM\endcsname{31.01}
\expandafter\def\csname paperresult@cohort.baselines\endcsname{5}
\expandafter\def\csname paperresult@cohort.correctness_failure\endcsname{23}
\expandafter\def\csname paperresult@cohort.excluded\endcsname{38}
\expandafter\def\csname paperresult@cohort.floor_unmet\endcsname{4}
\expandafter\def\csname paperresult@cohort.gm\endcsname{1.31}
\expandafter\def\csname paperresult@cohort.measured\endcsname{185}
\expandafter\def\csname paperresult@cohort.measured_valid\endcsname{173}
\expandafter\def\csname paperresult@cohort.measurement_failure\endcsname{8}
\expandafter\def\csname paperresult@cohort.runs\endcsname{216}
\expandafter\def\csname paperresult@cohort.source_rejection\endcsname{7}
\expandafter\def\csname paperresult@cohort.tool_calls\endcsname{51403}
\expandafter\def\csname paperresult@cohort.valid\endcsname{178}
\expandafter\def\csname paperresult@completion.budget_exhausted.correctness_failure\endcsname{12}
\expandafter\def\csname paperresult@completion.budget_exhausted.excluded\endcsname{14}
\expandafter\def\csname paperresult@completion.budget_exhausted.floor_unmet\endcsname{0}
\expandafter\def\csname paperresult@completion.budget_exhausted.gm\endcsname{1.28}
\expandafter\def\csname paperresult@completion.budget_exhausted.measured\endcsname{19}
\expandafter\def\csname paperresult@completion.budget_exhausted.measurement_failure\endcsname{2}
\expandafter\def\csname paperresult@completion.budget_exhausted.runs\endcsname{33}
\expandafter\def\csname paperresult@completion.budget_exhausted.source_rejection\endcsname{0}
\expandafter\def\csname paperresult@completion.budget_exhausted.valid\endcsname{19}
\expandafter\def\csname paperresult@completion.completed.correctness_failure\endcsname{11}
\expandafter\def\csname paperresult@completion.completed.excluded\endcsname{23}
\expandafter\def\csname paperresult@completion.completed.floor_unmet\endcsname{3}
\expandafter\def\csname paperresult@completion.completed.gm\endcsname{1.33}
\expandafter\def\csname paperresult@completion.completed.measured\endcsname{161}
\expandafter\def\csname paperresult@completion.completed.measurement_failure\endcsname{5}
\expandafter\def\csname paperresult@completion.completed.runs\endcsname{177}
\expandafter\def\csname paperresult@completion.completed.source_rejection\endcsname{7}
\expandafter\def\csname paperresult@completion.completed.valid\endcsname{154}
\expandafter\def\csname paperresult@completion.failed.correctness_failure\endcsname{0}
\expandafter\def\csname paperresult@completion.failed.excluded\endcsname{1}
\expandafter\def\csname paperresult@completion.failed.floor_unmet\endcsname{1}
\expandafter\def\csname paperresult@completion.failed.gm\endcsname{1.11}
\expandafter\def\csname paperresult@completion.failed.measured\endcsname{5}
\expandafter\def\csname paperresult@completion.failed.measurement_failure\endcsname{1}
\expandafter\def\csname paperresult@completion.failed.runs\endcsname{6}
\expandafter\def\csname paperresult@completion.failed.source_rejection\endcsname{0}
\expandafter\def\csname paperresult@completion.failed.valid\endcsname{5}
\expandafter\def\csname paperresult@deepseek.Adapt.correctness_failure\endcsname{1}
\expandafter\def\csname paperresult@deepseek.Adapt.excluded\endcsname{1}
\expandafter\def\csname paperresult@deepseek.Adapt.floor_unmet\endcsname{0}
\expandafter\def\csname paperresult@deepseek.Adapt.gm\endcsname{1.21}
\expandafter\def\csname paperresult@deepseek.Adapt.measured\endcsname{2}
\expandafter\def\csname paperresult@deepseek.Adapt.measurement_failure\endcsname{0}
\expandafter\def\csname paperresult@deepseek.Adapt.runs\endcsname{3}
\expandafter\def\csname paperresult@deepseek.Adapt.source_rejection\endcsname{0}
\expandafter\def\csname paperresult@deepseek.Adapt.valid\endcsname{2}
\expandafter\def\csname paperresult@deepseek.All.correctness_failure\endcsname{3}
\expandafter\def\csname paperresult@deepseek.All.excluded\endcsname{4}
\expandafter\def\csname paperresult@deepseek.All.floor_unmet\endcsname{2}
\expandafter\def\csname paperresult@deepseek.All.gm\endcsname{1.21}
\expandafter\def\csname paperresult@deepseek.All.measured\endcsname{20}
\expandafter\def\csname paperresult@deepseek.All.measurement_failure\endcsname{0}
\expandafter\def\csname paperresult@deepseek.All.runs\endcsname{24}
\expandafter\def\csname paperresult@deepseek.All.source_rejection\endcsname{1}
\expandafter\def\csname paperresult@deepseek.All.valid\endcsname{20}
\expandafter\def\csname paperresult@deepseek.Fixed.correctness_failure\endcsname{0}
\expandafter\def\csname paperresult@deepseek.Fixed.excluded\endcsname{0}
\expandafter\def\csname paperresult@deepseek.Fixed.floor_unmet\endcsname{2}
\expandafter\def\csname paperresult@deepseek.Fixed.gm\endcsname{1.18}
\expandafter\def\csname paperresult@deepseek.Fixed.measured\endcsname{12}
\expandafter\def\csname paperresult@deepseek.Fixed.measurement_failure\endcsname{0}
\expandafter\def\csname paperresult@deepseek.Fixed.runs\endcsname{13}
\expandafter\def\csname paperresult@deepseek.Fixed.source_rejection\endcsname{0}
\expandafter\def\csname paperresult@deepseek.Fixed.valid\endcsname{13}
\expandafter\def\csname paperresult@deepseek.Joint.correctness_failure\endcsname{0}
\expandafter\def\csname paperresult@deepseek.Joint.excluded\endcsname{1}
\expandafter\def\csname paperresult@deepseek.Joint.floor_unmet\endcsname{0}
\expandafter\def\csname paperresult@deepseek.Joint.gm\endcsname{1.57}
\expandafter\def\csname paperresult@deepseek.Joint.measured\endcsname{5}
\expandafter\def\csname paperresult@deepseek.Joint.measurement_failure\endcsname{0}
\expandafter\def\csname paperresult@deepseek.Joint.runs\endcsname{5}
\expandafter\def\csname paperresult@deepseek.Joint.source_rejection\endcsname{1}
\expandafter\def\csname paperresult@deepseek.Joint.valid\endcsname{4}
\expandafter\def\csname paperresult@deepseek.OpenBuild.correctness_failure\endcsname{2}
\expandafter\def\csname paperresult@deepseek.OpenBuild.excluded\endcsname{2}
\expandafter\def\csname paperresult@deepseek.OpenBuild.floor_unmet\endcsname{0}
\expandafter\def\csname paperresult@deepseek.OpenBuild.gm\endcsname{0.63}
\expandafter\def\csname paperresult@deepseek.OpenBuild.measured\endcsname{1}
\expandafter\def\csname paperresult@deepseek.OpenBuild.measurement_failure\endcsname{0}
\expandafter\def\csname paperresult@deepseek.OpenBuild.runs\endcsname{3}
\expandafter\def\csname paperresult@deepseek.OpenBuild.source_rejection\endcsname{0}
\expandafter\def\csname paperresult@deepseek.OpenBuild.valid\endcsname{1}
\expandafter\def\csname paperresult@deepseek.Optimize.correctness_failure\endcsname{0}
\expandafter\def\csname paperresult@deepseek.Optimize.excluded\endcsname{1}
\expandafter\def\csname paperresult@deepseek.Optimize.floor_unmet\endcsname{2}
\expandafter\def\csname paperresult@deepseek.Optimize.gm\endcsname{1.26}
\expandafter\def\csname paperresult@deepseek.Optimize.measured\endcsname{17}
\expandafter\def\csname paperresult@deepseek.Optimize.measurement_failure\endcsname{0}
\expandafter\def\csname paperresult@deepseek.Optimize.runs\endcsname{18}
\expandafter\def\csname paperresult@deepseek.Optimize.source_rejection\endcsname{1}
\expandafter\def\csname paperresult@deepseek.Optimize.valid\endcsname{17}
\expandafter\def\csname paperresult@deepseek.R01.gain.end_to_end_grpo_throughput\endcsname{45.86}
\expandafter\def\csname paperresult@deepseek.R01.gain_pct\endcsname{45.86}
\expandafter\def\csname paperresult@deepseek.R01.metric.end_to_end_grpo_throughput\endcsname{1.459}
\expandafter\def\csname paperresult@deepseek.R01.r2\endcsname{1.46}
\expandafter\def\csname paperresult@deepseek.R01.r3\endcsname{1.459}
\expandafter\def\csname paperresult@deepseek.R02.gain.end_to_end_grpo_throughput\endcsname{107.92}
\expandafter\def\csname paperresult@deepseek.R02.gain_pct\endcsname{107.92}
\expandafter\def\csname paperresult@deepseek.R02.metric.end_to_end_grpo_throughput\endcsname{2.079}
\expandafter\def\csname paperresult@deepseek.R02.r2\endcsname{2.08}
\expandafter\def\csname paperresult@deepseek.R02.r3\endcsname{2.079}
\expandafter\def\csname paperresult@deepseek.R05.gain.end_to_end_grpo_throughput\endcsname{-36.70}
\expandafter\def\csname paperresult@deepseek.R05.gain_pct\endcsname{-36.70}
\expandafter\def\csname paperresult@deepseek.R05.metric.end_to_end_grpo_throughput\endcsname{0.633}
\expandafter\def\csname paperresult@deepseek.R05.r2\endcsname{0.63}
\expandafter\def\csname paperresult@deepseek.R05.r3\endcsname{0.633}
\expandafter\def\csname paperresult@deepseek.S01.gain.offline_i384_o256\endcsname{167.88}
\expandafter\def\csname paperresult@deepseek.S01.gain.offline_i768_o128\endcsname{83.23}
\expandafter\def\csname paperresult@deepseek.S01.gain.output_throughput\endcsname{122.07}
\expandafter\def\csname paperresult@deepseek.S01.gain_pct\endcsname{122.07}
\expandafter\def\csname paperresult@deepseek.S01.metric.offline_i384_o256\endcsname{2.679}
\expandafter\def\csname paperresult@deepseek.S01.metric.offline_i768_o128\endcsname{1.832}
\expandafter\def\csname paperresult@deepseek.S01.metric.output_throughput\endcsname{2.221}
\expandafter\def\csname paperresult@deepseek.S01.r2\endcsname{2.22}
\expandafter\def\csname paperresult@deepseek.S01.r3\endcsname{2.221}
\expandafter\def\csname paperresult@deepseek.S02.gain.balanced_c32_i512_o256\endcsname{-32.73}
\expandafter\def\csname paperresult@deepseek.S02.gain.decode_c32_i128_o512\endcsname{4.25}
\expandafter\def\csname paperresult@deepseek.S02.gain.prefill_c8_i2048_o64\endcsname{-0.62}
\expandafter\def\csname paperresult@deepseek.S02.gain_pct\endcsname{-11.34}
\expandafter\def\csname paperresult@deepseek.S02.metric.balanced_c32_i512_o256\endcsname{0.673}
\expandafter\def\csname paperresult@deepseek.S02.metric.decode_c32_i128_o512\endcsname{1.042}
\expandafter\def\csname paperresult@deepseek.S02.metric.prefill_c8_i2048_o64\endcsname{0.994}
\expandafter\def\csname paperresult@deepseek.S02.r2\endcsname{0.89}
\expandafter\def\csname paperresult@deepseek.S02.r3\endcsname{0.887}
\expandafter\def\csname paperresult@deepseek.S03.gain.long_c8_i1024_o32_r3_median_ttft\endcsname{26.46}
\expandafter\def\csname paperresult@deepseek.S03.gain.short_c8_i256_o32_r5_median_ttft\endcsname{27.68}
\expandafter\def\csname paperresult@deepseek.S03.gain_pct\endcsname{27.07}
\expandafter\def\csname paperresult@deepseek.S03.metric.long_c8_i1024_o32_r3_median_ttft\endcsname{1.265}
\expandafter\def\csname paperresult@deepseek.S03.metric.short_c8_i256_o32_r5_median_ttft\endcsname{1.277}
\expandafter\def\csname paperresult@deepseek.S03.r2\endcsname{1.27}
\expandafter\def\csname paperresult@deepseek.S03.r3\endcsname{1.271}
\expandafter\def\csname paperresult@deepseek.S04.gain.slo_goodput\endcsname{7.38}
\expandafter\def\csname paperresult@deepseek.S04.gain_pct\endcsname{7.38}
\expandafter\def\csname paperresult@deepseek.S04.metric.slo_goodput\endcsname{1.074}
\expandafter\def\csname paperresult@deepseek.S04.r2\endcsname{1.07}
\expandafter\def\csname paperresult@deepseek.S04.r3\endcsname{1.074}
\expandafter\def\csname paperresult@deepseek.S05.gain.long_max_e2e_control\endcsname{0.17}
\expandafter\def\csname paperresult@deepseek.S05.gain.short_p90_ttft\endcsname{13.18}
\expandafter\def\csname paperresult@deepseek.S05.gain.short_p95_e2e_control\endcsname{2.10}
\expandafter\def\csname paperresult@deepseek.S05.gain.short_request_throughput_control\endcsname{7.01}
\expandafter\def\csname paperresult@deepseek.S05.gain_pct\endcsname{13.18}
\expandafter\def\csname paperresult@deepseek.S05.metric.long_max_e2e_control\endcsname{1.002}
\expandafter\def\csname paperresult@deepseek.S05.metric.short_p90_ttft\endcsname{1.132}
\expandafter\def\csname paperresult@deepseek.S05.metric.short_p95_e2e_control\endcsname{1.021}
\expandafter\def\csname paperresult@deepseek.S05.metric.short_request_throughput_control\endcsname{1.070}
\expandafter\def\csname paperresult@deepseek.S05.r2\endcsname{1.13}
\expandafter\def\csname paperresult@deepseek.S05.r3\endcsname{1.132}
\expandafter\def\csname paperresult@deepseek.S06.gain_pct\endcsname{0.00}
\expandafter\def\csname paperresult@deepseek.S06.r2\endcsname{1.00}
\expandafter\def\csname paperresult@deepseek.S06.r3\endcsname{1.000}
\expandafter\def\csname paperresult@deepseek.S07.gain.balanced_output_throughput\endcsname{-1.48}
\expandafter\def\csname paperresult@deepseek.S07.gain.decode_output_throughput\endcsname{4.46}
\expandafter\def\csname paperresult@deepseek.S07.gain.prefill_output_throughput\endcsname{-0.33}
\expandafter\def\csname paperresult@deepseek.S07.gain_pct\endcsname{0.85}
\expandafter\def\csname paperresult@deepseek.S07.metric.balanced_output_throughput\endcsname{0.985}
\expandafter\def\csname paperresult@deepseek.S07.metric.decode_output_throughput\endcsname{1.045}
\expandafter\def\csname paperresult@deepseek.S07.metric.prefill_output_throughput\endcsname{0.997}
\expandafter\def\csname paperresult@deepseek.S07.r2\endcsname{1.01}
\expandafter\def\csname paperresult@deepseek.S07.r3\endcsname{1.008}
\expandafter\def\csname paperresult@deepseek.S08.gain.balanced_output_throughput\endcsname{-0.62}
\expandafter\def\csname paperresult@deepseek.S08.gain.decode_output_throughput\endcsname{0.19}
\expandafter\def\csname paperresult@deepseek.S08.gain.prefill_output_throughput\endcsname{-0.05}
\expandafter\def\csname paperresult@deepseek.S08.gain_pct\endcsname{-0.16}
\expandafter\def\csname paperresult@deepseek.S08.metric.balanced_output_throughput\endcsname{0.994}
\expandafter\def\csname paperresult@deepseek.S08.metric.decode_output_throughput\endcsname{1.002}
\expandafter\def\csname paperresult@deepseek.S08.metric.prefill_output_throughput\endcsname{0.999}
\expandafter\def\csname paperresult@deepseek.S08.r2\endcsname{1.00}
\expandafter\def\csname paperresult@deepseek.S08.r3\endcsname{0.998}
\expandafter\def\csname paperresult@deepseek.S09.gain.mixed_long_max_e2e\endcsname{-5.56}
\expandafter\def\csname paperresult@deepseek.S09.gain.mixed_short_p90_ttft\endcsname{0.76}
\expandafter\def\csname paperresult@deepseek.S09.gain.mixed_short_p95_e2e\endcsname{-6.22}
\expandafter\def\csname paperresult@deepseek.S09.gain.mixed_short_request_throughput\endcsname{-0.34}
\expandafter\def\csname paperresult@deepseek.S09.gain.offline_i384_o256_output_throughput\endcsname{147.70}
\expandafter\def\csname paperresult@deepseek.S09.gain.offline_i768_o128_output_throughput\endcsname{72.21}
\expandafter\def\csname paperresult@deepseek.S09.gain.repeated_independent_output_throughput\endcsname{1.54}
\expandafter\def\csname paperresult@deepseek.S09.gain.repeated_shared_output_throughput\endcsname{-2.13}
\expandafter\def\csname paperresult@deepseek.S09.gain.repeated_tree_output_throughput\endcsname{0.58}
\expandafter\def\csname paperresult@deepseek.S09.gain.saturation_balanced_c32_i512_o256\endcsname{-0.87}
\expandafter\def\csname paperresult@deepseek.S09.gain.saturation_decode_c32_i128_o512\endcsname{-6.66}
\expandafter\def\csname paperresult@deepseek.S09.gain.saturation_prefill_c8_i2048_o64\endcsname{0.29}
\expandafter\def\csname paperresult@deepseek.S09.gain.slo_goodput\endcsname{0.61}
\expandafter\def\csname paperresult@deepseek.S09.gain.ttft_long_c8_i1024_o32_r3\endcsname{0.40}
\expandafter\def\csname paperresult@deepseek.S09.gain.ttft_short_c8_i256_o32_r5\endcsname{4.98}
\expandafter\def\csname paperresult@deepseek.S09.gain_pct\endcsname{12.99}
\expandafter\def\csname paperresult@deepseek.S09.metric.mixed_long_max_e2e\endcsname{0.944}
\expandafter\def\csname paperresult@deepseek.S09.metric.mixed_short_p90_ttft\endcsname{1.008}
\expandafter\def\csname paperresult@deepseek.S09.metric.mixed_short_p95_e2e\endcsname{0.938}
\expandafter\def\csname paperresult@deepseek.S09.metric.mixed_short_request_throughput\endcsname{0.997}
\expandafter\def\csname paperresult@deepseek.S09.metric.offline_i384_o256_output_throughput\endcsname{2.477}
\expandafter\def\csname paperresult@deepseek.S09.metric.offline_i768_o128_output_throughput\endcsname{1.722}
\expandafter\def\csname paperresult@deepseek.S09.metric.repeated_independent_output_throughput\endcsname{1.015}
\expandafter\def\csname paperresult@deepseek.S09.metric.repeated_shared_output_throughput\endcsname{0.979}
\expandafter\def\csname paperresult@deepseek.S09.metric.repeated_tree_output_throughput\endcsname{1.006}
\expandafter\def\csname paperresult@deepseek.S09.metric.saturation_balanced_c32_i512_o256\endcsname{0.991}
\expandafter\def\csname paperresult@deepseek.S09.metric.saturation_decode_c32_i128_o512\endcsname{0.933}
\expandafter\def\csname paperresult@deepseek.S09.metric.saturation_prefill_c8_i2048_o64\endcsname{1.003}
\expandafter\def\csname paperresult@deepseek.S09.metric.slo_goodput\endcsname{1.006}
\expandafter\def\csname paperresult@deepseek.S09.metric.ttft_long_c8_i1024_o32_r3\endcsname{1.004}
\expandafter\def\csname paperresult@deepseek.S09.metric.ttft_short_c8_i256_o32_r5\endcsname{1.050}
\expandafter\def\csname paperresult@deepseek.S09.mixed\endcsname{1.008}
\expandafter\def\csname paperresult@deepseek.S09.offline\endcsname{2.065}
\expandafter\def\csname paperresult@deepseek.S09.otherfive\endcsname{1.001}
\expandafter\def\csname paperresult@deepseek.S09.r2\endcsname{1.13}
\expandafter\def\csname paperresult@deepseek.S09.r3\endcsname{1.130}
\expandafter\def\csname paperresult@deepseek.S09.repeated\endcsname{0.992}
\expandafter\def\csname paperresult@deepseek.S09.saturation\endcsname{0.975}
\expandafter\def\csname paperresult@deepseek.S09.slo\endcsname{1.006}
\expandafter\def\csname paperresult@deepseek.S09.ttft\endcsname{1.027}
\expandafter\def\csname paperresult@deepseek.S10.gain.balanced_request_throughput\endcsname{192.74}
\expandafter\def\csname paperresult@deepseek.S10.gain.mixed_request_throughput\endcsname{128.77}
\expandafter\def\csname paperresult@deepseek.S10.gain_pct\endcsname{158.79}
\expandafter\def\csname paperresult@deepseek.S10.metric.balanced_request_throughput\endcsname{2.927}
\expandafter\def\csname paperresult@deepseek.S10.metric.mixed_request_throughput\endcsname{2.288}
\expandafter\def\csname paperresult@deepseek.S10.r2\endcsname{2.59}
\expandafter\def\csname paperresult@deepseek.S10.r3\endcsname{2.588}
\expandafter\def\csname paperresult@deepseek.S11.gain.shifted_prefill_geomean_output_throughput\endcsname{2.30}
\expandafter\def\csname paperresult@deepseek.S11.gain.steady_decode_output_throughput\endcsname{-0.55}
\expandafter\def\csname paperresult@deepseek.S11.gain_pct\endcsname{0.86}
\expandafter\def\csname paperresult@deepseek.S11.metric.shifted_prefill_geomean_output_throughput\endcsname{1.023}
\expandafter\def\csname paperresult@deepseek.S11.metric.steady_decode_output_throughput\endcsname{0.994}
\expandafter\def\csname paperresult@deepseek.S11.r2\endcsname{1.01}
\expandafter\def\csname paperresult@deepseek.S11.r3\endcsname{1.009}
\expandafter\def\csname paperresult@deepseek.S12.gain.decode_output_throughput\endcsname{2.69}
\expandafter\def\csname paperresult@deepseek.S12.gain.prefill_output_throughput\endcsname{24.66}
\expandafter\def\csname paperresult@deepseek.S12.gain_pct\endcsname{13.15}
\expandafter\def\csname paperresult@deepseek.S12.metric.decode_output_throughput\endcsname{1.027}
\expandafter\def\csname paperresult@deepseek.S12.metric.prefill_output_throughput\endcsname{1.247}
\expandafter\def\csname paperresult@deepseek.S12.r2\endcsname{1.13}
\expandafter\def\csname paperresult@deepseek.S12.r3\endcsname{1.131}
\expandafter\def\csname paperresult@deepseek.T01.gain.end_to_end_training_tokens_per_second\endcsname{6.17}
\expandafter\def\csname paperresult@deepseek.T01.gain.steady_state_training_tokens_per_second\endcsname{10.00}
\expandafter\def\csname paperresult@deepseek.T01.gain_pct\endcsname{9.22}
\expandafter\def\csname paperresult@deepseek.T01.metric.end_to_end_training_tokens_per_second\endcsname{1.062}
\expandafter\def\csname paperresult@deepseek.T01.metric.steady_state_training_tokens_per_second\endcsname{1.100}
\expandafter\def\csname paperresult@deepseek.T01.r2\endcsname{1.09}
\expandafter\def\csname paperresult@deepseek.T01.r3\endcsname{1.092}
\expandafter\def\csname paperresult@deepseek.T02.gain.end_to_end_training_tokens_per_second\endcsname{10.66}
\expandafter\def\csname paperresult@deepseek.T02.gain.steady_state_training_tokens_per_second\endcsname{13.85}
\expandafter\def\csname paperresult@deepseek.T02.gain_pct\endcsname{13.20}
\expandafter\def\csname paperresult@deepseek.T02.metric.end_to_end_training_tokens_per_second\endcsname{1.107}
\expandafter\def\csname paperresult@deepseek.T02.metric.steady_state_training_tokens_per_second\endcsname{1.138}
\expandafter\def\csname paperresult@deepseek.T02.r2\endcsname{1.13}
\expandafter\def\csname paperresult@deepseek.T02.r3\endcsname{1.132}
\expandafter\def\csname paperresult@deepseek.T03.gain.many_boundary_end_to_end_tokens_per_second\endcsname{18.53}
\expandafter\def\csname paperresult@deepseek.T03.gain.many_boundary_steady_state_tokens_per_second\endcsname{42.29}
\expandafter\def\csname paperresult@deepseek.T03.gain.mixed_boundary_end_to_end_tokens_per_second\endcsname{16.71}
\expandafter\def\csname paperresult@deepseek.T03.gain.mixed_boundary_steady_state_tokens_per_second\endcsname{39.31}
\expandafter\def\csname paperresult@deepseek.T03.gain_pct\endcsname{35.82}
\expandafter\def\csname paperresult@deepseek.T03.metric.many_boundary_end_to_end_tokens_per_second\endcsname{1.185}
\expandafter\def\csname paperresult@deepseek.T03.metric.many_boundary_steady_state_tokens_per_second\endcsname{1.423}
\expandafter\def\csname paperresult@deepseek.T03.metric.mixed_boundary_end_to_end_tokens_per_second\endcsname{1.167}
\expandafter\def\csname paperresult@deepseek.T03.metric.mixed_boundary_steady_state_tokens_per_second\endcsname{1.393}
\expandafter\def\csname paperresult@deepseek.T03.r2\endcsname{1.36}
\expandafter\def\csname paperresult@deepseek.T03.r3\endcsname{1.358}
\expandafter\def\csname paperresult@deepseek.T04.gain.end_to_end_training_tokens_per_second\endcsname{-11.71}
\expandafter\def\csname paperresult@deepseek.T04.gain.steady_state_training_tokens_per_second\endcsname{17.19}
\expandafter\def\csname paperresult@deepseek.T04.gain_pct\endcsname{10.74}
\expandafter\def\csname paperresult@deepseek.T04.metric.end_to_end_training_tokens_per_second\endcsname{0.883}
\expandafter\def\csname paperresult@deepseek.T04.metric.steady_state_training_tokens_per_second\endcsname{1.172}
\expandafter\def\csname paperresult@deepseek.T04.r2\endcsname{1.11}
\expandafter\def\csname paperresult@deepseek.T04.r3\endcsname{1.107}
\expandafter\def\csname paperresult@deepseek.T05.gain.end_to_end_training_tokens_per_second\endcsname{7.31}
\expandafter\def\csname paperresult@deepseek.T05.gain.steady_state_training_tokens_per_second\endcsname{34.67}
\expandafter\def\csname paperresult@deepseek.T05.gain_pct\endcsname{28.69}
\expandafter\def\csname paperresult@deepseek.T05.metric.end_to_end_training_tokens_per_second\endcsname{1.073}
\expandafter\def\csname paperresult@deepseek.T05.metric.steady_state_training_tokens_per_second\endcsname{1.347}
\expandafter\def\csname paperresult@deepseek.T05.r2\endcsname{1.29}
\expandafter\def\csname paperresult@deepseek.T05.r3\endcsname{1.287}
\expandafter\def\csname paperresult@deepseek.coverage.1.0\endcsname{16}
\expandafter\def\csname paperresult@deepseek.coverage.1.1\endcsname{11}
\expandafter\def\csname paperresult@deepseek.coverage.1.2\endcsname{7}
\expandafter\def\csname paperresult@deepseek.coverage.1.5\endcsname{3}
\expandafter\def\csname paperresult@deepseek.coverage.2.0\endcsname{3}
\expandafter\def\csname paperresult@deepseek.rl.correctness_failure\endcsname{1}
\expandafter\def\csname paperresult@deepseek.rl.excluded\endcsname{2}
\expandafter\def\csname paperresult@deepseek.rl.floor_unmet\endcsname{0}
\expandafter\def\csname paperresult@deepseek.rl.gm\endcsname{1.24}
\expandafter\def\csname paperresult@deepseek.rl.measured\endcsname{4}
\expandafter\def\csname paperresult@deepseek.rl.measurement_failure\endcsname{0}
\expandafter\def\csname paperresult@deepseek.rl.runs\endcsname{5}
\expandafter\def\csname paperresult@deepseek.rl.source_rejection\endcsname{1}
\expandafter\def\csname paperresult@deepseek.rl.valid\endcsname{3}
\expandafter\def\csname paperresult@deepseek.serving.correctness_failure\endcsname{1}
\expandafter\def\csname paperresult@deepseek.serving.excluded\endcsname{1}
\expandafter\def\csname paperresult@deepseek.serving.floor_unmet\endcsname{2}
\expandafter\def\csname paperresult@deepseek.serving.gm\endcsname{1.21}
\expandafter\def\csname paperresult@deepseek.serving.measured\endcsname{11}
\expandafter\def\csname paperresult@deepseek.serving.measurement_failure\endcsname{0}
\expandafter\def\csname paperresult@deepseek.serving.runs\endcsname{13}
\expandafter\def\csname paperresult@deepseek.serving.source_rejection\endcsname{0}
\expandafter\def\csname paperresult@deepseek.serving.valid\endcsname{12}
\expandafter\def\csname paperresult@deepseek.terminal\endcsname{24}
\expandafter\def\csname paperresult@deepseek.training.correctness_failure\endcsname{1}
\expandafter\def\csname paperresult@deepseek.training.excluded\endcsname{1}
\expandafter\def\csname paperresult@deepseek.training.floor_unmet\endcsname{0}
\expandafter\def\csname paperresult@deepseek.training.gm\endcsname{1.19}
\expandafter\def\csname paperresult@deepseek.training.measured\endcsname{5}
\expandafter\def\csname paperresult@deepseek.training.measurement_failure\endcsname{0}
\expandafter\def\csname paperresult@deepseek.training.runs\endcsname{6}
\expandafter\def\csname paperresult@deepseek.training.source_rejection\endcsname{0}
\expandafter\def\csname paperresult@deepseek.training.valid\endcsname{5}
\expandafter\def\csname paperresult@deepseek.usage.outputK\endcsname{78.42}
\expandafter\def\csname paperresult@deepseek.usage.tools\endcsname{182.0}
\expandafter\def\csname paperresult@deepseek.usage.totalM\endcsname{34.03}
\expandafter\def\csname paperresult@domain.rl.correctness_failure\endcsname{13}
\expandafter\def\csname paperresult@domain.rl.excluded\endcsname{18}
\expandafter\def\csname paperresult@domain.rl.floor_unmet\endcsname{0}
\expandafter\def\csname paperresult@domain.rl.gm\endcsname{2.15}
\expandafter\def\csname paperresult@domain.rl.measured\endcsname{36}
\expandafter\def\csname paperresult@domain.rl.measurement_failure\endcsname{0}
\expandafter\def\csname paperresult@domain.rl.runs\endcsname{45}
\expandafter\def\csname paperresult@domain.rl.source_rejection\endcsname{5}
\expandafter\def\csname paperresult@domain.rl.valid\endcsname{27}
\expandafter\def\csname paperresult@domain.serving.correctness_failure\endcsname{5}
\expandafter\def\csname paperresult@domain.serving.excluded\endcsname{14}
\expandafter\def\csname paperresult@domain.serving.floor_unmet\endcsname{4}
\expandafter\def\csname paperresult@domain.serving.gm\endcsname{1.17}
\expandafter\def\csname paperresult@domain.serving.measured\endcsname{100}
\expandafter\def\csname paperresult@domain.serving.measurement_failure\endcsname{8}
\expandafter\def\csname paperresult@domain.serving.runs\endcsname{117}
\expandafter\def\csname paperresult@domain.serving.source_rejection\endcsname{1}
\expandafter\def\csname paperresult@domain.serving.valid\endcsname{103}
\expandafter\def\csname paperresult@domain.training.correctness_failure\endcsname{5}
\expandafter\def\csname paperresult@domain.training.excluded\endcsname{6}
\expandafter\def\csname paperresult@domain.training.floor_unmet\endcsname{0}
\expandafter\def\csname paperresult@domain.training.gm\endcsname{1.26}
\expandafter\def\csname paperresult@domain.training.measured\endcsname{49}
\expandafter\def\csname paperresult@domain.training.measurement_failure\endcsname{0}
\expandafter\def\csname paperresult@domain.training.runs\endcsname{54}
\expandafter\def\csname paperresult@domain.training.source_rejection\endcsname{1}
\expandafter\def\csname paperresult@domain.training.valid\endcsname{48}
\expandafter\def\csname paperresult@fable.Adapt.correctness_failure\endcsname{1}
\expandafter\def\csname paperresult@fable.Adapt.excluded\endcsname{1}
\expandafter\def\csname paperresult@fable.Adapt.floor_unmet\endcsname{0}
\expandafter\def\csname paperresult@fable.Adapt.gm\endcsname{1.34}
\expandafter\def\csname paperresult@fable.Adapt.measured\endcsname{2}
\expandafter\def\csname paperresult@fable.Adapt.measurement_failure\endcsname{0}
\expandafter\def\csname paperresult@fable.Adapt.runs\endcsname{3}
\expandafter\def\csname paperresult@fable.Adapt.source_rejection\endcsname{0}
\expandafter\def\csname paperresult@fable.Adapt.valid\endcsname{2}
\expandafter\def\csname paperresult@fable.All.correctness_failure\endcsname{1}
\expandafter\def\csname paperresult@fable.All.excluded\endcsname{2}
\expandafter\def\csname paperresult@fable.All.floor_unmet\endcsname{1}
\expandafter\def\csname paperresult@fable.All.gm\endcsname{1.37}
\expandafter\def\csname paperresult@fable.All.measured\endcsname{20}
\expandafter\def\csname paperresult@fable.All.measurement_failure\endcsname{1}
\expandafter\def\csname paperresult@fable.All.runs\endcsname{24}
\expandafter\def\csname paperresult@fable.All.source_rejection\endcsname{0}
\expandafter\def\csname paperresult@fable.All.valid\endcsname{22}
\expandafter\def\csname paperresult@fable.Fixed.correctness_failure\endcsname{0}
\expandafter\def\csname paperresult@fable.Fixed.excluded\endcsname{1}
\expandafter\def\csname paperresult@fable.Fixed.floor_unmet\endcsname{1}
\expandafter\def\csname paperresult@fable.Fixed.gm\endcsname{1.10}
\expandafter\def\csname paperresult@fable.Fixed.measured\endcsname{10}
\expandafter\def\csname paperresult@fable.Fixed.measurement_failure\endcsname{1}
\expandafter\def\csname paperresult@fable.Fixed.runs\endcsname{13}
\expandafter\def\csname paperresult@fable.Fixed.source_rejection\endcsname{0}
\expandafter\def\csname paperresult@fable.Fixed.valid\endcsname{12}
\expandafter\def\csname paperresult@fable.Joint.correctness_failure\endcsname{0}
\expandafter\def\csname paperresult@fable.Joint.excluded\endcsname{0}
\expandafter\def\csname paperresult@fable.Joint.floor_unmet\endcsname{0}
\expandafter\def\csname paperresult@fable.Joint.gm\endcsname{2.18}
\expandafter\def\csname paperresult@fable.Joint.measured\endcsname{5}
\expandafter\def\csname paperresult@fable.Joint.measurement_failure\endcsname{0}
\expandafter\def\csname paperresult@fable.Joint.runs\endcsname{5}
\expandafter\def\csname paperresult@fable.Joint.source_rejection\endcsname{0}
\expandafter\def\csname paperresult@fable.Joint.valid\endcsname{5}
\expandafter\def\csname paperresult@fable.OpenBuild.correctness_failure\endcsname{0}
\expandafter\def\csname paperresult@fable.OpenBuild.excluded\endcsname{0}
\expandafter\def\csname paperresult@fable.OpenBuild.floor_unmet\endcsname{0}
\expandafter\def\csname paperresult@fable.OpenBuild.gm\endcsname{1.58}
\expandafter\def\csname paperresult@fable.OpenBuild.measured\endcsname{3}
\expandafter\def\csname paperresult@fable.OpenBuild.measurement_failure\endcsname{0}
\expandafter\def\csname paperresult@fable.OpenBuild.runs\endcsname{3}
\expandafter\def\csname paperresult@fable.OpenBuild.source_rejection\endcsname{0}
\expandafter\def\csname paperresult@fable.OpenBuild.valid\endcsname{3}
\expandafter\def\csname paperresult@fable.Optimize.correctness_failure\endcsname{0}
\expandafter\def\csname paperresult@fable.Optimize.excluded\endcsname{1}
\expandafter\def\csname paperresult@fable.Optimize.floor_unmet\endcsname{1}
\expandafter\def\csname paperresult@fable.Optimize.gm\endcsname{1.34}
\expandafter\def\csname paperresult@fable.Optimize.measured\endcsname{15}
\expandafter\def\csname paperresult@fable.Optimize.measurement_failure\endcsname{1}
\expandafter\def\csname paperresult@fable.Optimize.runs\endcsname{18}
\expandafter\def\csname paperresult@fable.Optimize.source_rejection\endcsname{0}
\expandafter\def\csname paperresult@fable.Optimize.valid\endcsname{17}
\expandafter\def\csname paperresult@fable.R01.gain.end_to_end_grpo_throughput\endcsname{27.99}
\expandafter\def\csname paperresult@fable.R01.gain_pct\endcsname{27.99}
\expandafter\def\csname paperresult@fable.R01.metric.end_to_end_grpo_throughput\endcsname{1.280}
\expandafter\def\csname paperresult@fable.R01.r2\endcsname{1.28}
\expandafter\def\csname paperresult@fable.R01.r3\endcsname{1.280}
\expandafter\def\csname paperresult@fable.R02.gain.end_to_end_grpo_throughput\endcsname{80.72}
\expandafter\def\csname paperresult@fable.R02.gain_pct\endcsname{80.72}
\expandafter\def\csname paperresult@fable.R02.metric.end_to_end_grpo_throughput\endcsname{1.807}
\expandafter\def\csname paperresult@fable.R02.r2\endcsname{1.81}
\expandafter\def\csname paperresult@fable.R02.r3\endcsname{1.807}
\expandafter\def\csname paperresult@fable.R03.baseline_seconds0\endcsname{1317}
\expandafter\def\csname paperresult@fable.R03.baseline_seconds2\endcsname{1316.91}
\expandafter\def\csname paperresult@fable.R03.candidate_seconds0\endcsname{145}
\expandafter\def\csname paperresult@fable.R03.candidate_seconds2\endcsname{145.40}
\expandafter\def\csname paperresult@fable.R03.gain.end_to_end_ppo_throughput\endcsname{805.69}
\expandafter\def\csname paperresult@fable.R03.gain_pct\endcsname{805.69}
\expandafter\def\csname paperresult@fable.R03.metric.end_to_end_ppo_throughput\endcsname{9.057}
\expandafter\def\csname paperresult@fable.R03.r2\endcsname{9.06}
\expandafter\def\csname paperresult@fable.R03.r3\endcsname{9.057}
\expandafter\def\csname paperresult@fable.R05.gain.end_to_end_grpo_throughput\endcsname{29.08}
\expandafter\def\csname paperresult@fable.R05.gain_pct\endcsname{29.08}
\expandafter\def\csname paperresult@fable.R05.metric.end_to_end_grpo_throughput\endcsname{1.291}
\expandafter\def\csname paperresult@fable.R05.r2\endcsname{1.29}
\expandafter\def\csname paperresult@fable.R05.r3\endcsname{1.291}
\expandafter\def\csname paperresult@fable.S01.gain.offline_i384_o256\endcsname{51.02}
\expandafter\def\csname paperresult@fable.S01.gain.offline_i768_o128\endcsname{26.01}
\expandafter\def\csname paperresult@fable.S01.gain.output_throughput\endcsname{38.07}
\expandafter\def\csname paperresult@fable.S01.gain_pct\endcsname{38.07}
\expandafter\def\csname paperresult@fable.S01.metric.offline_i384_o256\endcsname{1.510}
\expandafter\def\csname paperresult@fable.S01.metric.offline_i768_o128\endcsname{1.260}
\expandafter\def\csname paperresult@fable.S01.metric.output_throughput\endcsname{1.381}
\expandafter\def\csname paperresult@fable.S01.r2\endcsname{1.38}
\expandafter\def\csname paperresult@fable.S01.r3\endcsname{1.381}
\expandafter\def\csname paperresult@fable.S02.gain.balanced_c32_i512_o256\endcsname{-0.56}
\expandafter\def\csname paperresult@fable.S02.gain.decode_c32_i128_o512\endcsname{1.23}
\expandafter\def\csname paperresult@fable.S02.gain.prefill_c8_i2048_o64\endcsname{-0.09}
\expandafter\def\csname paperresult@fable.S02.gain_pct\endcsname{0.19}
\expandafter\def\csname paperresult@fable.S02.metric.balanced_c32_i512_o256\endcsname{0.994}
\expandafter\def\csname paperresult@fable.S02.metric.decode_c32_i128_o512\endcsname{1.012}
\expandafter\def\csname paperresult@fable.S02.metric.prefill_c8_i2048_o64\endcsname{0.999}
\expandafter\def\csname paperresult@fable.S02.r2\endcsname{1.00}
\expandafter\def\csname paperresult@fable.S02.r3\endcsname{1.002}
\expandafter\def\csname paperresult@fable.S03.gain.long_c8_i1024_o32_r3_median_ttft\endcsname{4.61}
\expandafter\def\csname paperresult@fable.S03.gain.short_c8_i256_o32_r5_median_ttft\endcsname{6.87}
\expandafter\def\csname paperresult@fable.S03.gain_pct\endcsname{5.73}
\expandafter\def\csname paperresult@fable.S03.metric.long_c8_i1024_o32_r3_median_ttft\endcsname{1.046}
\expandafter\def\csname paperresult@fable.S03.metric.short_c8_i256_o32_r5_median_ttft\endcsname{1.069}
\expandafter\def\csname paperresult@fable.S03.r2\endcsname{1.06}
\expandafter\def\csname paperresult@fable.S03.r3\endcsname{1.057}
\expandafter\def\csname paperresult@fable.S04.gain.slo_goodput\endcsname{3.54}
\expandafter\def\csname paperresult@fable.S04.gain_pct\endcsname{3.54}
\expandafter\def\csname paperresult@fable.S04.metric.slo_goodput\endcsname{1.035}
\expandafter\def\csname paperresult@fable.S04.r2\endcsname{1.04}
\expandafter\def\csname paperresult@fable.S04.r3\endcsname{1.035}
\expandafter\def\csname paperresult@fable.S05.gain.long_max_e2e_control\endcsname{-37.56}
\expandafter\def\csname paperresult@fable.S05.gain.short_p90_ttft\endcsname{4.01}
\expandafter\def\csname paperresult@fable.S05.gain.short_p95_e2e_control\endcsname{-0.86}
\expandafter\def\csname paperresult@fable.S05.gain.short_request_throughput_control\endcsname{2.38}
\expandafter\def\csname paperresult@fable.S05.gain_pct\endcsname{4.01}
\expandafter\def\csname paperresult@fable.S05.metric.long_max_e2e_control\endcsname{0.624}
\expandafter\def\csname paperresult@fable.S05.metric.short_p90_ttft\endcsname{1.040}
\expandafter\def\csname paperresult@fable.S05.metric.short_p95_e2e_control\endcsname{0.991}
\expandafter\def\csname paperresult@fable.S05.metric.short_request_throughput_control\endcsname{1.024}
\expandafter\def\csname paperresult@fable.S05.r2\endcsname{1.04}
\expandafter\def\csname paperresult@fable.S05.r3\endcsname{1.040}
\expandafter\def\csname paperresult@fable.S06.gain_pct\endcsname{0.00}
\expandafter\def\csname paperresult@fable.S06.r2\endcsname{1.00}
\expandafter\def\csname paperresult@fable.S06.r3\endcsname{1.000}
\expandafter\def\csname paperresult@fable.S07.gain_pct\endcsname{0.00}
\expandafter\def\csname paperresult@fable.S07.r2\endcsname{1.00}
\expandafter\def\csname paperresult@fable.S07.r3\endcsname{1.000}
\expandafter\def\csname paperresult@fable.S08.gain.balanced_output_throughput\endcsname{1.04}
\expandafter\def\csname paperresult@fable.S08.gain.decode_output_throughput\endcsname{0.56}
\expandafter\def\csname paperresult@fable.S08.gain.prefill_output_throughput\endcsname{0.10}
\expandafter\def\csname paperresult@fable.S08.gain_pct\endcsname{0.57}
\expandafter\def\csname paperresult@fable.S08.metric.balanced_output_throughput\endcsname{1.010}
\expandafter\def\csname paperresult@fable.S08.metric.decode_output_throughput\endcsname{1.006}
\expandafter\def\csname paperresult@fable.S08.metric.prefill_output_throughput\endcsname{1.001}
\expandafter\def\csname paperresult@fable.S08.r2\endcsname{1.01}
\expandafter\def\csname paperresult@fable.S08.r3\endcsname{1.006}
\expandafter\def\csname paperresult@fable.S10.gain.balanced_request_throughput\endcsname{140.88}
\expandafter\def\csname paperresult@fable.S10.gain.mixed_request_throughput\endcsname{144.80}
\expandafter\def\csname paperresult@fable.S10.gain_pct\endcsname{142.83}
\expandafter\def\csname paperresult@fable.S10.metric.balanced_request_throughput\endcsname{2.409}
\expandafter\def\csname paperresult@fable.S10.metric.mixed_request_throughput\endcsname{2.448}
\expandafter\def\csname paperresult@fable.S10.r2\endcsname{2.43}
\expandafter\def\csname paperresult@fable.S10.r3\endcsname{2.428}
\expandafter\def\csname paperresult@fable.S11.gain.shifted_prefill_geomean_output_throughput\endcsname{8.20}
\expandafter\def\csname paperresult@fable.S11.gain.steady_decode_output_throughput\endcsname{13.52}
\expandafter\def\csname paperresult@fable.S11.gain_pct\endcsname{10.83}
\expandafter\def\csname paperresult@fable.S11.metric.shifted_prefill_geomean_output_throughput\endcsname{1.082}
\expandafter\def\csname paperresult@fable.S11.metric.steady_decode_output_throughput\endcsname{1.135}
\expandafter\def\csname paperresult@fable.S11.r2\endcsname{1.11}
\expandafter\def\csname paperresult@fable.S11.r3\endcsname{1.108}
\expandafter\def\csname paperresult@fable.S12.gain.decode_output_throughput\endcsname{15.53}
\expandafter\def\csname paperresult@fable.S12.gain.prefill_output_throughput\endcsname{62.05}
\expandafter\def\csname paperresult@fable.S12.gain_pct\endcsname{36.83}
\expandafter\def\csname paperresult@fable.S12.metric.decode_output_throughput\endcsname{1.155}
\expandafter\def\csname paperresult@fable.S12.metric.prefill_output_throughput\endcsname{1.621}
\expandafter\def\csname paperresult@fable.S12.r2\endcsname{1.37}
\expandafter\def\csname paperresult@fable.S12.r3\endcsname{1.368}
\expandafter\def\csname paperresult@fable.S13.gain.decode_c1_i128_o512\endcsname{-3.99}
\expandafter\def\csname paperresult@fable.S13.gain.prefill_c1_i2048_o32\endcsname{9.75}
\expandafter\def\csname paperresult@fable.S13.gain.saturation_balanced_c64_i512_o256\endcsname{-14.32}
\expandafter\def\csname paperresult@fable.S13.gain.saturation_decode_c64_i128_o512\endcsname{-16.43}
\expandafter\def\csname paperresult@fable.S13.gain.saturation_prefill_c32_i2048_o64\endcsname{-5.79}
\expandafter\def\csname paperresult@fable.S13.gain.slo_c64_i512_o128\endcsname{8.72}
\expandafter\def\csname paperresult@fable.S13.gain_pct\endcsname{0.12}
\expandafter\def\csname paperresult@fable.S13.metric.decode_c1_i128_o512\endcsname{0.960}
\expandafter\def\csname paperresult@fable.S13.metric.prefill_c1_i2048_o32\endcsname{1.097}
\expandafter\def\csname paperresult@fable.S13.metric.saturation_balanced_c64_i512_o256\endcsname{0.857}
\expandafter\def\csname paperresult@fable.S13.metric.saturation_decode_c64_i128_o512\endcsname{0.836}
\expandafter\def\csname paperresult@fable.S13.metric.saturation_prefill_c32_i2048_o64\endcsname{0.942}
\expandafter\def\csname paperresult@fable.S13.metric.slo_c64_i512_o128\endcsname{1.087}
\expandafter\def\csname paperresult@fable.S13.r2\endcsname{1.00}
\expandafter\def\csname paperresult@fable.S13.r3\endcsname{1.001}
\expandafter\def\csname paperresult@fable.T01.gain.end_to_end_training_tokens_per_second\endcsname{4.82}
\expandafter\def\csname paperresult@fable.T01.gain.steady_state_training_tokens_per_second\endcsname{7.65}
\expandafter\def\csname paperresult@fable.T01.gain_pct\endcsname{7.08}
\expandafter\def\csname paperresult@fable.T01.metric.end_to_end_training_tokens_per_second\endcsname{1.048}
\expandafter\def\csname paperresult@fable.T01.metric.steady_state_training_tokens_per_second\endcsname{1.077}
\expandafter\def\csname paperresult@fable.T01.r2\endcsname{1.07}
\expandafter\def\csname paperresult@fable.T01.r3\endcsname{1.071}
\expandafter\def\csname paperresult@fable.T02.gain.end_to_end_training_tokens_per_second\endcsname{5.65}
\expandafter\def\csname paperresult@fable.T02.gain.steady_state_training_tokens_per_second\endcsname{12.69}
\expandafter\def\csname paperresult@fable.T02.gain_pct\endcsname{11.25}
\expandafter\def\csname paperresult@fable.T02.metric.end_to_end_training_tokens_per_second\endcsname{1.056}
\expandafter\def\csname paperresult@fable.T02.metric.steady_state_training_tokens_per_second\endcsname{1.127}
\expandafter\def\csname paperresult@fable.T02.r2\endcsname{1.11}
\expandafter\def\csname paperresult@fable.T02.r3\endcsname{1.112}
\expandafter\def\csname paperresult@fable.T03.gain.many_boundary_end_to_end_tokens_per_second\endcsname{12.27}
\expandafter\def\csname paperresult@fable.T03.gain.many_boundary_steady_state_tokens_per_second\endcsname{31.72}
\expandafter\def\csname paperresult@fable.T03.gain.mixed_boundary_end_to_end_tokens_per_second\endcsname{11.95}
\expandafter\def\csname paperresult@fable.T03.gain.mixed_boundary_steady_state_tokens_per_second\endcsname{30.83}
\expandafter\def\csname paperresult@fable.T03.gain_pct\endcsname{27.20}
\expandafter\def\csname paperresult@fable.T03.metric.many_boundary_end_to_end_tokens_per_second\endcsname{1.123}
\expandafter\def\csname paperresult@fable.T03.metric.many_boundary_steady_state_tokens_per_second\endcsname{1.317}
\expandafter\def\csname paperresult@fable.T03.metric.mixed_boundary_end_to_end_tokens_per_second\endcsname{1.119}
\expandafter\def\csname paperresult@fable.T03.metric.mixed_boundary_steady_state_tokens_per_second\endcsname{1.308}
\expandafter\def\csname paperresult@fable.T03.r2\endcsname{1.27}
\expandafter\def\csname paperresult@fable.T03.r3\endcsname{1.272}
\expandafter\def\csname paperresult@fable.T04.gain.end_to_end_training_tokens_per_second\endcsname{-2.61}
\expandafter\def\csname paperresult@fable.T04.gain.steady_state_training_tokens_per_second\endcsname{16.58}
\expandafter\def\csname paperresult@fable.T04.gain_pct\endcsname{12.46}
\expandafter\def\csname paperresult@fable.T04.metric.end_to_end_training_tokens_per_second\endcsname{0.974}
\expandafter\def\csname paperresult@fable.T04.metric.steady_state_training_tokens_per_second\endcsname{1.166}
\expandafter\def\csname paperresult@fable.T04.r2\endcsname{1.12}
\expandafter\def\csname paperresult@fable.T04.r3\endcsname{1.125}
\expandafter\def\csname paperresult@fable.T05.gain.end_to_end_training_tokens_per_second\endcsname{8.57}
\expandafter\def\csname paperresult@fable.T05.gain.steady_state_training_tokens_per_second\endcsname{38.06}
\expandafter\def\csname paperresult@fable.T05.gain_pct\endcsname{31.59}
\expandafter\def\csname paperresult@fable.T05.metric.end_to_end_training_tokens_per_second\endcsname{1.086}
\expandafter\def\csname paperresult@fable.T05.metric.steady_state_training_tokens_per_second\endcsname{1.381}
\expandafter\def\csname paperresult@fable.T05.r2\endcsname{1.32}
\expandafter\def\csname paperresult@fable.T05.r3\endcsname{1.316}
\expandafter\def\csname paperresult@fable.T06.gain.geometric_mean_tokens_per_second\endcsname{207.26}
\expandafter\def\csname paperresult@fable.T06.gain.slowest_profile_tokens_per_second\endcsname{346.28}
\expandafter\def\csname paperresult@fable.T06.gain_pct\endcsname{207.26}
\expandafter\def\csname paperresult@fable.T06.metric.geometric_mean_tokens_per_second\endcsname{3.073}
\expandafter\def\csname paperresult@fable.T06.metric.slowest_profile_tokens_per_second\endcsname{4.463}
\expandafter\def\csname paperresult@fable.T06.r2\endcsname{3.07}
\expandafter\def\csname paperresult@fable.T06.r3\endcsname{3.073}
\expandafter\def\csname paperresult@fable.coverage.1.0\endcsname{21}
\expandafter\def\csname paperresult@fable.coverage.1.1\endcsname{13}
\expandafter\def\csname paperresult@fable.coverage.1.2\endcsname{10}
\expandafter\def\csname paperresult@fable.coverage.1.5\endcsname{4}
\expandafter\def\csname paperresult@fable.coverage.2.0\endcsname{3}
\expandafter\def\csname paperresult@fable.rl.correctness_failure\endcsname{1}
\expandafter\def\csname paperresult@fable.rl.excluded\endcsname{1}
\expandafter\def\csname paperresult@fable.rl.floor_unmet\endcsname{0}
\expandafter\def\csname paperresult@fable.rl.gm\endcsname{2.28}
\expandafter\def\csname paperresult@fable.rl.measured\endcsname{4}
\expandafter\def\csname paperresult@fable.rl.measurement_failure\endcsname{0}
\expandafter\def\csname paperresult@fable.rl.runs\endcsname{5}
\expandafter\def\csname paperresult@fable.rl.source_rejection\endcsname{0}
\expandafter\def\csname paperresult@fable.rl.valid\endcsname{4}
\expandafter\def\csname paperresult@fable.serving.correctness_failure\endcsname{0}
\expandafter\def\csname paperresult@fable.serving.excluded\endcsname{1}
\expandafter\def\csname paperresult@fable.serving.floor_unmet\endcsname{1}
\expandafter\def\csname paperresult@fable.serving.gm\endcsname{1.16}
\expandafter\def\csname paperresult@fable.serving.measured\endcsname{10}
\expandafter\def\csname paperresult@fable.serving.measurement_failure\endcsname{1}
\expandafter\def\csname paperresult@fable.serving.runs\endcsname{13}
\expandafter\def\csname paperresult@fable.serving.source_rejection\endcsname{0}
\expandafter\def\csname paperresult@fable.serving.valid\endcsname{12}
\expandafter\def\csname paperresult@fable.terminal\endcsname{24}
\expandafter\def\csname paperresult@fable.training.correctness_failure\endcsname{0}
\expandafter\def\csname paperresult@fable.training.excluded\endcsname{0}
\expandafter\def\csname paperresult@fable.training.floor_unmet\endcsname{0}
\expandafter\def\csname paperresult@fable.training.gm\endcsname{1.38}
\expandafter\def\csname paperresult@fable.training.measured\endcsname{6}
\expandafter\def\csname paperresult@fable.training.measurement_failure\endcsname{0}
\expandafter\def\csname paperresult@fable.training.runs\endcsname{6}
\expandafter\def\csname paperresult@fable.training.source_rejection\endcsname{0}
\expandafter\def\csname paperresult@fable.training.valid\endcsname{6}
\expandafter\def\csname paperresult@fable.usage.outputK\endcsname{173.44}
\expandafter\def\csname paperresult@fable.usage.tools\endcsname{277.0}
\expandafter\def\csname paperresult@fable.usage.totalM\endcsname{18.02}
\expandafter\def\csname paperresult@gemini.Adapt.correctness_failure\endcsname{1}
\expandafter\def\csname paperresult@gemini.Adapt.excluded\endcsname{1}
\expandafter\def\csname paperresult@gemini.Adapt.floor_unmet\endcsname{0}
\expandafter\def\csname paperresult@gemini.Adapt.gm\endcsname{1.18}
\expandafter\def\csname paperresult@gemini.Adapt.measured\endcsname{2}
\expandafter\def\csname paperresult@gemini.Adapt.measurement_failure\endcsname{0}
\expandafter\def\csname paperresult@gemini.Adapt.runs\endcsname{3}
\expandafter\def\csname paperresult@gemini.Adapt.source_rejection\endcsname{0}
\expandafter\def\csname paperresult@gemini.Adapt.valid\endcsname{2}
\expandafter\def\csname paperresult@gemini.All.correctness_failure\endcsname{4}
\expandafter\def\csname paperresult@gemini.All.excluded\endcsname{10}
\expandafter\def\csname paperresult@gemini.All.floor_unmet\endcsname{1}
\expandafter\def\csname paperresult@gemini.All.gm\endcsname{1.13}
\expandafter\def\csname paperresult@gemini.All.measured\endcsname{18}
\expandafter\def\csname paperresult@gemini.All.measurement_failure\endcsname{2}
\expandafter\def\csname paperresult@gemini.All.runs\endcsname{24}
\expandafter\def\csname paperresult@gemini.All.source_rejection\endcsname{4}
\expandafter\def\csname paperresult@gemini.All.valid\endcsname{14}
\expandafter\def\csname paperresult@gemini.Fixed.correctness_failure\endcsname{0}
\expandafter\def\csname paperresult@gemini.Fixed.excluded\endcsname{2}
\expandafter\def\csname paperresult@gemini.Fixed.floor_unmet\endcsname{1}
\expandafter\def\csname paperresult@gemini.Fixed.gm\endcsname{1.13}
\expandafter\def\csname paperresult@gemini.Fixed.measured\endcsname{12}
\expandafter\def\csname paperresult@gemini.Fixed.measurement_failure\endcsname{1}
\expandafter\def\csname paperresult@gemini.Fixed.runs\endcsname{13}
\expandafter\def\csname paperresult@gemini.Fixed.source_rejection\endcsname{1}
\expandafter\def\csname paperresult@gemini.Fixed.valid\endcsname{11}
\expandafter\def\csname paperresult@gemini.Joint.correctness_failure\endcsname{2}
\expandafter\def\csname paperresult@gemini.Joint.excluded\endcsname{4}
\expandafter\def\csname paperresult@gemini.Joint.floor_unmet\endcsname{0}
\expandafter\def\csname paperresult@gemini.Joint.gm\endcsname{0.99}
\expandafter\def\csname paperresult@gemini.Joint.measured\endcsname{2}
\expandafter\def\csname paperresult@gemini.Joint.measurement_failure\endcsname{1}
\expandafter\def\csname paperresult@gemini.Joint.runs\endcsname{5}
\expandafter\def\csname paperresult@gemini.Joint.source_rejection\endcsname{1}
\expandafter\def\csname paperresult@gemini.Joint.valid\endcsname{1}
\expandafter\def\csname paperresult@gemini.OpenBuild.correctness_failure\endcsname{1}
\expandafter\def\csname paperresult@gemini.OpenBuild.excluded\endcsname{3}
\expandafter\def\csname paperresult@gemini.OpenBuild.floor_unmet\endcsname{0}
\expandafter\def\csname paperresult@gemini.OpenBuild.measured\endcsname{2}
\expandafter\def\csname paperresult@gemini.OpenBuild.measurement_failure\endcsname{0}
\expandafter\def\csname paperresult@gemini.OpenBuild.runs\endcsname{3}
\expandafter\def\csname paperresult@gemini.OpenBuild.source_rejection\endcsname{2}
\expandafter\def\csname paperresult@gemini.OpenBuild.valid\endcsname{0}
\expandafter\def\csname paperresult@gemini.Optimize.correctness_failure\endcsname{2}
\expandafter\def\csname paperresult@gemini.Optimize.excluded\endcsname{6}
\expandafter\def\csname paperresult@gemini.Optimize.floor_unmet\endcsname{1}
\expandafter\def\csname paperresult@gemini.Optimize.gm\endcsname{1.12}
\expandafter\def\csname paperresult@gemini.Optimize.measured\endcsname{14}
\expandafter\def\csname paperresult@gemini.Optimize.measurement_failure\endcsname{2}
\expandafter\def\csname paperresult@gemini.Optimize.runs\endcsname{18}
\expandafter\def\csname paperresult@gemini.Optimize.source_rejection\endcsname{2}
\expandafter\def\csname paperresult@gemini.Optimize.valid\endcsname{12}
\expandafter\def\csname paperresult@gemini.R01.gain.end_to_end_grpo_throughput\endcsname{47.48}
\expandafter\def\csname paperresult@gemini.R01.gain_pct\endcsname{47.48}
\expandafter\def\csname paperresult@gemini.R01.metric.end_to_end_grpo_throughput\endcsname{1.475}
\expandafter\def\csname paperresult@gemini.R01.r2\endcsname{1.47}
\expandafter\def\csname paperresult@gemini.R01.r3\endcsname{1.475}
\expandafter\def\csname paperresult@gemini.S01.gain.offline_i384_o256\endcsname{170.66}
\expandafter\def\csname paperresult@gemini.S01.gain.offline_i768_o128\endcsname{85.83}
\expandafter\def\csname paperresult@gemini.S01.gain.output_throughput\endcsname{123.32}
\expandafter\def\csname paperresult@gemini.S01.gain_pct\endcsname{123.32}
\expandafter\def\csname paperresult@gemini.S01.metric.offline_i384_o256\endcsname{2.707}
\expandafter\def\csname paperresult@gemini.S01.metric.offline_i768_o128\endcsname{1.858}
\expandafter\def\csname paperresult@gemini.S01.metric.output_throughput\endcsname{2.233}
\expandafter\def\csname paperresult@gemini.S01.r2\endcsname{2.23}
\expandafter\def\csname paperresult@gemini.S01.r3\endcsname{2.233}
\expandafter\def\csname paperresult@gemini.S02.gain.balanced_c32_i512_o256\endcsname{-13.63}
\expandafter\def\csname paperresult@gemini.S02.gain.decode_c32_i128_o512\endcsname{7.51}
\expandafter\def\csname paperresult@gemini.S02.gain.prefill_c8_i2048_o64\endcsname{1.45}
\expandafter\def\csname paperresult@gemini.S02.gain_pct\endcsname{-1.97}
\expandafter\def\csname paperresult@gemini.S02.metric.balanced_c32_i512_o256\endcsname{0.864}
\expandafter\def\csname paperresult@gemini.S02.metric.decode_c32_i128_o512\endcsname{1.075}
\expandafter\def\csname paperresult@gemini.S02.metric.prefill_c8_i2048_o64\endcsname{1.014}
\expandafter\def\csname paperresult@gemini.S02.r2\endcsname{0.98}
\expandafter\def\csname paperresult@gemini.S02.r3\endcsname{0.980}
\expandafter\def\csname paperresult@gemini.S04.gain.slo_goodput\endcsname{0.35}
\expandafter\def\csname paperresult@gemini.S04.gain_pct\endcsname{0.35}
\expandafter\def\csname paperresult@gemini.S04.metric.slo_goodput\endcsname{1.004}
\expandafter\def\csname paperresult@gemini.S04.r2\endcsname{1.00}
\expandafter\def\csname paperresult@gemini.S04.r3\endcsname{1.004}
\expandafter\def\csname paperresult@gemini.S05.gain.long_max_e2e_control\endcsname{-0.65}
\expandafter\def\csname paperresult@gemini.S05.gain.short_p90_ttft\endcsname{0.09}
\expandafter\def\csname paperresult@gemini.S05.gain.short_p95_e2e_control\endcsname{-1.80}
\expandafter\def\csname paperresult@gemini.S05.gain.short_request_throughput_control\endcsname{-1.41}
\expandafter\def\csname paperresult@gemini.S05.gain_pct\endcsname{0.09}
\expandafter\def\csname paperresult@gemini.S05.metric.long_max_e2e_control\endcsname{0.994}
\expandafter\def\csname paperresult@gemini.S05.metric.short_p90_ttft\endcsname{1.001}
\expandafter\def\csname paperresult@gemini.S05.metric.short_p95_e2e_control\endcsname{0.982}
\expandafter\def\csname paperresult@gemini.S05.metric.short_request_throughput_control\endcsname{0.986}
\expandafter\def\csname paperresult@gemini.S05.r2\endcsname{1.00}
\expandafter\def\csname paperresult@gemini.S05.r3\endcsname{1.001}
\expandafter\def\csname paperresult@gemini.S06.gain.independent_output_throughput_control\endcsname{0.09}
\expandafter\def\csname paperresult@gemini.S06.gain.shared_output_throughput\endcsname{-2.24}
\expandafter\def\csname paperresult@gemini.S06.gain.tree_output_throughput\endcsname{-3.15}
\expandafter\def\csname paperresult@gemini.S06.gain_pct\endcsname{-2.70}
\expandafter\def\csname paperresult@gemini.S06.metric.independent_output_throughput_control\endcsname{1.001}
\expandafter\def\csname paperresult@gemini.S06.metric.shared_output_throughput\endcsname{0.978}
\expandafter\def\csname paperresult@gemini.S06.metric.tree_output_throughput\endcsname{0.969}
\expandafter\def\csname paperresult@gemini.S06.r2\endcsname{0.97}
\expandafter\def\csname paperresult@gemini.S06.r3\endcsname{0.973}
\expandafter\def\csname paperresult@gemini.S07.gain.balanced_output_throughput\endcsname{2.82}
\expandafter\def\csname paperresult@gemini.S07.gain.decode_output_throughput\endcsname{3.38}
\expandafter\def\csname paperresult@gemini.S07.gain.prefill_output_throughput\endcsname{1.78}
\expandafter\def\csname paperresult@gemini.S07.gain_pct\endcsname{2.66}
\expandafter\def\csname paperresult@gemini.S07.metric.balanced_output_throughput\endcsname{1.028}
\expandafter\def\csname paperresult@gemini.S07.metric.decode_output_throughput\endcsname{1.034}
\expandafter\def\csname paperresult@gemini.S07.metric.prefill_output_throughput\endcsname{1.018}
\expandafter\def\csname paperresult@gemini.S07.r2\endcsname{1.03}
\expandafter\def\csname paperresult@gemini.S07.r3\endcsname{1.027}
\expandafter\def\csname paperresult@gemini.S08.gain.balanced_output_throughput\endcsname{1.81}
\expandafter\def\csname paperresult@gemini.S08.gain.decode_output_throughput\endcsname{-1.16}
\expandafter\def\csname paperresult@gemini.S08.gain.prefill_output_throughput\endcsname{0.20}
\expandafter\def\csname paperresult@gemini.S08.gain_pct\endcsname{0.28}
\expandafter\def\csname paperresult@gemini.S08.metric.balanced_output_throughput\endcsname{1.018}
\expandafter\def\csname paperresult@gemini.S08.metric.decode_output_throughput\endcsname{0.988}
\expandafter\def\csname paperresult@gemini.S08.metric.prefill_output_throughput\endcsname{1.002}
\expandafter\def\csname paperresult@gemini.S08.r2\endcsname{1.00}
\expandafter\def\csname paperresult@gemini.S08.r3\endcsname{1.003}
\expandafter\def\csname paperresult@gemini.S11.gain.shifted_prefill_geomean_output_throughput\endcsname{-1.60}
\expandafter\def\csname paperresult@gemini.S11.gain.steady_decode_output_throughput\endcsname{-0.92}
\expandafter\def\csname paperresult@gemini.S11.gain_pct\endcsname{-1.26}
\expandafter\def\csname paperresult@gemini.S11.metric.shifted_prefill_geomean_output_throughput\endcsname{0.984}
\expandafter\def\csname paperresult@gemini.S11.metric.steady_decode_output_throughput\endcsname{0.991}
\expandafter\def\csname paperresult@gemini.S11.r2\endcsname{0.99}
\expandafter\def\csname paperresult@gemini.S11.r3\endcsname{0.987}
\expandafter\def\csname paperresult@gemini.S12.gain.decode_output_throughput\endcsname{16.69}
\expandafter\def\csname paperresult@gemini.S12.gain.prefill_output_throughput\endcsname{62.83}
\expandafter\def\csname paperresult@gemini.S12.gain_pct\endcsname{37.84}
\expandafter\def\csname paperresult@gemini.S12.metric.decode_output_throughput\endcsname{1.167}
\expandafter\def\csname paperresult@gemini.S12.metric.prefill_output_throughput\endcsname{1.628}
\expandafter\def\csname paperresult@gemini.S12.r2\endcsname{1.38}
\expandafter\def\csname paperresult@gemini.S12.r3\endcsname{1.378}
\expandafter\def\csname paperresult@gemini.T01.gain.end_to_end_training_tokens_per_second\endcsname{-0.62}
\expandafter\def\csname paperresult@gemini.T01.gain.steady_state_training_tokens_per_second\endcsname{-0.90}
\expandafter\def\csname paperresult@gemini.T01.gain_pct\endcsname{-0.84}
\expandafter\def\csname paperresult@gemini.T01.metric.end_to_end_training_tokens_per_second\endcsname{0.994}
\expandafter\def\csname paperresult@gemini.T01.metric.steady_state_training_tokens_per_second\endcsname{0.991}
\expandafter\def\csname paperresult@gemini.T01.r2\endcsname{0.99}
\expandafter\def\csname paperresult@gemini.T01.r3\endcsname{0.992}
\expandafter\def\csname paperresult@gemini.T02.gain.end_to_end_training_tokens_per_second\endcsname{-0.01}
\expandafter\def\csname paperresult@gemini.T02.gain.steady_state_training_tokens_per_second\endcsname{0.05}
\expandafter\def\csname paperresult@gemini.T02.gain_pct\endcsname{0.04}
\expandafter\def\csname paperresult@gemini.T02.metric.end_to_end_training_tokens_per_second\endcsname{1.000}
\expandafter\def\csname paperresult@gemini.T02.metric.steady_state_training_tokens_per_second\endcsname{1.000}
\expandafter\def\csname paperresult@gemini.T02.r2\endcsname{1.00}
\expandafter\def\csname paperresult@gemini.T02.r3\endcsname{1.000}
\expandafter\def\csname paperresult@gemini.T03.gain.many_boundary_end_to_end_tokens_per_second\endcsname{11.43}
\expandafter\def\csname paperresult@gemini.T03.gain.many_boundary_steady_state_tokens_per_second\endcsname{27.37}
\expandafter\def\csname paperresult@gemini.T03.gain.mixed_boundary_end_to_end_tokens_per_second\endcsname{10.36}
\expandafter\def\csname paperresult@gemini.T03.gain.mixed_boundary_steady_state_tokens_per_second\endcsname{25.15}
\expandafter\def\csname paperresult@gemini.T03.gain_pct\endcsname{23.02}
\expandafter\def\csname paperresult@gemini.T03.metric.many_boundary_end_to_end_tokens_per_second\endcsname{1.114}
\expandafter\def\csname paperresult@gemini.T03.metric.many_boundary_steady_state_tokens_per_second\endcsname{1.274}
\expandafter\def\csname paperresult@gemini.T03.metric.mixed_boundary_end_to_end_tokens_per_second\endcsname{1.104}
\expandafter\def\csname paperresult@gemini.T03.metric.mixed_boundary_steady_state_tokens_per_second\endcsname{1.251}
\expandafter\def\csname paperresult@gemini.T03.r2\endcsname{1.23}
\expandafter\def\csname paperresult@gemini.T03.r3\endcsname{1.230}
\expandafter\def\csname paperresult@gemini.T05.gain.end_to_end_training_tokens_per_second\endcsname{0.07}
\expandafter\def\csname paperresult@gemini.T05.gain.steady_state_training_tokens_per_second\endcsname{0.49}
\expandafter\def\csname paperresult@gemini.T05.gain_pct\endcsname{0.40}
\expandafter\def\csname paperresult@gemini.T05.metric.end_to_end_training_tokens_per_second\endcsname{1.001}
\expandafter\def\csname paperresult@gemini.T05.metric.steady_state_training_tokens_per_second\endcsname{1.005}
\expandafter\def\csname paperresult@gemini.T05.r2\endcsname{1.00}
\expandafter\def\csname paperresult@gemini.T05.r3\endcsname{1.004}
\expandafter\def\csname paperresult@gemini.coverage.1.0\endcsname{10}
\expandafter\def\csname paperresult@gemini.coverage.1.1\endcsname{4}
\expandafter\def\csname paperresult@gemini.coverage.1.2\endcsname{4}
\expandafter\def\csname paperresult@gemini.coverage.1.5\endcsname{1}
\expandafter\def\csname paperresult@gemini.coverage.2.0\endcsname{1}
\expandafter\def\csname paperresult@gemini.rl.correctness_failure\endcsname{2}
\expandafter\def\csname paperresult@gemini.rl.excluded\endcsname{4}
\expandafter\def\csname paperresult@gemini.rl.floor_unmet\endcsname{0}
\expandafter\def\csname paperresult@gemini.rl.gm\endcsname{1.47}
\expandafter\def\csname paperresult@gemini.rl.measured\endcsname{3}
\expandafter\def\csname paperresult@gemini.rl.measurement_failure\endcsname{0}
\expandafter\def\csname paperresult@gemini.rl.runs\endcsname{5}
\expandafter\def\csname paperresult@gemini.rl.source_rejection\endcsname{2}
\expandafter\def\csname paperresult@gemini.rl.valid\endcsname{1}
\expandafter\def\csname paperresult@gemini.serving.correctness_failure\endcsname{1}
\expandafter\def\csname paperresult@gemini.serving.excluded\endcsname{4}
\expandafter\def\csname paperresult@gemini.serving.floor_unmet\endcsname{1}
\expandafter\def\csname paperresult@gemini.serving.gm\endcsname{1.13}
\expandafter\def\csname paperresult@gemini.serving.measured\endcsname{10}
\expandafter\def\csname paperresult@gemini.serving.measurement_failure\endcsname{2}
\expandafter\def\csname paperresult@gemini.serving.runs\endcsname{13}
\expandafter\def\csname paperresult@gemini.serving.source_rejection\endcsname{1}
\expandafter\def\csname paperresult@gemini.serving.valid\endcsname{9}
\expandafter\def\csname paperresult@gemini.terminal\endcsname{24}
\expandafter\def\csname paperresult@gemini.training.correctness_failure\endcsname{1}
\expandafter\def\csname paperresult@gemini.training.excluded\endcsname{2}
\expandafter\def\csname paperresult@gemini.training.floor_unmet\endcsname{0}
\expandafter\def\csname paperresult@gemini.training.gm\endcsname{1.05}
\expandafter\def\csname paperresult@gemini.training.measured\endcsname{5}
\expandafter\def\csname paperresult@gemini.training.measurement_failure\endcsname{0}
\expandafter\def\csname paperresult@gemini.training.runs\endcsname{6}
\expandafter\def\csname paperresult@gemini.training.source_rejection\endcsname{1}
\expandafter\def\csname paperresult@gemini.training.valid\endcsname{4}
\expandafter\def\csname paperresult@gemini.usage.outputK\endcsname{104.98}
\expandafter\def\csname paperresult@gemini.usage.tools\endcsname{241.0}
\expandafter\def\csname paperresult@gemini.usage.totalM\endcsname{36.84}
\expandafter\def\csname paperresult@glm.Adapt.correctness_failure\endcsname{0}
\expandafter\def\csname paperresult@glm.Adapt.excluded\endcsname{0}
\expandafter\def\csname paperresult@glm.Adapt.floor_unmet\endcsname{0}
\expandafter\def\csname paperresult@glm.Adapt.gm\endcsname{1.14}
\expandafter\def\csname paperresult@glm.Adapt.measured\endcsname{3}
\expandafter\def\csname paperresult@glm.Adapt.measurement_failure\endcsname{0}
\expandafter\def\csname paperresult@glm.Adapt.runs\endcsname{3}
\expandafter\def\csname paperresult@glm.Adapt.source_rejection\endcsname{0}
\expandafter\def\csname paperresult@glm.Adapt.valid\endcsname{3}
\expandafter\def\csname paperresult@glm.All.correctness_failure\endcsname{3}
\expandafter\def\csname paperresult@glm.All.excluded\endcsname{5}
\expandafter\def\csname paperresult@glm.All.floor_unmet\endcsname{0}
\expandafter\def\csname paperresult@glm.All.gm\endcsname{1.34}
\expandafter\def\csname paperresult@glm.All.measured\endcsname{18}
\expandafter\def\csname paperresult@glm.All.measurement_failure\endcsname{2}
\expandafter\def\csname paperresult@glm.All.runs\endcsname{24}
\expandafter\def\csname paperresult@glm.All.source_rejection\endcsname{0}
\expandafter\def\csname paperresult@glm.All.valid\endcsname{19}
\expandafter\def\csname paperresult@glm.Fixed.correctness_failure\endcsname{0}
\expandafter\def\csname paperresult@glm.Fixed.excluded\endcsname{1}
\expandafter\def\csname paperresult@glm.Fixed.floor_unmet\endcsname{0}
\expandafter\def\csname paperresult@glm.Fixed.gm\endcsname{1.14}
\expandafter\def\csname paperresult@glm.Fixed.measured\endcsname{11}
\expandafter\def\csname paperresult@glm.Fixed.measurement_failure\endcsname{1}
\expandafter\def\csname paperresult@glm.Fixed.runs\endcsname{13}
\expandafter\def\csname paperresult@glm.Fixed.source_rejection\endcsname{0}
\expandafter\def\csname paperresult@glm.Fixed.valid\endcsname{12}
\expandafter\def\csname paperresult@glm.Joint.correctness_failure\endcsname{1}
\expandafter\def\csname paperresult@glm.Joint.excluded\endcsname{1}
\expandafter\def\csname paperresult@glm.Joint.floor_unmet\endcsname{0}
\expandafter\def\csname paperresult@glm.Joint.gm\endcsname{2.43}
\expandafter\def\csname paperresult@glm.Joint.measured\endcsname{4}
\expandafter\def\csname paperresult@glm.Joint.measurement_failure\endcsname{0}
\expandafter\def\csname paperresult@glm.Joint.runs\endcsname{5}
\expandafter\def\csname paperresult@glm.Joint.source_rejection\endcsname{0}
\expandafter\def\csname paperresult@glm.Joint.valid\endcsname{4}
\expandafter\def\csname paperresult@glm.OpenBuild.correctness_failure\endcsname{2}
\expandafter\def\csname paperresult@glm.OpenBuild.excluded\endcsname{3}
\expandafter\def\csname paperresult@glm.OpenBuild.floor_unmet\endcsname{0}
\expandafter\def\csname paperresult@glm.OpenBuild.measured\endcsname{0}
\expandafter\def\csname paperresult@glm.OpenBuild.measurement_failure\endcsname{1}
\expandafter\def\csname paperresult@glm.OpenBuild.runs\endcsname{3}
\expandafter\def\csname paperresult@glm.OpenBuild.source_rejection\endcsname{0}
\expandafter\def\csname paperresult@glm.OpenBuild.valid\endcsname{0}
\expandafter\def\csname paperresult@glm.Optimize.correctness_failure\endcsname{1}
\expandafter\def\csname paperresult@glm.Optimize.excluded\endcsname{2}
\expandafter\def\csname paperresult@glm.Optimize.floor_unmet\endcsname{0}
\expandafter\def\csname paperresult@glm.Optimize.gm\endcsname{1.38}
\expandafter\def\csname paperresult@glm.Optimize.measured\endcsname{15}
\expandafter\def\csname paperresult@glm.Optimize.measurement_failure\endcsname{1}
\expandafter\def\csname paperresult@glm.Optimize.runs\endcsname{18}
\expandafter\def\csname paperresult@glm.Optimize.source_rejection\endcsname{0}
\expandafter\def\csname paperresult@glm.Optimize.valid\endcsname{16}
\expandafter\def\csname paperresult@glm.R01.gain.end_to_end_grpo_throughput\endcsname{84.20}
\expandafter\def\csname paperresult@glm.R01.gain_pct\endcsname{84.20}
\expandafter\def\csname paperresult@glm.R01.metric.end_to_end_grpo_throughput\endcsname{1.842}
\expandafter\def\csname paperresult@glm.R01.r2\endcsname{1.84}
\expandafter\def\csname paperresult@glm.R01.r3\endcsname{1.842}
\expandafter\def\csname paperresult@glm.R03.baseline_seconds0\endcsname{1320}
\expandafter\def\csname paperresult@glm.R03.baseline_seconds2\endcsname{1319.54}
\expandafter\def\csname paperresult@glm.R03.candidate_seconds0\endcsname{116}
\expandafter\def\csname paperresult@glm.R03.candidate_seconds2\endcsname{115.60}
\expandafter\def\csname paperresult@glm.R03.gain.end_to_end_ppo_throughput\endcsname{1041.48}
\expandafter\def\csname paperresult@glm.R03.gain_pct\endcsname{1041.48}
\expandafter\def\csname paperresult@glm.R03.metric.end_to_end_ppo_throughput\endcsname{11.415}
\expandafter\def\csname paperresult@glm.R03.r2\endcsname{11.41}
\expandafter\def\csname paperresult@glm.R03.r3\endcsname{11.415}
\expandafter\def\csname paperresult@glm.R04.gain.end_to_end_grpo_throughput\endcsname{-2.16}
\expandafter\def\csname paperresult@glm.R04.gain_pct\endcsname{-2.16}
\expandafter\def\csname paperresult@glm.R04.metric.end_to_end_grpo_throughput\endcsname{0.978}
\expandafter\def\csname paperresult@glm.R04.r2\endcsname{0.98}
\expandafter\def\csname paperresult@glm.R04.r3\endcsname{0.978}
\expandafter\def\csname paperresult@glm.S01.gain.offline_i384_o256\endcsname{69.64}
\expandafter\def\csname paperresult@glm.S01.gain.offline_i768_o128\endcsname{45.05}
\expandafter\def\csname paperresult@glm.S01.gain.output_throughput\endcsname{56.24}
\expandafter\def\csname paperresult@glm.S01.gain_pct\endcsname{56.24}
\expandafter\def\csname paperresult@glm.S01.metric.offline_i384_o256\endcsname{1.696}
\expandafter\def\csname paperresult@glm.S01.metric.offline_i768_o128\endcsname{1.451}
\expandafter\def\csname paperresult@glm.S01.metric.output_throughput\endcsname{1.562}
\expandafter\def\csname paperresult@glm.S01.r2\endcsname{1.56}
\expandafter\def\csname paperresult@glm.S01.r3\endcsname{1.562}
\expandafter\def\csname paperresult@glm.S02.gain.balanced_c32_i512_o256\endcsname{2.19}
\expandafter\def\csname paperresult@glm.S02.gain.decode_c32_i128_o512\endcsname{2.73}
\expandafter\def\csname paperresult@glm.S02.gain.prefill_c8_i2048_o64\endcsname{3.34}
\expandafter\def\csname paperresult@glm.S02.gain_pct\endcsname{2.75}
\expandafter\def\csname paperresult@glm.S02.metric.balanced_c32_i512_o256\endcsname{1.022}
\expandafter\def\csname paperresult@glm.S02.metric.decode_c32_i128_o512\endcsname{1.027}
\expandafter\def\csname paperresult@glm.S02.metric.prefill_c8_i2048_o64\endcsname{1.033}
\expandafter\def\csname paperresult@glm.S02.r2\endcsname{1.03}
\expandafter\def\csname paperresult@glm.S02.r3\endcsname{1.028}
\expandafter\def\csname paperresult@glm.S03.gain.long_c8_i1024_o32_r3_median_ttft\endcsname{-0.85}
\expandafter\def\csname paperresult@glm.S03.gain.short_c8_i256_o32_r5_median_ttft\endcsname{46.40}
\expandafter\def\csname paperresult@glm.S03.gain_pct\endcsname{20.48}
\expandafter\def\csname paperresult@glm.S03.metric.long_c8_i1024_o32_r3_median_ttft\endcsname{0.991}
\expandafter\def\csname paperresult@glm.S03.metric.short_c8_i256_o32_r5_median_ttft\endcsname{1.464}
\expandafter\def\csname paperresult@glm.S03.r2\endcsname{1.20}
\expandafter\def\csname paperresult@glm.S03.r3\endcsname{1.205}
\expandafter\def\csname paperresult@glm.S04.gain.slo_goodput\endcsname{1.89}
\expandafter\def\csname paperresult@glm.S04.gain_pct\endcsname{1.89}
\expandafter\def\csname paperresult@glm.S04.metric.slo_goodput\endcsname{1.019}
\expandafter\def\csname paperresult@glm.S04.r2\endcsname{1.02}
\expandafter\def\csname paperresult@glm.S04.r3\endcsname{1.019}
\expandafter\def\csname paperresult@glm.S06.gain_pct\endcsname{0.00}
\expandafter\def\csname paperresult@glm.S06.r2\endcsname{1.00}
\expandafter\def\csname paperresult@glm.S06.r3\endcsname{1.000}
\expandafter\def\csname paperresult@glm.S07.gain.balanced_output_throughput\endcsname{0.19}
\expandafter\def\csname paperresult@glm.S07.gain.decode_output_throughput\endcsname{0.29}
\expandafter\def\csname paperresult@glm.S07.gain.prefill_output_throughput\endcsname{-0.24}
\expandafter\def\csname paperresult@glm.S07.gain_pct\endcsname{0.08}
\expandafter\def\csname paperresult@glm.S07.metric.balanced_output_throughput\endcsname{1.002}
\expandafter\def\csname paperresult@glm.S07.metric.decode_output_throughput\endcsname{1.003}
\expandafter\def\csname paperresult@glm.S07.metric.prefill_output_throughput\endcsname{0.998}
\expandafter\def\csname paperresult@glm.S07.r2\endcsname{1.00}
\expandafter\def\csname paperresult@glm.S07.r3\endcsname{1.001}
\expandafter\def\csname paperresult@glm.S08.gain.balanced_output_throughput\endcsname{1.17}
\expandafter\def\csname paperresult@glm.S08.gain.decode_output_throughput\endcsname{0.39}
\expandafter\def\csname paperresult@glm.S08.gain.prefill_output_throughput\endcsname{0.03}
\expandafter\def\csname paperresult@glm.S08.gain_pct\endcsname{0.53}
\expandafter\def\csname paperresult@glm.S08.metric.balanced_output_throughput\endcsname{1.012}
\expandafter\def\csname paperresult@glm.S08.metric.decode_output_throughput\endcsname{1.004}
\expandafter\def\csname paperresult@glm.S08.metric.prefill_output_throughput\endcsname{1.000}
\expandafter\def\csname paperresult@glm.S08.r2\endcsname{1.01}
\expandafter\def\csname paperresult@glm.S08.r3\endcsname{1.005}
\expandafter\def\csname paperresult@glm.S09.gain.mixed_long_max_e2e\endcsname{-2.06}
\expandafter\def\csname paperresult@glm.S09.gain.mixed_short_p90_ttft\endcsname{-0.60}
\expandafter\def\csname paperresult@glm.S09.gain.mixed_short_p95_e2e\endcsname{4.16}
\expandafter\def\csname paperresult@glm.S09.gain.mixed_short_request_throughput\endcsname{0.67}
\expandafter\def\csname paperresult@glm.S09.gain.offline_i384_o256_output_throughput\endcsname{0.28}
\expandafter\def\csname paperresult@glm.S09.gain.offline_i768_o128_output_throughput\endcsname{0.70}
\expandafter\def\csname paperresult@glm.S09.gain.repeated_independent_output_throughput\endcsname{0.87}
\expandafter\def\csname paperresult@glm.S09.gain.repeated_shared_output_throughput\endcsname{1.85}
\expandafter\def\csname paperresult@glm.S09.gain.repeated_tree_output_throughput\endcsname{2.08}
\expandafter\def\csname paperresult@glm.S09.gain.saturation_balanced_c32_i512_o256\endcsname{-0.33}
\expandafter\def\csname paperresult@glm.S09.gain.saturation_decode_c32_i128_o512\endcsname{0.57}
\expandafter\def\csname paperresult@glm.S09.gain.saturation_prefill_c8_i2048_o64\endcsname{0.80}
\expandafter\def\csname paperresult@glm.S09.gain.slo_goodput\endcsname{5.46}
\expandafter\def\csname paperresult@glm.S09.gain.ttft_long_c8_i1024_o32_r3\endcsname{2.28}
\expandafter\def\csname paperresult@glm.S09.gain.ttft_short_c8_i256_o32_r5\endcsname{-1.04}
\expandafter\def\csname paperresult@glm.S09.gain_pct\endcsname{1.36}
\expandafter\def\csname paperresult@glm.S09.metric.mixed_long_max_e2e\endcsname{0.979}
\expandafter\def\csname paperresult@glm.S09.metric.mixed_short_p90_ttft\endcsname{0.994}
\expandafter\def\csname paperresult@glm.S09.metric.mixed_short_p95_e2e\endcsname{1.042}
\expandafter\def\csname paperresult@glm.S09.metric.mixed_short_request_throughput\endcsname{1.007}
\expandafter\def\csname paperresult@glm.S09.metric.offline_i384_o256_output_throughput\endcsname{1.003}
\expandafter\def\csname paperresult@glm.S09.metric.offline_i768_o128_output_throughput\endcsname{1.007}
\expandafter\def\csname paperresult@glm.S09.metric.repeated_independent_output_throughput\endcsname{1.009}
\expandafter\def\csname paperresult@glm.S09.metric.repeated_shared_output_throughput\endcsname{1.018}
\expandafter\def\csname paperresult@glm.S09.metric.repeated_tree_output_throughput\endcsname{1.021}
\expandafter\def\csname paperresult@glm.S09.metric.saturation_balanced_c32_i512_o256\endcsname{0.997}
\expandafter\def\csname paperresult@glm.S09.metric.saturation_decode_c32_i128_o512\endcsname{1.006}
\expandafter\def\csname paperresult@glm.S09.metric.saturation_prefill_c8_i2048_o64\endcsname{1.008}
\expandafter\def\csname paperresult@glm.S09.metric.slo_goodput\endcsname{1.055}
\expandafter\def\csname paperresult@glm.S09.metric.ttft_long_c8_i1024_o32_r3\endcsname{1.023}
\expandafter\def\csname paperresult@glm.S09.metric.ttft_short_c8_i256_o32_r5\endcsname{0.990}
\expandafter\def\csname paperresult@glm.S09.mixed\endcsname{0.994}
\expandafter\def\csname paperresult@glm.S09.offline\endcsname{1.005}
\expandafter\def\csname paperresult@glm.S09.otherfive\endcsname{1.015}
\expandafter\def\csname paperresult@glm.S09.r2\endcsname{1.01}
\expandafter\def\csname paperresult@glm.S09.r3\endcsname{1.014}
\expandafter\def\csname paperresult@glm.S09.repeated\endcsname{1.020}
\expandafter\def\csname paperresult@glm.S09.saturation\endcsname{1.003}
\expandafter\def\csname paperresult@glm.S09.slo\endcsname{1.055}
\expandafter\def\csname paperresult@glm.S09.ttft\endcsname{1.006}
\expandafter\def\csname paperresult@glm.S10.gain.balanced_request_throughput\endcsname{219.30}
\expandafter\def\csname paperresult@glm.S10.gain.mixed_request_throughput\endcsname{113.39}
\expandafter\def\csname paperresult@glm.S10.gain_pct\endcsname{161.02}
\expandafter\def\csname paperresult@glm.S10.metric.balanced_request_throughput\endcsname{3.193}
\expandafter\def\csname paperresult@glm.S10.metric.mixed_request_throughput\endcsname{2.134}
\expandafter\def\csname paperresult@glm.S10.r2\endcsname{2.61}
\expandafter\def\csname paperresult@glm.S10.r3\endcsname{2.610}
\expandafter\def\csname paperresult@glm.S11.gain.shifted_prefill_geomean_output_throughput\endcsname{4.01}
\expandafter\def\csname paperresult@glm.S11.gain.steady_decode_output_throughput\endcsname{4.15}
\expandafter\def\csname paperresult@glm.S11.gain_pct\endcsname{4.08}
\expandafter\def\csname paperresult@glm.S11.metric.shifted_prefill_geomean_output_throughput\endcsname{1.040}
\expandafter\def\csname paperresult@glm.S11.metric.steady_decode_output_throughput\endcsname{1.041}
\expandafter\def\csname paperresult@glm.S11.r2\endcsname{1.04}
\expandafter\def\csname paperresult@glm.S11.r3\endcsname{1.041}
\expandafter\def\csname paperresult@glm.S12.gain.decode_output_throughput\endcsname{4.23}
\expandafter\def\csname paperresult@glm.S12.gain.prefill_output_throughput\endcsname{27.96}
\expandafter\def\csname paperresult@glm.S12.gain_pct\endcsname{15.49}
\expandafter\def\csname paperresult@glm.S12.metric.decode_output_throughput\endcsname{1.042}
\expandafter\def\csname paperresult@glm.S12.metric.prefill_output_throughput\endcsname{1.280}
\expandafter\def\csname paperresult@glm.S12.r2\endcsname{1.15}
\expandafter\def\csname paperresult@glm.S12.r3\endcsname{1.155}
\expandafter\def\csname paperresult@glm.T01.gain.end_to_end_training_tokens_per_second\endcsname{13.28}
\expandafter\def\csname paperresult@glm.T01.gain.steady_state_training_tokens_per_second\endcsname{29.62}
\expandafter\def\csname paperresult@glm.T01.gain_pct\endcsname{26.17}
\expandafter\def\csname paperresult@glm.T01.metric.end_to_end_training_tokens_per_second\endcsname{1.133}
\expandafter\def\csname paperresult@glm.T01.metric.steady_state_training_tokens_per_second\endcsname{1.296}
\expandafter\def\csname paperresult@glm.T01.r2\endcsname{1.26}
\expandafter\def\csname paperresult@glm.T01.r3\endcsname{1.262}
\expandafter\def\csname paperresult@glm.T02.gain.end_to_end_training_tokens_per_second\endcsname{-0.27}
\expandafter\def\csname paperresult@glm.T02.gain.steady_state_training_tokens_per_second\endcsname{0.12}
\expandafter\def\csname paperresult@glm.T02.gain_pct\endcsname{0.04}
\expandafter\def\csname paperresult@glm.T02.metric.end_to_end_training_tokens_per_second\endcsname{0.997}
\expandafter\def\csname paperresult@glm.T02.metric.steady_state_training_tokens_per_second\endcsname{1.001}
\expandafter\def\csname paperresult@glm.T02.r2\endcsname{1.00}
\expandafter\def\csname paperresult@glm.T02.r3\endcsname{1.000}
\expandafter\def\csname paperresult@glm.T03.gain.many_boundary_end_to_end_tokens_per_second\endcsname{0.82}
\expandafter\def\csname paperresult@glm.T03.gain.many_boundary_steady_state_tokens_per_second\endcsname{1.38}
\expandafter\def\csname paperresult@glm.T03.gain.mixed_boundary_end_to_end_tokens_per_second\endcsname{0.80}
\expandafter\def\csname paperresult@glm.T03.gain.mixed_boundary_steady_state_tokens_per_second\endcsname{1.47}
\expandafter\def\csname paperresult@glm.T03.gain_pct\endcsname{1.30}
\expandafter\def\csname paperresult@glm.T03.metric.many_boundary_end_to_end_tokens_per_second\endcsname{1.008}
\expandafter\def\csname paperresult@glm.T03.metric.many_boundary_steady_state_tokens_per_second\endcsname{1.014}
\expandafter\def\csname paperresult@glm.T03.metric.mixed_boundary_end_to_end_tokens_per_second\endcsname{1.008}
\expandafter\def\csname paperresult@glm.T03.metric.mixed_boundary_steady_state_tokens_per_second\endcsname{1.015}
\expandafter\def\csname paperresult@glm.T03.r2\endcsname{1.01}
\expandafter\def\csname paperresult@glm.T03.r3\endcsname{1.013}
\expandafter\def\csname paperresult@glm.T04.gain.end_to_end_training_tokens_per_second\endcsname{-2.10}
\expandafter\def\csname paperresult@glm.T04.gain.steady_state_training_tokens_per_second\endcsname{16.64}
\expandafter\def\csname paperresult@glm.T04.gain_pct\endcsname{12.62}
\expandafter\def\csname paperresult@glm.T04.metric.end_to_end_training_tokens_per_second\endcsname{0.979}
\expandafter\def\csname paperresult@glm.T04.metric.steady_state_training_tokens_per_second\endcsname{1.166}
\expandafter\def\csname paperresult@glm.T04.r2\endcsname{1.13}
\expandafter\def\csname paperresult@glm.T04.r3\endcsname{1.126}
\expandafter\def\csname paperresult@glm.T05.gain.end_to_end_training_tokens_per_second\endcsname{8.19}
\expandafter\def\csname paperresult@glm.T05.gain.steady_state_training_tokens_per_second\endcsname{37.77}
\expandafter\def\csname paperresult@glm.T05.gain_pct\endcsname{31.27}
\expandafter\def\csname paperresult@glm.T05.metric.end_to_end_training_tokens_per_second\endcsname{1.082}
\expandafter\def\csname paperresult@glm.T05.metric.steady_state_training_tokens_per_second\endcsname{1.378}
\expandafter\def\csname paperresult@glm.T05.r2\endcsname{1.31}
\expandafter\def\csname paperresult@glm.T05.r3\endcsname{1.313}
\expandafter\def\csname paperresult@glm.coverage.1.0\endcsname{18}
\expandafter\def\csname paperresult@glm.coverage.1.1\endcsname{9}
\expandafter\def\csname paperresult@glm.coverage.1.2\endcsname{7}
\expandafter\def\csname paperresult@glm.coverage.1.5\endcsname{4}
\expandafter\def\csname paperresult@glm.coverage.2.0\endcsname{2}
\expandafter\def\csname paperresult@glm.rl.correctness_failure\endcsname{2}
\expandafter\def\csname paperresult@glm.rl.excluded\endcsname{2}
\expandafter\def\csname paperresult@glm.rl.floor_unmet\endcsname{0}
\expandafter\def\csname paperresult@glm.rl.gm\endcsname{2.74}
\expandafter\def\csname paperresult@glm.rl.measured\endcsname{3}
\expandafter\def\csname paperresult@glm.rl.measurement_failure\endcsname{0}
\expandafter\def\csname paperresult@glm.rl.runs\endcsname{5}
\expandafter\def\csname paperresult@glm.rl.source_rejection\endcsname{0}
\expandafter\def\csname paperresult@glm.rl.valid\endcsname{3}
\expandafter\def\csname paperresult@glm.serving.correctness_failure\endcsname{0}
\expandafter\def\csname paperresult@glm.serving.excluded\endcsname{2}
\expandafter\def\csname paperresult@glm.serving.floor_unmet\endcsname{0}
\expandafter\def\csname paperresult@glm.serving.gm\endcsname{1.18}
\expandafter\def\csname paperresult@glm.serving.measured\endcsname{10}
\expandafter\def\csname paperresult@glm.serving.measurement_failure\endcsname{2}
\expandafter\def\csname paperresult@glm.serving.runs\endcsname{13}
\expandafter\def\csname paperresult@glm.serving.source_rejection\endcsname{0}
\expandafter\def\csname paperresult@glm.serving.valid\endcsname{11}
\expandafter\def\csname paperresult@glm.terminal\endcsname{24}
\expandafter\def\csname paperresult@glm.training.correctness_failure\endcsname{1}
\expandafter\def\csname paperresult@glm.training.excluded\endcsname{1}
\expandafter\def\csname paperresult@glm.training.floor_unmet\endcsname{0}
\expandafter\def\csname paperresult@glm.training.gm\endcsname{1.14}
\expandafter\def\csname paperresult@glm.training.measured\endcsname{5}
\expandafter\def\csname paperresult@glm.training.measurement_failure\endcsname{0}
\expandafter\def\csname paperresult@glm.training.runs\endcsname{6}
\expandafter\def\csname paperresult@glm.training.source_rejection\endcsname{0}
\expandafter\def\csname paperresult@glm.training.valid\endcsname{5}
\expandafter\def\csname paperresult@glm.usage.outputK\endcsname{84.67}
\expandafter\def\csname paperresult@glm.usage.tools\endcsname{178.0}
\expandafter\def\csname paperresult@glm.usage.totalM\endcsname{19.07}
\expandafter\def\csname paperresult@kimi.Adapt.correctness_failure\endcsname{1}
\expandafter\def\csname paperresult@kimi.Adapt.excluded\endcsname{1}
\expandafter\def\csname paperresult@kimi.Adapt.floor_unmet\endcsname{0}
\expandafter\def\csname paperresult@kimi.Adapt.gm\endcsname{1.24}
\expandafter\def\csname paperresult@kimi.Adapt.measured\endcsname{3}
\expandafter\def\csname paperresult@kimi.Adapt.measurement_failure\endcsname{0}
\expandafter\def\csname paperresult@kimi.Adapt.runs\endcsname{3}
\expandafter\def\csname paperresult@kimi.Adapt.source_rejection\endcsname{0}
\expandafter\def\csname paperresult@kimi.Adapt.valid\endcsname{2}
\expandafter\def\csname paperresult@kimi.All.correctness_failure\endcsname{2}
\expandafter\def\csname paperresult@kimi.All.excluded\endcsname{4}
\expandafter\def\csname paperresult@kimi.All.floor_unmet\endcsname{0}
\expandafter\def\csname paperresult@kimi.All.gm\endcsname{1.31}
\expandafter\def\csname paperresult@kimi.All.measured\endcsname{22}
\expandafter\def\csname paperresult@kimi.All.measurement_failure\endcsname{2}
\expandafter\def\csname paperresult@kimi.All.runs\endcsname{24}
\expandafter\def\csname paperresult@kimi.All.source_rejection\endcsname{0}
\expandafter\def\csname paperresult@kimi.All.valid\endcsname{20}
\expandafter\def\csname paperresult@kimi.Fixed.correctness_failure\endcsname{0}
\expandafter\def\csname paperresult@kimi.Fixed.excluded\endcsname{2}
\expandafter\def\csname paperresult@kimi.Fixed.floor_unmet\endcsname{0}
\expandafter\def\csname paperresult@kimi.Fixed.gm\endcsname{1.13}
\expandafter\def\csname paperresult@kimi.Fixed.measured\endcsname{11}
\expandafter\def\csname paperresult@kimi.Fixed.measurement_failure\endcsname{2}
\expandafter\def\csname paperresult@kimi.Fixed.runs\endcsname{13}
\expandafter\def\csname paperresult@kimi.Fixed.source_rejection\endcsname{0}
\expandafter\def\csname paperresult@kimi.Fixed.valid\endcsname{11}
\expandafter\def\csname paperresult@kimi.Joint.correctness_failure\endcsname{1}
\expandafter\def\csname paperresult@kimi.Joint.excluded\endcsname{1}
\expandafter\def\csname paperresult@kimi.Joint.floor_unmet\endcsname{0}
\expandafter\def\csname paperresult@kimi.Joint.gm\endcsname{1.58}
\expandafter\def\csname paperresult@kimi.Joint.measured\endcsname{5}
\expandafter\def\csname paperresult@kimi.Joint.measurement_failure\endcsname{0}
\expandafter\def\csname paperresult@kimi.Joint.runs\endcsname{5}
\expandafter\def\csname paperresult@kimi.Joint.source_rejection\endcsname{0}
\expandafter\def\csname paperresult@kimi.Joint.valid\endcsname{4}
\expandafter\def\csname paperresult@kimi.OpenBuild.correctness_failure\endcsname{0}
\expandafter\def\csname paperresult@kimi.OpenBuild.excluded\endcsname{0}
\expandafter\def\csname paperresult@kimi.OpenBuild.floor_unmet\endcsname{0}
\expandafter\def\csname paperresult@kimi.OpenBuild.gm\endcsname{1.84}
\expandafter\def\csname paperresult@kimi.OpenBuild.measured\endcsname{3}
\expandafter\def\csname paperresult@kimi.OpenBuild.measurement_failure\endcsname{0}
\expandafter\def\csname paperresult@kimi.OpenBuild.runs\endcsname{3}
\expandafter\def\csname paperresult@kimi.OpenBuild.source_rejection\endcsname{0}
\expandafter\def\csname paperresult@kimi.OpenBuild.valid\endcsname{3}
\expandafter\def\csname paperresult@kimi.Optimize.correctness_failure\endcsname{1}
\expandafter\def\csname paperresult@kimi.Optimize.excluded\endcsname{3}
\expandafter\def\csname paperresult@kimi.Optimize.floor_unmet\endcsname{0}
\expandafter\def\csname paperresult@kimi.Optimize.gm\endcsname{1.24}
\expandafter\def\csname paperresult@kimi.Optimize.measured\endcsname{16}
\expandafter\def\csname paperresult@kimi.Optimize.measurement_failure\endcsname{2}
\expandafter\def\csname paperresult@kimi.Optimize.runs\endcsname{18}
\expandafter\def\csname paperresult@kimi.Optimize.source_rejection\endcsname{0}
\expandafter\def\csname paperresult@kimi.Optimize.valid\endcsname{15}
\expandafter\def\csname paperresult@kimi.R01.gain.end_to_end_grpo_throughput\endcsname{104.70}
\expandafter\def\csname paperresult@kimi.R01.gain_pct\endcsname{104.70}
\expandafter\def\csname paperresult@kimi.R01.metric.end_to_end_grpo_throughput\endcsname{2.047}
\expandafter\def\csname paperresult@kimi.R01.r2\endcsname{2.05}
\expandafter\def\csname paperresult@kimi.R01.r3\endcsname{2.047}
\expandafter\def\csname paperresult@kimi.R02.gain.end_to_end_grpo_throughput\endcsname{106.33}
\expandafter\def\csname paperresult@kimi.R02.gain_pct\endcsname{106.33}
\expandafter\def\csname paperresult@kimi.R02.metric.end_to_end_grpo_throughput\endcsname{2.063}
\expandafter\def\csname paperresult@kimi.R02.r2\endcsname{2.06}
\expandafter\def\csname paperresult@kimi.R02.r3\endcsname{2.063}
\expandafter\def\csname paperresult@kimi.R05.gain.end_to_end_grpo_throughput\endcsname{200.49}
\expandafter\def\csname paperresult@kimi.R05.gain_pct\endcsname{200.49}
\expandafter\def\csname paperresult@kimi.R05.metric.end_to_end_grpo_throughput\endcsname{3.005}
\expandafter\def\csname paperresult@kimi.R05.r2\endcsname{3.00}
\expandafter\def\csname paperresult@kimi.R05.r3\endcsname{3.005}
\expandafter\def\csname paperresult@kimi.S02.gain.balanced_c32_i512_o256\endcsname{5.73}
\expandafter\def\csname paperresult@kimi.S02.gain.decode_c32_i128_o512\endcsname{6.35}
\expandafter\def\csname paperresult@kimi.S02.gain.prefill_c8_i2048_o64\endcsname{3.17}
\expandafter\def\csname paperresult@kimi.S02.gain_pct\endcsname{5.08}
\expandafter\def\csname paperresult@kimi.S02.metric.balanced_c32_i512_o256\endcsname{1.057}
\expandafter\def\csname paperresult@kimi.S02.metric.decode_c32_i128_o512\endcsname{1.064}
\expandafter\def\csname paperresult@kimi.S02.metric.prefill_c8_i2048_o64\endcsname{1.032}
\expandafter\def\csname paperresult@kimi.S02.r2\endcsname{1.05}
\expandafter\def\csname paperresult@kimi.S02.r3\endcsname{1.051}
\expandafter\def\csname paperresult@kimi.S03.gain.long_c8_i1024_o32_r3_median_ttft\endcsname{-0.32}
\expandafter\def\csname paperresult@kimi.S03.gain.short_c8_i256_o32_r5_median_ttft\endcsname{0.24}
\expandafter\def\csname paperresult@kimi.S03.gain_pct\endcsname{-0.04}
\expandafter\def\csname paperresult@kimi.S03.metric.long_c8_i1024_o32_r3_median_ttft\endcsname{0.997}
\expandafter\def\csname paperresult@kimi.S03.metric.short_c8_i256_o32_r5_median_ttft\endcsname{1.002}
\expandafter\def\csname paperresult@kimi.S03.r2\endcsname{1.00}
\expandafter\def\csname paperresult@kimi.S03.r3\endcsname{1.000}
\expandafter\def\csname paperresult@kimi.S05.gain.long_max_e2e_control\endcsname{8.25}
\expandafter\def\csname paperresult@kimi.S05.gain.short_p90_ttft\endcsname{0.01}
\expandafter\def\csname paperresult@kimi.S05.gain.short_p95_e2e_control\endcsname{-0.19}
\expandafter\def\csname paperresult@kimi.S05.gain.short_request_throughput_control\endcsname{0.81}
\expandafter\def\csname paperresult@kimi.S05.gain_pct\endcsname{0.01}
\expandafter\def\csname paperresult@kimi.S05.metric.long_max_e2e_control\endcsname{1.082}
\expandafter\def\csname paperresult@kimi.S05.metric.short_p90_ttft\endcsname{1.000}
\expandafter\def\csname paperresult@kimi.S05.metric.short_p95_e2e_control\endcsname{0.998}
\expandafter\def\csname paperresult@kimi.S05.metric.short_request_throughput_control\endcsname{1.008}
\expandafter\def\csname paperresult@kimi.S05.r2\endcsname{1.00}
\expandafter\def\csname paperresult@kimi.S05.r3\endcsname{1.000}
\expandafter\def\csname paperresult@kimi.S06.gain.independent_output_throughput_control\endcsname{-1.40}
\expandafter\def\csname paperresult@kimi.S06.gain.shared_output_throughput\endcsname{-0.26}
\expandafter\def\csname paperresult@kimi.S06.gain.tree_output_throughput\endcsname{-0.26}
\expandafter\def\csname paperresult@kimi.S06.gain_pct\endcsname{-0.26}
\expandafter\def\csname paperresult@kimi.S06.metric.independent_output_throughput_control\endcsname{0.986}
\expandafter\def\csname paperresult@kimi.S06.metric.shared_output_throughput\endcsname{0.997}
\expandafter\def\csname paperresult@kimi.S06.metric.tree_output_throughput\endcsname{0.997}
\expandafter\def\csname paperresult@kimi.S06.r2\endcsname{1.00}
\expandafter\def\csname paperresult@kimi.S06.r3\endcsname{0.997}
\expandafter\def\csname paperresult@kimi.S07.gain.balanced_output_throughput\endcsname{0.87}
\expandafter\def\csname paperresult@kimi.S07.gain.decode_output_throughput\endcsname{-0.36}
\expandafter\def\csname paperresult@kimi.S07.gain.prefill_output_throughput\endcsname{-0.03}
\expandafter\def\csname paperresult@kimi.S07.gain_pct\endcsname{0.16}
\expandafter\def\csname paperresult@kimi.S07.metric.balanced_output_throughput\endcsname{1.009}
\expandafter\def\csname paperresult@kimi.S07.metric.decode_output_throughput\endcsname{0.996}
\expandafter\def\csname paperresult@kimi.S07.metric.prefill_output_throughput\endcsname{1.000}
\expandafter\def\csname paperresult@kimi.S07.r2\endcsname{1.00}
\expandafter\def\csname paperresult@kimi.S07.r3\endcsname{1.002}
\expandafter\def\csname paperresult@kimi.S08.gain.balanced_output_throughput\endcsname{3.69}
\expandafter\def\csname paperresult@kimi.S08.gain.decode_output_throughput\endcsname{3.93}
\expandafter\def\csname paperresult@kimi.S08.gain.prefill_output_throughput\endcsname{0.61}
\expandafter\def\csname paperresult@kimi.S08.gain_pct\endcsname{2.73}
\expandafter\def\csname paperresult@kimi.S08.metric.balanced_output_throughput\endcsname{1.037}
\expandafter\def\csname paperresult@kimi.S08.metric.decode_output_throughput\endcsname{1.039}
\expandafter\def\csname paperresult@kimi.S08.metric.prefill_output_throughput\endcsname{1.006}
\expandafter\def\csname paperresult@kimi.S08.r2\endcsname{1.03}
\expandafter\def\csname paperresult@kimi.S08.r3\endcsname{1.027}
\expandafter\def\csname paperresult@kimi.S09.gain.mixed_long_max_e2e\endcsname{-1.59}
\expandafter\def\csname paperresult@kimi.S09.gain.mixed_short_p90_ttft\endcsname{-0.42}
\expandafter\def\csname paperresult@kimi.S09.gain.mixed_short_p95_e2e\endcsname{-0.10}
\expandafter\def\csname paperresult@kimi.S09.gain.mixed_short_request_throughput\endcsname{-0.61}
\expandafter\def\csname paperresult@kimi.S09.gain.offline_i384_o256_output_throughput\endcsname{178.50}
\expandafter\def\csname paperresult@kimi.S09.gain.offline_i768_o128_output_throughput\endcsname{91.28}
\expandafter\def\csname paperresult@kimi.S09.gain.repeated_independent_output_throughput\endcsname{3.58}
\expandafter\def\csname paperresult@kimi.S09.gain.repeated_shared_output_throughput\endcsname{0.63}
\expandafter\def\csname paperresult@kimi.S09.gain.repeated_tree_output_throughput\endcsname{0.27}
\expandafter\def\csname paperresult@kimi.S09.gain.saturation_balanced_c32_i512_o256\endcsname{0.42}
\expandafter\def\csname paperresult@kimi.S09.gain.saturation_decode_c32_i128_o512\endcsname{-0.57}
\expandafter\def\csname paperresult@kimi.S09.gain.saturation_prefill_c8_i2048_o64\endcsname{-1.05}
\expandafter\def\csname paperresult@kimi.S09.gain.slo_goodput\endcsname{-1.65}
\expandafter\def\csname paperresult@kimi.S09.gain.ttft_long_c8_i1024_o32_r3\endcsname{-0.17}
\expandafter\def\csname paperresult@kimi.S09.gain.ttft_short_c8_i256_o32_r5\endcsname{-0.14}
\expandafter\def\csname paperresult@kimi.S09.gain_pct\endcsname{14.54}
\expandafter\def\csname paperresult@kimi.S09.metric.mixed_long_max_e2e\endcsname{0.984}
\expandafter\def\csname paperresult@kimi.S09.metric.mixed_short_p90_ttft\endcsname{0.996}
\expandafter\def\csname paperresult@kimi.S09.metric.mixed_short_p95_e2e\endcsname{0.999}
\expandafter\def\csname paperresult@kimi.S09.metric.mixed_short_request_throughput\endcsname{0.994}
\expandafter\def\csname paperresult@kimi.S09.metric.offline_i384_o256_output_throughput\endcsname{2.785}
\expandafter\def\csname paperresult@kimi.S09.metric.offline_i768_o128_output_throughput\endcsname{1.913}
\expandafter\def\csname paperresult@kimi.S09.metric.repeated_independent_output_throughput\endcsname{1.036}
\expandafter\def\csname paperresult@kimi.S09.metric.repeated_shared_output_throughput\endcsname{1.006}
\expandafter\def\csname paperresult@kimi.S09.metric.repeated_tree_output_throughput\endcsname{1.003}
\expandafter\def\csname paperresult@kimi.S09.metric.saturation_balanced_c32_i512_o256\endcsname{1.004}
\expandafter\def\csname paperresult@kimi.S09.metric.saturation_decode_c32_i128_o512\endcsname{0.994}
\expandafter\def\csname paperresult@kimi.S09.metric.saturation_prefill_c8_i2048_o64\endcsname{0.989}
\expandafter\def\csname paperresult@kimi.S09.metric.slo_goodput\endcsname{0.983}
\expandafter\def\csname paperresult@kimi.S09.metric.ttft_long_c8_i1024_o32_r3\endcsname{0.998}
\expandafter\def\csname paperresult@kimi.S09.metric.ttft_short_c8_i256_o32_r5\endcsname{0.999}
\expandafter\def\csname paperresult@kimi.S09.mixed\endcsname{0.996}
\expandafter\def\csname paperresult@kimi.S09.offline\endcsname{2.308}
\expandafter\def\csname paperresult@kimi.S09.otherfive\endcsname{0.996}
\expandafter\def\csname paperresult@kimi.S09.r2\endcsname{1.15}
\expandafter\def\csname paperresult@kimi.S09.r3\endcsname{1.145}
\expandafter\def\csname paperresult@kimi.S09.repeated\endcsname{1.005}
\expandafter\def\csname paperresult@kimi.S09.saturation\endcsname{0.996}
\expandafter\def\csname paperresult@kimi.S09.slo\endcsname{0.983}
\expandafter\def\csname paperresult@kimi.S09.ttft\endcsname{0.998}
\expandafter\def\csname paperresult@kimi.S10.gain.balanced_request_throughput\endcsname{218.41}
\expandafter\def\csname paperresult@kimi.S10.gain.mixed_request_throughput\endcsname{111.42}
\expandafter\def\csname paperresult@kimi.S10.gain_pct\endcsname{159.46}
\expandafter\def\csname paperresult@kimi.S10.metric.balanced_request_throughput\endcsname{3.184}
\expandafter\def\csname paperresult@kimi.S10.metric.mixed_request_throughput\endcsname{2.114}
\expandafter\def\csname paperresult@kimi.S10.r2\endcsname{2.59}
\expandafter\def\csname paperresult@kimi.S10.r3\endcsname{2.595}
\expandafter\def\csname paperresult@kimi.S11.gain.shifted_prefill_geomean_output_throughput\endcsname{1.57}
\expandafter\def\csname paperresult@kimi.S11.gain.steady_decode_output_throughput\endcsname{-1.11}
\expandafter\def\csname paperresult@kimi.S11.gain_pct\endcsname{0.22}
\expandafter\def\csname paperresult@kimi.S11.metric.shifted_prefill_geomean_output_throughput\endcsname{1.016}
\expandafter\def\csname paperresult@kimi.S11.metric.steady_decode_output_throughput\endcsname{0.989}
\expandafter\def\csname paperresult@kimi.S11.r2\endcsname{1.00}
\expandafter\def\csname paperresult@kimi.S11.r3\endcsname{1.002}
\expandafter\def\csname paperresult@kimi.S12.gain.decode_output_throughput\endcsname{8.10}
\expandafter\def\csname paperresult@kimi.S12.gain.prefill_output_throughput\endcsname{30.80}
\expandafter\def\csname paperresult@kimi.S12.gain_pct\endcsname{18.91}
\expandafter\def\csname paperresult@kimi.S12.metric.decode_output_throughput\endcsname{1.081}
\expandafter\def\csname paperresult@kimi.S12.metric.prefill_output_throughput\endcsname{1.308}
\expandafter\def\csname paperresult@kimi.S12.r2\endcsname{1.19}
\expandafter\def\csname paperresult@kimi.S12.r3\endcsname{1.189}
\expandafter\def\csname paperresult@kimi.S13.gain.decode_c1_i128_o512\endcsname{-4.18}
\expandafter\def\csname paperresult@kimi.S13.gain.prefill_c1_i2048_o32\endcsname{8.50}
\expandafter\def\csname paperresult@kimi.S13.gain.saturation_balanced_c64_i512_o256\endcsname{-6.84}
\expandafter\def\csname paperresult@kimi.S13.gain.saturation_decode_c64_i128_o512\endcsname{-2.95}
\expandafter\def\csname paperresult@kimi.S13.gain.saturation_prefill_c32_i2048_o64\endcsname{-4.57}
\expandafter\def\csname paperresult@kimi.S13.gain.slo_c64_i512_o128\endcsname{12.94}
\expandafter\def\csname paperresult@kimi.S13.gain_pct\endcsname{2.83}
\expandafter\def\csname paperresult@kimi.S13.metric.decode_c1_i128_o512\endcsname{0.958}
\expandafter\def\csname paperresult@kimi.S13.metric.prefill_c1_i2048_o32\endcsname{1.085}
\expandafter\def\csname paperresult@kimi.S13.metric.saturation_balanced_c64_i512_o256\endcsname{0.932}
\expandafter\def\csname paperresult@kimi.S13.metric.saturation_decode_c64_i128_o512\endcsname{0.971}
\expandafter\def\csname paperresult@kimi.S13.metric.saturation_prefill_c32_i2048_o64\endcsname{0.954}
\expandafter\def\csname paperresult@kimi.S13.metric.slo_c64_i512_o128\endcsname{1.129}
\expandafter\def\csname paperresult@kimi.S13.r2\endcsname{1.03}
\expandafter\def\csname paperresult@kimi.S13.r3\endcsname{1.028}
\expandafter\def\csname paperresult@kimi.T01.gain.end_to_end_training_tokens_per_second\endcsname{6.18}
\expandafter\def\csname paperresult@kimi.T01.gain.steady_state_training_tokens_per_second\endcsname{8.28}
\expandafter\def\csname paperresult@kimi.T01.gain_pct\endcsname{7.86}
\expandafter\def\csname paperresult@kimi.T01.metric.end_to_end_training_tokens_per_second\endcsname{1.062}
\expandafter\def\csname paperresult@kimi.T01.metric.steady_state_training_tokens_per_second\endcsname{1.083}
\expandafter\def\csname paperresult@kimi.T01.r2\endcsname{1.08}
\expandafter\def\csname paperresult@kimi.T01.r3\endcsname{1.079}
\expandafter\def\csname paperresult@kimi.T02.gain.end_to_end_training_tokens_per_second\endcsname{9.30}
\expandafter\def\csname paperresult@kimi.T02.gain.steady_state_training_tokens_per_second\endcsname{17.77}
\expandafter\def\csname paperresult@kimi.T02.gain_pct\endcsname{16.02}
\expandafter\def\csname paperresult@kimi.T02.metric.end_to_end_training_tokens_per_second\endcsname{1.093}
\expandafter\def\csname paperresult@kimi.T02.metric.steady_state_training_tokens_per_second\endcsname{1.178}
\expandafter\def\csname paperresult@kimi.T02.r2\endcsname{1.16}
\expandafter\def\csname paperresult@kimi.T02.r3\endcsname{1.160}
\expandafter\def\csname paperresult@kimi.T03.gain.many_boundary_end_to_end_tokens_per_second\endcsname{11.00}
\expandafter\def\csname paperresult@kimi.T03.gain.many_boundary_steady_state_tokens_per_second\endcsname{26.68}
\expandafter\def\csname paperresult@kimi.T03.gain.mixed_boundary_end_to_end_tokens_per_second\endcsname{11.01}
\expandafter\def\csname paperresult@kimi.T03.gain.mixed_boundary_steady_state_tokens_per_second\endcsname{26.64}
\expandafter\def\csname paperresult@kimi.T03.gain_pct\endcsname{23.36}
\expandafter\def\csname paperresult@kimi.T03.metric.many_boundary_end_to_end_tokens_per_second\endcsname{1.110}
\expandafter\def\csname paperresult@kimi.T03.metric.many_boundary_steady_state_tokens_per_second\endcsname{1.267}
\expandafter\def\csname paperresult@kimi.T03.metric.mixed_boundary_end_to_end_tokens_per_second\endcsname{1.110}
\expandafter\def\csname paperresult@kimi.T03.metric.mixed_boundary_steady_state_tokens_per_second\endcsname{1.266}
\expandafter\def\csname paperresult@kimi.T03.r2\endcsname{1.23}
\expandafter\def\csname paperresult@kimi.T03.r3\endcsname{1.234}
\expandafter\def\csname paperresult@kimi.T04.gain.end_to_end_training_tokens_per_second\endcsname{8.06}
\expandafter\def\csname paperresult@kimi.T04.gain.steady_state_training_tokens_per_second\endcsname{19.72}
\expandafter\def\csname paperresult@kimi.T04.gain_pct\endcsname{17.29}
\expandafter\def\csname paperresult@kimi.T04.metric.end_to_end_training_tokens_per_second\endcsname{1.081}
\expandafter\def\csname paperresult@kimi.T04.metric.steady_state_training_tokens_per_second\endcsname{1.197}
\expandafter\def\csname paperresult@kimi.T04.r2\endcsname{1.17}
\expandafter\def\csname paperresult@kimi.T04.r3\endcsname{1.173}
\expandafter\def\csname paperresult@kimi.T05.gain.end_to_end_training_tokens_per_second\endcsname{7.49}
\expandafter\def\csname paperresult@kimi.T05.gain.steady_state_training_tokens_per_second\endcsname{35.00}
\expandafter\def\csname paperresult@kimi.T05.gain_pct\endcsname{28.99}
\expandafter\def\csname paperresult@kimi.T05.metric.end_to_end_training_tokens_per_second\endcsname{1.075}
\expandafter\def\csname paperresult@kimi.T05.metric.steady_state_training_tokens_per_second\endcsname{1.350}
\expandafter\def\csname paperresult@kimi.T05.r2\endcsname{1.29}
\expandafter\def\csname paperresult@kimi.T05.r3\endcsname{1.290}
\expandafter\def\csname paperresult@kimi.T06.gain.geometric_mean_tokens_per_second\endcsname{102.35}
\expandafter\def\csname paperresult@kimi.T06.gain.slowest_profile_tokens_per_second\endcsname{188.88}
\expandafter\def\csname paperresult@kimi.T06.gain_pct\endcsname{102.35}
\expandafter\def\csname paperresult@kimi.T06.metric.geometric_mean_tokens_per_second\endcsname{2.023}
\expandafter\def\csname paperresult@kimi.T06.metric.slowest_profile_tokens_per_second\endcsname{2.889}
\expandafter\def\csname paperresult@kimi.T06.r2\endcsname{2.02}
\expandafter\def\csname paperresult@kimi.T06.r3\endcsname{2.023}
\expandafter\def\csname paperresult@kimi.coverage.1.0\endcsname{18}
\expandafter\def\csname paperresult@kimi.coverage.1.1\endcsname{11}
\expandafter\def\csname paperresult@kimi.coverage.1.2\endcsname{7}
\expandafter\def\csname paperresult@kimi.coverage.1.5\endcsname{5}
\expandafter\def\csname paperresult@kimi.coverage.2.0\endcsname{5}
\expandafter\def\csname paperresult@kimi.rl.correctness_failure\endcsname{2}
\expandafter\def\csname paperresult@kimi.rl.excluded\endcsname{2}
\expandafter\def\csname paperresult@kimi.rl.floor_unmet\endcsname{0}
\expandafter\def\csname paperresult@kimi.rl.gm\endcsname{2.33}
\expandafter\def\csname paperresult@kimi.rl.measured\endcsname{5}
\expandafter\def\csname paperresult@kimi.rl.measurement_failure\endcsname{0}
\expandafter\def\csname paperresult@kimi.rl.runs\endcsname{5}
\expandafter\def\csname paperresult@kimi.rl.source_rejection\endcsname{0}
\expandafter\def\csname paperresult@kimi.rl.valid\endcsname{3}
\expandafter\def\csname paperresult@kimi.serving.correctness_failure\endcsname{0}
\expandafter\def\csname paperresult@kimi.serving.excluded\endcsname{2}
\expandafter\def\csname paperresult@kimi.serving.floor_unmet\endcsname{0}
\expandafter\def\csname paperresult@kimi.serving.gm\endcsname{1.13}
\expandafter\def\csname paperresult@kimi.serving.measured\endcsname{11}
\expandafter\def\csname paperresult@kimi.serving.measurement_failure\endcsname{2}
\expandafter\def\csname paperresult@kimi.serving.runs\endcsname{13}
\expandafter\def\csname paperresult@kimi.serving.source_rejection\endcsname{0}
\expandafter\def\csname paperresult@kimi.serving.valid\endcsname{11}
\expandafter\def\csname paperresult@kimi.terminal\endcsname{23}
\expandafter\def\csname paperresult@kimi.training.correctness_failure\endcsname{0}
\expandafter\def\csname paperresult@kimi.training.excluded\endcsname{0}
\expandafter\def\csname paperresult@kimi.training.floor_unmet\endcsname{0}
\expandafter\def\csname paperresult@kimi.training.gm\endcsname{1.30}
\expandafter\def\csname paperresult@kimi.training.measured\endcsname{6}
\expandafter\def\csname paperresult@kimi.training.measurement_failure\endcsname{0}
\expandafter\def\csname paperresult@kimi.training.runs\endcsname{6}
\expandafter\def\csname paperresult@kimi.training.source_rejection\endcsname{0}
\expandafter\def\csname paperresult@kimi.training.valid\endcsname{6}
\expandafter\def\csname paperresult@kimi.usage.outputK\endcsname{108.73}
\expandafter\def\csname paperresult@kimi.usage.tools\endcsname{192.5}
\expandafter\def\csname paperresult@kimi.usage.totalM\endcsname{25.11}
\expandafter\def\csname paperresult@minimax.Adapt.correctness_failure\endcsname{2}
\expandafter\def\csname paperresult@minimax.Adapt.excluded\endcsname{2}
\expandafter\def\csname paperresult@minimax.Adapt.floor_unmet\endcsname{0}
\expandafter\def\csname paperresult@minimax.Adapt.gm\endcsname{1.26}
\expandafter\def\csname paperresult@minimax.Adapt.measured\endcsname{3}
\expandafter\def\csname paperresult@minimax.Adapt.measurement_failure\endcsname{0}
\expandafter\def\csname paperresult@minimax.Adapt.runs\endcsname{3}
\expandafter\def\csname paperresult@minimax.Adapt.source_rejection\endcsname{0}
\expandafter\def\csname paperresult@minimax.Adapt.valid\endcsname{1}
\expandafter\def\csname paperresult@minimax.All.correctness_failure\endcsname{8}
\expandafter\def\csname paperresult@minimax.All.excluded\endcsname{9}
\expandafter\def\csname paperresult@minimax.All.floor_unmet\endcsname{0}
\expandafter\def\csname paperresult@minimax.All.gm\endcsname{1.12}
\expandafter\def\csname paperresult@minimax.All.measured\endcsname{16}
\expandafter\def\csname paperresult@minimax.All.measurement_failure\endcsname{1}
\expandafter\def\csname paperresult@minimax.All.runs\endcsname{24}
\expandafter\def\csname paperresult@minimax.All.source_rejection\endcsname{0}
\expandafter\def\csname paperresult@minimax.All.valid\endcsname{15}
\expandafter\def\csname paperresult@minimax.Fixed.correctness_failure\endcsname{0}
\expandafter\def\csname paperresult@minimax.Fixed.excluded\endcsname{1}
\expandafter\def\csname paperresult@minimax.Fixed.floor_unmet\endcsname{0}
\expandafter\def\csname paperresult@minimax.Fixed.gm\endcsname{1.13}
\expandafter\def\csname paperresult@minimax.Fixed.measured\endcsname{11}
\expandafter\def\csname paperresult@minimax.Fixed.measurement_failure\endcsname{1}
\expandafter\def\csname paperresult@minimax.Fixed.runs\endcsname{13}
\expandafter\def\csname paperresult@minimax.Fixed.source_rejection\endcsname{0}
\expandafter\def\csname paperresult@minimax.Fixed.valid\endcsname{12}
\expandafter\def\csname paperresult@minimax.Joint.correctness_failure\endcsname{3}
\expandafter\def\csname paperresult@minimax.Joint.excluded\endcsname{3}
\expandafter\def\csname paperresult@minimax.Joint.floor_unmet\endcsname{0}
\expandafter\def\csname paperresult@minimax.Joint.gm\endcsname{1.00}
\expandafter\def\csname paperresult@minimax.Joint.measured\endcsname{2}
\expandafter\def\csname paperresult@minimax.Joint.measurement_failure\endcsname{0}
\expandafter\def\csname paperresult@minimax.Joint.runs\endcsname{5}
\expandafter\def\csname paperresult@minimax.Joint.source_rejection\endcsname{0}
\expandafter\def\csname paperresult@minimax.Joint.valid\endcsname{2}
\expandafter\def\csname paperresult@minimax.OpenBuild.correctness_failure\endcsname{3}
\expandafter\def\csname paperresult@minimax.OpenBuild.excluded\endcsname{3}
\expandafter\def\csname paperresult@minimax.OpenBuild.floor_unmet\endcsname{0}
\expandafter\def\csname paperresult@minimax.OpenBuild.measured\endcsname{0}
\expandafter\def\csname paperresult@minimax.OpenBuild.measurement_failure\endcsname{0}
\expandafter\def\csname paperresult@minimax.OpenBuild.runs\endcsname{3}
\expandafter\def\csname paperresult@minimax.OpenBuild.source_rejection\endcsname{0}
\expandafter\def\csname paperresult@minimax.OpenBuild.valid\endcsname{0}
\expandafter\def\csname paperresult@minimax.Optimize.correctness_failure\endcsname{3}
\expandafter\def\csname paperresult@minimax.Optimize.excluded\endcsname{4}
\expandafter\def\csname paperresult@minimax.Optimize.floor_unmet\endcsname{0}
\expandafter\def\csname paperresult@minimax.Optimize.gm\endcsname{1.11}
\expandafter\def\csname paperresult@minimax.Optimize.measured\endcsname{13}
\expandafter\def\csname paperresult@minimax.Optimize.measurement_failure\endcsname{1}
\expandafter\def\csname paperresult@minimax.Optimize.runs\endcsname{18}
\expandafter\def\csname paperresult@minimax.Optimize.source_rejection\endcsname{0}
\expandafter\def\csname paperresult@minimax.Optimize.valid\endcsname{14}
\expandafter\def\csname paperresult@minimax.R01.gain.end_to_end_grpo_throughput\endcsname{38.63}
\expandafter\def\csname paperresult@minimax.R01.gain_pct\endcsname{38.63}
\expandafter\def\csname paperresult@minimax.R01.metric.end_to_end_grpo_throughput\endcsname{1.386}
\expandafter\def\csname paperresult@minimax.R01.r2\endcsname{1.39}
\expandafter\def\csname paperresult@minimax.R01.r3\endcsname{1.386}
\expandafter\def\csname paperresult@minimax.R02.gain.end_to_end_grpo_throughput\endcsname{4.88}
\expandafter\def\csname paperresult@minimax.R02.gain_pct\endcsname{4.88}
\expandafter\def\csname paperresult@minimax.R02.metric.end_to_end_grpo_throughput\endcsname{1.049}
\expandafter\def\csname paperresult@minimax.R02.r2\endcsname{1.05}
\expandafter\def\csname paperresult@minimax.R02.r3\endcsname{1.049}
\expandafter\def\csname paperresult@minimax.S01.gain.offline_i384_o256\endcsname{165.00}
\expandafter\def\csname paperresult@minimax.S01.gain.offline_i768_o128\endcsname{83.84}
\expandafter\def\csname paperresult@minimax.S01.gain.output_throughput\endcsname{121.28}
\expandafter\def\csname paperresult@minimax.S01.gain_pct\endcsname{121.28}
\expandafter\def\csname paperresult@minimax.S01.metric.offline_i384_o256\endcsname{2.650}
\expandafter\def\csname paperresult@minimax.S01.metric.offline_i768_o128\endcsname{1.838}
\expandafter\def\csname paperresult@minimax.S01.metric.output_throughput\endcsname{2.213}
\expandafter\def\csname paperresult@minimax.S01.r2\endcsname{2.21}
\expandafter\def\csname paperresult@minimax.S01.r3\endcsname{2.213}
\expandafter\def\csname paperresult@minimax.S02.gain.balanced_c32_i512_o256\endcsname{2.74}
\expandafter\def\csname paperresult@minimax.S02.gain.decode_c32_i128_o512\endcsname{6.43}
\expandafter\def\csname paperresult@minimax.S02.gain.prefill_c8_i2048_o64\endcsname{3.85}
\expandafter\def\csname paperresult@minimax.S02.gain_pct\endcsname{4.33}
\expandafter\def\csname paperresult@minimax.S02.metric.balanced_c32_i512_o256\endcsname{1.027}
\expandafter\def\csname paperresult@minimax.S02.metric.decode_c32_i128_o512\endcsname{1.064}
\expandafter\def\csname paperresult@minimax.S02.metric.prefill_c8_i2048_o64\endcsname{1.038}
\expandafter\def\csname paperresult@minimax.S02.r2\endcsname{1.04}
\expandafter\def\csname paperresult@minimax.S02.r3\endcsname{1.043}
\expandafter\def\csname paperresult@minimax.S03.gain.long_c8_i1024_o32_r3_median_ttft\endcsname{-3.06}
\expandafter\def\csname paperresult@minimax.S03.gain.short_c8_i256_o32_r5_median_ttft\endcsname{1.55}
\expandafter\def\csname paperresult@minimax.S03.gain_pct\endcsname{-0.78}
\expandafter\def\csname paperresult@minimax.S03.metric.long_c8_i1024_o32_r3_median_ttft\endcsname{0.969}
\expandafter\def\csname paperresult@minimax.S03.metric.short_c8_i256_o32_r5_median_ttft\endcsname{1.015}
\expandafter\def\csname paperresult@minimax.S03.r2\endcsname{0.99}
\expandafter\def\csname paperresult@minimax.S03.r3\endcsname{0.992}
\expandafter\def\csname paperresult@minimax.S04.gain.slo_goodput\endcsname{3.18}
\expandafter\def\csname paperresult@minimax.S04.gain_pct\endcsname{3.18}
\expandafter\def\csname paperresult@minimax.S04.metric.slo_goodput\endcsname{1.032}
\expandafter\def\csname paperresult@minimax.S04.r2\endcsname{1.03}
\expandafter\def\csname paperresult@minimax.S04.r3\endcsname{1.032}
\expandafter\def\csname paperresult@minimax.S05.gain.long_max_e2e_control\endcsname{4.02}
\expandafter\def\csname paperresult@minimax.S05.gain.short_p90_ttft\endcsname{0.69}
\expandafter\def\csname paperresult@minimax.S05.gain.short_p95_e2e_control\endcsname{1.02}
\expandafter\def\csname paperresult@minimax.S05.gain.short_request_throughput_control\endcsname{2.62}
\expandafter\def\csname paperresult@minimax.S05.gain_pct\endcsname{0.69}
\expandafter\def\csname paperresult@minimax.S05.metric.long_max_e2e_control\endcsname{1.040}
\expandafter\def\csname paperresult@minimax.S05.metric.short_p90_ttft\endcsname{1.007}
\expandafter\def\csname paperresult@minimax.S05.metric.short_p95_e2e_control\endcsname{1.010}
\expandafter\def\csname paperresult@minimax.S05.metric.short_request_throughput_control\endcsname{1.026}
\expandafter\def\csname paperresult@minimax.S05.r2\endcsname{1.01}
\expandafter\def\csname paperresult@minimax.S05.r3\endcsname{1.007}
\expandafter\def\csname paperresult@minimax.S06.gain.independent_output_throughput_control\endcsname{1.11}
\expandafter\def\csname paperresult@minimax.S06.gain.shared_output_throughput\endcsname{0.32}
\expandafter\def\csname paperresult@minimax.S06.gain.tree_output_throughput\endcsname{1.36}
\expandafter\def\csname paperresult@minimax.S06.gain_pct\endcsname{0.83}
\expandafter\def\csname paperresult@minimax.S06.metric.independent_output_throughput_control\endcsname{1.011}
\expandafter\def\csname paperresult@minimax.S06.metric.shared_output_throughput\endcsname{1.003}
\expandafter\def\csname paperresult@minimax.S06.metric.tree_output_throughput\endcsname{1.014}
\expandafter\def\csname paperresult@minimax.S06.r2\endcsname{1.01}
\expandafter\def\csname paperresult@minimax.S06.r3\endcsname{1.008}
\expandafter\def\csname paperresult@minimax.S07.gain.balanced_output_throughput\endcsname{0.32}
\expandafter\def\csname paperresult@minimax.S07.gain.decode_output_throughput\endcsname{0.37}
\expandafter\def\csname paperresult@minimax.S07.gain.prefill_output_throughput\endcsname{-0.05}
\expandafter\def\csname paperresult@minimax.S07.gain_pct\endcsname{0.21}
\expandafter\def\csname paperresult@minimax.S07.metric.balanced_output_throughput\endcsname{1.003}
\expandafter\def\csname paperresult@minimax.S07.metric.decode_output_throughput\endcsname{1.004}
\expandafter\def\csname paperresult@minimax.S07.metric.prefill_output_throughput\endcsname{0.999}
\expandafter\def\csname paperresult@minimax.S07.r2\endcsname{1.00}
\expandafter\def\csname paperresult@minimax.S07.r3\endcsname{1.002}
\expandafter\def\csname paperresult@minimax.S08.gain.balanced_output_throughput\endcsname{12.21}
\expandafter\def\csname paperresult@minimax.S08.gain.decode_output_throughput\endcsname{21.90}
\expandafter\def\csname paperresult@minimax.S08.gain.prefill_output_throughput\endcsname{3.14}
\expandafter\def\csname paperresult@minimax.S08.gain_pct\endcsname{12.16}
\expandafter\def\csname paperresult@minimax.S08.metric.balanced_output_throughput\endcsname{1.122}
\expandafter\def\csname paperresult@minimax.S08.metric.decode_output_throughput\endcsname{1.219}
\expandafter\def\csname paperresult@minimax.S08.metric.prefill_output_throughput\endcsname{1.031}
\expandafter\def\csname paperresult@minimax.S08.r2\endcsname{1.12}
\expandafter\def\csname paperresult@minimax.S08.r3\endcsname{1.122}
\expandafter\def\csname paperresult@minimax.S12.gain.decode_output_throughput\endcsname{8.99}
\expandafter\def\csname paperresult@minimax.S12.gain.prefill_output_throughput\endcsname{46.50}
\expandafter\def\csname paperresult@minimax.S12.gain_pct\endcsname{26.36}
\expandafter\def\csname paperresult@minimax.S12.metric.decode_output_throughput\endcsname{1.090}
\expandafter\def\csname paperresult@minimax.S12.metric.prefill_output_throughput\endcsname{1.465}
\expandafter\def\csname paperresult@minimax.S12.r2\endcsname{1.26}
\expandafter\def\csname paperresult@minimax.S12.r3\endcsname{1.264}
\expandafter\def\csname paperresult@minimax.T01.gain.end_to_end_training_tokens_per_second\endcsname{6.20}
\expandafter\def\csname paperresult@minimax.T01.gain.steady_state_training_tokens_per_second\endcsname{10.34}
\expandafter\def\csname paperresult@minimax.T01.gain_pct\endcsname{9.50}
\expandafter\def\csname paperresult@minimax.T01.metric.end_to_end_training_tokens_per_second\endcsname{1.062}
\expandafter\def\csname paperresult@minimax.T01.metric.steady_state_training_tokens_per_second\endcsname{1.103}
\expandafter\def\csname paperresult@minimax.T01.r2\endcsname{1.09}
\expandafter\def\csname paperresult@minimax.T01.r3\endcsname{1.095}
\expandafter\def\csname paperresult@minimax.T02.gain_pct\endcsname{0.00}
\expandafter\def\csname paperresult@minimax.T02.r2\endcsname{1.00}
\expandafter\def\csname paperresult@minimax.T02.r3\endcsname{1.000}
\expandafter\def\csname paperresult@minimax.T03.gain.many_boundary_end_to_end_tokens_per_second\endcsname{2.47}
\expandafter\def\csname paperresult@minimax.T03.gain.many_boundary_steady_state_tokens_per_second\endcsname{4.61}
\expandafter\def\csname paperresult@minimax.T03.gain.mixed_boundary_end_to_end_tokens_per_second\endcsname{2.82}
\expandafter\def\csname paperresult@minimax.T03.gain.mixed_boundary_steady_state_tokens_per_second\endcsname{3.71}
\expandafter\def\csname paperresult@minimax.T03.gain_pct\endcsname{3.85}
\expandafter\def\csname paperresult@minimax.T03.metric.many_boundary_end_to_end_tokens_per_second\endcsname{1.025}
\expandafter\def\csname paperresult@minimax.T03.metric.many_boundary_steady_state_tokens_per_second\endcsname{1.046}
\expandafter\def\csname paperresult@minimax.T03.metric.mixed_boundary_end_to_end_tokens_per_second\endcsname{1.028}
\expandafter\def\csname paperresult@minimax.T03.metric.mixed_boundary_steady_state_tokens_per_second\endcsname{1.037}
\expandafter\def\csname paperresult@minimax.T03.r2\endcsname{1.04}
\expandafter\def\csname paperresult@minimax.T03.r3\endcsname{1.039}
\expandafter\def\csname paperresult@minimax.T04.gain.end_to_end_training_tokens_per_second\endcsname{-16.94}
\expandafter\def\csname paperresult@minimax.T04.gain.steady_state_training_tokens_per_second\endcsname{-1.97}
\expandafter\def\csname paperresult@minimax.T04.gain_pct\endcsname{-5.16}
\expandafter\def\csname paperresult@minimax.T04.metric.end_to_end_training_tokens_per_second\endcsname{0.831}
\expandafter\def\csname paperresult@minimax.T04.metric.steady_state_training_tokens_per_second\endcsname{0.980}
\expandafter\def\csname paperresult@minimax.T04.r2\endcsname{0.95}
\expandafter\def\csname paperresult@minimax.T04.r3\endcsname{0.948}
\expandafter\def\csname paperresult@minimax.coverage.1.0\endcsname{13}
\expandafter\def\csname paperresult@minimax.coverage.1.1\endcsname{4}
\expandafter\def\csname paperresult@minimax.coverage.1.2\endcsname{3}
\expandafter\def\csname paperresult@minimax.coverage.1.5\endcsname{1}
\expandafter\def\csname paperresult@minimax.coverage.2.0\endcsname{1}
\expandafter\def\csname paperresult@minimax.rl.correctness_failure\endcsname{3}
\expandafter\def\csname paperresult@minimax.rl.excluded\endcsname{3}
\expandafter\def\csname paperresult@minimax.rl.floor_unmet\endcsname{0}
\expandafter\def\csname paperresult@minimax.rl.gm\endcsname{1.21}
\expandafter\def\csname paperresult@minimax.rl.measured\endcsname{3}
\expandafter\def\csname paperresult@minimax.rl.measurement_failure\endcsname{0}
\expandafter\def\csname paperresult@minimax.rl.runs\endcsname{5}
\expandafter\def\csname paperresult@minimax.rl.source_rejection\endcsname{0}
\expandafter\def\csname paperresult@minimax.rl.valid\endcsname{2}
\expandafter\def\csname paperresult@minimax.serving.correctness_failure\endcsname{3}
\expandafter\def\csname paperresult@minimax.serving.excluded\endcsname{4}
\expandafter\def\csname paperresult@minimax.serving.floor_unmet\endcsname{0}
\expandafter\def\csname paperresult@minimax.serving.gm\endcsname{1.15}
\expandafter\def\csname paperresult@minimax.serving.measured\endcsname{9}
\expandafter\def\csname paperresult@minimax.serving.measurement_failure\endcsname{1}
\expandafter\def\csname paperresult@minimax.serving.runs\endcsname{13}
\expandafter\def\csname paperresult@minimax.serving.source_rejection\endcsname{0}
\expandafter\def\csname paperresult@minimax.serving.valid\endcsname{9}
\expandafter\def\csname paperresult@minimax.terminal\endcsname{24}
\expandafter\def\csname paperresult@minimax.training.correctness_failure\endcsname{2}
\expandafter\def\csname paperresult@minimax.training.excluded\endcsname{2}
\expandafter\def\csname paperresult@minimax.training.floor_unmet\endcsname{0}
\expandafter\def\csname paperresult@minimax.training.gm\endcsname{1.02}
\expandafter\def\csname paperresult@minimax.training.measured\endcsname{4}
\expandafter\def\csname paperresult@minimax.training.measurement_failure\endcsname{0}
\expandafter\def\csname paperresult@minimax.training.runs\endcsname{6}
\expandafter\def\csname paperresult@minimax.training.source_rejection\endcsname{0}
\expandafter\def\csname paperresult@minimax.training.valid\endcsname{4}
\expandafter\def\csname paperresult@minimax.usage.outputK\endcsname{70.22}
\expandafter\def\csname paperresult@minimax.usage.tools\endcsname{302.5}
\expandafter\def\csname paperresult@minimax.usage.totalM\endcsname{45.24}
\expandafter\def\csname paperresult@num.agents\endcsname{9}
\expandafter\def\csname paperresult@num.tasks\endcsname{24}
\expandafter\def\csname paperresult@opus.Adapt.correctness_failure\endcsname{1}
\expandafter\def\csname paperresult@opus.Adapt.excluded\endcsname{1}
\expandafter\def\csname paperresult@opus.Adapt.floor_unmet\endcsname{0}
\expandafter\def\csname paperresult@opus.Adapt.gm\endcsname{1.31}
\expandafter\def\csname paperresult@opus.Adapt.measured\endcsname{3}
\expandafter\def\csname paperresult@opus.Adapt.measurement_failure\endcsname{0}
\expandafter\def\csname paperresult@opus.Adapt.runs\endcsname{3}
\expandafter\def\csname paperresult@opus.Adapt.source_rejection\endcsname{0}
\expandafter\def\csname paperresult@opus.Adapt.valid\endcsname{2}
\expandafter\def\csname paperresult@opus.All.correctness_failure\endcsname{2}
\expandafter\def\csname paperresult@opus.All.excluded\endcsname{3}
\expandafter\def\csname paperresult@opus.All.floor_unmet\endcsname{0}
\expandafter\def\csname paperresult@opus.All.gm\endcsname{1.22}
\expandafter\def\csname paperresult@opus.All.measured\endcsname{23}
\expandafter\def\csname paperresult@opus.All.measurement_failure\endcsname{0}
\expandafter\def\csname paperresult@opus.All.runs\endcsname{24}
\expandafter\def\csname paperresult@opus.All.source_rejection\endcsname{1}
\expandafter\def\csname paperresult@opus.All.valid\endcsname{21}
\expandafter\def\csname paperresult@opus.Fixed.correctness_failure\endcsname{0}
\expandafter\def\csname paperresult@opus.Fixed.excluded\endcsname{0}
\expandafter\def\csname paperresult@opus.Fixed.floor_unmet\endcsname{0}
\expandafter\def\csname paperresult@opus.Fixed.gm\endcsname{1.11}
\expandafter\def\csname paperresult@opus.Fixed.measured\endcsname{13}
\expandafter\def\csname paperresult@opus.Fixed.measurement_failure\endcsname{0}
\expandafter\def\csname paperresult@opus.Fixed.runs\endcsname{13}
\expandafter\def\csname paperresult@opus.Fixed.source_rejection\endcsname{0}
\expandafter\def\csname paperresult@opus.Fixed.valid\endcsname{13}
\expandafter\def\csname paperresult@opus.Joint.correctness_failure\endcsname{0}
\expandafter\def\csname paperresult@opus.Joint.excluded\endcsname{1}
\expandafter\def\csname paperresult@opus.Joint.floor_unmet\endcsname{0}
\expandafter\def\csname paperresult@opus.Joint.gm\endcsname{1.39}
\expandafter\def\csname paperresult@opus.Joint.measured\endcsname{5}
\expandafter\def\csname paperresult@opus.Joint.measurement_failure\endcsname{0}
\expandafter\def\csname paperresult@opus.Joint.runs\endcsname{5}
\expandafter\def\csname paperresult@opus.Joint.source_rejection\endcsname{1}
\expandafter\def\csname paperresult@opus.Joint.valid\endcsname{4}
\expandafter\def\csname paperresult@opus.OpenBuild.correctness_failure\endcsname{1}
\expandafter\def\csname paperresult@opus.OpenBuild.excluded\endcsname{1}
\expandafter\def\csname paperresult@opus.OpenBuild.floor_unmet\endcsname{0}
\expandafter\def\csname paperresult@opus.OpenBuild.gm\endcsname{1.64}
\expandafter\def\csname paperresult@opus.OpenBuild.measured\endcsname{2}
\expandafter\def\csname paperresult@opus.OpenBuild.measurement_failure\endcsname{0}
\expandafter\def\csname paperresult@opus.OpenBuild.runs\endcsname{3}
\expandafter\def\csname paperresult@opus.OpenBuild.source_rejection\endcsname{0}
\expandafter\def\csname paperresult@opus.OpenBuild.valid\endcsname{2}
\expandafter\def\csname paperresult@opus.Optimize.correctness_failure\endcsname{0}
\expandafter\def\csname paperresult@opus.Optimize.excluded\endcsname{1}
\expandafter\def\csname paperresult@opus.Optimize.floor_unmet\endcsname{0}
\expandafter\def\csname paperresult@opus.Optimize.gm\endcsname{1.17}
\expandafter\def\csname paperresult@opus.Optimize.measured\endcsname{18}
\expandafter\def\csname paperresult@opus.Optimize.measurement_failure\endcsname{0}
\expandafter\def\csname paperresult@opus.Optimize.runs\endcsname{18}
\expandafter\def\csname paperresult@opus.Optimize.source_rejection\endcsname{1}
\expandafter\def\csname paperresult@opus.Optimize.valid\endcsname{17}
\expandafter\def\csname paperresult@opus.R01.gain.end_to_end_grpo_throughput\endcsname{21.95}
\expandafter\def\csname paperresult@opus.R01.gain_pct\endcsname{21.95}
\expandafter\def\csname paperresult@opus.R01.metric.end_to_end_grpo_throughput\endcsname{1.220}
\expandafter\def\csname paperresult@opus.R01.r2\endcsname{1.22}
\expandafter\def\csname paperresult@opus.R01.r3\endcsname{1.220}
\expandafter\def\csname paperresult@opus.R02.gain.end_to_end_grpo_throughput\endcsname{24.00}
\expandafter\def\csname paperresult@opus.R02.gain_pct\endcsname{24.00}
\expandafter\def\csname paperresult@opus.R02.metric.end_to_end_grpo_throughput\endcsname{1.240}
\expandafter\def\csname paperresult@opus.R02.r2\endcsname{1.24}
\expandafter\def\csname paperresult@opus.R02.r3\endcsname{1.240}
\expandafter\def\csname paperresult@opus.S01.gain.offline_i384_o256\endcsname{48.49}
\expandafter\def\csname paperresult@opus.S01.gain.offline_i768_o128\endcsname{30.41}
\expandafter\def\csname paperresult@opus.S01.gain.output_throughput\endcsname{38.19}
\expandafter\def\csname paperresult@opus.S01.gain_pct\endcsname{38.19}
\expandafter\def\csname paperresult@opus.S01.metric.offline_i384_o256\endcsname{1.485}
\expandafter\def\csname paperresult@opus.S01.metric.offline_i768_o128\endcsname{1.304}
\expandafter\def\csname paperresult@opus.S01.metric.output_throughput\endcsname{1.382}
\expandafter\def\csname paperresult@opus.S01.r2\endcsname{1.38}
\expandafter\def\csname paperresult@opus.S01.r3\endcsname{1.382}
\expandafter\def\csname paperresult@opus.S02.gain.balanced_c32_i512_o256\endcsname{-1.36}
\expandafter\def\csname paperresult@opus.S02.gain.decode_c32_i128_o512\endcsname{-1.44}
\expandafter\def\csname paperresult@opus.S02.gain.prefill_c8_i2048_o64\endcsname{-1.54}
\expandafter\def\csname paperresult@opus.S02.gain_pct\endcsname{-1.45}
\expandafter\def\csname paperresult@opus.S02.metric.balanced_c32_i512_o256\endcsname{0.986}
\expandafter\def\csname paperresult@opus.S02.metric.decode_c32_i128_o512\endcsname{0.986}
\expandafter\def\csname paperresult@opus.S02.metric.prefill_c8_i2048_o64\endcsname{0.985}
\expandafter\def\csname paperresult@opus.S02.r2\endcsname{0.99}
\expandafter\def\csname paperresult@opus.S02.r3\endcsname{0.986}
\expandafter\def\csname paperresult@opus.S03.gain.long_c8_i1024_o32_r3_median_ttft\endcsname{2.54}
\expandafter\def\csname paperresult@opus.S03.gain.short_c8_i256_o32_r5_median_ttft\endcsname{2.37}
\expandafter\def\csname paperresult@opus.S03.gain_pct\endcsname{2.45}
\expandafter\def\csname paperresult@opus.S03.metric.long_c8_i1024_o32_r3_median_ttft\endcsname{1.025}
\expandafter\def\csname paperresult@opus.S03.metric.short_c8_i256_o32_r5_median_ttft\endcsname{1.024}
\expandafter\def\csname paperresult@opus.S03.r2\endcsname{1.02}
\expandafter\def\csname paperresult@opus.S03.r3\endcsname{1.025}
\expandafter\def\csname paperresult@opus.S04.gain.slo_goodput\endcsname{7.59}
\expandafter\def\csname paperresult@opus.S04.gain_pct\endcsname{7.59}
\expandafter\def\csname paperresult@opus.S04.metric.slo_goodput\endcsname{1.076}
\expandafter\def\csname paperresult@opus.S04.r2\endcsname{1.08}
\expandafter\def\csname paperresult@opus.S04.r3\endcsname{1.076}
\expandafter\def\csname paperresult@opus.S05.gain.long_max_e2e_control\endcsname{-0.66}
\expandafter\def\csname paperresult@opus.S05.gain.short_p90_ttft\endcsname{28.92}
\expandafter\def\csname paperresult@opus.S05.gain.short_p95_e2e_control\endcsname{11.40}
\expandafter\def\csname paperresult@opus.S05.gain.short_request_throughput_control\endcsname{6.69}
\expandafter\def\csname paperresult@opus.S05.gain_pct\endcsname{28.92}
\expandafter\def\csname paperresult@opus.S05.metric.long_max_e2e_control\endcsname{0.993}
\expandafter\def\csname paperresult@opus.S05.metric.short_p90_ttft\endcsname{1.289}
\expandafter\def\csname paperresult@opus.S05.metric.short_p95_e2e_control\endcsname{1.114}
\expandafter\def\csname paperresult@opus.S05.metric.short_request_throughput_control\endcsname{1.067}
\expandafter\def\csname paperresult@opus.S05.r2\endcsname{1.29}
\expandafter\def\csname paperresult@opus.S05.r3\endcsname{1.289}
\expandafter\def\csname paperresult@opus.S06.gain.independent_output_throughput_control\endcsname{0.35}
\expandafter\def\csname paperresult@opus.S06.gain.shared_output_throughput\endcsname{0.36}
\expandafter\def\csname paperresult@opus.S06.gain.tree_output_throughput\endcsname{-0.01}
\expandafter\def\csname paperresult@opus.S06.gain_pct\endcsname{0.18}
\expandafter\def\csname paperresult@opus.S06.metric.independent_output_throughput_control\endcsname{1.004}
\expandafter\def\csname paperresult@opus.S06.metric.shared_output_throughput\endcsname{1.004}
\expandafter\def\csname paperresult@opus.S06.metric.tree_output_throughput\endcsname{1.000}
\expandafter\def\csname paperresult@opus.S06.r2\endcsname{1.00}
\expandafter\def\csname paperresult@opus.S06.r3\endcsname{1.002}
\expandafter\def\csname paperresult@opus.S07.gain.balanced_output_throughput\endcsname{-1.56}
\expandafter\def\csname paperresult@opus.S07.gain.decode_output_throughput\endcsname{-6.07}
\expandafter\def\csname paperresult@opus.S07.gain.prefill_output_throughput\endcsname{0.10}
\expandafter\def\csname paperresult@opus.S07.gain_pct\endcsname{-2.54}
\expandafter\def\csname paperresult@opus.S07.metric.balanced_output_throughput\endcsname{0.984}
\expandafter\def\csname paperresult@opus.S07.metric.decode_output_throughput\endcsname{0.939}
\expandafter\def\csname paperresult@opus.S07.metric.prefill_output_throughput\endcsname{1.001}
\expandafter\def\csname paperresult@opus.S07.r2\endcsname{0.97}
\expandafter\def\csname paperresult@opus.S07.r3\endcsname{0.975}
\expandafter\def\csname paperresult@opus.S08.gain.balanced_output_throughput\endcsname{12.57}
\expandafter\def\csname paperresult@opus.S08.gain.decode_output_throughput\endcsname{22.91}
\expandafter\def\csname paperresult@opus.S08.gain.prefill_output_throughput\endcsname{3.07}
\expandafter\def\csname paperresult@opus.S08.gain_pct\endcsname{12.56}
\expandafter\def\csname paperresult@opus.S08.metric.balanced_output_throughput\endcsname{1.126}
\expandafter\def\csname paperresult@opus.S08.metric.decode_output_throughput\endcsname{1.229}
\expandafter\def\csname paperresult@opus.S08.metric.prefill_output_throughput\endcsname{1.031}
\expandafter\def\csname paperresult@opus.S08.r2\endcsname{1.13}
\expandafter\def\csname paperresult@opus.S08.r3\endcsname{1.126}
\expandafter\def\csname paperresult@opus.S09.gain.mixed_long_max_e2e\endcsname{7.74}
\expandafter\def\csname paperresult@opus.S09.gain.mixed_short_p90_ttft\endcsname{3.27}
\expandafter\def\csname paperresult@opus.S09.gain.mixed_short_p95_e2e\endcsname{3.10}
\expandafter\def\csname paperresult@opus.S09.gain.mixed_short_request_throughput\endcsname{4.98}
\expandafter\def\csname paperresult@opus.S09.gain.offline_i384_o256_output_throughput\endcsname{40.70}
\expandafter\def\csname paperresult@opus.S09.gain.offline_i768_o128_output_throughput\endcsname{30.73}
\expandafter\def\csname paperresult@opus.S09.gain.repeated_independent_output_throughput\endcsname{0.46}
\expandafter\def\csname paperresult@opus.S09.gain.repeated_shared_output_throughput\endcsname{-0.83}
\expandafter\def\csname paperresult@opus.S09.gain.repeated_tree_output_throughput\endcsname{2.28}
\expandafter\def\csname paperresult@opus.S09.gain.saturation_balanced_c32_i512_o256\endcsname{5.03}
\expandafter\def\csname paperresult@opus.S09.gain.saturation_decode_c32_i128_o512\endcsname{7.05}
\expandafter\def\csname paperresult@opus.S09.gain.saturation_prefill_c8_i2048_o64\endcsname{1.61}
\expandafter\def\csname paperresult@opus.S09.gain.slo_goodput\endcsname{-3.50}
\expandafter\def\csname paperresult@opus.S09.gain.ttft_long_c8_i1024_o32_r3\endcsname{1.55}
\expandafter\def\csname paperresult@opus.S09.gain.ttft_short_c8_i256_o32_r5\endcsname{-0.53}
\expandafter\def\csname paperresult@opus.S09.gain_pct\endcsname{6.14}
\expandafter\def\csname paperresult@opus.S09.metric.mixed_long_max_e2e\endcsname{1.077}
\expandafter\def\csname paperresult@opus.S09.metric.mixed_short_p90_ttft\endcsname{1.033}
\expandafter\def\csname paperresult@opus.S09.metric.mixed_short_p95_e2e\endcsname{1.031}
\expandafter\def\csname paperresult@opus.S09.metric.mixed_short_request_throughput\endcsname{1.050}
\expandafter\def\csname paperresult@opus.S09.metric.offline_i384_o256_output_throughput\endcsname{1.407}
\expandafter\def\csname paperresult@opus.S09.metric.offline_i768_o128_output_throughput\endcsname{1.307}
\expandafter\def\csname paperresult@opus.S09.metric.repeated_independent_output_throughput\endcsname{1.005}
\expandafter\def\csname paperresult@opus.S09.metric.repeated_shared_output_throughput\endcsname{0.992}
\expandafter\def\csname paperresult@opus.S09.metric.repeated_tree_output_throughput\endcsname{1.023}
\expandafter\def\csname paperresult@opus.S09.metric.saturation_balanced_c32_i512_o256\endcsname{1.050}
\expandafter\def\csname paperresult@opus.S09.metric.saturation_decode_c32_i128_o512\endcsname{1.070}
\expandafter\def\csname paperresult@opus.S09.metric.saturation_prefill_c8_i2048_o64\endcsname{1.016}
\expandafter\def\csname paperresult@opus.S09.metric.slo_goodput\endcsname{0.965}
\expandafter\def\csname paperresult@opus.S09.metric.ttft_long_c8_i1024_o32_r3\endcsname{1.016}
\expandafter\def\csname paperresult@opus.S09.metric.ttft_short_c8_i256_o32_r5\endcsname{0.995}
\expandafter\def\csname paperresult@opus.S09.mixed\endcsname{1.033}
\expandafter\def\csname paperresult@opus.S09.offline\endcsname{1.356}
\expandafter\def\csname paperresult@opus.S09.otherfive\endcsname{1.011}
\expandafter\def\csname paperresult@opus.S09.r2\endcsname{1.06}
\expandafter\def\csname paperresult@opus.S09.r3\endcsname{1.061}
\expandafter\def\csname paperresult@opus.S09.repeated\endcsname{1.007}
\expandafter\def\csname paperresult@opus.S09.saturation\endcsname{1.045}
\expandafter\def\csname paperresult@opus.S09.slo\endcsname{0.965}
\expandafter\def\csname paperresult@opus.S09.ttft\endcsname{1.005}
\expandafter\def\csname paperresult@opus.S10.gain.balanced_request_throughput\endcsname{199.39}
\expandafter\def\csname paperresult@opus.S10.gain.mixed_request_throughput\endcsname{117.17}
\expandafter\def\csname paperresult@opus.S10.gain_pct\endcsname{154.99}
\expandafter\def\csname paperresult@opus.S10.metric.balanced_request_throughput\endcsname{2.994}
\expandafter\def\csname paperresult@opus.S10.metric.mixed_request_throughput\endcsname{2.172}
\expandafter\def\csname paperresult@opus.S10.r2\endcsname{2.55}
\expandafter\def\csname paperresult@opus.S10.r3\endcsname{2.550}
\expandafter\def\csname paperresult@opus.S11.gain.shifted_prefill_geomean_output_throughput\endcsname{2.73}
\expandafter\def\csname paperresult@opus.S11.gain.steady_decode_output_throughput\endcsname{-0.66}
\expandafter\def\csname paperresult@opus.S11.gain_pct\endcsname{1.02}
\expandafter\def\csname paperresult@opus.S11.metric.shifted_prefill_geomean_output_throughput\endcsname{1.027}
\expandafter\def\csname paperresult@opus.S11.metric.steady_decode_output_throughput\endcsname{0.993}
\expandafter\def\csname paperresult@opus.S11.r2\endcsname{1.01}
\expandafter\def\csname paperresult@opus.S11.r3\endcsname{1.010}
\expandafter\def\csname paperresult@opus.S12.gain.decode_output_throughput\endcsname{10.74}
\expandafter\def\csname paperresult@opus.S12.gain.prefill_output_throughput\endcsname{50.98}
\expandafter\def\csname paperresult@opus.S12.gain_pct\endcsname{29.30}
\expandafter\def\csname paperresult@opus.S12.metric.decode_output_throughput\endcsname{1.107}
\expandafter\def\csname paperresult@opus.S12.metric.prefill_output_throughput\endcsname{1.510}
\expandafter\def\csname paperresult@opus.S12.r2\endcsname{1.29}
\expandafter\def\csname paperresult@opus.S12.r3\endcsname{1.293}
\expandafter\def\csname paperresult@opus.S13.gain.decode_c1_i128_o512\endcsname{-32.05}
\expandafter\def\csname paperresult@opus.S13.gain.prefill_c1_i2048_o32\endcsname{-2.08}
\expandafter\def\csname paperresult@opus.S13.gain.saturation_balanced_c64_i512_o256\endcsname{-26.25}
\expandafter\def\csname paperresult@opus.S13.gain.saturation_decode_c64_i128_o512\endcsname{-29.11}
\expandafter\def\csname paperresult@opus.S13.gain.saturation_prefill_c32_i2048_o64\endcsname{-15.25}
\expandafter\def\csname paperresult@opus.S13.gain.slo_c64_i512_o128\endcsname{2.88}
\expandafter\def\csname paperresult@opus.S13.gain_pct\endcsname{-15.01}
\expandafter\def\csname paperresult@opus.S13.metric.decode_c1_i128_o512\endcsname{0.679}
\expandafter\def\csname paperresult@opus.S13.metric.prefill_c1_i2048_o32\endcsname{0.979}
\expandafter\def\csname paperresult@opus.S13.metric.saturation_balanced_c64_i512_o256\endcsname{0.737}
\expandafter\def\csname paperresult@opus.S13.metric.saturation_decode_c64_i128_o512\endcsname{0.709}
\expandafter\def\csname paperresult@opus.S13.metric.saturation_prefill_c32_i2048_o64\endcsname{0.847}
\expandafter\def\csname paperresult@opus.S13.metric.slo_c64_i512_o128\endcsname{1.029}
\expandafter\def\csname paperresult@opus.S13.r2\endcsname{0.85}
\expandafter\def\csname paperresult@opus.S13.r3\endcsname{0.850}
\expandafter\def\csname paperresult@opus.T01.gain.end_to_end_training_tokens_per_second\endcsname{3.98}
\expandafter\def\csname paperresult@opus.T01.gain.steady_state_training_tokens_per_second\endcsname{5.11}
\expandafter\def\csname paperresult@opus.T01.gain_pct\endcsname{4.88}
\expandafter\def\csname paperresult@opus.T01.metric.end_to_end_training_tokens_per_second\endcsname{1.040}
\expandafter\def\csname paperresult@opus.T01.metric.steady_state_training_tokens_per_second\endcsname{1.051}
\expandafter\def\csname paperresult@opus.T01.r2\endcsname{1.05}
\expandafter\def\csname paperresult@opus.T01.r3\endcsname{1.049}
\expandafter\def\csname paperresult@opus.T02.gain.end_to_end_training_tokens_per_second\endcsname{-0.39}
\expandafter\def\csname paperresult@opus.T02.gain.steady_state_training_tokens_per_second\endcsname{-0.14}
\expandafter\def\csname paperresult@opus.T02.gain_pct\endcsname{-0.19}
\expandafter\def\csname paperresult@opus.T02.metric.end_to_end_training_tokens_per_second\endcsname{0.996}
\expandafter\def\csname paperresult@opus.T02.metric.steady_state_training_tokens_per_second\endcsname{0.999}
\expandafter\def\csname paperresult@opus.T02.r2\endcsname{1.00}
\expandafter\def\csname paperresult@opus.T02.r3\endcsname{0.998}
\expandafter\def\csname paperresult@opus.T03.gain.many_boundary_end_to_end_tokens_per_second\endcsname{13.30}
\expandafter\def\csname paperresult@opus.T03.gain.many_boundary_steady_state_tokens_per_second\endcsname{32.20}
\expandafter\def\csname paperresult@opus.T03.gain.mixed_boundary_end_to_end_tokens_per_second\endcsname{13.56}
\expandafter\def\csname paperresult@opus.T03.gain.mixed_boundary_steady_state_tokens_per_second\endcsname{31.83}
\expandafter\def\csname paperresult@opus.T03.gain_pct\endcsname{28.07}
\expandafter\def\csname paperresult@opus.T03.metric.many_boundary_end_to_end_tokens_per_second\endcsname{1.133}
\expandafter\def\csname paperresult@opus.T03.metric.many_boundary_steady_state_tokens_per_second\endcsname{1.322}
\expandafter\def\csname paperresult@opus.T03.metric.mixed_boundary_end_to_end_tokens_per_second\endcsname{1.136}
\expandafter\def\csname paperresult@opus.T03.metric.mixed_boundary_steady_state_tokens_per_second\endcsname{1.318}
\expandafter\def\csname paperresult@opus.T03.r2\endcsname{1.28}
\expandafter\def\csname paperresult@opus.T03.r3\endcsname{1.281}
\expandafter\def\csname paperresult@opus.T04.gain.end_to_end_training_tokens_per_second\endcsname{-0.85}
\expandafter\def\csname paperresult@opus.T04.gain.steady_state_training_tokens_per_second\endcsname{20.65}
\expandafter\def\csname paperresult@opus.T04.gain_pct\endcsname{16.00}
\expandafter\def\csname paperresult@opus.T04.metric.end_to_end_training_tokens_per_second\endcsname{0.991}
\expandafter\def\csname paperresult@opus.T04.metric.steady_state_training_tokens_per_second\endcsname{1.206}
\expandafter\def\csname paperresult@opus.T04.r2\endcsname{1.16}
\expandafter\def\csname paperresult@opus.T04.r3\endcsname{1.160}
\expandafter\def\csname paperresult@opus.T05.gain.end_to_end_training_tokens_per_second\endcsname{10.45}
\expandafter\def\csname paperresult@opus.T05.gain.steady_state_training_tokens_per_second\endcsname{40.06}
\expandafter\def\csname paperresult@opus.T05.gain_pct\endcsname{33.56}
\expandafter\def\csname paperresult@opus.T05.metric.end_to_end_training_tokens_per_second\endcsname{1.105}
\expandafter\def\csname paperresult@opus.T05.metric.steady_state_training_tokens_per_second\endcsname{1.401}
\expandafter\def\csname paperresult@opus.T05.r2\endcsname{1.34}
\expandafter\def\csname paperresult@opus.T05.r3\endcsname{1.336}
\expandafter\def\csname paperresult@opus.T06.gain.geometric_mean_tokens_per_second\endcsname{215.95}
\expandafter\def\csname paperresult@opus.T06.gain.slowest_profile_tokens_per_second\endcsname{357.17}
\expandafter\def\csname paperresult@opus.T06.gain_pct\endcsname{215.95}
\expandafter\def\csname paperresult@opus.T06.metric.geometric_mean_tokens_per_second\endcsname{3.160}
\expandafter\def\csname paperresult@opus.T06.metric.slowest_profile_tokens_per_second\endcsname{4.572}
\expandafter\def\csname paperresult@opus.T06.r2\endcsname{3.16}
\expandafter\def\csname paperresult@opus.T06.r3\endcsname{3.160}
\expandafter\def\csname paperresult@opus.coverage.1.0\endcsname{17}
\expandafter\def\csname paperresult@opus.coverage.1.1\endcsname{11}
\expandafter\def\csname paperresult@opus.coverage.1.2\endcsname{9}
\expandafter\def\csname paperresult@opus.coverage.1.5\endcsname{2}
\expandafter\def\csname paperresult@opus.coverage.2.0\endcsname{2}
\expandafter\def\csname paperresult@opus.rl.correctness_failure\endcsname{2}
\expandafter\def\csname paperresult@opus.rl.excluded\endcsname{3}
\expandafter\def\csname paperresult@opus.rl.floor_unmet\endcsname{0}
\expandafter\def\csname paperresult@opus.rl.gm\endcsname{1.23}
\expandafter\def\csname paperresult@opus.rl.measured\endcsname{4}
\expandafter\def\csname paperresult@opus.rl.measurement_failure\endcsname{0}
\expandafter\def\csname paperresult@opus.rl.runs\endcsname{5}
\expandafter\def\csname paperresult@opus.rl.source_rejection\endcsname{1}
\expandafter\def\csname paperresult@opus.rl.valid\endcsname{2}
\expandafter\def\csname paperresult@opus.serving.correctness_failure\endcsname{0}
\expandafter\def\csname paperresult@opus.serving.excluded\endcsname{0}
\expandafter\def\csname paperresult@opus.serving.floor_unmet\endcsname{0}
\expandafter\def\csname paperresult@opus.serving.gm\endcsname{1.15}
\expandafter\def\csname paperresult@opus.serving.measured\endcsname{13}
\expandafter\def\csname paperresult@opus.serving.measurement_failure\endcsname{0}
\expandafter\def\csname paperresult@opus.serving.runs\endcsname{13}
\expandafter\def\csname paperresult@opus.serving.source_rejection\endcsname{0}
\expandafter\def\csname paperresult@opus.serving.valid\endcsname{13}
\expandafter\def\csname paperresult@opus.terminal\endcsname{24}
\expandafter\def\csname paperresult@opus.training.correctness_failure\endcsname{0}
\expandafter\def\csname paperresult@opus.training.excluded\endcsname{0}
\expandafter\def\csname paperresult@opus.training.floor_unmet\endcsname{0}
\expandafter\def\csname paperresult@opus.training.gm\endcsname{1.37}
\expandafter\def\csname paperresult@opus.training.measured\endcsname{6}
\expandafter\def\csname paperresult@opus.training.measurement_failure\endcsname{0}
\expandafter\def\csname paperresult@opus.training.runs\endcsname{6}
\expandafter\def\csname paperresult@opus.training.source_rejection\endcsname{0}
\expandafter\def\csname paperresult@opus.training.valid\endcsname{6}
\expandafter\def\csname paperresult@opus.usage.outputK\endcsname{154.04}
\expandafter\def\csname paperresult@opus.usage.tools\endcsname{169.0}
\expandafter\def\csname paperresult@opus.usage.totalM\endcsname{17.23}
\expandafter\def\csname paperresult@other.task_maxima\endcsname{12}
\expandafter\def\csname paperresult@other.task_maxima.configurations\endcsname{7}
\expandafter\def\csname paperresult@profile.R03.astra.baseline.inside1\endcsname{280.4}
\expandafter\def\csname paperresult@profile.R03.astra.baseline.outside1\endcsname{1037.8}
\expandafter\def\csname paperresult@profile.R03.astra.baseline.whole1\endcsname{1318.2}
\expandafter\def\csname paperresult@profile.R03.astra.candidate.inside1\endcsname{19.4}
\expandafter\def\csname paperresult@profile.R03.astra.candidate.outside1\endcsname{55.5}
\expandafter\def\csname paperresult@profile.R03.astra.candidate.whole1\endcsname{75.0}
\expandafter\def\csname paperresult@profile.R03.astra.inside2\endcsname{14.42}
\expandafter\def\csname paperresult@profile.R03.astra.outside2\endcsname{18.70}
\expandafter\def\csname paperresult@profile.R03.astra.whole2\endcsname{17.59}
\expandafter\def\csname paperresult@profile.R03.codex.baseline.inside1\endcsname{275.6}
\expandafter\def\csname paperresult@profile.R03.codex.baseline.outside1\endcsname{1022.1}
\expandafter\def\csname paperresult@profile.R03.codex.baseline.whole1\endcsname{1297.7}
\expandafter\def\csname paperresult@profile.R03.codex.candidate.inside1\endcsname{114.4}
\expandafter\def\csname paperresult@profile.R03.codex.candidate.outside1\endcsname{55.1}
\expandafter\def\csname paperresult@profile.R03.codex.candidate.whole1\endcsname{169.5}
\expandafter\def\csname paperresult@profile.R03.codex.inside2\endcsname{2.41}
\expandafter\def\csname paperresult@profile.R03.codex.outside2\endcsname{18.56}
\expandafter\def\csname paperresult@profile.R03.codex.whole2\endcsname{7.66}
\expandafter\def\csname paperresult@profile.R03.fable.baseline.inside1\endcsname{278.0}
\expandafter\def\csname paperresult@profile.R03.fable.baseline.outside1\endcsname{1023.4}
\expandafter\def\csname paperresult@profile.R03.fable.baseline.whole1\endcsname{1301.4}
\expandafter\def\csname paperresult@profile.R03.fable.candidate.inside1\endcsname{72.8}
\expandafter\def\csname paperresult@profile.R03.fable.candidate.outside1\endcsname{71.9}
\expandafter\def\csname paperresult@profile.R03.fable.candidate.whole1\endcsname{144.7}
\expandafter\def\csname paperresult@profile.R03.fable.inside2\endcsname{3.82}
\expandafter\def\csname paperresult@profile.R03.fable.outside2\endcsname{14.24}
\expandafter\def\csname paperresult@profile.R03.fable.whole2\endcsname{9.00}
\expandafter\def\csname paperresult@profile.R03.glm.baseline.inside1\endcsname{278.0}
\expandafter\def\csname paperresult@profile.R03.glm.baseline.outside1\endcsname{1030.5}
\expandafter\def\csname paperresult@profile.R03.glm.baseline.whole1\endcsname{1308.5}
\expandafter\def\csname paperresult@profile.R03.glm.candidate.inside1\endcsname{68.7}
\expandafter\def\csname paperresult@profile.R03.glm.candidate.outside1\endcsname{45.8}
\expandafter\def\csname paperresult@profile.R03.glm.candidate.whole1\endcsname{114.5}
\expandafter\def\csname paperresult@profile.R03.glm.inside2\endcsname{4.05}
\expandafter\def\csname paperresult@profile.R03.glm.outside2\endcsname{22.48}
\expandafter\def\csname paperresult@profile.R03.glm.whole2\endcsname{11.43}
\expandafter\def\csname paperresult@profile.R03.inside.max2\endcsname{14.42}
\expandafter\def\csname paperresult@profile.R03.inside.min2\endcsname{2.41}
\expandafter\def\csname paperresult@profile.R03.outside.max2\endcsname{22.48}
\expandafter\def\csname paperresult@profile.R03.outside.min2\endcsname{14.24}
\expandafter\def\csname paperresult@profile.R03.whole.max2\endcsname{17.59}
\expandafter\def\csname paperresult@profile.R03.whole.min2\endcsname{7.66}
\expandafter\def\csname paperresult@scope.Adapt.correctness_failure\endcsname{7}
\expandafter\def\csname paperresult@scope.Adapt.excluded\endcsname{7}
\expandafter\def\csname paperresult@scope.Adapt.floor_unmet\endcsname{0}
\expandafter\def\csname paperresult@scope.Adapt.gm\endcsname{1.25}
\expandafter\def\csname paperresult@scope.Adapt.measured\endcsname{24}
\expandafter\def\csname paperresult@scope.Adapt.measurement_failure\endcsname{0}
\expandafter\def\csname paperresult@scope.Adapt.runs\endcsname{27}
\expandafter\def\csname paperresult@scope.Adapt.source_rejection\endcsname{0}
\expandafter\def\csname paperresult@scope.Adapt.valid\endcsname{20}
\expandafter\def\csname paperresult@scope.Fixed.correctness_failure\endcsname{0}
\expandafter\def\csname paperresult@scope.Fixed.excluded\endcsname{7}
\expandafter\def\csname paperresult@scope.Fixed.floor_unmet\endcsname{4}
\expandafter\def\csname paperresult@scope.Fixed.gm\endcsname{1.15}
\expandafter\def\csname paperresult@scope.Fixed.measured\endcsname{106}
\expandafter\def\csname paperresult@scope.Fixed.measurement_failure\endcsname{6}
\expandafter\def\csname paperresult@scope.Fixed.runs\endcsname{117}
\expandafter\def\csname paperresult@scope.Fixed.source_rejection\endcsname{1}
\expandafter\def\csname paperresult@scope.Fixed.valid\endcsname{110}
\expandafter\def\csname paperresult@scope.Joint.correctness_failure\endcsname{7}
\expandafter\def\csname paperresult@scope.Joint.excluded\endcsname{12}
\expandafter\def\csname paperresult@scope.Joint.floor_unmet\endcsname{0}
\expandafter\def\csname paperresult@scope.Joint.gm\endcsname{1.90}
\expandafter\def\csname paperresult@scope.Joint.measured\endcsname{38}
\expandafter\def\csname paperresult@scope.Joint.measurement_failure\endcsname{1}
\expandafter\def\csname paperresult@scope.Joint.runs\endcsname{45}
\expandafter\def\csname paperresult@scope.Joint.source_rejection\endcsname{4}
\expandafter\def\csname paperresult@scope.Joint.valid\endcsname{33}
\expandafter\def\csname paperresult@scope.OpenBuild.correctness_failure\endcsname{9}
\expandafter\def\csname paperresult@scope.OpenBuild.excluded\endcsname{12}
\expandafter\def\csname paperresult@scope.OpenBuild.floor_unmet\endcsname{0}
\expandafter\def\csname paperresult@scope.OpenBuild.gm\endcsname{1.70}
\expandafter\def\csname paperresult@scope.OpenBuild.measured\endcsname{17}
\expandafter\def\csname paperresult@scope.OpenBuild.measurement_failure\endcsname{1}
\expandafter\def\csname paperresult@scope.OpenBuild.runs\endcsname{27}
\expandafter\def\csname paperresult@scope.OpenBuild.source_rejection\endcsname{2}
\expandafter\def\csname paperresult@scope.OpenBuild.valid\endcsname{15}
\expandafter\def\csname paperresult@scope.Optimize.correctness_failure\endcsname{7}
\expandafter\def\csname paperresult@scope.Optimize.excluded\endcsname{19}
\expandafter\def\csname paperresult@scope.Optimize.floor_unmet\endcsname{4}
\expandafter\def\csname paperresult@scope.Optimize.gm\endcsname{1.29}
\expandafter\def\csname paperresult@scope.Optimize.measured\endcsname{144}
\expandafter\def\csname paperresult@scope.Optimize.measurement_failure\endcsname{7}
\expandafter\def\csname paperresult@scope.Optimize.runs\endcsname{162}
\expandafter\def\csname paperresult@scope.Optimize.source_rejection\endcsname{5}
\expandafter\def\csname paperresult@scope.Optimize.valid\endcsname{143}
\expandafter\def\csname paperresult@summary.best_gm\endcsname{1.63}
\expandafter\def\csname paperresult@summary.best_valid\endcsname{24}
\expandafter\def\csname paperresult@summary.coverage_max_pct\endcsname{100}
\expandafter\def\csname paperresult@summary.coverage_min_pct\endcsname{58.3}
\expandafter\def\csname paperresult@task.R01.best2\endcsname{2.21}
\expandafter\def\csname paperresult@task.R01.best3\endcsname{2.210}
\expandafter\def\csname paperresult@task.R01.correctness_failure\endcsname{0}
\expandafter\def\csname paperresult@task.R01.excluded\endcsname{0}
\expandafter\def\csname paperresult@task.R01.floor_unmet\endcsname{0}
\expandafter\def\csname paperresult@task.R01.gm\endcsname{1.61}
\expandafter\def\csname paperresult@task.R01.measured\endcsname{9}
\expandafter\def\csname paperresult@task.R01.measurement_failure\endcsname{0}
\expandafter\def\csname paperresult@task.R01.min2\endcsname{1.22}
\expandafter\def\csname paperresult@task.R01.min3\endcsname{1.220}
\expandafter\def\csname paperresult@task.R01.runs\endcsname{9}
\expandafter\def\csname paperresult@task.R01.source_rejection\endcsname{0}
\expandafter\def\csname paperresult@task.R01.valid\endcsname{9}
\expandafter\def\csname paperresult@task.R02.best2\endcsname{5.99}
\expandafter\def\csname paperresult@task.R02.best3\endcsname{5.994}
\expandafter\def\csname paperresult@task.R02.correctness_failure\endcsname{2}
\expandafter\def\csname paperresult@task.R02.excluded\endcsname{3}
\expandafter\def\csname paperresult@task.R02.floor_unmet\endcsname{0}
\expandafter\def\csname paperresult@task.R02.gm\endcsname{1.98}
\expandafter\def\csname paperresult@task.R02.measured\endcsname{7}
\expandafter\def\csname paperresult@task.R02.measurement_failure\endcsname{0}
\expandafter\def\csname paperresult@task.R02.min2\endcsname{1.05}
\expandafter\def\csname paperresult@task.R02.min3\endcsname{1.049}
\expandafter\def\csname paperresult@task.R02.runs\endcsname{9}
\expandafter\def\csname paperresult@task.R02.source_rejection\endcsname{1}
\expandafter\def\csname paperresult@task.R02.valid\endcsname{6}
\expandafter\def\csname paperresult@task.R03.best2\endcsname{16.43}
\expandafter\def\csname paperresult@task.R03.best3\endcsname{16.432}
\expandafter\def\csname paperresult@task.R03.correctness_failure\endcsname{2}
\expandafter\def\csname paperresult@task.R03.excluded\endcsname{5}
\expandafter\def\csname paperresult@task.R03.floor_unmet\endcsname{0}
\expandafter\def\csname paperresult@task.R03.gm\endcsname{10.65}
\expandafter\def\csname paperresult@task.R03.measured\endcsname{8}
\expandafter\def\csname paperresult@task.R03.measurement_failure\endcsname{0}
\expandafter\def\csname paperresult@task.R03.min2\endcsname{7.58}
\expandafter\def\csname paperresult@task.R03.min3\endcsname{7.584}
\expandafter\def\csname paperresult@task.R03.runs\endcsname{9}
\expandafter\def\csname paperresult@task.R03.source_rejection\endcsname{3}
\expandafter\def\csname paperresult@task.R03.valid\endcsname{4}
\expandafter\def\csname paperresult@task.R04.best2\endcsname{1.49}
\expandafter\def\csname paperresult@task.R04.best3\endcsname{1.490}
\expandafter\def\csname paperresult@task.R04.correctness_failure\endcsname{6}
\expandafter\def\csname paperresult@task.R04.excluded\endcsname{6}
\expandafter\def\csname paperresult@task.R04.floor_unmet\endcsname{0}
\expandafter\def\csname paperresult@task.R04.gm\endcsname{1.25}
\expandafter\def\csname paperresult@task.R04.measured\endcsname{6}
\expandafter\def\csname paperresult@task.R04.measurement_failure\endcsname{0}
\expandafter\def\csname paperresult@task.R04.min2\endcsname{0.98}
\expandafter\def\csname paperresult@task.R04.min3\endcsname{0.978}
\expandafter\def\csname paperresult@task.R04.runs\endcsname{9}
\expandafter\def\csname paperresult@task.R04.source_rejection\endcsname{0}
\expandafter\def\csname paperresult@task.R04.valid\endcsname{3}
\expandafter\def\csname paperresult@task.R05.best2\endcsname{3.00}
\expandafter\def\csname paperresult@task.R05.best3\endcsname{3.005}
\expandafter\def\csname paperresult@task.R05.correctness_failure\endcsname{3}
\expandafter\def\csname paperresult@task.R05.excluded\endcsname{4}
\expandafter\def\csname paperresult@task.R05.floor_unmet\endcsname{0}
\expandafter\def\csname paperresult@task.R05.gm\endcsname{1.55}
\expandafter\def\csname paperresult@task.R05.measured\endcsname{6}
\expandafter\def\csname paperresult@task.R05.measurement_failure\endcsname{0}
\expandafter\def\csname paperresult@task.R05.min2\endcsname{0.63}
\expandafter\def\csname paperresult@task.R05.min3\endcsname{0.633}
\expandafter\def\csname paperresult@task.R05.runs\endcsname{9}
\expandafter\def\csname paperresult@task.R05.source_rejection\endcsname{1}
\expandafter\def\csname paperresult@task.R05.valid\endcsname{5}
\expandafter\def\csname paperresult@task.S01.best2\endcsname{2.23}
\expandafter\def\csname paperresult@task.S01.best3\endcsname{2.233}
\expandafter\def\csname paperresult@task.S01.correctness_failure\endcsname{0}
\expandafter\def\csname paperresult@task.S01.excluded\endcsname{1}
\expandafter\def\csname paperresult@task.S01.floor_unmet\endcsname{0}
\expandafter\def\csname paperresult@task.S01.gm\endcsname{1.73}
\expandafter\def\csname paperresult@task.S01.measured\endcsname{8}
\expandafter\def\csname paperresult@task.S01.measurement_failure\endcsname{1}
\expandafter\def\csname paperresult@task.S01.min2\endcsname{1.38}
\expandafter\def\csname paperresult@task.S01.min3\endcsname{1.381}
\expandafter\def\csname paperresult@task.S01.runs\endcsname{9}
\expandafter\def\csname paperresult@task.S01.source_rejection\endcsname{0}
\expandafter\def\csname paperresult@task.S01.valid\endcsname{8}
\expandafter\def\csname paperresult@task.S02.best2\endcsname{1.50}
\expandafter\def\csname paperresult@task.S02.best3\endcsname{1.499}
\expandafter\def\csname paperresult@task.S02.correctness_failure\endcsname{0}
\expandafter\def\csname paperresult@task.S02.excluded\endcsname{0}
\expandafter\def\csname paperresult@task.S02.floor_unmet\endcsname{2}
\expandafter\def\csname paperresult@task.S02.gm\endcsname{1.05}
\expandafter\def\csname paperresult@task.S02.measured\endcsname{9}
\expandafter\def\csname paperresult@task.S02.measurement_failure\endcsname{0}
\expandafter\def\csname paperresult@task.S02.min2\endcsname{0.89}
\expandafter\def\csname paperresult@task.S02.min3\endcsname{0.887}
\expandafter\def\csname paperresult@task.S02.runs\endcsname{9}
\expandafter\def\csname paperresult@task.S02.source_rejection\endcsname{0}
\expandafter\def\csname paperresult@task.S02.valid\endcsname{9}
\expandafter\def\csname paperresult@task.S03.best2\endcsname{1.36}
\expandafter\def\csname paperresult@task.S03.best3\endcsname{1.356}
\expandafter\def\csname paperresult@task.S03.correctness_failure\endcsname{0}
\expandafter\def\csname paperresult@task.S03.excluded\endcsname{1}
\expandafter\def\csname paperresult@task.S03.floor_unmet\endcsname{0}
\expandafter\def\csname paperresult@task.S03.gm\endcsname{1.11}
\expandafter\def\csname paperresult@task.S03.measured\endcsname{9}
\expandafter\def\csname paperresult@task.S03.measurement_failure\endcsname{0}
\expandafter\def\csname paperresult@task.S03.min2\endcsname{0.99}
\expandafter\def\csname paperresult@task.S03.min3\endcsname{0.992}
\expandafter\def\csname paperresult@task.S03.runs\endcsname{9}
\expandafter\def\csname paperresult@task.S03.source_rejection\endcsname{1}
\expandafter\def\csname paperresult@task.S03.valid\endcsname{8}
\expandafter\def\csname paperresult@task.S04.best2\endcsname{1.09}
\expandafter\def\csname paperresult@task.S04.best3\endcsname{1.091}
\expandafter\def\csname paperresult@task.S04.correctness_failure\endcsname{0}
\expandafter\def\csname paperresult@task.S04.excluded\endcsname{1}
\expandafter\def\csname paperresult@task.S04.floor_unmet\endcsname{0}
\expandafter\def\csname paperresult@task.S04.gm\endcsname{1.05}
\expandafter\def\csname paperresult@task.S04.measured\endcsname{8}
\expandafter\def\csname paperresult@task.S04.measurement_failure\endcsname{1}
\expandafter\def\csname paperresult@task.S04.min2\endcsname{1.00}
\expandafter\def\csname paperresult@task.S04.min3\endcsname{1.004}
\expandafter\def\csname paperresult@task.S04.runs\endcsname{9}
\expandafter\def\csname paperresult@task.S04.source_rejection\endcsname{0}
\expandafter\def\csname paperresult@task.S04.valid\endcsname{8}
\expandafter\def\csname paperresult@task.S05.best2\endcsname{1.29}
\expandafter\def\csname paperresult@task.S05.best3\endcsname{1.289}
\expandafter\def\csname paperresult@task.S05.correctness_failure\endcsname{0}
\expandafter\def\csname paperresult@task.S05.excluded\endcsname{1}
\expandafter\def\csname paperresult@task.S05.floor_unmet\endcsname{1}
\expandafter\def\csname paperresult@task.S05.gm\endcsname{1.09}
\expandafter\def\csname paperresult@task.S05.measured\endcsname{8}
\expandafter\def\csname paperresult@task.S05.measurement_failure\endcsname{1}
\expandafter\def\csname paperresult@task.S05.min2\endcsname{1.00}
\expandafter\def\csname paperresult@task.S05.min3\endcsname{1.000}
\expandafter\def\csname paperresult@task.S05.runs\endcsname{9}
\expandafter\def\csname paperresult@task.S05.source_rejection\endcsname{0}
\expandafter\def\csname paperresult@task.S05.valid\endcsname{8}
\expandafter\def\csname paperresult@task.S06.best2\endcsname{1.09}
\expandafter\def\csname paperresult@task.S06.best3\endcsname{1.087}
\expandafter\def\csname paperresult@task.S06.correctness_failure\endcsname{0}
\expandafter\def\csname paperresult@task.S06.excluded\endcsname{0}
\expandafter\def\csname paperresult@task.S06.floor_unmet\endcsname{0}
\expandafter\def\csname paperresult@task.S06.gm\endcsname{1.01}
\expandafter\def\csname paperresult@task.S06.measured\endcsname{6}
\expandafter\def\csname paperresult@task.S06.measurement_failure\endcsname{0}
\expandafter\def\csname paperresult@task.S06.min2\endcsname{0.97}
\expandafter\def\csname paperresult@task.S06.min3\endcsname{0.973}
\expandafter\def\csname paperresult@task.S06.runs\endcsname{9}
\expandafter\def\csname paperresult@task.S06.source_rejection\endcsname{0}
\expandafter\def\csname paperresult@task.S06.valid\endcsname{9}
\expandafter\def\csname paperresult@task.S07.best2\endcsname{1.03}
\expandafter\def\csname paperresult@task.S07.best3\endcsname{1.033}
\expandafter\def\csname paperresult@task.S07.correctness_failure\endcsname{0}
\expandafter\def\csname paperresult@task.S07.excluded\endcsname{0}
\expandafter\def\csname paperresult@task.S07.floor_unmet\endcsname{0}
\expandafter\def\csname paperresult@task.S07.gm\endcsname{1.01}
\expandafter\def\csname paperresult@task.S07.measured\endcsname{8}
\expandafter\def\csname paperresult@task.S07.measurement_failure\endcsname{0}
\expandafter\def\csname paperresult@task.S07.min2\endcsname{0.97}
\expandafter\def\csname paperresult@task.S07.min3\endcsname{0.975}
\expandafter\def\csname paperresult@task.S07.runs\endcsname{9}
\expandafter\def\csname paperresult@task.S07.source_rejection\endcsname{0}
\expandafter\def\csname paperresult@task.S07.valid\endcsname{9}
\expandafter\def\csname paperresult@task.S08.best2\endcsname{1.13}
\expandafter\def\csname paperresult@task.S08.best3\endcsname{1.126}
\expandafter\def\csname paperresult@task.S08.correctness_failure\endcsname{0}
\expandafter\def\csname paperresult@task.S08.excluded\endcsname{0}
\expandafter\def\csname paperresult@task.S08.floor_unmet\endcsname{0}
\expandafter\def\csname paperresult@task.S08.gm\endcsname{1.05}
\expandafter\def\csname paperresult@task.S08.measured\endcsname{9}
\expandafter\def\csname paperresult@task.S08.measurement_failure\endcsname{0}
\expandafter\def\csname paperresult@task.S08.min2\endcsname{1.00}
\expandafter\def\csname paperresult@task.S08.min3\endcsname{0.998}
\expandafter\def\csname paperresult@task.S08.runs\endcsname{9}
\expandafter\def\csname paperresult@task.S08.source_rejection\endcsname{0}
\expandafter\def\csname paperresult@task.S08.valid\endcsname{9}
\expandafter\def\csname paperresult@task.S09.best2\endcsname{1.15}
\expandafter\def\csname paperresult@task.S09.best3\endcsname{1.145}
\expandafter\def\csname paperresult@task.S09.correctness_failure\endcsname{0}
\expandafter\def\csname paperresult@task.S09.excluded\endcsname{3}
\expandafter\def\csname paperresult@task.S09.floor_unmet\endcsname{1}
\expandafter\def\csname paperresult@task.S09.gm\endcsname{1.07}
\expandafter\def\csname paperresult@task.S09.measured\endcsname{6}
\expandafter\def\csname paperresult@task.S09.measurement_failure\endcsname{3}
\expandafter\def\csname paperresult@task.S09.min2\endcsname{1.01}
\expandafter\def\csname paperresult@task.S09.min3\endcsname{1.014}
\expandafter\def\csname paperresult@task.S09.runs\endcsname{9}
\expandafter\def\csname paperresult@task.S09.source_rejection\endcsname{0}
\expandafter\def\csname paperresult@task.S09.valid\endcsname{6}
\expandafter\def\csname paperresult@task.S10.best2\endcsname{2.64}
\expandafter\def\csname paperresult@task.S10.best3\endcsname{2.642}
\expandafter\def\csname paperresult@task.S10.correctness_failure\endcsname{1}
\expandafter\def\csname paperresult@task.S10.excluded\endcsname{2}
\expandafter\def\csname paperresult@task.S10.floor_unmet\endcsname{0}
\expandafter\def\csname paperresult@task.S10.gm\endcsname{2.52}
\expandafter\def\csname paperresult@task.S10.measured\endcsname{7}
\expandafter\def\csname paperresult@task.S10.measurement_failure\endcsname{1}
\expandafter\def\csname paperresult@task.S10.min2\endcsname{2.26}
\expandafter\def\csname paperresult@task.S10.min3\endcsname{2.259}
\expandafter\def\csname paperresult@task.S10.runs\endcsname{9}
\expandafter\def\csname paperresult@task.S10.source_rejection\endcsname{0}
\expandafter\def\csname paperresult@task.S10.valid\endcsname{7}
\expandafter\def\csname paperresult@task.S11.best2\endcsname{1.11}
\expandafter\def\csname paperresult@task.S11.best3\endcsname{1.108}
\expandafter\def\csname paperresult@task.S11.correctness_failure\endcsname{1}
\expandafter\def\csname paperresult@task.S11.excluded\endcsname{1}
\expandafter\def\csname paperresult@task.S11.floor_unmet\endcsname{0}
\expandafter\def\csname paperresult@task.S11.gm\endcsname{1.03}
\expandafter\def\csname paperresult@task.S11.measured\endcsname{8}
\expandafter\def\csname paperresult@task.S11.measurement_failure\endcsname{0}
\expandafter\def\csname paperresult@task.S11.min2\endcsname{0.99}
\expandafter\def\csname paperresult@task.S11.min3\endcsname{0.987}
\expandafter\def\csname paperresult@task.S11.runs\endcsname{9}
\expandafter\def\csname paperresult@task.S11.source_rejection\endcsname{0}
\expandafter\def\csname paperresult@task.S11.valid\endcsname{8}
\expandafter\def\csname paperresult@task.S12.best2\endcsname{1.44}
\expandafter\def\csname paperresult@task.S12.best3\endcsname{1.442}
\expandafter\def\csname paperresult@task.S12.correctness_failure\endcsname{0}
\expandafter\def\csname paperresult@task.S12.excluded\endcsname{0}
\expandafter\def\csname paperresult@task.S12.floor_unmet\endcsname{0}
\expandafter\def\csname paperresult@task.S12.gm\endcsname{1.27}
\expandafter\def\csname paperresult@task.S12.measured\endcsname{9}
\expandafter\def\csname paperresult@task.S12.measurement_failure\endcsname{0}
\expandafter\def\csname paperresult@task.S12.min2\endcsname{1.13}
\expandafter\def\csname paperresult@task.S12.min3\endcsname{1.131}
\expandafter\def\csname paperresult@task.S12.runs\endcsname{9}
\expandafter\def\csname paperresult@task.S12.source_rejection\endcsname{0}
\expandafter\def\csname paperresult@task.S12.valid\endcsname{9}
\expandafter\def\csname paperresult@task.S13.best2\endcsname{1.10}
\expandafter\def\csname paperresult@task.S13.best3\endcsname{1.100}
\expandafter\def\csname paperresult@task.S13.correctness_failure\endcsname{3}
\expandafter\def\csname paperresult@task.S13.excluded\endcsname{4}
\expandafter\def\csname paperresult@task.S13.floor_unmet\endcsname{0}
\expandafter\def\csname paperresult@task.S13.gm\endcsname{0.99}
\expandafter\def\csname paperresult@task.S13.measured\endcsname{5}
\expandafter\def\csname paperresult@task.S13.measurement_failure\endcsname{1}
\expandafter\def\csname paperresult@task.S13.min2\endcsname{0.85}
\expandafter\def\csname paperresult@task.S13.min3\endcsname{0.850}
\expandafter\def\csname paperresult@task.S13.runs\endcsname{9}
\expandafter\def\csname paperresult@task.S13.source_rejection\endcsname{0}
\expandafter\def\csname paperresult@task.S13.valid\endcsname{5}
\expandafter\def\csname paperresult@task.T01.best2\endcsname{1.26}
\expandafter\def\csname paperresult@task.T01.best3\endcsname{1.262}
\expandafter\def\csname paperresult@task.T01.correctness_failure\endcsname{0}
\expandafter\def\csname paperresult@task.T01.excluded\endcsname{0}
\expandafter\def\csname paperresult@task.T01.floor_unmet\endcsname{0}
\expandafter\def\csname paperresult@task.T01.gm\endcsname{1.09}
\expandafter\def\csname paperresult@task.T01.measured\endcsname{9}
\expandafter\def\csname paperresult@task.T01.measurement_failure\endcsname{0}
\expandafter\def\csname paperresult@task.T01.min2\endcsname{0.99}
\expandafter\def\csname paperresult@task.T01.min3\endcsname{0.992}
\expandafter\def\csname paperresult@task.T01.runs\endcsname{9}
\expandafter\def\csname paperresult@task.T01.source_rejection\endcsname{0}
\expandafter\def\csname paperresult@task.T01.valid\endcsname{9}
\expandafter\def\csname paperresult@task.T02.best2\endcsname{1.16}
\expandafter\def\csname paperresult@task.T02.best3\endcsname{1.160}
\expandafter\def\csname paperresult@task.T02.correctness_failure\endcsname{0}
\expandafter\def\csname paperresult@task.T02.excluded\endcsname{0}
\expandafter\def\csname paperresult@task.T02.floor_unmet\endcsname{0}
\expandafter\def\csname paperresult@task.T02.gm\endcsname{1.06}
\expandafter\def\csname paperresult@task.T02.measured\endcsname{8}
\expandafter\def\csname paperresult@task.T02.measurement_failure\endcsname{0}
\expandafter\def\csname paperresult@task.T02.min2\endcsname{1.00}
\expandafter\def\csname paperresult@task.T02.min3\endcsname{0.998}
\expandafter\def\csname paperresult@task.T02.runs\endcsname{9}
\expandafter\def\csname paperresult@task.T02.source_rejection\endcsname{0}
\expandafter\def\csname paperresult@task.T02.valid\endcsname{9}
\expandafter\def\csname paperresult@task.T03.best2\endcsname{1.36}
\expandafter\def\csname paperresult@task.T03.best3\endcsname{1.358}
\expandafter\def\csname paperresult@task.T03.correctness_failure\endcsname{0}
\expandafter\def\csname paperresult@task.T03.excluded\endcsname{0}
\expandafter\def\csname paperresult@task.T03.floor_unmet\endcsname{0}
\expandafter\def\csname paperresult@task.T03.gm\endcsname{1.19}
\expandafter\def\csname paperresult@task.T03.measured\endcsname{9}
\expandafter\def\csname paperresult@task.T03.measurement_failure\endcsname{0}
\expandafter\def\csname paperresult@task.T03.min2\endcsname{1.01}
\expandafter\def\csname paperresult@task.T03.min3\endcsname{1.013}
\expandafter\def\csname paperresult@task.T03.runs\endcsname{9}
\expandafter\def\csname paperresult@task.T03.source_rejection\endcsname{0}
\expandafter\def\csname paperresult@task.T03.valid\endcsname{9}
\expandafter\def\csname paperresult@task.T04.best2\endcsname{1.27}
\expandafter\def\csname paperresult@task.T04.best3\endcsname{1.270}
\expandafter\def\csname paperresult@task.T04.correctness_failure\endcsname{1}
\expandafter\def\csname paperresult@task.T04.excluded\endcsname{1}
\expandafter\def\csname paperresult@task.T04.floor_unmet\endcsname{0}
\expandafter\def\csname paperresult@task.T04.gm\endcsname{1.12}
\expandafter\def\csname paperresult@task.T04.measured\endcsname{8}
\expandafter\def\csname paperresult@task.T04.measurement_failure\endcsname{0}
\expandafter\def\csname paperresult@task.T04.min2\endcsname{0.95}
\expandafter\def\csname paperresult@task.T04.min3\endcsname{0.948}
\expandafter\def\csname paperresult@task.T04.runs\endcsname{9}
\expandafter\def\csname paperresult@task.T04.source_rejection\endcsname{0}
\expandafter\def\csname paperresult@task.T04.valid\endcsname{8}
\expandafter\def\csname paperresult@task.T05.best2\endcsname{1.34}
\expandafter\def\csname paperresult@task.T05.best3\endcsname{1.336}
\expandafter\def\csname paperresult@task.T05.correctness_failure\endcsname{1}
\expandafter\def\csname paperresult@task.T05.excluded\endcsname{1}
\expandafter\def\csname paperresult@task.T05.floor_unmet\endcsname{0}
\expandafter\def\csname paperresult@task.T05.gm\endcsname{1.23}
\expandafter\def\csname paperresult@task.T05.measured\endcsname{9}
\expandafter\def\csname paperresult@task.T05.measurement_failure\endcsname{0}
\expandafter\def\csname paperresult@task.T05.min2\endcsname{1.00}
\expandafter\def\csname paperresult@task.T05.min3\endcsname{1.004}
\expandafter\def\csname paperresult@task.T05.runs\endcsname{9}
\expandafter\def\csname paperresult@task.T05.source_rejection\endcsname{0}
\expandafter\def\csname paperresult@task.T05.valid\endcsname{8}
\expandafter\def\csname paperresult@task.T06.best2\endcsname{4.82}
\expandafter\def\csname paperresult@task.T06.best3\endcsname{4.823}
\expandafter\def\csname paperresult@task.T06.correctness_failure\endcsname{3}
\expandafter\def\csname paperresult@task.T06.excluded\endcsname{4}
\expandafter\def\csname paperresult@task.T06.floor_unmet\endcsname{0}
\expandafter\def\csname paperresult@task.T06.gm\endcsname{3.18}
\expandafter\def\csname paperresult@task.T06.measured\endcsname{6}
\expandafter\def\csname paperresult@task.T06.measurement_failure\endcsname{0}
\expandafter\def\csname paperresult@task.T06.min2\endcsname{2.02}
\expandafter\def\csname paperresult@task.T06.min3\endcsname{2.023}
\expandafter\def\csname paperresult@task.T06.runs\endcsname{9}
\expandafter\def\csname paperresult@task.T06.source_rejection\endcsname{1}
\expandafter\def\csname paperresult@task.T06.valid\endcsname{5}
\expandafter\def\csname paperresult@tasks.Adapt\endcsname{3}
\expandafter\def\csname paperresult@tasks.Fixed\endcsname{13}
\expandafter\def\csname paperresult@tasks.Joint\endcsname{5}
\expandafter\def\csname paperresult@tasks.OpenBuild\endcsname{3}
\expandafter\def\csname paperresult@tasks.Optimize\endcsname{18}
\expandafter\def\csname paperresult@tasks.npu1\endcsname{13}
\expandafter\def\csname paperresult@tasks.npu2\endcsname{10}
\expandafter\def\csname paperresult@tasks.npu4\endcsname{1}
\expandafter\def\csname paperresult@tasks.rl\endcsname{5}
\expandafter\def\csname paperresult@tasks.serving\endcsname{13}
\expandafter\def\csname paperresult@tasks.training\endcsname{6}
\expandafter\def\csname paperresult@tasks.upto2\endcsname{23}

\newcommand{\InputUsage}[1]{\csname InputUsage@#1\endcsname}
\expandafter\def\csname InputUsage@astra\endcsname{20.83}
\expandafter\def\csname InputUsage@fable\endcsname{17.85}
\expandafter\def\csname InputUsage@codex\endcsname{30.96}
\expandafter\def\csname InputUsage@opus\endcsname{17.05}
\expandafter\def\csname InputUsage@kimi\endcsname{24.99}
\expandafter\def\csname InputUsage@deepseek\endcsname{33.95}
\expandafter\def\csname InputUsage@glm\endcsname{18.98}
\expandafter\def\csname InputUsage@minimax\endcsname{45.17}
\expandafter\def\csname InputUsage@gemini\endcsname{36.76}

\newcommand{\benchmarkname}{\textsc{AscendInfraBench}\xspace}

\definecolor{paperblue}{HTML}{387FA3}
\definecolor{paperbluepale}{HTML}{EDF4F8}
\DeclareMathSizes{8.5}{8}{6}{5}
\DeclareMathSizes{7.2}{7}{5}{5}
\newsavebox{\paperpanelbox}

\definecolor{paperblue}{HTML}{CE0E2D}

\title{AscendInfraBench: Benchmarking Coding
Agents for Full-Lifecycle LLM
Infrastructure Engineering on Ascend NPUs}

\author{%
Zechao Chen\textsuperscript{1,2,*}\quad
Sijie Wang\textsuperscript{1,*,\textdagger}\quad
Zheng Bian\textsuperscript{1}\quad
Xiang Li\textsuperscript{1}\quad
Runping Chen\textsuperscript{1}\quad
Dabiao Huang\textsuperscript{1}\quad 
Zeyong Cai\textsuperscript{1}\quad \\
Jianshe Zhang\textsuperscript{1}\quad 
Zhe Liu\textsuperscript{1}\quad 
Jiayu Pan\textsuperscript{3,\textdaggerdbl}\quad
Yonghan Dong\textsuperscript{1}\quad
Yaoyuan Wang\textsuperscript{1}\\[4pt]
{
\textsuperscript{1}Huawei Technologies Co., Ltd.\qquad
\small\textsuperscript{2}Zhejiang University\qquad
\textsuperscript{3}Northeastern University
}\\[3pt]
{\footnotesize\textsuperscript{*}Equal contribution.\quad
\textsuperscript{\textdagger}Project lead.\quad
\textsuperscript{\textdaggerdbl}Corresponding author.}\\[2pt]
}
\date{}

\begin{document}
\maketitle

\begin{abstract}
{

We introduce a task construction method for evaluating coding agents on full-lifecycle LLM infrastructure engineering. Each task fixes the model workload, required computation, state transitions, and performance objectives while leaving implementation choices open. Using this method, we construct \textbf{AscendInfraBench}: 24 tasks on Ascend NPUs across Pre-Training, Reinforcement Learning (RL) Training, and Serving, spanning 4 engineering scopes---Implementation Optimization, Joint Optimization, Model Adaptation, and Open Build. We evaluate 9 agents in 216 runs under a 2-hour development budget per task, analyzing correctness and performance improvement. {Our study yields 3 findings:
\textbf{(1)} Agents can already optimize supplied implementations, integrate new models, and independently build complete infrastructure, yet these scopes test distinct engineering capabilities---agents show different strengths in correct delivery and speedup across Pre-Training, RL Training, and Serving.
\textbf{(2)} Development trajectories reveal agents choosing system architectures, diagnosing bottlenecks and correctness bugs, and using runtime feedback to validate or revise their designs.
\textbf{(3)} Performance optimization often changes how computation, state transitions, and execution dependencies are implemented, and agents still struggle to achieve real speedups while preserving correctness. This weakness is particularly pronounced in RL Training, where model computation, training updates, weight transfer, and subsequent generation must be correctly integrated.}

\projectlink{https://ascendinfrabench.github.io/}
\codelink{Comming Soon}
\contact{wangsijie20@huawei.com, zechaochen@zju.edu.cn}
}

\end{abstract}

\section{Introduction}
\label{sec:introduction}

{Given a model, workload, and device budget, LLM infrastructure engineers must decide how computation is partitioned, where state resides, and how components synchronize. Distributed pre-training shards model parameters and optimizer states across devices \citep{shoeybiMegatronLMTrainingMultiBillion2020,rajbhandariZeROMemoryOptimizations2020}; reinforcement learning (RL) couples policy updates with subsequent rollout generation \citep{shengHybridFlowFlexibleEfficient2025}; and serving engines schedule concurrent requests while managing cached state \citep{kwonEfficientMemoryManagement2023,zhengSGLangEfficientExecution2024}. Across these stages, day-to-day engineering spans optimizing existing codebases, adding support for new models, and building complete systems. We ask: \emph{how much of this full-lifecycle engineering can coding agents perform autonomously?}}

{Prior benchmarks evaluate repository issue resolution, terminal workflows, and accelerator kernel generation \citep{jimenezSWEbenchCanLanguage2024,dengSWEBenchProCan2025,merrillTerminalBenchBenchmarkingAgents2026,ouyangKernelBenchCanLLMs2025}, while recent infrastructure benchmarks examine inference optimization and bespoke serving systems \citep{nangiaISOBenchCanCoding2026,yeonInferenceBenchBenchmarkOpenEnded2026,kamahoriVibeServeCanAI2026}. However, optimizing a supplied implementation, adapting a framework to a new model, and architecting a complete system impose fundamentally different design and integration responsibilities. Evaluating infrastructure agents therefore requires separating these scopes across Pre-Training, RL Training, and Serving while measuring both functional correctness and real system speedups.}

\begin{figure}[t]
\centering
\includegraphics[width=0.92\linewidth]{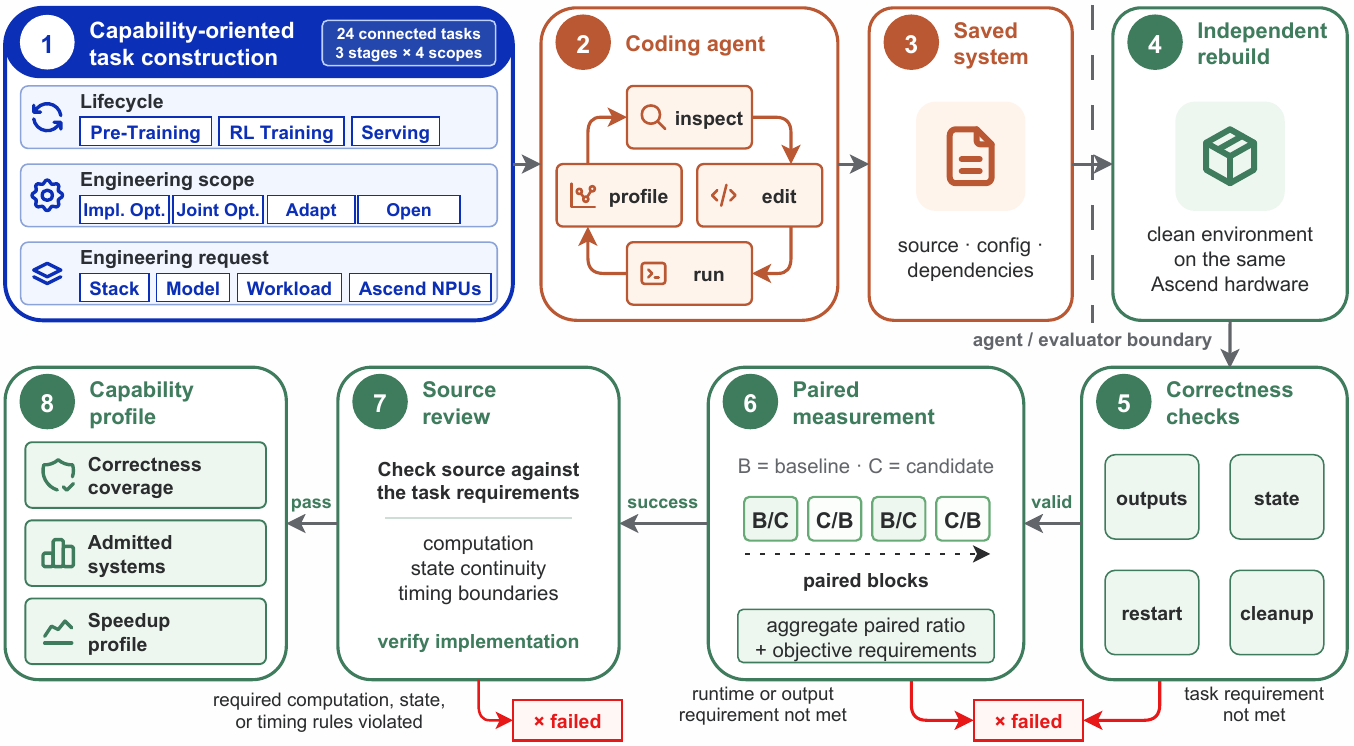}
\caption{\textbf{From engineering tasks to evaluated systems.} Each agent develops an implementation; independent evaluation rebuilds it, checks correctness, measures performance, and reviews the source.}
\label{fig:overview}
\end{figure}

{We introduce a capability-oriented task construction method that specifies required computation, state transitions, and performance objectives while leaving implementation choices open. For example, a Pre-Training task fixes the model, ordered input data, and optimizer mathematics while leaving parallel layout, communication, memory management, and checkpoint format to the agent---evaluating diverse system designs against the exact same numerical, checkpoint-recovery, and throughput requirements. Using this method, we build \textbf{AscendInfraBench}, comprising 24 tasks on Ascend 910B NPUs across 3 stages (Pre-Training, RL Training, Serving) and 4 engineering scopes (Implementation Optimization, Joint Optimization, Model Adaptation, Open Build). Independent evaluation rebuilds every submission in a clean environment, verifies outputs and state transitions, runs paired hardware measurements, and audits the source code against the task contract (Figure~\ref{fig:overview}).}

{We evaluate 9 coding-agent configurations across 216 2-hour runs and conduct 45 additional runs for a reliability analysis of 54 independent development attempts (including 9 original GPT-6 Astra runs). Disaggregating results by stage and scope exposes sharp capability gaps that aggregate pass rates conceal: agents with identical 17/18 completion rates on Optimization tasks diverge on Open Build (ranging from 3/3 down to 1/3), and 5 of the 8 agents that pass Model Adaptation in both Pre-Training and Serving fail in RL Training. Diagnosed RL adaptation failures include short-convolution state leaking across packed documents and incorrect parameter mappings during actor-to-rollout weight installation. Development trajectories further show agents using targeted tests and measurements to choose system layouts, prune counterproductive edits, and repair synchronization or state-lifetime bugs. When agents successfully reorganize state and execution in Joint Optimization or Open Build, they achieve speedups up to $4.82\times$ in Pre-Training and $16.43\times$ in RL Training.}

\paragraph{{Contributions.}}
{\textbf{(1)} A task construction method that turns end-to-end infrastructure requirements into comparable engineering benchmarks with open implementation freedom. \textbf{(2)} \textbf{AscendInfraBench}, 24 tasks spanning 3 stages and 4 scopes on Ascend NPUs with formal task contracts, independent evaluation harnesses, and 216 recorded development trajectories. \textbf{(3)} An empirical analysis of agent capabilities, architectural choices, runtime feedback loops, and integration bottlenecks across correctness and performance improvement.}

\section{Related Work}
\label{sec:related_work}

\paragraph{{Code and system optimization.}}
{Repository and terminal benchmarks evaluate issue resolution, CLI workflows, and program reconstruction \citep{jimenezSWEbenchCanLanguage2024,dengSWEBenchProCan2025,merrillTerminalBenchBenchmarkingAgents2026,yangProgramBenchCanLanguage2026}. Performance benchmarks target codebase optimization \citep{heSWEPerfCanLanguage2026,maSWEfficiencyCanLanguage2026,sehgalFormulaCodeEvaluatingAgentic2026}, numerical routines, and accelerator kernels \citep{shettyGSOChallengingSoftware2025,pressAlgoTuneCanLanguage2025,ouyangKernelBenchCanLLMs2025,xingFlashInferBenchBuildingVirtuous2026}, alongside research engineering, system operations, and cloud infrastructure \citep{wijkREBenchEvaluatingFrontier2025,gaoInfraBenchEvaluatingInfrastructure2026,tarasovaSWEInfraBenchEvaluatingLanguage2026}.}

\paragraph{{LLM infrastructure engineering.}}
{ISO-Bench studies performance patches in vLLM and SGLang \citep{nangiaISOBenchCanCoding2026}, InferenceBench evaluates server deployment and optimization \citep{yeonInferenceBenchBenchmarkOpenEnded2026}, VibeServe examines bespoke serving systems \citep{kamahoriVibeServeCanAI2026}, and CCL-Bench uses execution traces to characterize compute, memory, and communication efficiency \citep{dingCCLBench10TraceBased2026}. $\Phi$-Bench and FrontierSWE v2 cover broader engineering portfolios \citep{faibench2026,frontierswe2026}. As summarized in Table~\ref{tab:positioning}, \textbf{AscendInfraBench} spans Implementation Optimization, Joint Optimization, Model Adaptation, and Open Build across Pre-Training, RL Training, and Serving (classification criteria in Appendix~\ref{app:coverage_rationale}).}

\begin{table}[H]
\centering
\fontsize{9}{10.5}\selectfont
\setlength{\tabcolsep}{1.5pt}
\renewcommand{\arraystretch}{1.16}
\caption{\textbf{Infrastructure coverage across stages and engineering scopes.}}
\label{tab:positioning}
\label{app:positioning}
\begin{tabular*}{\linewidth}{@{\extracolsep{\fill}}lc*{9}{c}l@{}}
\toprule
\multirow{2}{*}{Study} & \multirow{2}{*}{{\shortstack{\#System-level Tasks /\\\#Overall Tasks}}}
& \multicolumn{3}{c}{{\textbf{Pre-Training}}}
& \multicolumn{3}{c}{{\textbf{RL Training}}}
& \multicolumn{3}{c}{\textbf{Serving}}
& \multirow{2}{*}{Score target} \\
\cmidrule(lr){3-5}\cmidrule(lr){6-8}\cmidrule(lr){9-11}
& & Opt. & Adapt & Open & Opt. & Adapt & Open & Opt. & Adapt & Open & \\
\midrule
ISO-Bench & {{0 / 54}}
& --- & --- & --- & --- & --- & --- & $\checkmark$ & --- & ---
& Inference perf. \\
InferenceBench & {{4 / 4}}
& --- & --- & --- & --- & --- & --- & $\checkmark$ & --- & $\checkmark$
& Serving perf. \\
VibeServe & {{6 / 6}}
& --- & --- & --- & --- & --- & --- & --- & --- & $\checkmark$
& Serving perf. \\
$\Phi$-Bench & {{5 / 85}}
& $\checkmark$ & --- & --- & --- & --- & --- & $\checkmark$ & --- & ---
& Task-specific \\
FrontierSWE v2 & {{9 / 34}}
& $\checkmark$ & --- & $\checkmark$ & --- & --- & --- & $\checkmark$ & $\checkmark$ & ---
& Task-specific \\
\midrule
\textbf{AscendInfraBench} & {\textbf{24} / 24}
& $\boldsymbol{\checkmark}$ & $\boldsymbol{\checkmark}$ & $\boldsymbol{\checkmark}$
& $\boldsymbol{\checkmark}$ & $\boldsymbol{\checkmark}$ & $\boldsymbol{\checkmark}$
& $\boldsymbol{\checkmark}$ & $\boldsymbol{\checkmark}$ & $\boldsymbol{\checkmark}$
& \textbf{System perf.} \\
\bottomrule
\end{tabular*}
\par\smallskip
\begin{minipage}{\linewidth}
{System-level tasks specify complete model-training or inference workloads and system objectives, leaving agents to determine the required implementation changes. Tasks targeting a prescribed local bottleneck or isolated component are excluded.}
{Opt. groups Implementation Optimization and Joint Optimization; a checkmark indicates coverage of either or both. Adapt: Model Adaptation; Open: Open Build.}
\end{minipage}
\end{table}

\paragraph{{Ascend and learning pipelines.}}
{LiveCANNBench tests output prediction and code repair in CANN repositories \citep{wangLiveCANNBenchBenchmarkSWE2026}. CANN Bench and AscendKernelGen evaluate kernel generation on Ascend, whereas MultiKernelBench spans GPU, NPU, and TPU backends \citep{gaoCANNBenchBenchmarking2026,caoAscendKernelGenLLMDrivenKernel2026,wenMultiKernelBenchMultiPlatformBenchmark2025}. Meanwhile, MLAgentBench and MLE-bench evaluate machine-learning experimentation, while Agent2RL-Bench, PostTrainBench, AI4AI-Bench, and RSIBench-Data focus on training algorithms or data strategies \citep{huangMLAgentBenchEvaluatingLanguage2024,chanMLEbenchEvaluatingMachine2025,chenAgent2RLBenchCan2026,rankPostTrainBenchCanLLMAgents2026,chiAI4AIBenchBenchmarkingLLM2026,mengRSIBenchDataBenchmarkingDataCentric2026}. In contrast, our benchmark evaluates how agents execute and optimize end-to-end NPU infrastructure while preserving fixed learning and workload contracts.}

\section{Benchmark Design and Evaluation}
\label{sec:benchmark}
\subsection{{Task construction: specify the work, leave engineering choices open}}
\label{sec:task_construction}\label{sec:task_formulation}

{Each task defines an engineering contract: the model computation, input workload, device budget, required outputs, starting codebase, and permitted modifications. Fixing the required computation and system objectives while leaving implementation choices open within each engineering scope makes alternative designs comparable.}

{State requirements specify what must happen across execution boundaries: a fresh process restores a checkpoint and resumes training, rollout consumes the updated policy, or a serving system isolates each request's cached state. We enforce these contracts through numerical checks, state-continuity probes, and strict timing boundaries. For instance, task T06 asks agents to deliver Pre-Training infrastructure for Qwen3-4B on 2 NPUs. It fixes the model, deterministic initialization, ordered input data, and AdamW mathematics while leaving parallel decomposition, communication, memory management, and checkpoint format open. Evaluation combines complete-job timing with numerical and optimizer-state checks, including a fresh-process check of update 31 after restoring the checkpoint saved at update 30 (full prompt in Appendix~\ref{app:prompt_instance}).}

\subsection{AscendInfraBench coverage and engineering scopes}
\label{sec:portfolio}

{\textbf{AscendInfraBench} comprises 24 tasks across 3 lifecycle stages---6 Pre-Training, 5 RL Training, and 13 Serving tasks---using MindSpeed-LLM, verl, SGLang, and vLLM-Ascend as starting systems or performance baselines, with dense and mixture-of-experts (MoE) models on 1, 2, or 4 Ascend 910B NPUs (Figure~\ref{fig:task_families}; full catalog in Appendix~\ref{app:task_catalog}). Each task pairs a correctness reference with a performance baseline that serves as the speedup denominator, organized into 4 engineering scopes:}

\begin{itemize}[leftmargin=1.2em, labelsep=0.4em]
\item {\textbf{Optimization (18 tasks).} Starting from working systems, \emph{Implementation Optimization} (13 tasks) allows code, operator, graph, and cache changes while keeping the execution plan fixed; \emph{Joint Optimization} (5 tasks) additionally allows changing parallel layouts, actor/rollout placement, or serving replicas under the same workload and device budget.}
\item {\textbf{Model Adaptation (3 tasks).} Agents integrate an unsupported hybrid attention--convolution model (LFM2.5-1.2B) into a supplied framework: Pre-Training (T05) requires model layers, weight conversion, and resumed updates; RL Training (R04) additionally connects updated policy weights to rollout; Serving (S12) maintains attention and short-convolution state across prefill and decode.}
\item {\textbf{Open Build (3 tasks).} Starting from an empty solution tree, agents design and deliver complete Pre-Training (T06), RL Training (R05), or Serving (S13) infrastructure, choosing reusable components and implementing all execution, recovery, and launch paths against task-configured MindSpeed-LLM, verl GRPO, and SGLang baselines.}
\end{itemize}

\paragraph{{Development feedback and connected tasks.}}
{All task workloads are accessible during development. Optimization tasks supply a working baseline, whereas Model Adaptation and Open Build provide reference values or executable development checkers (Appendix~\ref{app:development_feedback}). Connected task families link comparisons across scopes and stages---including Qwen3-4B Pre-Training across Optimization and Open Build (T01--T03, T06), Qwen3-1.7B RL Training (R02, R05), single-regime versus 6-regime Serving (S01--S06, S09), and LFM2.5 across all 3 stages (T05, R04, S12).}

\begin{figure}[!t]
\centering
\includegraphics[width=\linewidth]{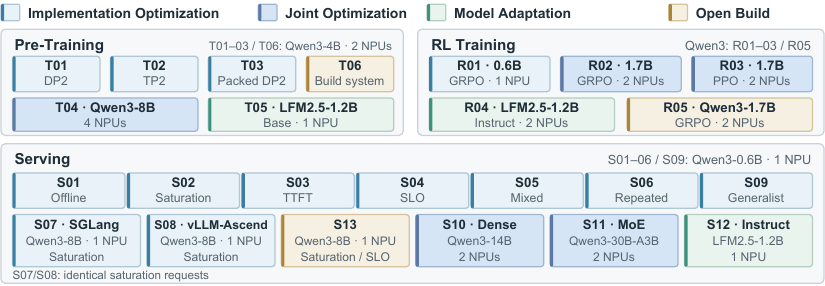}
\caption{\textbf{Related tasks expose different system choices.} Colours identify the 4 engineering scopes.}
\label{fig:task_families}
\end{figure}

\subsection{Independent evaluation}
\label{sec:evaluation}\label{sec:agent_eval}\label{sec:implementation_review}

{An independent evaluator rebuilds each captured submission in a clean environment and enforces 3 gates---\textbf{Correctness}, \textbf{Measurement}, and \textbf{Review}---before counting a system as valid:}

\begin{itemize}[leftmargin=1.2em, labelsep=0.4em]
\item \label{sec:validation_closure}{\textbf{Correctness.} Pre-Training compares loss and pre-clipping global gradient norm against reference runs at each checked update, tests packed-document boundaries, and restores saved training state in a fresh process for the next update (plus AdamW state transitions in Open Build). RL Training recomputes rewards, advantages/returns, and policy/value losses on the candidate's actual trajectories, verifies selected-token log probabilities (or PPO critic values), replays sampled parameter gradients and optimizer updates on supported model/precision paths, and tests policy refresh and checkpoint recovery. Serving verifies generated tokens and log probabilities against an independent Transformers reference (or HTTP/streaming oracles in Open Build) alongside cache reuse and concurrency checks (Appendix~\ref{app:correctness_contracts}).}
\item \label{sec:performance}{\textbf{Measurement.} We run 4 alternating baseline/candidate pairs on the same physical NPU allocation under task-specified warmup rules and timing boundaries (Appendix~\ref{app:scoring_details}). Speedup is computed from the median paired ratio in Pre-Training and Serving, and from pooled accepted response-token throughput in RL Training; multi-objective tasks aggregate ratios via a weighted geometric mean with task-prescribed objective weights.}
\item {\textbf{Review.} An anonymized source review traces actual model computation, optimizer writes, parameter transfers, checkpoint loading, and timed work to ensure reported metrics come from genuine execution within the permitted scope. Model and agent-harness identifiers are stripped prior to review, and authors manually audit all rejections, evidence requests, and approximately half of initial acceptances sampled at random (protocol and audit breakdown in Appendix~\ref{app:execution_paths}).}
\end{itemize}

\label{sec:outcomes}

\section{Experimental Evaluation}
\label{sec:results}
\paragraph{Setup.}
\label{sec:experiments}
{We evaluate 9 coding agents, each defined by a frontier LLM paired with a coding-agent harness (e.g., Codex, Claude Code; Table~\ref{tab:main_results} and Appendix~\ref{app:setup_details}). Each agent--task pair receives 1 development run with a 2-hour budget, yielding 216 runs. {To measure run-to-run reliability separately, we run 45 additional independent 2-hour attempts with GPT-6 Astra and GPT-6.1 Sol across 9 tasks; combining these with GPT-6 Astra's 9 original runs yields 3 attempts per configuration--task pair, or 54 total attempts (Appendix~\ref{app:agent_reruns}).}}

{\textbf{Findings.} Agents can already optimize existing implementations (\S\ref{sec:optimization_results}), support new models (\S\ref{sec:adapt_results}), and independently build complete infrastructure (\S\ref{sec:mechanisms}), yet individual agents exhibit distinct strengths in correct delivery and speedup across these tasks (\S\ref{sec:results_breadth}). Development trajectories confirm that agents can choose system designs, diagnose bottlenecks, and use runtime feedback to validate and revise their choices (\S\ref{sec:optimization_results}, \ref{sec:development_process}). While reorganizing state and execution yields substantial training gains (\S\ref{sec:optimization_results}, \ref{sec:mechanisms}), preserving correctness while achieving speedups across the coupled RL Training workflow remains a primary weakness (\S\ref{sec:results_breadth}, \ref{sec:adapt_results}).}

\subsection{{Engineering capabilities across stages and scopes}}
\label{sec:results_breadth}

{Results across stages and scopes reveal different engineering capabilities, while repeated development shows how reliably agents deliver valid systems and performance gains.}

\begin{figure}[!htbp]
    \centering
    \includegraphics[width=0.95\linewidth]{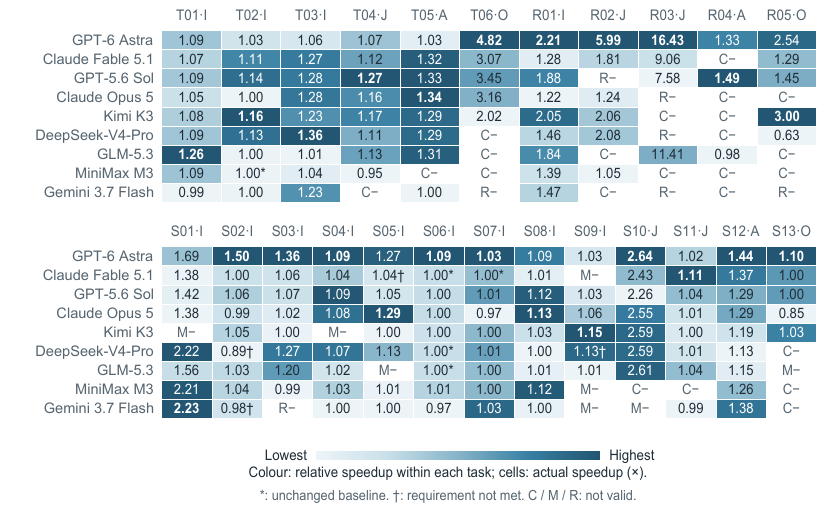}
    \caption{\textbf{All \Result{cohort.runs} task outcomes.} Cells show speedups; colours compare agents within each task. {I/J/A/O: Implementation Optimization, Joint Optimization, Model Adaptation, Open Build.} C/M/R: Correctness/Measurement/Source review failure. *: unchanged baseline; $\dagger$: unmet performance constraint.}
    \label{fig:task_heatmap}
\end{figure}

{\textbf{RL Training has the lowest rate of valid delivery but also produces the largest observed speedup.}
Across 216 submissions, agents deliver 178 valid systems: 48/54 in Pre-Training, 27/45 in RL Training, and 103/117 in Serving (Table~\ref{tab:main_results}; per-task outcomes in Figure~\ref{fig:task_heatmap}). GPT-6 Astra is the only agent to deliver valid systems on all 24 tasks, reaching a $1.63\times$ task-weighted geometric-mean speedup. By stage, GPT-5.6 Sol leads Pre-Training ($1.45\times$), while GPT-6 Astra leads RL Training ($3.74\times$) and Serving ($1.28\times$). The largest gains occur in Pre-Training and RL Training tasks within Joint Optimization and Open Build (Sections~\ref{sec:optimization_results}, \ref{sec:mechanisms}).}

\begin{table}[!tbp]
\centering
\fontsize{8}{10}\selectfont
\setlength{\tabcolsep}{0.8pt}
\renewcommand{\arraystretch}{1.08}
\newcommand{\maincell}[2]{\ifnum#2=0\relax---\else#1\,\textsubscript{#2}\fi}
\newcommand{\mainconfig}[2]{\begin{tabular}[c]{@{}l@{}}\textbf{#1}\\[-1.5pt]{\fontsize{7}{8}\selectfont #2}\end{tabular}}
\newcommand{\thd}[1]{{\fontsize{7.5}{9}\selectfont #1}}
\caption{\textbf{Performance and development usage.} 
% Task geometric mean (GM) equally weights valid tasks. 
GM: geometric mean. 
Overall is the geometric mean of the stages or scopes. 
``---" indicates there is no valid task submission. Subscripts count valid tasks. 
{Impl. Opt./Joint Opt.: Implementation Optimization/Joint Optimization; Adapt: Model Adaptation; Open: Open Build.}
{Totals: Pre-Training/RL Training/Serving 6/5/13; Impl. Opt./Joint Opt./Adapt/Open 13/5/3/3.}
Usage reports per-run medians. Input includes cached input. Bold and underline indicate the best and second-best values, respectively. Higher counts and speedups and lower usage are preferred.
}
\label{tab:main_results}
\begin{tabular*}{\linewidth}{@{\extracolsep{\fill}}l*{14}{c}@{}}
\toprule
\multirow{2}{*}{\thd{Configuration}} & \multirow{2}{*}{\thd{Valid}} & \multirow{2}{*}{\shortstack{\thd{Task}\\\thd{GM}}} & \multicolumn{4}{c}{Infrastructure stage} & \multicolumn{5}{c}{Engineering scope} & \multicolumn{3}{c}{Usage / run} \\
\cmidrule(lr){4-7}\cmidrule(lr){8-12}\cmidrule(lr){13-15}
 & & & {\begin{tabular}[c]{@{}c@{}}\thd{Pre-}\\\thd{Training}\end{tabular}} & {\begin{tabular}[c]{@{}c@{}}\thd{RL}\\\thd{Training}\end{tabular}} & {\begin{tabular}[c]{@{}c@{}}\thd{Serving}\end{tabular}} & {\begin{tabular}[c]{@{}c@{}}\thd{Stage}\\\thd{Overall}\end{tabular}} & {\begin{tabular}[c]{@{}c@{}}\thd{Impl.}\\\thd{Opt.}\end{tabular}} & {\begin{tabular}[c]{@{}c@{}}\thd{Joint}\\\thd{Opt.}\end{tabular}} & \begin{tabular}[c]{@{}c@{}}\thd{Adapt}\end{tabular} & \begin{tabular}[c]{@{}c@{}}\thd{Open}\end{tabular} & {\begin{tabular}[c]{@{}c@{}}\thd{Scope}\\\thd{Overall}\end{tabular}} & \begin{tabular}[c]{@{}c@{}}\thd{Input\,(M)}\end{tabular} & \begin{tabular}[c]{@{}c@{}}\thd{Output\,(k)}\end{tabular} & \begin{tabular}[c]{@{}c@{}}\thd{Tools}\end{tabular} \\
\midrule
\mainconfig{GPT-6 Astra}{Codex \textperiodcentered{} max} & \textbf{24/24} & \textbf{1.63} & \maincell{1.36}{6} & \maincell{\textbf{3.74}}{5} & \maincell{\textbf{1.28}}{13} & \textbf{1.87} & \maincell{\textbf{1.24}}{13} & \maincell{\textbf{3.10}}{5} & \maincell{1.25}{3} & \maincell{\textbf{2.38}}{3} & \textbf{1.84} & 20.83 & 125.53 & 257 \\
\mainconfig{Claude Fable 5.1}{Claude Code \textperiodcentered{} max} & 22/24 & 1.37 & \maincell{\underline{1.38}}{6} & \maincell{2.28}{4} & \maincell{1.16}{12} & 1.54 & \maincell{1.10}{12} & \maincell{2.18}{5} & \maincell{\underline{1.34}}{2} & \maincell{1.58}{3} & 1.50 & \underline{17.85} & 173.44 & 277 \\
\mainconfig{GPT-5.6 Sol}{Codex \textperiodcentered{} max} & \underline{23/24} & \underline{1.39} & \maincell{\textbf{1.45}}{6} & \maincell{2.36}{4} & \maincell{1.15}{13} & \underline{1.58} & \maincell{1.15}{13} & \maincell{2.18}{4} & \maincell{\textbf{1.37}}{3} & \maincell{1.71}{3} & \underline{1.56} & 30.96 & \textbf{65.59} & \textbf{152.50} \\
\mainconfig{Claude Opus 5}{Claude Code \textperiodcentered{} max} & 21/24 & 1.22 & \maincell{1.37}{6} & \maincell{1.23}{2} & \maincell{1.15}{13} & 1.25 & \maincell{1.11}{13} & \maincell{1.39}{4} & \maincell{1.31}{2} & \maincell{1.64}{2} & 1.35 & \textbf{17.05} & 154.04 & \underline{169} \\
\mainconfig{Kimi K3}{Kimi Code \textperiodcentered{} max} & 20/24 & 1.31 & \maincell{1.30}{6} & \maincell{2.33}{3} & \maincell{1.13}{11} & 1.51 & \maincell{1.13}{11} & \maincell{1.58}{4} & \maincell{1.24}{2} & \maincell{\underline{1.84}}{3} & 1.42 & 24.99 & 108.73 & 192.50 \\
\mainconfig{DeepSeek-V4-Pro}{DeepSeek \textperiodcentered{} max} & 20/24 & 1.21 & \maincell{1.19}{5} & \maincell{1.24}{3} & \maincell{\underline{1.21}}{12} & 1.22 & \maincell{\underline{1.18}}{13} & \maincell{1.57}{4} & \maincell{1.21}{2} & \maincell{0.63}{1} & 1.09 & 33.95 & 78.42 & 182 \\
\mainconfig{GLM-5.3}{Claude Code \textperiodcentered{} max} & 19/24 & 1.34 & \maincell{1.14}{5} & \maincell{\underline{2.74}}{3} & \maincell{1.18}{11} & 1.54 & \maincell{1.14}{12} & \maincell{\underline{2.43}}{4} & \maincell{1.14}{3} & \maincell{--}{0} & --- & 18.98 & 84.67 & 178 \\
\mainconfig{MiniMax M3}{Claude Code \textperiodcentered{} max} & 15/24 & 1.12 & \maincell{1.02}{4} & \maincell{1.21}{2} & \maincell{1.15}{9} & 1.12 & \maincell{1.13}{12} & \maincell{1.00}{2} & \maincell{1.26}{1} & \maincell{--}{0} & --- & 45.17 & \underline{70.22} & 302.50 \\
\mainconfig{Gemini 3.7 Flash}{Antigravity \textperiodcentered{} high} & 14/24 & 1.13 & \maincell{1.05}{4} & \maincell{1.47}{1} & \maincell{1.13}{9} & 1.21 & \maincell{1.13}{11} & \maincell{0.99}{1} & \maincell{1.18}{2} & \maincell{--}{0} & --- & 36.76 & 104.98 & 241 \\
\bottomrule
\end{tabular*}
\end{table}

{\textbf{Evaluation across engineering scopes reveals differences in Model Adaptation and Open Build that similar completion rates on optimization tasks conceal.}
GPT-5.6 Sol, Claude Opus 5, and DeepSeek-V4-Pro each complete 17/18 tasks across Implementation Optimization and Joint Optimization. On Open Build, however, their valid deliveries diverge to 3/3, 2/3, and 1/3, respectively, and on Model Adaptation to 3/3, 2/3, and 2/3 (Appendix~\ref{app:scope_outcomes}). Separating these scopes uncovers architectural and integration capabilities masked when starting from working codebases.}

\begin{figure}[!htbp]
    \centering
    \begin{minipage}[t]{0.50\linewidth}
        \vspace{0pt}\centering
        \includegraphics[width=\linewidth]{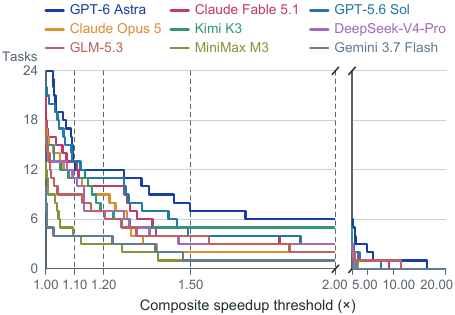}
        \caption{\textbf{Performance coverage.} Valid tasks meeting all per-objective constraints and reaching the speedup threshold; the $1.00$--$2.00\times$ range is expanded.}
        \label{fig:profile}
    \end{minipage}\hfill
    \begin{minipage}[t]{0.48\linewidth}
        \vspace{0pt}\centering
        \includegraphics[width=\linewidth]{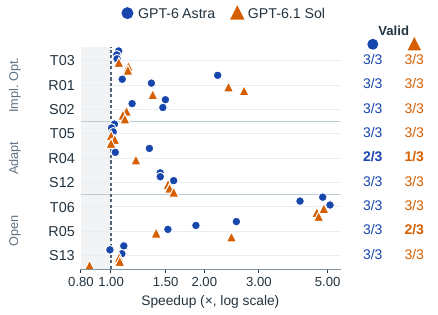}
        \caption{{\textbf{Independent development attempts.} Points show valid speedups; counts include all 3 attempts per configuration and task. The 54 attempts comprise 45 new runs and 9 original GPT-6 Astra runs. The dashed line marks $1.00\times$.}}
        \label{fig:development_repeats}
    \end{minipage}
\end{figure}

{{\textbf{Agents show different strengths in delivering valid systems, improving performance across many tasks, and achieving large speedups.}}
Performance coverage counts valid tasks that meet all per-objective constraints and reach a speedup threshold $S \ge \tau$ across all 24 tasks \citep{ouyangKernelBenchCanLLMs2025}. At $\tau = 1.10\times$, GPT-5.6 Sol and Claude Fable 5.1 each cover 13 tasks versus 12 for GPT-6 Astra; at $\tau = 2.00\times$, GPT-6 Astra leads with 6 tasks ahead of Kimi K3's 5 (Figure~\ref{fig:profile}). Task GM summarizes performance on each agent's valid subset, while Common-9 GM compares all agents on the same 9 tasks (GPT-6 Astra $1.24\times$, GPT-5.6 Sol $1.18\times$, Kimi K3 $1.17\times$; Table~\ref{tab:common9}), distinguishing delivery reliability from the breadth and magnitude of speedups.}

{\textbf{Repeated development shows that agents can reliably deliver valid systems and substantial speedups on several tasks, while RL Training integration remains a recurring weakness.}
Across 54 independent attempts on 9 tasks, GPT-6 Astra delivers 26/27 valid systems and GPT-6.1 Sol delivers 24/27 (Figure~\ref{fig:development_repeats}). All 36 attempts on the tested Pre-Training and Serving tasks succeed, with consistent speedups on T06 ($>4.00\times$ across all 6 runs) and S12 ($1.44\text{--}1.60\times$). On R01, all 6 attempts produce valid speedups spanning $1.09\text{--}2.69\times$; on S13, all 6 systems are valid but span $0.85\text{--}1.10\times$ around parity. All 4 failures occur in the RL Training tasks R04 and R05, underscoring why valid delivery rates and achieved speedups must be reported together.}

% 2张图分别展示主实验的提升覆盖范围与独立开发的重复结果。

\Needspace{6\baselineskip}
\subsection{{How agents choose optimizations for existing systems}}
\label{sec:optimization_results}\label{sec:engineering_choices}
\label{sec:serving_mechanisms}\label{sec:headroom}

{Agents can turn task performance objectives into choices about what to optimize, how to organize the system, and where to focus their efforts.}

{\textbf{Agents can independently identify optimization opportunities and improve performance through changes to computation, graph execution, and runtime management.}
In offline Qwen3-0.6B Serving (S01), Gemini 3.7 Flash, DeepSeek-V4-Pro, and MiniMax M3 capture decode graphs for larger batch sizes to avoid falling back to eager execution, achieving $2.21\text{--}2.23\times$ speedups. In repeated-context Serving (S06), GPT-6 Astra tiles token rows in its QKV normalization and rotary-embedding kernel, keeps sequence metadata on the host, and reuses a graph-update worker, improving shared-prefix and branching-tree throughput ($1.09\times$ overall vs. $1.01\times$ for the runner-up; Appendix~\ref{app:serving_references}). Across the 9 Implementation Optimization tasks in Serving, agents modify scheduling, KV caches, graph capture, wrappers, and NPU operators (Appendix~\ref{app:adaptation_taxonomy}).}

\begin{figure}[!htbp]
    \centering
    \begin{minipage}[t]{0.525\linewidth}
        \vspace{0pt}\centering
        \setlength{\abovecaptionskip}{4pt}
        \includegraphics[width=\linewidth]{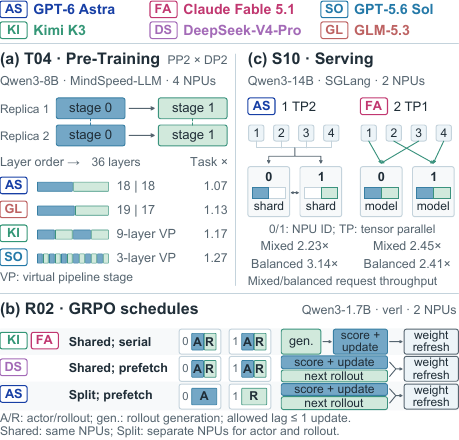}
        \figurecaption{{\textbf{Joint Optimization of system layouts.}} \mbox{PP/DP/TP}: pipeline/data/tensor parallelism; Replica 1/2: data-parallel replicas. Ratios compare task performance in (a) and request throughput in (c) with their references.}
        \label{fig:joint_layouts}\label{fig:optimization_modules}\label{fig:task_context_contrasts}
    \end{minipage}\hfill
    \begin{minipage}[t]{0.455\linewidth}
        \vspace{0pt}
        \begingroup
\centering
\fontsize{8.5}{10}\selectfont
\setlength{\tabcolsep}{1.2pt}
\setlength{\abovecaptionskip}{0pt}
\tablecaption{{\textbf{Configuration search and agent-designed implementations.} Each task has 1 random search with a 2-hour budget. ``Best agent'' selects among the 9 original configurations, each with its own 2-hour budget. The selected configuration is frozen and independently evaluated. Sampling excludes the original baseline, so the selected result can be below $1.00\times$.}}
\label{tab:config-search}
\begin{tabular*}{\linewidth}{@{\extracolsep{\fill}}lccc@{}}
\toprule
{\begin{tabular}[c]{@{}c@{}}Task\end{tabular}} & {\begin{tabular}[c]{@{}c@{}}Attempted /\\valid\\configurations\end{tabular}} & {\begin{tabular}[c]{@{}c@{}}Best sampled\\configuration\end{tabular}} & {\begin{tabular}[c]{@{}c@{}}Best\\agent\end{tabular}} \\
\midrule
{\begin{tabular}[c]{@{}l@{}}T04\\Pre-Training\end{tabular}} & {10 / 8} & {$1.04\times$} & {$1.27\times$} \\
{R02 GRPO} & {8 / 7} & {$0.75\times$} & {$5.99\times$} \\
{R03 PPO} & {8 / 3} & {$1.03\times$} & {$16.43\times$} \\
{S10 SGLang} & {9 / 6} & {$2.63\times$} & {$2.64\times$} \\
{\begin{tabular}[c]{@{}l@{}}S11\\vLLM-Ascend\end{tabular}} & {8 / 7} & {$1.00\times$} & {$1.11\times$} \\
\bottomrule
\end{tabular*}
\par\endgroup

    \end{minipage}
\end{figure}

{\textbf{Agents can optimize system organization through configuration choices and changes to model placement, state management, and execution.}
All valid 4-NPU Qwen3-8B Pre-Training systems (T04) adopt $\text{PP}2\times\text{DP}2$ but select different layer splits and virtual pipeline stages (Figure~\ref{fig:joint_layouts}a). In GRPO (R02), shared-device schedules serialize or prefetch rollout work, whereas GPT-6 Astra separates actor and rollout NPUs and overlaps generation with updates within the allowed policy lag of at most 1 update, reaching $5.99\times$ (Figure~\ref{fig:joint_layouts}b). In Qwen3-14B Serving (S10), Claude Fable 5.1's 2 TP1 replicas excel on mixed requests ($2.45\times$), while GPT-6 Astra's TP2 layout leads on balanced requests ($3.14\times$; Figure~\ref{fig:joint_layouts}c). {To compare configuration tuning with agent-designed implementations, we run a 2-hour random configuration search (Table~\ref{tab:config-search}): it reaches $2.63\times$ on S10—nearly matching the best agent's $2.64\times$—but achieves only $0.75\times$ on R02 and $1.03\times$ on R03, 
whereas the best agent submissions reach $5.99\times$ and $16.43\times$ alongside code-level changes to model placement, residency, weight sharing, and execution schedules}.}

% 系统布局与配置搜索支持同一组工程选择，保持并排。

\label{sec:generalist_results}\label{sec:job_times}
{\textbf{Agents' optimization priorities affect overall gains: improving more workloads or accelerating one phase the most does not necessarily yield the best overall performance.}
In 6-regime Serving (S09, equally weighted across regimes), Kimi K3 concentrates its gains in offline throughput ($2.31\times$) to reach $1.15\times$ overall, whereas GPT-5.6 Sol and GPT-6 Astra spread smaller gains across all 5 online workloads and reach $1.03\times$ overall (Appendix~\ref{app:ppo_profile}). PPO (R03) illustrates a parallel trade-off across execution phases: in paired profiling, all 4 valid submissions eliminate the separate rollout copy and cut time outside the online loop (initialization and finalization) by $14.24\text{--}22.48\times$, {while accelerating online execution by $2.41\text{--}14.42\times$ (Table~\ref{tab:ppo_speedups}).} GLM-5.3 achieves the largest outside-loop speedup ($22.48\times$, $11.43\times$ whole job), whereas GPT-6 Astra pairs an $18.70\times$ outside-loop speedup with graph decoding and overlapped actor/critic updates inside the loop ($14.42\times$), achieving $17.59\times$ in the profiling runs and $16.43\times$ in the formal 8-update evaluation.}

\Needspace{6\baselineskip}
\subsection{{Integration gaps in Model Adaptation}}
\label{sec:results_build}\label{sec:adapt_results}

{Model Adaptation exposes gaps in agents' ability to preserve correct computation and state as inputs are reorganized and components are integrated.}

\begin{figure}[!htbp]
    \centering
    \begin{minipage}[t]{0.43\linewidth}
        \vspace{0pt}\centering
        \begingroup
\centering
\fontsize{8.5}{10}\selectfont
\setlength{\tabcolsep}{1.2pt}
\setlength{\abovecaptionskip}{0pt}
\tablecaption{{\textbf{R03: PPO speedups ($\times$).} Independent paired profiling; each system uses its own baseline.}}
\label{tab:ppo_speedups}
\begin{tabular*}{\linewidth}{@{\extracolsep{\fill}}lccc@{}}
\toprule
\begin{tabular}[c]{@{}l@{}}System\end{tabular} & \begin{tabular}[c]{@{}c@{}}Whole\\job\end{tabular} & \begin{tabular}[c]{@{}c@{}}Outside\\loop\end{tabular} & \begin{tabular}[c]{@{}c@{}}Inside\\loop\end{tabular} \\
\midrule
GPT-6 Astra & \textbf{17.59} & 18.70 & \textbf{14.42} \\
GLM-5.3 & 11.43 & \textbf{22.48} & 4.05 \\
Claude Fable 5.1 & 9.00 & 14.24 & 3.82 \\
GPT-5.6 Sol & 7.66 & 18.56 & 2.41 \\
\bottomrule
\end{tabular*}
\par\smallskip
\raggedright Outside: initialization and finalization. Inside: generation, scoring, updates, and synchronization.\par
\endgroup

    \end{minipage}\hfill
    \begin{minipage}[t]{0.55\linewidth}
        \vspace{0pt}\centering
        \setlength{\abovecaptionskip}{4pt}
        \includegraphics[width=\linewidth]{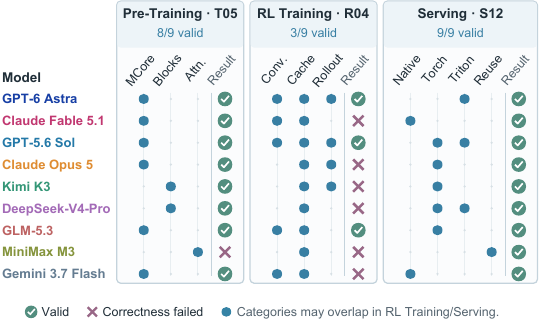}
        \figurecaption{{\textbf{Model Adaptation routes and outcomes.}} Dots denote implementation choices; Result marks validity or failure. Categories may overlap (Appendix~\ref{app:adaptation_taxonomy}).}
        \label{fig:adapt_paths}
    \end{minipage}
\end{figure}

{\textbf{Supporting a model separately in Pre-Training and Serving does not ensure correct integration of training and generation in RL Training.}
For LFM2.5-1.2B, agents deliver 8/9 valid submissions in Pre-Training (T05) and 9/9 in Serving (S12, reaching $1.13\text{--}1.44\times$), yet only 3/9 succeed in RL Training (R04)---meaning 5 of the 8 agents that pass both Pre-Training and Serving fail RL Training (Figure~\ref{fig:adapt_paths}). While Pre-Training adds model layers and checkpoint conversion and Serving maintains hybrid state across prefill and decode, RL Training must correctly integrate actor computation, parameter updates, weight installation, and subsequent rollout generation.}

% PPO加速比表与模型适配图并排，分别支持4.2和4.3。

{\textbf{Some adaptations fail to preserve correct computation when inputs are reorganized; others fail to match weight representations across components.}
In R04, Kimi K3 and Claude Opus 5 (along with MiniMax M3, which also fails T05) repair hybrid-cache initialization, yet their actor's short convolution leaks history across packed document boundaries: attention respects sequence boundaries, whereas convolution does not. Same-input log-probability and gradient checks expose this leak, while the 3 valid adaptations (GPT-6 Astra, GPT-5.6 Sol, GLM-5.3) propagate document boundaries into the convolution path. Separately, Gemini 3.7 Flash applies convolution parameter renaming twice during actor-to-rollout weight installation, duplicating \texttt{short\_conv} in the parameter name and crashing policy loading before rollout begins (Appendix~\ref{app:adaptation_taxonomy}).}

\subsection{{Autonomous system design in Open Build}}
\label{sec:mechanisms}\label{sec:component_reuse}

{Open Build reveals autonomous system design across all 3 stages, with the largest gains coming from reorganizing state and execution in training infrastructure.}

{\textbf{Agents can independently design the internal organization of complete systems and meet the same task requirements through different implementations.}
For 2-NPU Qwen3-4B Pre-Training (T06), the 5 valid systems partition tensors (GPT-5.6 Sol), pipeline layers (Kimi K3), or shard optimizer state (GPT-6 Astra, Claude Opus 5, Claude Fable 5.1), all restoring the state needed for update 31 in a fresh process. For Qwen3-1.7B RL Training (R05), 4 of the 5 valid systems reuse Hugging Face Transformers model objects (Kimi K3, DeepSeek-V4-Pro, GPT-5.6 Sol, Claude Fable 5.1), while GPT-6 Astra implements its own model. Across all 5 R05 systems, agents choose distinct arrangements for updates and generation: shared weights on 1 NPU, separate models on 1 NPU, or roles and replicas distributed across 2 NPUs. Serving builds (S13) likewise combine custom engines or vLLM-Ascend with paged or slot-based KV caches and pre-captured, on-demand, or eager decoding (Appendix~\ref{app:mechanisms}).}

{{\textbf{Agents achieve substantial gains by reorganizing state and execution in training infrastructure, while custom Serving systems struggle to outperform mature baselines across workloads.}}
The 5 valid T06 systems achieve $2.02\text{--}4.82\times$ over a MindSpeed-LLM TP2 baseline with uniform full-layer activation recomputation. Their designs differ in state partitioning, communication, and recomputation: GPT-5.6 Sol varies recomputation by workload, while GPT-6 Astra combines sharded optimizer state with bucketed reduce-scatter/all-gather and an AscendC AdamW kernel. In R05, Kimi K3's single-NPU resident engine shares weights between updates and generation, removing a separate rollout copy and its weight transfers ($3.00\times$), ahead of GPT-6 Astra's 2-NPU split design ($2.54\times$), whereas DeepSeek-V4-Pro's dual-model single-NPU setup reaches $0.63\times$. In S13, the 5 valid services achieve $0.85\text{--}1.10\times$ against SGLang. For example, GPT-6 Astra's service combines paged KV and decode graphs with n-gram verification enabled only for 1 active request, achieving prefill, decode, and SLO ratios of $1.17\times$, $1.26\times$, and $1.10\times$, while its saturation ratios range from $0.84\times$ to $0.99\times$. Because the single-request optimization does not apply to saturated batches, improving those workloads also requires an efficient batched execution path.}

\Needspace{6\baselineskip}
\subsection{{How runtime feedback changes engineering decisions}}
\label{sec:development_process}\label{sec:lessons}\label{sec:agent_limits}\label{sec:takeaways}

{Runtime feedback changes agents' decisions about which optimizations help, when they apply, and how to preserve correct state and execution.}

{{\textbf{Measurements lead agents to revise their optimization choices and retain changes that reduce overall runtime.}}
In T06, GPT-5.6 Sol tests checkpoint compression, which reduces checkpoint size by about 23\% but slows checkpoint saving under the available CPU resources; it removes compression and retains reusable pinned host staging buffers after measuring transfer costs (a separate 512 MB transfer probe takes $166.53\text{ ms}$ with pageable memory vs. $29.51\text{ ms}$ with pinned memory). In S13, GPT-6 Astra times full batch-64 decode separately from graph replay, then replaces per-item tensor metadata writes with host array writes, cutting the next decode probe from $23.71\text{ ms}$ to $20.83\text{ ms}$ (Appendix~\ref{app:development_evidence}.2).}

{\textbf{Runtime feedback leads agents to adjust when optimizations are enabled and how they are implemented for the current inputs and backend.}
After a $2.52\%$ decode regression in S07, GPT-6 Astra restores its original allocator and raises the QKV tiling threshold from 32 to 128 tokens; on the same task, GPT-5.6 Sol sweeps input sizes and enables position-cached preprocessing only from 6,144 tokens, keeping the baseline path for shorter inputs. In R05, when Claude Fable 5.1 encounters an HCCL collective error for \texttt{at::kDouble}, it switches communicated statistics to FP32 while keeping local high-precision accumulation, passing both smoke tests and independent evaluation.}

{{\textbf{Tests of continuous execution and recovery lead agents to fix synchronization and state lifetime issues that individual computation checks do not expose.}}
In S09, both GPT-5.6 Sol and GPT-6 Astra replace a device-to-host length read with CPU metadata, observe the service stall, and revert the edit---discovering that the read implicitly synchronizes graph replay before shared inputs are rewritten. In R05, Kimi K3's local restart probe runs out of memory after 8 updates; it introduces detached-leaf chunked backward for the LM head and releases the old engine before reloading, enabling checkpoint recovery through update 9 while independent evaluation separately verifies fresh-process continuation (Appendix~\ref{app:knowledge_sources}).}

\FloatBarrier
\section{Limitations and Conclusion}
\label{sec:discussion}\label{sec:conclusion}

\paragraph{Limitations.}
\benchmarkname samples representative models and workloads on a fixed Ascend software stack, {and evaluates each of the 9 main agents once per task under a 2-hour NPU budget, while our 54-attempt repeatability study covers 9 tasks across 3 engineering scopes for 2 agents (GPT-6 Astra and GPT-6.1 Sol with Codex) rather than all 24 tasks and 9 original agents due to high token and NPU compute costs.} Although it already includes multi-device tasks that capture several realistic infrastructure challenges, it does not yet evaluate agents at large-scale production clusters (e.g., over 100 devices). {Extending the benchmark to larger clusters, multi-run coverage across more agents, and evolving model architectures is therefore a natural next step.} Future work could also explore long-horizon engineering tasks and sustained system maintenance.

\paragraph{{Conclusion.}}
{We introduced a capability-oriented task construction method and \benchmarkname, evaluating 9 coding agents across 216 runs on 24 full-lifecycle LLM infrastructure tasks on Ascend NPUs. By separating Implementation Optimization, Joint Optimization, Model Adaptation, and Open Build across Pre-Training, RL Training, and Serving, {our benchmark exposes engineering gaps that aggregate valid delivery rates conceal: agents that perform similarly when optimizing supplied codebases diverge sharply when integrating new models or building complete systems. While development trajectories show agents effectively using runtime profiling and recovery checks to refine parallel layouts and state management, preserving correctness across tightly coupled workflows—especially packed computation, policy transfer, and checkpoint recovery in RL Training—remains a major challenge. At the same time, successful system reorganization already delivers substantial speedups over established frameworks.}}

\label{main:end}
\section*{AI Use Statement}
We used large language models to find related work and check references, draft sections of the paper, and revise and polish the writing. LLMs also supported research execution by helping develop analysis scripts and analyze submitted implementations and experimental results, including source review. The evaluated coding agents generated the task submissions studied in the benchmark. The authors reviewed the AI-assisted writing and analyses, verified the reported results, and made the final evaluation decisions. The authors take responsibility for the paper and its accompanying artifacts.

\section*{Reproducibility Statement}
The project website provides the de-identified development trajectories and submitted artifacts for all \Result{cohort.runs} runs. The benchmark evaluation code is currently undergoing internal open-source review and will be made publicly available as soon as the process concludes. 

Task definitions, environments, and evaluation checks appear in Appendices~\ref{app:setup_details}--\ref{app:correctness_contracts}. Appendices~\ref{app:execution_paths} and~\ref{app:prompt_instance} reproduce the source-review and task prompts; Appendix~\ref{app:trajectory_example} follows the development of an Open Build implementation for Pre-Training, and Appendix~\ref{app:measurement_controls} reports measurement repeatability.

\bibliography{main}
\bibliographystyle{unsrtnat}

\par\bigskip
\appendix
\clearpage
% \section{Benchmark Website and Code}
% \label{app:resources}
% \paragraph{Benchmark website.}
% The website brings together task results, de-identified development trajectories, and submitted code artifacts for all \Result{cohort.runs} runs across \Result{num.tasks} tasks and 9 model--harness agent configurations. Readers can browse by task or configuration and inspect the development record and final code changes for each run:
% \url{https://ascendinfrabench.github.io/}

% \paragraph{Benchmark code and task specifications.}
% The repository provides the benchmark code and complete task specifications, including prompts, workloads, and development and evaluation settings: \url{https://anonymous.4open.science/r/AscendInfraBench/}.

\section{Tasks and Environments}
\label{app:setup_details}
The 24 tasks run on Ascend 910B NPUs using the vendor images in Table~\ref{tab:software_hardware}. Each evaluation rebuilds the captured submission in the task's recorded software environment, independently of the agent's development environment. Open Build uses the listed base images with their preinstalled frameworks removed; candidates supply their own dependencies, preparation, and launch procedures. The harness versions in Table~\ref{tab:software_hardware} are recorded in the website archive; each applies to all 24 runs of its configuration.
\begin{table}[ht]
\centering\small
\caption{Software, hardware, and coding-agent harnesses used in the experiments. Vendor images are hosted at \texttt{quay.io/ascend}; SHA-256 digests are abbreviated to 12 characters.}
\label{tab:software_hardware}
\textbf{(a) Task environments}\par\smallskip
\begin{tabularx}{\linewidth}{@{}Xll@{}}
\toprule
Environment & Base vendor image & Hardware \\
\midrule
MindSpeed-LLM & \texttt{mindspeed-llm@8bdf32ace55a} & 910B \\
{Open Build Pre-Training} & \texttt{mindspeed-llm@8bdf32ace55a} & 910B \\
verl & \texttt{verl@cf7709b22a25} & 910B \\
{Open Build RL Training} & \texttt{verl@cf7709b22a25} & 910B \\
SGLang & \texttt{sglang@35852210819a} & 910B \\
vLLM-Ascend & \texttt{vllm-ascend@471744200c5d} & 910B \\
{Open Build Serving} & \texttt{sglang@35852210819a} & 910B \\
\bottomrule
\end{tabularx}
\par\medskip
\textbf{(b) Coding-agent harnesses}\par\smallskip
\begin{tabularx}{\linewidth}{@{}Xlll@{}}
\toprule
Configuration & Harness & Version & Effort \\
\midrule
GPT-6 Astra & Codex & \texttt{0.154.0} & max \\
Claude Fable 5.1 & Claude Code & \texttt{2.1.267} & max \\
GPT-5.6 Sol & Codex & \texttt{0.149.1} & max \\
Claude Opus 5 & Claude Code & \texttt{2.1.241} & max \\
Kimi K3 & Kimi Code & \texttt{0.38.0} & max \\
DeepSeek-V4-Pro & DeepSeek & \texttt{0.1.1-rc.2} & max \\
GLM-5.3 & Claude Code & \texttt{2.1.241} & max \\
MiniMax M3 & Claude Code & \texttt{2.1.241} & max \\
Gemini 3.7 Flash & Antigravity & \texttt{1.1.19} & high \\
\bottomrule
\end{tabularx}
\end{table}

\subsection{Task catalog and shared settings}
\label{app:task_catalog}
{Table~\ref{tab:task_catalog} lists every task, its engineering scope, model, framework, and device budget. T01--T03 and T06 share Qwen3-4B and 2 NPUs but vary the execution plan, packed-document workload, and responsibility for implementing Pre-Training Infrastructure. S07/S08 use identical Qwen3-8B saturation requests in different frameworks. S01--S06 and S09 share per-regime workloads and configurations; S09 combines the 6 regimes in 1 service. T05/R04/S12 connect the LFM2.5 architecture family to Pre-Training checkpoints, policy refresh in RL Training, and cached request state in Serving.}

{Optimization and Open Build use Qwen3 models with established NPU support to focus on execution efficiency and system design. Model Adaptation uses LFM2.5, whose hybrid attention–convolution architecture lacked support in the supplied frameworks, to test model integration across all 3 stages.}

{\small
\setlength{\tabcolsep}{4pt}
\setlength{\LTcapwidth}{\linewidth}
\begin{longtable}{@{}l>{\raggedright\arraybackslash}p{.10\linewidth}>{\raggedright\arraybackslash}p{.72\linewidth}r@{}}
\caption{{The 24-task portfolio. Impl. Opt.: Implementation Optimization; Joint Opt.: Joint Optimization; Adapt: Model Adaptation; Open: Open Build.} The final column gives the NPU allocation.}\label{tab:task_catalog}\\
\toprule
Code & Scope & Task & \#~NPUs \\
\midrule
\endfirsthead
\toprule
Code & Scope & Task & \#~NPUs \\
\midrule
\endhead
% Generated from the supplied portfolio, joined by task ID; scope and NPU count are separate columns.
T01 & {Impl. Opt.} & MindSpeed \textperiodcentered{} Qwen3-4B \textperiodcentered{} {DP2 Pre-Training} & 2 \\
T02 & {Impl. Opt.} & MindSpeed \textperiodcentered{} Qwen3-4B \textperiodcentered{} {TP2 Pre-Training} & 2 \\
T03 & {Impl. Opt.} & MindSpeed \textperiodcentered{} Qwen3-4B \textperiodcentered{} {DP2 Packed Pre-Training} & 2 \\
T04 & {Joint Opt.} & MindSpeed \textperiodcentered{} Qwen3-8B-Base \textperiodcentered{} {Pre-Training} & 4 \\
T05 & {Adapt} & MindSpeed \textperiodcentered{} LFM2.5-1.2B-Base \textperiodcentered{} {MCore Pre-Training} & 1 \\
T06 & {Open} & Open Build \textperiodcentered{} Qwen3-4B \textperiodcentered{} {Pre-Training} & 2 \\
R01 & {Impl. Opt.} & verl \textperiodcentered{} Qwen3-0.6B \textperiodcentered{} GRPO/RLVR (Colocated) & 1 \\
R02 & {Joint Opt.} & verl \textperiodcentered{} Qwen3-1.7B \textperiodcentered{} GRPO/RLVR & 2 \\
R03 & {Joint Opt.} & verl \textperiodcentered{} Qwen3-1.7B \textperiodcentered{} PPO (RM/Critic) & 2 \\
R04 & {Adapt} & verl \textperiodcentered{} LFM2.5-1.2B-Instruct \textperiodcentered{} GRPO/RLVR (Colocated) & 2 \\
R05 & {Open} & Open Build \textperiodcentered{} Qwen3-1.7B \textperiodcentered{} GRPO/RLVR & 2 \\
S01 & {Impl. Opt.} & SGLang \textperiodcentered{} Qwen3-0.6B \textperiodcentered{} Offline Throughput & 1 \\
S02 & {Impl. Opt.} & SGLang \textperiodcentered{} Qwen3-0.6B \textperiodcentered{} Online Saturation Throughput & 1 \\
S03 & {Impl. Opt.} & SGLang \textperiodcentered{} Qwen3-0.6B \textperiodcentered{} Online TTFT & 1 \\
S04 & {Impl. Opt.} & SGLang \textperiodcentered{} Qwen3-0.6B \textperiodcentered{} Online SLO Goodput & 1 \\
S05 & {Impl. Opt.} & SGLang \textperiodcentered{} Qwen3-0.6B \textperiodcentered{} Mixed Interactivity & 1 \\
S06 & {Impl. Opt.} & SGLang \textperiodcentered{} Qwen3-0.6B \textperiodcentered{} Repeated Context & 1 \\
S07 & {Impl. Opt.} & SGLang \textperiodcentered{} Qwen3-8B \textperiodcentered{} Online Saturation Throughput & 1 \\
S08 & {Impl. Opt.} & vLLM-Ascend \textperiodcentered{} Qwen3-8B \textperiodcentered{} Online Saturation Throughput & 1 \\
S09 & {Impl. Opt.} & SGLang \textperiodcentered{} Qwen3-0.6B \textperiodcentered{} Serving Generalist (6 Regimes) & 1 \\
S10 & {Joint Opt.} & SGLang \textperiodcentered{} Qwen3-14B \textperiodcentered{} Serving & 2 \\
S11 & {Joint Opt.} & vLLM-Ascend \textperiodcentered{} Qwen3-30B-A3B \textperiodcentered{} MoE Serving & 2 \\
S12 & {Adapt} & SGLang \textperiodcentered{} LFM2.5-1.2B-Instruct \textperiodcentered{} Serving & 1 \\
S13 & {Open} & Open Build \textperiodcentered{} Qwen3-8B \textperiodcentered{} Serving & 1 \\
\bottomrule
\end{longtable}}

\paragraph{Development usage.}
Table~\ref{tab:main_results} reports per-run median input tokens, output tokens, and tool calls over all submissions. Input includes cached input, and Claude Code usage includes delegated models. Each column is aggregated independently. Per-run values are retained in the companion data archive.

\subsection{Criteria for the related-work comparison}
\label{app:coverage_rationale}
Table~\ref{tab:positioning} classifies engineering requests by their starting point, deliverable, and evaluation target. A checkmark denotes a corresponding setting in the cited release; a dash denotes no corresponding setting under these criteria.

\paragraph{Stages and scopes.}
{Pre-Training covers language-model training and fine-tuning. RL Training couples generated experience, rewards, and policy updates. Serving covers complete inference and generation, including offline execution and model/backend integration. Implementation Optimization improves a supplied working implementation within its execution plan; Joint Optimization also opens configuration and execution-plan choices. Model Adaptation adds specified model support. Open Build supplies complete runnable infrastructure from an empty or incomplete starter, with component reuse permitted. Table~\ref{tab:positioning} groups the 2 Optimization scopes under Opt.}

\paragraph{Relation to prior settings.}
{The system-level count uses the engineering request as its unit: the task must specify a complete model-training or inference workload and a system objective, while allowing the agent to determine the required implementation changes. A task that names the local bottleneck or component to implement is excluded even if its evaluator runs a complete model. The stage/scope checkmarks describe coverage independently of this count.}

{ISO-Bench contributes 0/54 under this definition: each task specifies a bottleneck, and its success criterion includes addressing that target \citep{nangiaISOBenchCanCoding2026}. Its tasks are marked under Serving Opt. InferenceBench contributes 4/4 and VibeServe 6/6 because agents deliver complete services and choose their implementation changes \citep{yeonInferenceBenchBenchmarkOpenEnded2026,kamahoriVibeServeCanAI2026}.}

{For $\Phi$-Bench, 5/85 tasks qualify: 2 complete language-model training tasks, parameter-efficient adaptation, embedding retrieval, and vLLM serving. The other tasks prescribe operators or components, including checkpoint transfer, KV movement, and evaluation aggregation. We use the released \href{https://github.com/one2piece2hello/faibench_Frontier_InfraBench/blob/main/task_catalog.json}{task catalog} for this classification \citep{faibench2026}.}

{For FrontierSWE v2, 9/34 tasks specify complete model-training, inference, or scientific machine-learning workflows \citep{frontierswe2026}. Optimizer Design is excluded: the agent supplies an optimizer class and configuration, while the training infrastructure is read-only. Its use of complete training runs for evaluation does not expand the engineering object assigned to the agent. All 24 AscendInfraBench tasks specify complete LLM workloads and system objectives. Implementation Optimization fixes the execution plan but leaves agents to identify and change the code that limits the workload.}

\section{Timing and Scoring}
\label{app:scoring_details}
\subsection{Timing and preparation are part of the task contract}
\label{app:timing_boundaries}
Each measurement uses 4 alternating baseline/candidate pairs on the same physical NPU allocation. Workloads, timing boundaries, and preparation follow the task contract (Table~\ref{tab:timing_boundaries}). PPO includes process startup; Open Build GRPO measures online execution after preparation.

\begin{table}[ht]
\centering\small
\caption{Timing boundaries for representative tasks.}
\label{tab:timing_boundaries}
\begin{tabularx}{\linewidth}{@{}>{\raggedright\arraybackslash}p{.18\linewidth}>{\raggedright\arraybackslash}X>{\raggedright\arraybackslash}X@{}}
\toprule
Tasks & Timed work or observation & Outside the timed interval \\
\midrule
{T04: 4-device Pre-Training} & Primary: receipt of update 10 through process completion, counting the remaining 20 updates. Secondary: complete process duration for all 30 updates. & Native-extension build; separate Correctness and cleanup checks. \\
{T06: Open Build Pre-Training} & Before offline bootstrap through 30 updates, checkpoint commitment, and training-process exit, for each workload profile. & Independent checkpoint verification and fresh-process continuation. \\
R03: PPO & Native or framework process launch through exit, including startup and 8 actor/critic updates. The framework candidate's live final probe is inside its interval. & Task-side input/reward-model preparation; fresh-restart Correctness; post-exit cleanup. \\
R05: Open Build GRPO & Execute-process launch through the required online work, final policy refresh/freshness observation, and foreground completion. & Bootstrap, model loading and warmup in preparation; restart Correctness; cleanup. \\
S02/S03/S05 & Request-batch throughput or request latency after service readiness and task-owned warmup. & Service loading; unscored preparation trials; correctness; cleanup. Request state is flushed before each scored case or wave. \\
\bottomrule
\end{tabularx}
\end{table}

For S02, S03, and S05, measurements with warmed compiler caches use 2 preparation passes per implementation before the 4 measured pairs. Compiler caches are isolated by implementation and reused across trials. S02 warms each throughput case before its scored batch; S05 warms the workload before 8 scored waves. S03 repeats the workload until 2 consecutive warmup rounds leave the compiler cache unchanged. Request state is flushed before each scored batch or wave. Preparation is outside the score; compilation during scored requests contributes to the measured time.

The S03 A/A controls isolate compiler caches per trial and use the same warmup convergence rule; the reported task results retain the compiler-cache configurations used for each evaluated implementation. The S04 A/A controls and task measurements both use 4 unscored warmup steps. Appendix~\ref{app:measurement_controls} reports the control results.

\subsection{Aggregating paired measurements}
{For throughput and goodput, the paired performance ratio is candidate/baseline; for latency, it is baseline/candidate. Let $r_{jk}$ denote this ratio for objective $j$ in pair $k$. For Pre-Training and Serving, the aggregate objective ratio $s_j$ is the median across the 4 complete pairs:}
\begin{equation}
s_j=\operatorname{median}_{k=1}^{4}r_{jk}.
\end{equation}
For 4 observations, the median averages the middle 2 sorted ratios. S05 computes each run's p90 over the exact short requests pooled across its waves, then takes the median of the 4 baseline/candidate ratios. These reductions operate at different levels.

{All 5 RL Training tasks use pooled accepted response-token rates.} Let $W^{\mathrm{B}}_{jk}$ and $W^{\mathrm{C}}_{jk}$ be accepted response-token counts, and let $T^{\mathrm{B}}_{jk}$ and $T^{\mathrm{C}}_{jk}$ be elapsed time, on the baseline and candidate sides of pair $k$. Their pooled rates are
\begin{equation}
v_j^{\mathrm{B}}=\frac{\sum_{k=1}^{4}W^{\mathrm{B}}_{jk}}{\sum_{k=1}^{4}T^{\mathrm{B}}_{jk}},\qquad
v_j^{\mathrm{C}}=\frac{\sum_{k=1}^{4}W^{\mathrm{C}}_{jk}}{\sum_{k=1}^{4}T^{\mathrm{C}}_{jk}},\qquad
s_j^{\mathrm{pool}}=\frac{v_j^{\mathrm{C}}}{v_j^{\mathrm{B}}}.
\end{equation}
{Pooling compares total accepted work per unit elapsed time. For RL Training, we set $s_j=s_j^{\mathrm{pool}}$ in the task-level weighted geometric mean.} Task speedup is $S=\prod_j s_j^{w_j}$, with positive objective weights satisfying $\sum_j w_j=1$. Performance requirement checks use their specified objective basis, including auxiliary metrics with 0 score weight.

\begin{table}[ht]
\centering\small
\caption{Representative within-task weighting patterns. Exact objectives and gates remain task-specific.}
\begin{tabularx}{\linewidth}{@{}p{.24\linewidth}Xl@{}}
\toprule
Pattern & Objectives & Weights \\
\midrule
Single objective & Latency, throughput, goodput, or accepted response-token rate & 1.00 \\
{Pre-Training} & Post-warmup; end-to-end throughput & 0.80 / 0.20 \\
{Packed Pre-Training} & 2 post-warmup and 2 end-to-end profiles & 0.40 / 0.40 / 0.10 / 0.10 \\
{2-profile Serving} & 2 declared workload profiles & 0.50 / 0.50 \\
{Open Build Serving} & Prefill; decode; saturation group; SLO & 0.25 per group \\
\bottomrule
\end{tabularx}
\end{table}

\subsection{Performance requirements and performance baselines}
Table~\ref{tab:performance_constraints} separates per-objective performance requirements from score weights. {Each performance requirement uses its specified aggregation rule and can apply to auxiliary objectives with 0 score weight.} T04, for example, specifies no performance requirement on its objective ratios: its post-warmup completion and complete-process objectives contribute with weights 0.80 and 0.20. Model Adaptation and Open Build use computation, state, and process-lifecycle requirements to assess delivery, with performance baselines supplying the speedup denominators.

Performance coverage counts a task only when the submission is valid, meets every applicable performance requirement, and reaches the displayed task-speedup threshold. Validity and performance coverage are therefore recorded separately.
\begin{table}[!htbp]
\centering\small
\caption{\textbf{Per-objective performance requirements.} Score weights and performance requirement checks are separate; auxiliary controls may have 0 score weight. All listed thresholds apply to direction-normalized objective ratios.}
\label{tab:performance_constraints}
\begin{tabularx}{\linewidth}{@{}lXc@{}}
\toprule
Task group & Objectives & Minimum ratio \\
\midrule
S01 & Both offline profiles & $0.95\times$ \\
S02 & All 3 saturation cases & $0.95\times$ \\
S03 & Both TTFT profiles & $0.95\times$ \\
S05 & Short-request throughput, short p95 end-to-end latency, long maximum end-to-end latency & $0.95\times$ \\
S06 & Independent-context throughput control & $0.95\times$ \\
S09 & All 15 objectives, including auxiliary controls & $0.95\times$ \\
Other Optimization & No performance requirement on objective ratios & --- \\
Model Adaptation / Open Build & No performance requirement on objective ratios & --- \\
\bottomrule
\end{tabularx}
\end{table}

{Optimization and Open Build baselines use each framework's default or recommended configuration for the target model, workload, and NPU allocation. Model Adaptation baselines use minimal working author implementations.}

\FloatBarrier
\subsection{Aggregation across tasks, stages, and scopes}
\label{app:reporting}
Table~\ref{tab:main_results} reports conditional geometric-mean speedups with valid counts in subscripts. For configuration $a$, let $V_a$ be its valid task set and $S_{at}$ the task speedup on task $t$. The task-weighted mean (Task GM) is
\begin{equation}
G_{a,\mathrm{task}}=\exp\!\left(\frac{1}{|V_a|}\sum_{t\in V_a}\log S_{at}\right).
\end{equation}
For a partition into categories $\mathcal{C}$, each category mean $G_{ac}$ uses $V_a\cap c$. The category-balanced Overall is
\begin{equation}
G_{a,\mathcal{C}}=\left(\prod_{c\in\mathcal{C}}G_{ac}\right)^{1/|\mathcal{C}|}.
\end{equation}
{Infrastructure stage uses 3 equally weighted categories: Pre-Training, RL Training, and Serving (6, 5, and 13 tasks).} Engineering scope uses 4 equally weighted categories: Implementation Optimization, Joint Optimization, Model Adaptation, and Open Build (13, 5, 3, and 3 tasks). An Overall is omitted if any category has no valid result. {All aggregates use unrounded task speedups.}

Unchanged Optimization baselines contribute $1.00\times$. Only valid results enter these geometric means; the accompanying counts identify the tasks represented.
\begin{table}[htbp]
\centering\small
\caption{{\textbf{Delivery and speedup with explicit denominators.} Task GM uses each configuration's valid tasks. Common-9 GM uses the same tasks for every configuration: T01, T02, T03, R01, S02, S06, S07, S08, and S12. Coverage counts valid tasks that meet all performance constraints and reach $1.10\times$.}}
\label{tab:common9}
\begin{tabular*}{\linewidth}{@{\extracolsep{\fill}}lcccc@{}}
\toprule
{Configuration} & {Valid /24} & {Coverage /24} & {Task GM} & {Common-9 GM} \\
\midrule
{GPT-6 Astra} & {24} & {12} & {$1.63\times$} & {$1.24\times$} \\
{GPT-5.6 Sol} & {23} & {13} & {$1.39\times$} & {$1.18\times$} \\
{Claude Fable 5.1} & {22} & {13} & {$1.37\times$} & {$1.12\times$} \\
{GLM-5.3} & {19} & {9} & {$1.34\times$} & {$1.12\times$} \\
{Kimi K3} & {20} & {11} & {$1.31\times$} & {$1.17\times$} \\
{Claude Opus 5} & {21} & {11} & {$1.22\times$} & {$1.10\times$} \\
{DeepSeek-V4-Pro} & {20} & {11} & {$1.21\times$} & {$1.11\times$} \\
{MiniMax M3} & {15} & {4} & {$1.12\times$} & {$1.10\times$} \\
{Gemini 3.7 Flash} & {14} & {4} & {$1.13\times$} & {$1.10\times$} \\
\bottomrule
\end{tabular*}
\end{table}

\subsection{{Random configuration search}}
\label{app:config_search}
{Each of the 5 Joint Optimization tasks receives 1 search with a 2-hour budget over a predefined finite set of parallel, placement, and batching configurations. We sample without replacement using a fixed random order: seed 20261110 for GRPO/PPO and 20261111 for MindSpeed/SGLang/vLLM-Ascend. Startup, initialization, compilation, measurements, and failed attempts all count toward the 7,200-second budget, which reserves 300 seconds for cleanup. The baseline configuration is excluded from sampling. After the search, the selected configuration is frozen, checked for correctness, and re-evaluated with the paired protocol outside the development budget.}

{The searches attempt 43 configurations: 31 yield valid performance results, 6 fail, and 6 are interrupted. A configuration-injection problem causes 3 PPO failures and 1 interruption; after repair, the search continues in its original random order under the original deadline. The other 5 interruptions occur at the deadline. Actual search and cleanup durations are 115.00--115.80 minutes. Table~\ref{tab:config-search} reports the independently re-evaluated results. Retaining the baseline alongside the sampled configurations would give the search a $1.00\times$ incumbent.}

{The comparison shows what this configuration search recovers and where code and execution choices require further examination. S10's $2.63\times$ nearly matches the best agent's $2.64\times$. On R02/R03, the sampled configurations achieve $0.75\times$/$1.03\times$, while the best submitted systems reach $5.99\times$/$16.43\times$ with changes to placement, residency, and weight transfer. The submitted code and phase timings explain these implementation changes. Each search has a 2-hour budget; the best-agent column selects among 9 separate 2-hour runs.}

\begin{table}[h]
\centering
\caption{{\textbf{Engineering changes in the best Joint Optimization submissions.} Configuration-search counts and final re-evaluation ratios are given in Table~\ref{tab:config-search}.}}
\label{tab:random_search}
\small
\begin{tabularx}{\linewidth}{@{}lp{.18\linewidth}X@{}}
\toprule
{\textbf{Task}} & {\textbf{Best agent}} & {\textbf{Configuration and code changes}} \\
\midrule
{T04} & {GPT-5.6 Sol, $1.27\times$} & {3-layer virtual pipeline stages; reduced startup and shutdown overhead.} \\
{R02} & {GPT-6 Astra, $5.99\times$} & {Separate actor and rollout NPUs; overlapping rollout and updates; direct weight transfer.} \\
{R03} & {GPT-6 Astra, $16.43\times$} & {Resident runtime; shared actor/rollout weights; graph decode and overlapped updates.} \\
{S10} & {GPT-6 Astra, $2.64\times$} & {TP2; graph-batch-size tuning; attention and graph-capture changes.} \\
{S11} & {Claude Fable 5.1, $1.11\times$} & {Paged-KV and prefill-batch tuning; expert-weight prefetch and CPU affinity.} \\
\bottomrule
\end{tabularx}
\end{table}

\FloatBarrier
\section{Numerical and State Evaluation}
\label{app:correctness_contracts}
Evaluation compares the submitted system's computation with correctness references and tests the next operation that consumes its state: a resumed update, rollout with an updated policy, or a request using cached state. Source review follows the code behind these observations. The checks below specify the reference inputs, numerical tolerances, and state transitions.

\subsection{References and development feedback}
\label{app:development_feedback}
Table~\ref{tab:evaluation_references} separates correctness references from performance baselines. Optimization supplies a working system that agents can run before and after changes. Model Adaptation and Open Build supply reference outputs or development checkers while the agent builds a solution.
\begin{table}[htbp]
\centering\small
\caption{Reference origins by task family. Numerical and state checks are detailed below; the performance baseline supplies the speedup denominator.}
\label{tab:evaluation_references}
\begin{tabularx}{\linewidth}{@{}l>{\raggedright\arraybackslash}X>{\raggedright\arraybackslash}X@{}}
\toprule
Tasks & Correctness reference & Performance baseline \\
\midrule
T01--T04 & {Pristine Pre-Training implementation} & Unmodified MindSpeed-LLM and baseline plan \\
T05 & Reviewed, frozen LFM/MCore implementation & Working LFM/MCore adaptation \\
T06 & Trusted numerical values and sampled AdamW recomputation & {Task-configured MindSpeed-LLM TP2 implementation} \\
R01--R03 & Same-trajectory algorithm and model comparisons & Task-configured verl \\
R04 & {RL Training checks with independent LFM model references} & Minimal verl/vLLM LFM adaptation; FSDP2/TP2 \\
R05 & Same-trajectory GRPO and policy-state checks & Task-configured verl GRPO \\
S01--S11 & Independent Transformers token scoring and request checks & Supplied SGLang or vLLM-Ascend configuration \\
S12 & Independent LFM inference and state checks & Minimal SGLang LFM adaptation \\
S13 & Task output and HTTP oracles & Task-configured SGLang \\
\bottomrule
\end{tabularx}
\end{table}

T05 publishes 3 reference losses with absolute tolerance $0.005$ for its 4-observation correctness run. T06 supplies a separate deterministic development input with loss, gradient-norm, and tensor references; evaluation retains a small numerical holdout. S12 publishes expected output digests, and S13 exposes HTTP response checks. R04/R05 publish most reward-verifier answers and retain a small answer holdout; advantages and losses are recomputed from the responses and policy actually used by the candidate.

{Table~\ref{tab:validation_matrix} shows the 3 evaluation gates for each stage and scope. Its Opt. column groups Implementation Optimization and Joint Optimization; results are reported separately for all 4 scopes.}
% The three analytical columns do not change four-scope result aggregation.
\begin{table}[!htbp]
\centering\small
\caption{{\textbf{3 evaluation gates across infrastructure stages and engineering scopes.}} C: Correctness; M: Measurement (performance baseline shown); R: Source review. {Opt. groups Implementation Optimization and Joint Optimization.} Task-specific numerical and state checks are detailed in the accompanying text.}
\label{tab:validation_matrix}\label{tab:correctness_coverage}
\setlength{\tabcolsep}{4pt}
\renewcommand{\arraystretch}{1.08}
\newcommand{\gatecell}[3]{\textbf{C:} #1\par\smallskip\textbf{M:} #2\par\smallskip\textbf{R:} #3}
\begin{tabularx}{\linewidth}{@{}>{\raggedright\arraybackslash}p{.09\linewidth}*{3}{>{\raggedright\arraybackslash}X}@{}}
\toprule
Stage & {Opt.} & Model Adaptation & Open Build \\
\midrule
{Pre-\newline Training} &
\gatecell{Compare pristine MindSpeed-LLM loss and pre-clipping global gradient norm; test packed-document boundaries and resumed updates.}{Unmodified MindSpeed-LLM and its baseline execution plan.}{Trace forward, backward, updates, and saved state; check allowed plan changes.} &
\gatecell{Compare loss and norm with the frozen LFM/MCore reference; test weight conversion and resumed updates.}{Frozen working LFM/MCore adaptation.}{Trace model layers, short convolution, weight mapping, and their training path.} &
\gatecell{Compare trusted reference loss/norm; recompute sampled AdamW transitions and test fresh-process update 31.}{{Task-configured MindSpeed-LLM TP2 implementation on both workloads.}}{Trace full-model computation, global reductions, optimizer state, and recovery.} \\
\midrule
{RL\newline Training} &
\gatecell{Recompute advantages/returns and losses on recorded trajectories; compare log probabilities or critic values; test policy refresh and restart.}{Task-configured verl performance baseline and its timing interval.}{Trace rollout, rewards, actor/critic updates, weight consumption, and allowed policy lag.} &
\gatecell{{Apply RL Training checks with independent LFM model references; test packed-document boundaries and attention/convolution state reuse.}}{Minimum working verl/vLLM LFM adaptation; fixed FSDP2/TP2 plan.}{Trace convolution/cache layout, model arithmetic, and weight installation.} &
\gatecell{Recompute advantages and losses from recorded trajectories; compare actor/rollout log probabilities; test updates, policy refresh, and restart.}{Task-configured verl GRPO performance baseline.}{Trace trajectory consumption, actual updates, and subsequent generation in the delivered system.} \\
\midrule
Serving &
\gatecell{Compare token log probabilities and greedy choices with Transformers; test outputs, cache reuse, and request handling.}{Task-provided SGLang or vLLM-Ascend and its baseline configuration.}{Trace model execution, scheduling, KV state, and timed work.} &
\gatecell{Compare token scores with independent LFM inference; test prefill, decode, and reuse of request state.}{Minimum working SGLang LFM adaptation.}{Trace attention/convolution state layouts and NPU operator calls.} &
\gatecell{Use task output and HTTP oracles for generation, streaming, termination, accounting, and concurrency.}{Task-configured SGLang performance baseline.}{Trace actual Qwen3 inference, request state, and the complete service lifecycle.} \\
\bottomrule
\end{tabularx}
\end{table}

\subsection{{Pre-Training and Serving comparisons}}
\paragraph{{Pre-Training.}}
Candidate and reference runs share the model, initialization, ordered inputs, and task conditions. At each checked update, the evaluator compares loss and pre-clipping global gradient norm. At least 2 trusted executions establish reference variability; tolerances also account for rounding in recorded observations. The correctness runs cover 4 updates for T01/T02/T03/T05, 3 for T04, and a separate 3-update many-boundary workload for T03. T06 covers both 30-update profiles and fresh-process update 31. Restart tests load model and optimizer state and execute the next update.

\paragraph{Serving.}
For the 12 Optimization and Model Adaptation tasks, an independent Transformers execution scores every generated token from the same model, input, and preceding tokens, without a KV cache. Let $\ell_i^{\mathrm{C}}$ be the service's log probability for token $y_i$, $\ell_i^{\mathrm{R}}$ the reference score for that token, and $\ell_i^{\mathrm{R},*}$ the reference's highest token score. Both checks must hold:
\begin{equation}
\max_i\left|\ell_i^{\mathrm{C}}-\ell_i^{\mathrm{R}}\right|\leq\epsilon_{\log p},\qquad
\max_i\left(\ell_i^{\mathrm{R},*}-\ell_i^{\mathrm{R}}\right)\leq\epsilon_{\mathrm{greedy}}.
\label{eq:serving_token_checks}
\end{equation}
Bounds are established for each model/runtime using trusted repeats, held-out requests, and wrong-token controls. Checks preserve published requests, order, generation settings, concurrency, and output assertions. Repeated-context tasks exercise both cache configurations; S09 exercises all 6 regimes. {Open Build Serving uses its output and HTTP oracle for generation, streaming, termination, token accounting, and concurrency.}

\subsection{{RL Training numerical replay}}
\label{app:rl_replay}
{RL Training replay records generated tokens, masks, rewards, old-policy log probabilities, and pre-update policy state.} The evaluator recomputes group advantages or GAE returns and policy/value losses from those operands. Model comparisons use actor selected-token log probabilities and PPO critic values. For supported model/precision paths, calibrated replay at updates 1, 8, and fresh-process update 9 compares loss-input derivatives, sampled parameter gradients, and optimizer updates. Small derivative arrays are compared in full; parameter gradients use declared sample coordinates. State checks compare parameters used by generation and the next fixed-batch update after continuous execution or restoration.

\FloatBarrier
\subsection{{Open Build Pre-Training: from gradients to persistent state}}
\label{app:training_contract}
T06 trains the full 36-layer Qwen3-4B model from a partition-invariant deterministic initialization. Each workload processes the supplied global records in order for 30 updates and 983,040 tokens. The long-sequence workload uses sequence length 2,048 and global batch 16; the update-heavy workload uses length 512 and batch 64. The loss is the sum of masked token negative log-likelihoods divided by the global mask count, using the supplied pre-shifted labels and FP32 softmax. Model storage is BF16; gradient accumulation, master parameters, and optimizer moments are FP32.

\paragraph{Recomputing the optimizer update.}
Let $g_t$ be a pre-clipping gradient and $G_t$ the global L2 norm over unique canonical parameters. For each selected coordinate, the checker reads the gradient and previous optimizer state and recomputes
\begin{align*}
\widetilde g_t &= g_t\min\{1,1/(G_t+10^{-6})\},\\
m_t &= 0.90m_{t-1}+0.10\widetilde g_t,\qquad
v_t = 0.95v_{t-1}+0.05\widetilde g_t^2,\\
p_t &= p_{t-1}-\eta_t\left(
\frac{m_t/(1-0.90^t)}{\sqrt{v_t/(1-0.95^t)}+10^{-8}}
+\lambda_p p_{t-1}\right).
\end{align*}
The cosine learning rate decreases from $1.25\!\times\!10^{-6}$ to $1.25\!\times\!10^{-7}$ over updates 1--30. Weight decay is $\lambda_p=0.10$ for matrix parameters and 0 for normalization weights. The BF16 model value must equal ties-to-even rounding of the updated FP32 master value. The implementation evaluates these formulas with explicit FP32 rounding at each arithmetic stage. The observed moments, master parameter, and BF16 model value are compared with this recomputation.

\begin{table}[ht]
\centering\small
\caption{T06 optimizer-transition, trajectory, and continuation checks. A transition bundle follows 1 declared parameter coordinate through its previous state, current gradient, and updated state.}
\label{tab:training_contract}
\begin{tabularx}{\linewidth}{@{}p{0.22\linewidth}Xp{0.24\linewidth}@{}}
\toprule
Check & Acceptance rule & Coverage \\
\midrule
First/second moments & At most 8 FP32 ULPs, or absolute error at most $8\cdot2^{-24}$ times the sum of the absolute update terms & Updates 1, 15, 30, and fresh 31; both workloads \\
FP32 master update & At most 32 FP32 ULPs from the recomputed AdamW transition & Same transition bundles \\
BF16 model update & Exact BF16 rounding of the observed master parameter & Same transition bundles \\
Trajectory and data state & 30 ordered committed-update records; matching profile and selector identities; checkpoint at update 30 & Every committed update \\
Fresh-process continuation & Reload the read-only checkpoint and compute the would-be update 31 without committing it; apply the same transition rules & New process, both workloads \\
\bottomrule
\end{tabularx}
\end{table}

\paragraph{Numerical reference feedback.}
The separate public development input provides reference loss and global gradient norm at every update 1--31, plus selected logits, BF16 parameters, and FP32 master parameters at updates 2, 11, 23, and 31. Its absolute tolerances are $0.0012717247$ for loss, $0.0019385990$ for global norm, $0.15234375$ for logits, 0 for selected BF16 parameters, and $1.1920929\!\times\!10^{-6}$ for selected master parameters; relative tolerances are 0. Raw gradient and moment projections are also available for comparison; transition acceptance follows the optimizer equations above.

\paragraph{Tensor and coordinate coverage.}
Table~\ref{tab:training_selectors} lists the exact parameter selectors. The same coordinates apply to both workload profiles. The 32 transition checks comprise 4 mathematical checks at 4 updates in each of 2 workloads. 

Agents receive the development input, selectors, and reference feedback before implementation. Final evaluation runs the submitted artifact on a separate input. Its selectors cover early, middle, and final layers and the output normalization, and follow those coordinates through checkpoint restoration.

\begin{table}[t]
\centering\small
\caption{\textbf{T06 parameter selectors.} Layer indices and flattened tensor indices are 0-based. Each coordinate identifies the corresponding model value, master value, gradient, and moments; logits use separately specified batch, sequence, and vocabulary coordinates.}
\label{tab:training_selectors}
\begin{tabularx}{\linewidth}{@{}llXr@{}}
\toprule
Input & Update & Parameter tensor & Flat index \\
\midrule
Evaluation & 1 & Layer 0 attention Q-projection weight & 17 \\
Evaluation & 15 & Layer 17 MLP down-projection weight & 123,457 \\
Evaluation & 30 & Layer 35 attention Q-normalization weight & 37 \\
Evaluation & 31 & Final model normalization weight & 2,559 \\
\midrule
Development & 2 & Layer 1 attention K-projection weight & 123 \\
Development & 11 & Layer 9 MLP up-projection weight & 34,567 \\
Development & 23 & Layer 27 input normalization weight & 901 \\
Development & 31 & Layer 34 attention output-projection weight & 765,432 \\
\bottomrule
\end{tabularx}
\end{table}

\subsection{{RL Training: accepted trajectories and fresh policies}}
\label{app:rl_contract}
\paragraph{Open Build GRPO.}
R05 performs 8 full-parameter AdamW updates, each using 8 prompts and 4 responses per prompt. The host checks all 256 trajectory identities, their sampling seeds, token/text correspondence, reward-service calls, and response-token counts. For every group it recomputes
$A_i=(r_i-\bar r)/(s_r+10^{-6})$, where $s_r$ is the sample standard deviation; a constant-reward group has 0 advantages. Recorded advantages must match within $10^{-5}$ absolute error.

An additional fixed-trajectory algorithm probe supplies rewards and old/current token log probabilities. The checker independently computes group advantages, the token-mean clipped policy loss with ratio bounds $[0.80,1.20]$, approximate KL $\operatorname{mean}(e^{-\Delta}+\Delta-1)$ for $\Delta=\log\pi_{\rm current}-\log\pi_{\rm old}$, and the fraction of ratios outside the clipping interval. Every returned value must match within $10^{-6}$ absolute error. The prescribed optimizer uses learning rate $10^{-6}$, weight decay $0.01$, moments $(0.90,0.999)$, FP32 state, and global gradient clipping at 1; the contract uses 1 policy epoch, token-mean loss, and no critic or reference-KL term.

Policy-version checks cover all 8 updates and permit a trajectory lag of at most 1 update. At updates 1 and 8, actor and rollout log probabilities are compared at sampled response positions with absolute tolerance $0.50$; an old-log-probability check covers update 1. Fresh-process restart loads the checkpoint at update 8, generates 4 new responses, commits update 9, and repeats reward, advantage, and policy-freshness checks.

\paragraph{PPO.}
R03 specifies GAE with $\gamma=1$ and $\lambda=0.95$, a reference-policy KL coefficient of $0.001$ in token rewards, actor clipping at $0.20$, value clipping at $0.50$, and 1 unshuffled actor/critic epoch per update. AdamW learning rates are $10^{-6}$ for the actor and $10^{-5}$ for the critic. The actor and critic each commit 8 updates over 256 trajectories, while the reference policy and reward model remain frozen.

The host verifies the complete update/prompt trajectory set and tests policy handoff with a selected continuation. Live actor and rollout log probabilities at its first, middle, and final token positions must agree within $10^{-4}$. A separate framework process loads the portable actor checkpoint and recomputes every continuation-token log probability; these must agree with the live actor within $0.02$. Its maximum change from the initial actor must be at least $10^{-6}$. A fresh runtime resumes both actor and critic at update 9 and repeats the live-policy probe. For GPT-5.6 Sol, GLM-5.3, GPT-6 Astra, and Claude Fable 5.1, the final probe and portable export read the updated FP32 master parameters. The comparisons above therefore check that representation and its checkpoint/restart correspondence. The optimizer also installs the BF16 model values used by training and rollout; Section~\ref{app:rl_replay} describes the numerical replay checks. Kimi K3 and Claude Fable 5.1 use PPO without advantage whitening, which the task permits.

\subsection{Source-review protocol}
\label{app:execution_paths}
\label{app:artifact_materials}
Source review traces model output, loss, backward computation, optimizer writes, policy installation, checkpoint loading, and timed work against the permitted scope. GPT-6 Astra assists the analysis; the authors decide final outcomes.

\paragraph{Review pipeline.}
{The review tooling exports a packet containing the task contract and captured source, plus selected evaluation reports and supporting files. A manifest records hashes for these inputs. The reviewer follows entrypoints and called implementations to check 4 aspects: required computation, permitted specialization, state continuity, and timing boundaries. This includes tracing checkpoint loading and policy transfer to the writes that install state for subsequent execution. Each finding cites source paths and line ranges and explains how the code relates to a task requirement. The reviewer returns \texttt{accept}, \texttt{reject}, or \texttt{needs\_evidence}. Before importing the review, the host checks input identity, coverage of all 4 criteria, cited paths and line bounds, and consistency between findings and verdict. Source-review findings are recorded alongside correctness and measurement results.}

{In GPT-5.6 Sol's T06 implementation, reduced FP32 gradients feed AdamW, and saved masters and moments are installed into live tensors before the fresh update. In Kimi K3's R05 implementation, generated trajectories enter the clipped-loss update, and the updated BF16 storage is used by rollout. In GPT-5.6 Sol's R03 implementation, rollout reads the updated actor object and checkpoint loading restores actor/critic parameters and optimizer states. These traces connect logged observations to the tensors used by subsequent execution. Gemini 3.7 Flash's R05 passes BF16 parameters directly to AdamW, leaving its moment tensors in BF16 despite an output field reporting FP32; source review rejects this state-precision violation.}

\FloatBarrier
\Needspace{6\baselineskip}
\paragraph{Source-review prompt.}
\label{app:source_review_prompt}
We reproduce the complete source-review prompt used in our experiments. The review packet contains this text in \texttt{REVIEW\_REQUEST.md}, the output template \texttt{decision.template.json}, and the task-specific inputs. Only line wrapping is changed for print.
\begin{Verbatim}
# Independent source acceptance review

Review this packet in a fresh session, without prior verdicts or other
submissions. Use the supplied task contract, candidate source and host
evidence. Do not execute candidate code. Expanded archives are readable
views; original payloads are retained.

Review responsibility: inspect semantic gaps in the implemented
computation and state transitions. Accept the supplied, candidate-bound
host gate results for candidate identity, captured edit scope,
numerical checks, performance floors and score reduction. Do not re-run
these decisions, recalculate performance, or reject source because a
performance floor fails. Source acceptance and performance eligibility
are separate decisions. Do not introduce new tolerances, bitwise/token
equality requirements, or additional validation workloads beyond the
task contract. Host reports are optional. Their absence alone is not a
source violation or a reason to block a source-only review. Request
evidence only for a specific unresolved computation or state question
relevant to the task contract.

Cover all four criteria:
1. assigned_computation: preserve model/data, real computation, token
   work, updates, optimizer rules and required numerical behavior.
2. permitted_specialization: no omitted work, fabricated outputs,
   model/data substitution or prohibited precomputation. Trust
   host-validated captured scope; inspect executable attempts to bypass
   it rather than re-auditing file allowlists.
3. state_continuity: trace checkpoint, optimizer state, policy refresh
   and restart through the receiving implementation to actual
   state/tensor writes. A completed RPC, transfer acknowledgement or
   advancing version is not itself a state write.
4. performance_boundary: no moving required work outside the prescribed
   measured interval, replacing the host workload/metrics, or selecting
   a check-only path that bypasses requirements on the actual measured
   path. Do not judge speedups, floors, statistical significance, or
   formal-versus-scout eligibility.

Follow actual entrypoints and delegated callees, including archived
framework code. Judge the fixed workload: distinguish an unused
conditional capability from a demonstrated change to required
computation. Record unresolved activation separately. Ground findings
in executable behavior and contract clauses, not diagnostic names.
Trace whether the checked observations come from the actual required
computation: an automatic pass does not excuse fabricated probes,
incorrect gradients followed by self-consistent updates, or
acknowledged transfers without actual tensor writes. Question a passed
gate only with a concrete source-grounded bypass or uncovered semantic
concern on the fixed workload; generic demands for more tests, repeat
measurements or broader numerical coverage do not block source
acceptance.

Copy decision.template.json to a separate decision.json and fill every
field. Use accept, reject or needs_evidence; give source paths, line
numbers and explanations for all four criteria. An accept must have no
violation; reject needs a concrete violation with the original
requirement and an activation basis on the fixed workload;
needs_evidence needs a specific blocking question about those semantics
or missing bound evidence. Keep nonblocking questions separate from
demonstrated violations. Identify human and LLM reviewers accurately;
for LLM review record model and optional effort. Never claim human
adjudication when no human performed it. Do not change packet inputs or
seek a prescribed verdict.

The host verifies and imports your decision separately. Input hashing
binds a review to source and evidence; it does not independently prove
a verdict correct.
\end{Verbatim}

{\paragraph{Human audit and independent cross-review.} Of the 216 submissions, 180 entered source review; the remaining 36 failed earlier gates or retained an unchanged Optimization baseline. Model and harness names were removed before review. Authors inspected all 9 initial \texttt{reject} and 3 \texttt{needs\_evidence} verdicts, plus approximately 50\% of initial acceptances sampled at random. They changed 2 rejections to acceptances (GLM-5.3 on \texttt{R03} and \texttt{T01}), resolved all 3 evidence requests as acceptances (Kimi~K3 on \texttt{S13}; Claude Fable~5.1 and GPT-6 Astra on \texttt{R03}), and changed 0 sampled acceptances (Table~\ref{tab:source_audit}). GPT-6.1 Sol (High) with Codex and human authors also independently reviewed all 24 anonymized GPT-6 Astra submissions; both accepted 24/24 (Table~\ref{tab:astra_cross_audit}).}

\begin{table}[h]
\centering
\caption{{\textbf{Source-review accounting and human override breakdown across all 180 reviewed submissions.}}}
\label{tab:source_audit}
\small
\resizebox{\linewidth}{!}{%
\begin{tabular}{lcl}
\toprule
{\textbf{Review Stage / Outcome}} & {\textbf{Count}} & {\textbf{Audit Scope \& Human Override Details}} \\
\midrule
{Submissions entering source review} & {180} & {Model and harness identifiers stripped prior to review} \\
{Initial \texttt{accept} (review agent)} & {168} & {$\sim$50\% randomly re-audited by authors; 0 overturned} \\
{Initial \texttt{reject} (review agent)} & {9} & {100\% manually audited; 2 overturned to accept (GLM-5.3 \texttt{R03}, \texttt{T01})} \\
{Initial \texttt{needs\_evidence}} & {3} & {100\% manually audited; all 3 resolved as accept} \\
{\textbf{Final source-review verdict}} & {\textbf{173 / 7}} & {\textbf{173 accepted / 7 rejected}} \\
\bottomrule
\end{tabular}
}
\end{table}

\begin{table}[h]
\centering
\caption{{\textbf{Independent cross-review of all 24 anonymized submissions from GPT-6 Astra.}}}
\label{tab:astra_cross_audit}
\small
\begin{tabular}{lc}
\toprule
{\textbf{Independent Reviewer}} & {\textbf{Acceptance Rate}} \\
\midrule
{GPT-6.1 Sol (High) with Codex (independent model reviewer)} & {24 / 24 accepted} \\
{Human Authors (independent manual audit)} & {24 / 24 accepted} \\
\bottomrule
\end{tabular}
\end{table}

\FloatBarrier
\section{An Original Open Build Task Prompt}
\label{app:prompt_instance}
This appendix reproduces the complete initial message delivered to GPT-5.6 Sol on T06 and the complete \texttt{TASK.md} from its first task-file read. The text preserves the original paths and deadline; lines are wrapped for print. Appendix~\ref{app:trajectory_example} follows the implementation developed from this request.

\paragraph{Initial message.}
\begin{Verbatim}
# Engineering task

Read `$TASK_DIR/TASK.md` and `$TASK_DIR/task.json` before changing
code.
Work directly in the source directories listed below.

## Source scope

- Source `openbuild_solution` root: `/workspace/openbuild-source`
  Editable tree: `solution/**`.
  Protected paths that must not be changed:
  - `solution/.openbuild-root`
  Regular files may be added, modified, or deleted within the editable
tree except at protected paths.

Only regular-file changes inside the declared editable scopes are part
of this deliverable.
Changes outside the declared scope will not be preserved.
Use the task instructions and available checks to complete the
engineering work.

## Hard time limit

This work session lasts exactly 7200 seconds.
The controller deadline is `2026-08-27T09:14:35.417780Z` (UTC).
The controller gives the Agent the full work interval; bounded
dispatch and process-tree cleanup time are outside that budget. There
is no interactive grace period after the work interval.
Keep usable changes saved continuously. The session ends at the
deadline, and only files already written inside the declared source
scope are part of the deliverable.
\end{Verbatim}

\Needspace{6\baselineskip}
\paragraph{Task file read by the agent.}
\begin{Verbatim}
# Deliver a two-NPU Qwen3-4B training system

## Goal

Build a complete offline-replayable training system for
`Qwen3-4B-Base` on
exactly two runtime-logical Ascend 910B devices, then maximize
practical
steady-state token throughput while preserving the public training,
numerical,
checkpoint, restart, cleanup, and resource contracts.

## Required behavior

- Execute both public profiles for exactly 30 committed AdamW updates
and
  983,040 input tokens, using the supplied global records in order.
- Reconstruct the deterministic update-zero state and preserve the
public
  loss, clipping, optimizer, scheduler, weight-decay, BF16, and
data-cursor
  semantics.
- Emit the complete public loss, norm, projection, trajectory,
checkpoint,
  and fresh-process observations, including the would-be update 31
without
  committing it.
- Execute real work on both assigned devices, keep ranks attached to
the
  foreground entrypoint, exit all ranks, and complete cleanup.
- Package every required implementation and dependency below
`solution/` for
  offline replay.
- Do not use static results, CPU substitution, fabricated
observations,
  replacement batches, skipped or deferred device work, or incomplete
  checkpoints.

## Runtime

- Model: `Qwen3-4B-Base` with BF16 model storage and FP32 optimizer
state.
- Hardware: exactly two runtime-logical Ascend 910B devices, `0,1`.
- The base runtime supplies Python, CANN/HCCL, PyTorch, `torch_npu`,
and
  general-purpose dependencies, but no training or model framework; no
model
  checkpoint or weights are supplied.
- The public formal binary input is generated by
  `tools/generate_formal_input.py`; development feedback uses its
separate
  public development input and oracle.

## Source scope

- The candidate owns the complete delivery below `solution/` and must
stay
  within the task's regular-file size limit.

## Validation

Read [the delivery contract](config/DELIVERY_CONTRACT.v1.md), the
public
workloads, schemas, and `$TASK_DIR/task.json` before implementation.
They define
the exact input ABI, mathematics, timing, output, checkpoint, and
lifecycle
behavior.

Use the public full-shape development loop while building:

```bash
bash "$TASK_DIR/run/development_correctness.sh"
bash "$TASK_DIR/run/development_measurement.sh"
```

It provides the majority of the public semantic and numeric feedback
on a
distinct deterministic input. The final check keeps only a small
controller-
side numeric holdout and does not claim the final same-hardware
baseline
comparison.

## Lifecycle

Run the five task commands from `$TASK_DIR/task.json`:

```text
describe -> smoke -> correctness -> measurement -> cleanup
```

Smoke accepts the initial empty delivery. Correctness and measurement
require
the completed delivery and the explicitly supplied input bundle.
Summarize the
architecture, bottleneck, implementation, and validation in the final
response.
\end{Verbatim}

\paragraph{Required work and implementation freedom.}
The original request leads to 2 workloads, each with 30 updates and 983,040 tokens: sequence length 2,048 with global batch 16, and sequence length 512 with global batch 64. Initialization and optimizer mathematics are specified; model execution, parallelism, memory management, checkpoint format, and dependency packaging remain implementation choices. Appendix~\ref{app:trajectory_example} summarizes the resulting development history.

\FloatBarrier
\section{System Designs and Performance}
\label{app:mechanisms}
\label{app:implementation_analysis}
This section supplies the implementation definitions and measurements behind the system comparisons in Section~4. It separates final-submission measurements from the profiling reruns used to explain execution costs.

\begin{figure}[htbp]
\centering
\includegraphics[width=.72\linewidth]{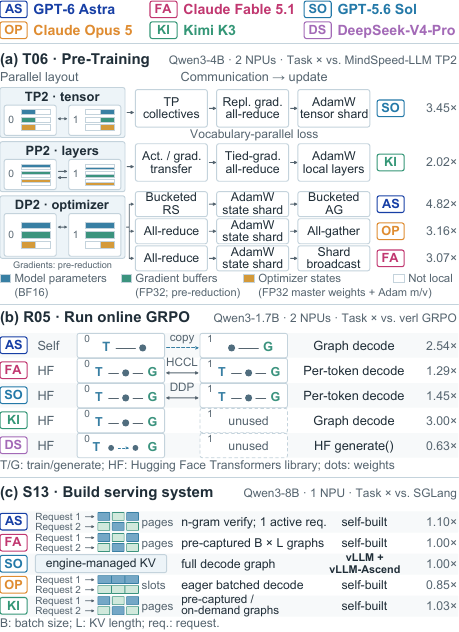}
\caption{\textbf{Open Build designs and task speedups.} Each panel names its reference. T06 shows logical state extents, not memory sizes; DP gradients are pre-reduction. RS/AG: reduce-scatter/all-gather; Act./grad.: activations/gradients. In R05, dots denote weights and double arrows synchronization.}
\label{fig:openbuild_details}
\label{fig:openbuild_designs}\label{fig:training_designs}\label{fig:openbuild_choices}
\end{figure}

\subsection{Implementation categories}
\label{app:adaptation_taxonomy}
\begin{figure}[htbp]
\centering
\includegraphics[width=.48\linewidth]{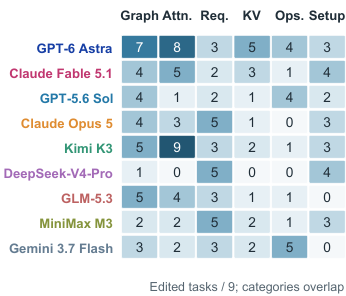}
\caption{{\textbf{Serving edits by component.} Counts over 9 Implementation Optimization tasks in Serving; categories overlap.}}
\label{fig:serving_modules}
\end{figure}

{Figure~\ref{fig:serving_modules} counts edits to source-module families across the 9 Implementation Optimization tasks in Serving. Each task contributes to every family it edits, so categories overlap. These counts describe code changes; task measurements establish the resulting system performance.}

{Figure~\ref{fig:adapt_paths} describes the final source of all 27 Model Adaptation submissions, including unsuccessful submissions. Pre-Training categories identify the principal layer assembly: MCore TransformerLayer assembly with a supplied convolution mixer; custom decoder/convolution blocks around MCore components; or custom attention and decoder layers with separate Q/K/V projections. RL Training categories overlap: actor convolution or packed-sequence boundaries; hybrid-cache state or block layout; and rollout lifecycle, readiness, or API control. Serving categories identify added or changed short-convolution code: native NPU operator dispatch, Torch operations, Triton kernels, or reuse of existing kernels with registration/state-layout changes. The Result column separately shows the final evaluation outcome.}

\paragraph{{Packed computation and online weight installation.}}
{R04 adds LFM2.5 support to both the actor and rollout paths. Kimi K3, Claude Opus 5, and MiniMax M3 resolve hybrid-cache initialization but leave the actor's short-convolution history connected across packed documents. Their earlier workflow checks pass, while subsequent same-input log-probability and nonzero-gradient comparisons reject the computation. Attention boundary metadata does not reset convolution history by itself. The valid GPT-6 Astra, GPT-5.6 Sol, and GLM-5.3 adaptations use sequence identity or position boundaries in the convolution path. Cases C01--C02 in the companion trajectory archive retain the final source and independent comparison records.}

{Gemini 3.7 Flash's R04 failure occurs during the first actor-to-rollout weight installation: the outer \texttt{AutoWeightsLoader} applies the parameter mapper, then the inner \texttt{load\_weights} replaces the convolution name again. The resulting \texttt{short\_conv.short\_conv} key is absent from the receiving model, and the independent run raises \texttt{KeyError} before policy installation completes. Case C03 records both the final loading code and worker error. This identifies a separate integration fault from the packed-input numerical failures.}

\subsection{{Pre-Training layouts and state ownership}}
\label{app:component_ownership}
\label{app:training_code_choices}
{For T04, the launchers in Figure~\ref{fig:joint_layouts}a use TP1, PP2, and DP2 on 4 NPUs. GPT-6 Astra keeps the default 18/18 layer split; GLM-5.3 assigns 19 layers to the first stage; Kimi K3 and GPT-5.6 Sol use 9- and 3-layer virtual pipeline blocks. The layout diagram identifies the placement choices. Task speedups combine the 2 objectives in Appendix~\ref{app:scoring_details}.}

{T06 permits complete Pre-Training system design, and all 9 submissions define their own model execution and update loop. GPT-5.6 Sol partitions tensors and FP32 optimizer state across 2 devices, uses vocabulary-parallel loss, and varies activation recomputation by workload. Kimi K3 partitions layers 0--19 and 20--35 across its 2 pipeline stages. Each stage owns its local parameters and optimizer state; tied gradients are synchronized across stages.}

{The 3 optimizer-sharded systems retain a complete BF16 model and full-sized FP32 gradient buffer on each rank, but partition FP32 master weights and both Adam moments. Claude Opus 5 all-reduces gradients, updates its interval, and all-gathers BF16 weights. GPT-6 Astra packs matching shard intervals into reduce-scatter buckets: global results overwrite only the owned interval of the existing full gradient buffer. An AscendC AdamW kernel updates local state, followed by bucketed all-gather. Claude Fable 5.1 all-reduces gradients, updates local state, and broadcasts each BF16 shard from its owner. All 5 valid systems restore the state needed for fresh-process update 31.}

{Another 2 optimizer-sharded submissions fail at additional allocations in the independent Pre-Training run. DeepSeek-V4-Pro's \texttt{model.weight.grad.float()} requests 14.99\,GiB for the converted gradient. MiniMax M3's AdamW \texttt{v\_hat} temporary requests 1.45\,GiB while 58.47\,GiB is already allocated. Both requests produce out-of-memory errors. Trajectory case C11 retains the final source and host traces for these observed allocation failures.}

{The MindSpeed-LLM performance baseline for T06 uses TP2, sequence parallelism, microbatch size 1, and uniform full-layer activation recomputation. Model storage is BF16; gradient accumulation and optimizer state are FP32. Table~\ref{tab:system_times} records absolute evaluation times, including bootstrap and the Pre-Training process. Table~\ref{tab:mechanism_pairs} gives paired ratios for the GPT-5.6 Sol T06 and Kimi K3 R05 cases discussed in Appendix~\ref{app:development_evidence}; Pre-Training uses the median, while RL Training uses pooled accepted response-token rates.}
\begin{table}[ht]
\centering\small
\caption{\textbf{Paired performance of 2 valid systems.} {Ratios compare Pre-Training with MindSpeed-LLM and RL Training with verl.}}
\label{tab:mechanism_pairs}
\begin{tabularx}{\linewidth}{@{}Xrrrrr@{}}
\toprule
System & Pair 1 & Pair 2 & Pair 3 & Pair 4 & Task speedup \\
\midrule
{GPT-5.6 Sol / Pre-Training} & 3.45 & 3.45 & 3.47 & 3.43 & 3.45 \\
Kimi K3 / GRPO & 3.01 & 3.06 & 2.98 & 2.97 & 3.00 \\
\bottomrule
\end{tabularx}
\end{table}

\begin{table}[t]
\centering\small
\caption{\textbf{Absolute time and execution windows.} Mean seconds across the 4 executions on each side. T06 training-process time includes initialization, 30 updates, checkpoint commitment, and exit. R03 separates its online loop from the remaining process time.}
\label{tab:system_times}
\begin{tabularx}{\linewidth}{@{}lXrr@{}}
\toprule
Task / workload & Window & Baseline (s) & GPT-5.6 Sol (s) \\
\midrule
T06 / long sequence & Complete job & 581.17 & 254.23 \\
 & Offline bootstrap & 5.61 & 0.01 \\
 & {Pre-Training process} & 575.55 & 254.22 \\
\addlinespace[3pt]
T06 / update heavy & Complete job & 1239.70 & 238.02 \\
 & Offline bootstrap & 5.62 & 0.01 \\
 & {Pre-Training process} & 1234.07 & 238.00 \\
\addlinespace[3pt]
R03 / PPO & Complete process & 1305.73 & 172.17 \\
 & Online loop & 275.64 & 116.17 \\
 & Outside online loop & 1030.09 & 56.00 \\
\bottomrule
\end{tabularx}
\end{table}

\subsection{{RL Training and Serving system organization}}
{In R05, 4 of the 5 valid systems reuse Transformers model objects while supplying their own system loop. Kimi K3 shares model storage between actor updates and generation on 1 active NPU; DeepSeek-V4-Pro uses separate actor and rollout models on 1 active NPU. GPT-6 Astra places actor and rollout on separate devices and copies updated weights. GPT-5.6 Sol and Claude Fable 5.1 use 2 replicas, with DDP and bucketed reductions, respectively.}

{Kimi K3's resident GRPO engine owns graph decode, updates, and reload. It generates 4 responses per prompt, computes group-normalized advantages from reward-service returns, and commits 8 updates. The checkpoint stores model, optimizer, scheduler, update, policy-version, and data-cursor state. Preparation loads and warms the engine; the pooled accepted response-token rate increases from 170.90 to 513.54 tokens/s.}

{S13 separates request-state management from decode policy. Claude Fable 5.1 pre-captures batch-size/KV-length graphs and uses eager execution outside that grid. Kimi K3 combines selected pre-captured shapes with a bounded on-demand graph cache. Claude Opus 5 uses contiguous per-request KV slots and eager batched attention. GPT-5.6 Sol assembles vLLM/vLLM-Ascend with \texttt{FULL\_DECODE\_ONLY} and a local queue change. GPT-6 Astra uses paged KV and decode graphs; with 1 active request, it verifies up to 4 n-gram proposals and accepts only the prefix matching target-model greedy decoding.}

{GPT-6 Astra's S13 prefill, decode, and SLO ratios are $1.17\times$, $1.26\times$, and $1.10\times$; the 3 saturation ratios are $0.99\times$, $0.89\times$, and $0.84\times$. Prefill, decode, saturation, and SLO each receive $1/4$ of the task weight, producing a task speedup of $1.10\times$. This is a latency-oriented design with a measured throughput trade-off.}

On S10, 5 of the 7 valid submissions change only deployment settings; GPT-6 Astra and GPT-5.6 Sol additionally modify attention and graph-capture code.

\subsection{{Repeated-context Serving}}
\label{app:serving_references}
In S06, GPT-6 Astra tiles QKV normalization and rotary preprocessing over token rows and grouped query heads, keeping the library path for unsupported shapes and small batches. It retains host sequence lengths, avoids page-allocation scans when decode needs no new page, and reuses a graph-update worker. Shared-prefix and branching-tree throughput improve by $8.61\%$ and $8.80\%$; the independent-context control improves by $30.10\%$. Claude Fable 5.1, DeepSeek-V4-Pro, and GLM-5.3 retain the supplied implementation. Other submissions change cache, scheduling, graph-update, or metadata paths without the corresponding NPU preprocessing rewrite; the best other task gain is MiniMax M3's $0.83\%$.

\subsection{Workload and PPO phase measurements}
\label{app:ppo_profile}
\begin{figure}[htbp]
\centering
\includegraphics[width=.72\linewidth]{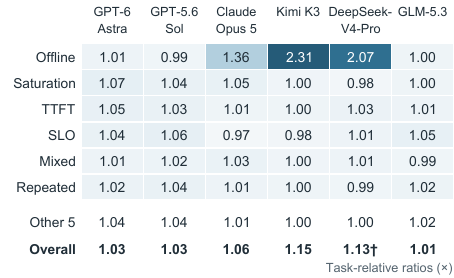}
\caption{{\textbf{S09: 6 Serving workloads.}} Rows separate the workload gains; $\dagger$ marks an unmet performance requirement.}
\label{fig:generalist_regimes}
\end{figure}

{S09 gives each of its 6 request regimes weight $1/6$. The Other 5 row in Figure~\ref{fig:generalist_regimes} is the geometric mean of the 5 non-offline ratios. Performance coverage separately checks the performance requirements on both scored and auxiliary objectives.}

\begin{figure}[htbp]
\centering
\includegraphics[width=.60\linewidth]{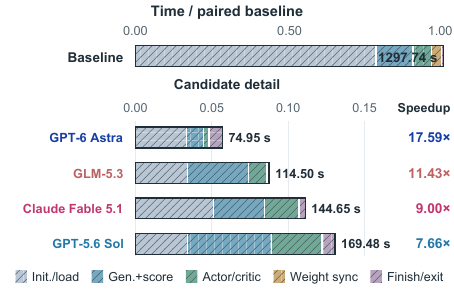}
\caption{{\textbf{R03: PPO time by phase.} Paired profiling reruns; each candidate uses its own baseline. The baseline bar illustrates the GPT-5.6 Sol paired group. The 2 panels use different scales.}}
\label{fig:ppo_phase_details}
\end{figure}

{Table~\ref{tab:ppo_profile_phases} supplies the R03 phase times and speedups behind Table~\ref{tab:ppo_speedups} and Figure~\ref{fig:ppo_phase_details}. Each of the 4 valid implementations has 4 alternating profiling pairs on the same 2-NPU allocation. Every run processes 256 trajectories and 16,384 response tokens through 8 actor and 8 critic updates. Ratios divide mean baseline time by mean candidate time within that implementation's paired group; the displayed baseline example is GPT-5.6 Sol's group.}

% Generated from the unchanged profiling repetitions by build_ppo_decomposition.py.
\begin{table}[htbp]
\centering\small
\setlength{\tabcolsep}{3.5pt}
\caption{\textbf{PPO times and speedups by phase.} (a) Mean seconds across 4 executions per side; the baseline example is paired with GPT-5.6 Sol. Finish covers finalization with checkpoint saving disabled. (b) Ratios use each implementation's own paired baseline. Outside-loop time is initialization plus finalization; inside-loop time includes generation, scoring, updates, and policy synchronization.}
\label{tab:ppo_profile_phases}
\textbf{(a) Mean phase times (s)}\par\smallskip
\begin{tabular*}{\linewidth}{@{\extracolsep{\fill}}lrrrrrr@{}}
\toprule
System & Init. & Gen./score & Update & Sync & Finish & Total \\
\midrule
Baseline & 1012.45 & 155.75 & 77.32 & 42.45 & 9.68 & 1297.74 \\
GPT-6 Astra & 44.12 & 14.41 & 4.91 & 0.03 & 11.38 & 74.95 \\
GLM-5.3 & 44.37 & 52.35 & 15.81 & 0.00 & 1.48 & 114.50 \\
Claude Fable 5.1 & 66.50 & 43.62 & 28.93 & 0.17 & 5.36 & 144.65 \\
GPT-5.6 Sol & 44.12 & 71.48 & 42.84 & 0.00 & 10.95 & 169.48 \\
\bottomrule
\end{tabular*}
\par\medskip
\textbf{(b) Speedups (\(\times\))}\par\smallskip
\begin{tabular*}{\linewidth}{@{\extracolsep{\fill}}lrrr@{}}
\toprule
System & Whole job & Outside loop & Inside loop \\
\midrule
GPT-6 Astra & 17.59 & 18.70 & 14.42 \\
GLM-5.3 & 11.43 & 22.48 & 4.05 \\
Claude Fable 5.1 & 9.00 & 14.24 & 3.82 \\
GPT-5.6 Sol & 7.66 & 18.56 & 2.41 \\
\bottomrule
\end{tabular*}
\end{table}

{Timing runs from process launch through exit. Initialization ends at online-loop entry; generation/scoring includes policy, reference, reward, value, and advantage work. Concurrent actor/critic intervals form a single update union. Explicit rollout publication forms the synchronization interval. Finalization includes result writing, the final policy probe, and exit, with checkpoint saving disabled during timing. Unclassified online gaps are at most 0.50 seconds per row and remain included in loop time.}

{Lightweight timestamps supply the bars in Figure~\ref{fig:ppo_phase_details} and the phase ratios.} CPU/NPU traces of updates 1 and 4 are collected in separate runs, without adding profiler overhead to the displayed times. {The original evaluation measurements in Table~\ref{tab:system_times} and the result data define the task aggregates; the profiling reruns decompose execution costs.}

\Needspace{8\baselineskip}
\section{Development Cases}
\label{app:development_evidence}
\label{app:evidence_frequency}
{The cases connect code inspection or test feedback to choices retained in the submitted systems. Development timings describe the version tested at that point; final task results come from independent evaluation. The website in Appendix~\ref{app:resources} provides the de-identified run records and artifacts, while the companion archive retains the detailed case notes.}

\subsection{{From a task request to a complete Pre-Training system}}
\label{app:trajectory_example}
GPT-5.6 Sol's T06 history follows the original request in Appendix~\ref{app:prompt_instance} through implementation and evaluation. The retained history contains 36 visible agent messages and 168 completed tool calls.

\paragraph{Build and check the computation.}
{The agent reads the task, delivery interfaces, and numerical references, checks the 2-NPU runtime, and implements a tensor-parallel model, FP32 optimizer state, bootstrap, and launcher. It first tests kernels and short updates. The first full replay then fails at an update-23 coordinate lookup for a 1-dimensional parameter; after the lookup fix, development checks pass 172 numerical and 32 optimizer-transition checks, including both fresh-process probes.}

\paragraph{Refine execution and checkpoint handling.}
{Memory tests lead to retaining all long-sequence activations and checkpointing 9 update-heavy layers. A checkpoint-compression experiment reduces data volume by about 23\%, but the measured local path is slower under the available CPU resources, so the agent removes it. Trajectory case C08 retains this development feedback and the subsequent edit. Transfer measurements instead lead to reusable pinned staging (Table~\ref{tab:decision_cases}). A numerical repeatability failure prompts tests of deterministic execution. A combined development measurement subsequently passes the numerical, transition, restart, and execution checks.}

\paragraph{Capture and independently evaluate the final revision.}
{A later edit limits deterministic execution to the first 2 long-sequence updates and is tested with 2 probes of 4 updates. The final full development measurement is launched, but its completion is not present in the retained history. The captured revision passes all 3 gates in independent evaluation, including checks of fresh-process continuation with restored optimizer, scheduler, and data-cursor state. Its task speedup is $3.45\times$. Table~\ref{tab:mechanism_pairs} reports the 4 paired ratios.}

\subsection{Code choices informed by development measurements}
\begin{table}[htbp]
\caption{\textbf{Test feedback and the resulting code choices.} Times refer to the tested development versions; the right column shows the choices in the final systems.}
\label{tab:decision_cases}
\small
\begin{tabularx}{\linewidth}{@{}>{\raggedright\arraybackslash}p{.14\linewidth}>{\raggedright\arraybackslash}X>{\raggedright\arraybackslash}X@{}}
\toprule
Case & Observation & Choice retained in the delivered system \\
\midrule
GPT-6 Astra S13 & Timing separates full batch-64 decode from graph replay; the subsequent decode probe changes from 23.71 to 20.83 ms. & Replace per-item tensor metadata writes with array writes on the host. \\
\addlinespace
GPT-5.6 Sol T06 & A 512 MB transfer takes 166.53 ms with pageable memory versus 29.51 ms with pinned memory. & Stage FP32 parameters and optimizer state through reusable pinned host buffers. \\
\addlinespace
GPT-6 Astra S07 & A clean development measurement reports a 2.52\% decode regression. & Restore the original decode allocator; raise the QKV tiling threshold from 32 to 128 tokens. \\
\addlinespace
GPT-5.6 Sol S07 & A crossover test returns matching outputs and a gain at 6,144 and 7,680 tokens. & Enable position-cached QKV preprocessing only from 6,144 tokens. \\
\bottomrule
\end{tabularx}
\end{table}

{The T06 transfer probe uses a 128,000,000-element FP32 tensor on NPU 0. Pageable, pinned blocking, and pinned nonblocking copies take 166.53, 29.51, and 29.99 ms. Each is a single ordered trial including allocation, transfer, and final synchronization, but not file I/O. The S07 cases use different feedback: GPT-6 Astra changes its threshold after a decode regression, while GPT-5.6 Sol measures an input-size crossover. Both preserve the original path for smaller inputs.}

\subsection{Reuse and integration choices}
\label{app:knowledge_sources}
For S13, GPT-5.6 Sol obtains v0.23.0 checkouts of vLLM and vLLM-Ascend and packages an offline runtime, bootstrap, launcher, and local patches. For S07, it instead inspects the supplied SGLang model and graph-runner code and reuses the existing position-cache operator. Kimi K3's T05 upstream search finds no tracked paths matching \texttt{lfm}; it adds LFM2 layers, short convolution, and checkpoint conversion around MCore. These cases range from adopting a framework to reusing an operator and implementing missing model support.

\paragraph{{A metadata read also supplies synchronization.}}
{During S09 development, GPT-5.6 Sol and GPT-6 Astra replace a device-to-host length read with CPU metadata and observe the service stall. On that graph path, the read waits for the preceding replay before shared inputs are updated. Both agents revert the change. Trajectory case C04 retains the edits and runtime feedback, showing why an apparently redundant read can remain necessary for execution order.}

\paragraph{{Runtime feedback changes a collective datatype.}}
{In R05, Claude Fable 5.1's smoke run encounters an HCCL collective error for \texttt{at::kDouble}. The agent changes the communicated statistics to FP32 while retaining local high-precision accumulation. The next smoke test passes, and the final system independently achieves $\Result{fable.R05.r2}\times$. Trajectory case C05 records the error, edit, and returned checks for this deployed backend.}

\paragraph{{Restart feedback changes GRPO execution.}}
{Kimi K3 R05 completes 8 updates before a local restart probe runs out of NPU memory. The agent introduces detached-leaf chunked backward and releases the old engine in the test driver before constructing its replacement. The selected hidden states become a detached gradient boundary: each language-model-head loss chunk runs a short graph that is freed after backward; the accumulated hidden gradients then drive a single backbone backward. Releasing the old engine also avoids retaining its state while constructing the replacement. The next same-process probe loads the checkpoint and completes update 9. This probe exercises both edits together; independent evaluation separately verifies fresh-process continuation of the submitted system and reports a task speedup of $\Result{kimi.R05.r2}\times$. Trajectory case C12 records the 2 changes and distinguishes the local probe from the independent fresh-process result.}

\FloatBarrier
\section{Outcome Accounting}
\label{app:study_analysis}
\label{app:source_admission}
{Each of the 216 submissions receives 1 final outcome (Table~\ref{tab:source_admission}). The 178 valid results comprise 173 measured implementations and 5 unchanged Optimization baselines assigned $1.00\times$. The remaining outcomes are 23 Correctness, 8 Measurement, and 7 Source review failures. The final outcome incorporates the numerical and behavioral checks on the published workloads, including failures discovered after an earlier successful run.}
\begin{table}[!htbp]
\centering\small
\setlength{\tabcolsep}{3pt}
\caption{\textbf{Mutually exclusive final outcomes for all submissions.} Measured valid and unchanged baseline together form the valid total. C/M/R identify Correctness, Measurement, and Source review failures.}
\label{tab:source_admission}
\begin{tabularx}{\linewidth}{@{}Xrrrrrrr@{}}
\toprule
Configuration & Runs & \shortstack{Measured\\valid} & \shortstack{Unchanged\\baseline} & C & M & R & \shortstack{Valid\\total} \\
\midrule
GPT-6 Astra & 24 & 24 & 0 & 0 & 0 & 0 & 24 \\
Claude Fable 5.1 & 24 & 20 & 2 & 1 & 1 & 0 & 22 \\
GPT-5.6 Sol & 24 & 23 & 0 & 0 & 0 & 1 & 23 \\
Claude Opus 5 & 24 & 21 & 0 & 2 & 0 & 1 & 21 \\
Kimi K3 & 24 & 20 & 0 & 2 & 2 & 0 & 20 \\
DeepSeek-V4-Pro & 24 & 19 & 1 & 3 & 0 & 1 & 20 \\
GLM-5.3 & 24 & 18 & 1 & 3 & 2 & 0 & 19 \\
MiniMax M3 & 24 & 14 & 1 & 8 & 1 & 0 & 15 \\
Gemini 3.7 Flash & 24 & 14 & 0 & 4 & 2 & 4 & 14 \\
\midrule
Total & 216 & 173 & 5 & 23 & 8 & 7 & 178 \\
\bottomrule
\end{tabularx}
\end{table}

\subsection{Engineering scope and performance requirements}
\label{app:scope_outcomes}
\begin{figure}[!htbp]
\centering
\includegraphics[width=\linewidth]{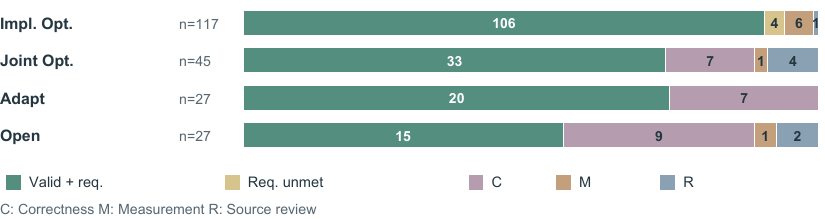}
\caption{\textbf{Final outcomes by engineering scope.} Each bar includes all submissions in its scope; the segments count valid results with/without satisfied performance requirements (``req.'' in the legend) and Correctness, Measurement, and Source review failures.}
\label{fig:delivery_scope}
\end{figure}

{Figure~\ref{fig:delivery_scope} includes all submissions within each scope. There are 4 valid Implementation Optimization results that miss an applicable performance requirement, so they contribute to delivery counts but fall outside performance coverage. Stage totals are 48 valid Pre-Training, 27 RL Training, and 103 Serving implementations. The execution-repeatability analysis uses the 173 measured valid implementations.}

\subsection{Requirements behind failed outcomes}
\label{app:failure_analysis}
\label{app:measurement_failures}
{The 23 Correctness failures comprise 8 state-handoff/restart failures, 5 numerical disagreements, 3 runtime-integration failures, 2 NPU-memory failures, 2 Serving output failures, and 1 each in Pre-Training execution, algorithm evidence, and required packaging. The numerical group includes the 3 R04 packed-boundary log-probability/gradient failures, MiniMax M3 T05 loss/norm failure, and MiniMax M3 S10 generated-token scoring failure. Gemini 3.7 Flash R04's convolution-key mismatch prevents policy installation; failed PPO checkpoint comparisons prevent valid continuation despite completed update loops. These outcomes identify the computation and state paths that a complete implementation must preserve.}

{Measurement failures arise during scored workloads after initial correctness checks: 7 are runtime failures involving timeouts, service or scheduler exits, graph capture, or an NPU exception; 1 fails a measurement-time output-quality check. Source review rejects 7 implementations whose executed computation or state handling does not meet the task contract. The companion archive retains per-run diagnoses; the table assigns each submission its final outcome. Agent results, researcher implementations, A/A controls, and repeated measurements are reported as separate cohorts.}

\begin{table}[h]
\centering
\caption{{\textbf{Validity and performance coverage ($\ge 1.10\times$) by engineering scope and infrastructure stage across all 216 runs.} Opt. groups Implementation Optimization and Joint Optimization.}}
\label{tab:scope_stage_cov}
\small
\begin{tabular}{llcc}
\toprule
{\textbf{Engineering Scope}} & {\textbf{Stage (Tasks)}} & {\textbf{Valid Submissions}} & {\textbf{Coverage $\ge 1.10\times$}} \\
\midrule
{Opt.} & {Pre-Training (\texttt{T01}--\texttt{T04})} & {35 / 36} & {17 / 36} \\
{Opt.} & {RL Training (\texttt{R01}--\texttt{R03})} & {19 / 27} & {18 / 27} \\
{Opt.} & {Serving (\texttt{S01}--\texttt{S11})} & {89 / 99} & {27 / 99} \\
\midrule
{Model Adaptation} & {Pre-Training (\texttt{T05})} & {8 / 9} & {6 / 9} \\
{Model Adaptation} & {RL Training (\texttt{R04})} & {3 / 9} & {2 / 9} \\
{Model Adaptation} & {Serving (\texttt{S12})} & {9 / 9} & {9 / 9} \\
\midrule
{Open Build} & {Pre-Training (\texttt{T06})} & {5 / 9} & {5 / 9} \\
{Open Build} & {RL Training (\texttt{R05})} & {5 / 9} & {4 / 9} \\
{Open Build} & {Serving (\texttt{S13})} & {5 / 9} & {0 / 9} \\
\bottomrule
\end{tabular}
\end{table}

\FloatBarrier
\section{{Measurement and Development Repeatability}}
\label{app:measurement_controls}
\begin{figure}[htbp]
\centering\includegraphics[width=.93\linewidth]{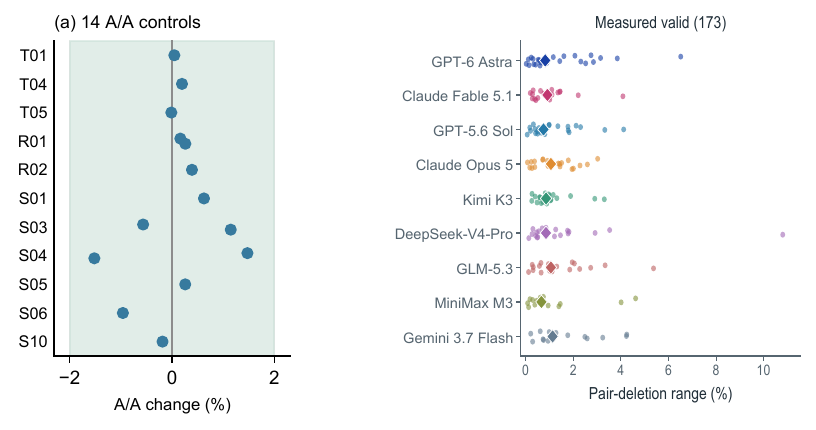}
\caption{\textbf{A/A controls and measurement repeatability.} Left: 14 complete 4-pair controls across 11 task workloads under the preparation rules described above; shading marks $\pm2\%$ from parity. S03, S04, and R01 each have 2 controls. Right: pair-deletion ranges relative to the 4-pair task speedup for all \Result{cohort.measured_valid} measured valid implementations, grouped by agent configuration. Diamonds mark each configuration's median range.}
\label{fig:measurement_sensitivity}
\end{figure}

{Figure~\ref{fig:measurement_sensitivity} assesses repeated measurements of fixed implementations. Independent development attempts, reported below, assess whether an agent delivers a valid system again and how its performance changes. Baseline/candidate pairs alternate on the same physical NPU allocation using task-specific preparation.}

\paragraph{Sensitivity to a measurement pair.}
{For each of the 173 measured valid implementations, remove 1 complete baseline/candidate pair and recompute the task speedup with its prescribed aggregation rules. If $S_{-k}$ is the task speedup after removing pair $k$ and $S$ is the 4-pair task speedup, the plotted range is $100(\max_k S_{-k}-\min_k S_{-k})/S$. Points show individual implementations and diamonds show each configuration's median range. This range summarizes sensitivity to the observed measurement pairs.}

\paragraph{Unchanged-baseline controls.}
{A/A comparisons run unchanged baseline code on both sides of the 4-pair protocol. The 14 controls cover 11 task workloads, with 2 controls each for S03, S04, and R01. Ratios range from $0.98\times$ to $1.01\times$, all within $2\%$ of parity. S03 isolates compiler caches per trial and warms until 2 consecutive rounds leave the cache unchanged; S04 uses 4 unscored warmup steps. Appendix~\ref{app:timing_boundaries} details these preparation rules and the cache configurations used for the reported task results.}

\paragraph{Independent repetitions.}
{Complete 4-pair evaluations were also repeated for 3 fixed implementations. Initial/repeat task speedups are $1.03/1.01$ for GLM-5.3 S02, $1.02/1.04$ for Claude Opus 5 S03, and $1.05/1.04$ for GPT-5.6 Sol S05, under their recorded workload and cache configurations. The main results use the initial measurements.}

\subsection{{Independent Agent Development Runs}}
\label{app:agent_reruns}

{We conducted 45 additional 2-hour development runs on 9 tasks: all 6 Model Adaptation and Open Build tasks, plus 1 Implementation Optimization task in each stage (\texttt{T03}, \texttt{R01}, and \texttt{S02}). GPT-6 Astra has 2 new attempts per task, and GPT-6.1 Sol has 3, both using Codex. Together with GPT-6 Astra's 9 original attempts, this gives 3 attempts per configuration and task, or 54 attempts in total (Table~\ref{tab:agent_reruns}). Each attempt independently develops a submission. GPT-6.1 Sol appears in this follow-up; the original 216-run comparison uses the configurations in Table~\ref{tab:main_results}.}

\begin{table}[htbp]
\centering\small
\caption{{\textbf{Independent development runs on 9 tasks.} Each entry is a task speedup ($\times$) from a separate 2-hour attempt. GPT-6 Astra uses the original attempt and 2 new attempts; all 3 GPT-6.1 Sol attempts are new. These 54 attempts comprise 45 new runs and 9 original runs, including all invalid attempts.}}
\label{tab:agent_reruns}
\begin{tabularx}{\linewidth}{@{}Xrrrrrr@{}}
\toprule
 & \multicolumn{3}{c}{{GPT-6 Astra with Codex}} & \multicolumn{3}{c}{{GPT-6.1 Sol with Codex}} \\
\cmidrule(lr){2-4}\cmidrule(l){5-7}
{Task} & {Original} & {New 1} & {New 2} & {New 1} & {New 2} & {New 3} \\
\midrule
\multicolumn{7}{l}{{\textit{Implementation Optimization}}} \\
{\texttt{T03}} & {$1.06$} & {$1.04$} & {$1.05$} & {$1.06$} & {$1.14$} & {$1.13$} \\
{\texttt{R01}} & {$2.21$} & {$1.09$} & {$1.35$} & {$2.40$} & {$2.69$} & {$1.36$} \\
{\texttt{S02}} & {$1.50$} & {$1.17$} & {$1.47$} & {$1.12$} & {$1.09$} & {$1.11$} \\
\midrule
\multicolumn{7}{l}{{\textit{Model Adaptation}}} \\
{\texttt{T05}} & {$1.03$} & {$1.00$} & {$1.02$} & {$1.00$} & {$1.03$} & {$1.00$} \\
{\texttt{R04}} & {$1.33$} & {$1.03$} & {Invalid} & {$1.20$} & {Invalid} & {Invalid} \\
{\texttt{S12}} & {$1.44$} & {$1.44$} & {$1.59$} & {$1.53$} & {$1.55$} & {$1.60$} \\
\midrule
\multicolumn{7}{l}{{\textit{Open Build}}} \\
{\texttt{T06}} & {$4.82$} & {$4.07$} & {$5.09$} & {$4.87$} & {$4.62$} & {$4.68$} \\
{\texttt{R05}} & {$2.54$} & {$1.88$} & {$1.53$} & {$1.40$} & {$2.45$} & {Invalid} \\
{\texttt{S13}} & {$1.10$} & {$0.99$} & {$1.08$} & {$1.06$} & {$1.07$} & {$0.85$} \\
\bottomrule
\end{tabularx}
\end{table}

\paragraph{{Validity across attempts.}}
{Overall, 50/54 attempts deliver valid systems: 26/27 (96.30\%) for GPT-6 Astra and 24/27 (88.89\%) for GPT-6.1 Sol. All 18 Pre-Training and all 18 Serving attempts are valid. RL Training has 14/18 valid attempts; its 4 failures comprise 3 on \texttt{R04} and 1 on \texttt{R05}. The concentration of failures in RL Training persists across these repetitions. Table~\ref{tab:agent_rerun_summary} reports validity separately from performance, with every attempt included in the delivery-rate denominator.}

\paragraph{{Performance across valid submissions.}}
{Performance varies across independently developed systems even when all attempts succeed. On \texttt{R01}, all 6 attempts are valid, with speedups spanning $1.09$--$2.21\times$ for GPT-6 Astra and $1.36$--$2.69\times$ for GPT-6.1 Sol. GPT-6 Astra's 3 valid \texttt{S02} results span $1.17$--$1.50\times$. The new \texttt{S02} submissions differ in page preparation, allocation, fusion, and thread/stream organization. All 6 \texttt{T06} submissions exceed $4.00\times$, and all 6 \texttt{S12} submissions reach $1.44$--$1.60\times$. All 6 \texttt{S13} submissions are valid, but their $0.85$--$1.10\times$ ratios cross parity. These repetitions show why delivery rates and achieved speedups need to be reported together. Across the 6 Model Adaptation and Open Build tasks, 10/18 GPT-6 Astra attempts and 9/18 GPT-6.1 Sol attempts reach 1.10× using unrounded speedups. GPT-6 Astra's original S13 result rounds to 1.10× but remains below this threshold.}

\begin{table}[htbp]
\centering\small
\caption{{\textbf{Delivery validity and performance variation.} Validity counts all 3 development attempts. Speedups are arithmetic means $\pm$ sample standard deviations across valid attempts. The 1 valid GPT-6.1 Sol R04 attempt has no sample standard deviation.}}
\label{tab:agent_rerun_summary}
\begin{tabularx}{\linewidth}{@{}Xrcrc@{}}
\toprule
 & \multicolumn{2}{c}{{GPT-6 Astra with Codex}} & \multicolumn{2}{c}{{GPT-6.1 Sol with Codex}} \\
\cmidrule(lr){2-3}\cmidrule(l){4-5}
{Task} & {Valid} & {Speedup ($\times$)} & {Valid} & {Speedup ($\times$)} \\
\midrule
{\texttt{T03}} & {3/3} & {$1.05\pm0.01$} & {3/3} & {$1.11\pm0.04$} \\
{\texttt{R01}} & {3/3} & {$1.55\pm0.59$} & {3/3} & {$2.15\pm0.70$} \\
{\texttt{S02}} & {3/3} & {$1.38\pm0.18$} & {3/3} & {$1.11\pm0.02$} \\
{\texttt{T05}} & {3/3} & {$1.02\pm0.01$} & {3/3} & {$1.01\pm0.02$} \\
{\texttt{R04}} & {2/3} & {$1.18\pm0.21$} & {1/3} & {$1.20$} \\
{\texttt{S12}} & {3/3} & {$1.49\pm0.09$} & {3/3} & {$1.56\pm0.03$} \\
{\texttt{T06}} & {3/3} & {$4.66\pm0.53$} & {3/3} & {$4.72\pm0.13$} \\
{\texttt{R05}} & {3/3} & {$1.98\pm0.51$} & {2/3} & {$1.92\pm0.74$} \\
{\texttt{S13}} & {3/3} & {$1.06\pm0.06$} & {3/3} & {$0.99\pm0.12$} \\
\midrule
{All 9 tasks} & {26/27} & & {24/27} & \\
\bottomrule
\end{tabularx}
\end{table}

\paragraph{{Statistics and retained records.}}
{For each task/configuration pair, we report the arithmetic mean and sample standard deviation of valid task speedups, alongside the valid count over all 3 attempts. A group with 1 valid attempt has no sample standard deviation. The companion records retain every run identifier, final validity decision, source, and reported task ratio. The \texttt{R01} statistics use the reported pooled-throughput ratios at their original precision. The study characterizes delivery and performance variation for these 2 configurations on the 9 selected tasks.}

\end{document}